%% file: main.tex
\documentclass{article}

\usepackage{microtype}
\usepackage{graphicx}
\usepackage{booktabs}
\usepackage{multirow}
\usepackage{xcolor}
\usepackage{colortbl}
\usepackage{pifont}
\usepackage{hyperref}

\usepackage[preprint]{icml2026}

\usepackage{amsmath}
\usepackage{amssymb}
\usepackage{mathtools}
\usepackage{amsthm}
\usepackage[shortlabels]{enumitem}
\usepackage[capitalize,noabbrev]{cleveref}

\graphicspath{{images/}}


\theoremstyle{plain}
\newtheorem{theorem}{Theorem}
\newtheorem{proposition}{Proposition}
\newtheorem{lemma}{Lemma}

\theoremstyle{remark}
\newtheorem{remark}{Remark}

\newcommand{\method}{MP\mbox{-}SST}
\newcommand{\R}{\mathbb{R}}
\newcommand{\E}{\mathbb{E}}
\DeclareMathOperator{\Var}{Var}
\DeclareMathOperator{\Cov}{Cov}
\DeclareMathOperator{\KL}{KL}
\DeclareMathOperator{\TV}{TV}
\DeclareMathOperator{\sd}{sd}
\newcommand{\NN}{\mathrm{NN}}
\definecolor{oursrow}{rgb}{0.925,0.945,0.985}
\newcommand{\flagred}{\textcolor[HTML]{D03B3B}}

\icmltitlerunning{Moment-Preserving Score-Smoothed Sequential Tempering for Asymptotically Exact Training-Free Conditional Generation}

\begin{document}

\twocolumn[
  \icmltitle{Moment-Preserving Score-Smoothed Sequential Tempering\\
  for Asymptotically Exact Training-Free Conditional Generation}

  \icmlsetsymbol{equal}{*}

  \begin{icmlauthorlist}
    \icmlauthor{Zhenyu Yao}{ntu}
    \icmlauthor{Daniel Paulin}{ntu}
  \end{icmlauthorlist}

  \icmlaffiliation{ntu}{College of Computing and Data Science, Nanyang Technological University, Singapore}

  \icmlcorrespondingauthor{Zhenyu Yao}{YAOZ0012@e.ntu.edu.sg}
  \icmlcorrespondingauthor{Daniel Paulin}{daniel.paulin@ntu.edu.sg}

  \icmlkeywords{generative models, score smoothing, sequential Monte Carlo, Bayesian conditioning, training-free generation}

  \vskip 0.3in
]

\printAffiliationsAndNotice{}

\input{Abstract}
\input{Introduction}
\input{RelatedWork}
\input{Method}
\input{Theory}
\input{Experiments}
\input{Conclusion}
\input{ImpactStatement}

\bibliography{References}
\bibliographystyle{icml2026}

\newpage
\appendix
\crefalias{section}{appendix}\crefalias{subsection}{appendix}\crefalias{subsubsection}{appendix}
\onecolumn
\input{AppendixMethod}
\input{AppendixTheory}
\input{AppendixExperiments}
\input{AppendixRelatedWork}

\end{document}

%% file: Abstract.tex
\begin{abstract}
Diffusion models are costly to train, and on a finite training set, sampling with the exact minimiser of their
objective only reproduces the training points. Their ability to generalise is partly attributed to a smoothing of this empirical
score. Performed explicitly at a fixed noise level, the smoothing spreads probability along the data manifold, and an
exponential tilt that restores the mean and covariance yields an explicit density that generalises without training.
Existing Langevin samplers for it are exact only after infinitely long runs and do not sample posteriors. We introduce
Moment-Preserving Score-Smoothed Sequential Tempering (\method), a training-free sampler that reweights particles from
the Gaussian mixture of the training points to this density in finitely many steps. A maximal-coupling selection
replays one recorded run into any number of independent samples, and conditioning on a classifier or a text prompt
continues the run to the posterior. With exact weights and Metropolis-adjusted moves, \method{} is asymptotically
exact. We prove that its path is a moment-constrained Fisher--Rao gradient flow and that no step size enters its
error. On CelebA-HQ, it generates unconditional samples in minutes on a laptop CPU and, at equal memorisation, outperforms trained
latent diffusion and flow-matching models. Its main strength is conditional generation. Under text prompts on CelebA-HQ, its KID is
1.6 to 9.5 times lower than that of guided samplers for a trained diffusion model at equal adherence. On ImageNet,
its class posteriors match their importance-sampling references within sampling error, while guided samplers err 2 to 8 times as much.
\end{abstract}

%% file: Introduction.tex
\section{Introduction}\label{sec:intro}

\begin{figure*}[t]
\centering
\footnotesize
\setlength{\tabcolsep}{10pt}
\newcommand{\figone}[1]{\includegraphics[width=0.16\textwidth]{fig1_#1.pdf}}
\begin{tabular}{cccc}
Training data & Explicit density & Independent samples & Conditioned on one arm \\[2pt]
\figone{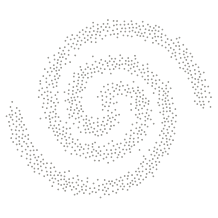} & \figone{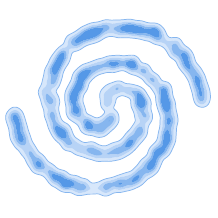} & \figone{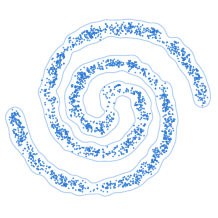} & \figone{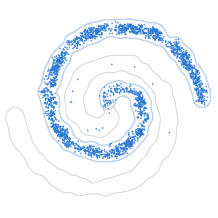} \\
\end{tabular}
\vskip -0.05in
\caption{\textbf{\method{} on two spirals.} The score-smoothed target of 1000 training points is an explicit density.
Replaying one recorded run gives independent samples from it, and continuing the run through a likelihood (a
classifier of the first arm) samples the Bayesian posterior. Outlines: exact densities; grey: the other arm.}
\label{fig:teaser}
\end{figure*}

Diffusion models generate data by following the score of the data distribution from noise to data
\citep{ho2020denoising,song2021score}, and learning this score requires training a large network. On a finite training
set, the training objective has a closed-form minimiser, the score of the empirical distribution after noising
\citep{vincent2011connection}, but reverse diffusion with this exact score only reproduces the training points
\citep{biroli2024dynamical}. Trained networks instead generate new samples, and theory traces this to their inductive
biases \citep{kadkhodaie2024generalization,kamb2025analytic}, one of which acts as a smoothing of the empirical score
\citep{chen2026interpolation,gabriel2025kernel,zhou2026smoothing}.

Smoothing the empirical score explicitly gives generators that need no training. At one fixed noise level, the
smoothing defines a density, the Gaussian mixture of the training points smoothed in the log domain, which spreads
probability along the data manifold but not across it \citep{farghly2025diffusion}. Too much smoothing collapses this
density towards barycentres of the training points, and an exponential tilt that restores the mean and covariance of
the mixture corrects this collapse \citep{yao2026training}. The tilted density is explicit: it assigns a likelihood to
every point, a single scale sets how much it memorises, and conditioning is Bayes' rule.

A density is a generative model only through its sampler. The Langevin samplers proposed for this density
\citep{yao2026training} are exact only in the limit of infinitely long runs and vanishing steps; their particle version
couples all particles, their independent chains need the tilt in advance, and none of them samples posteriors.

This gap matters most for conditional generation, where an explicit density has its largest advantage. With a trained diffusion
model, exact posterior sampling is intractable in general \citep{gupta2024diffusion}: guidance approximates the
likelihood term and is biased (\citealp{chung2023diffusion}; \hyperlink{cite.geyfman2026calibrated}{Geyfman} \hyperlink{cite.geyfman2026calibrated}{et~al.}, \citeyear{geyfman2026calibrated}), and sequential Monte Carlo (SMC)
corrections \citep{wu2023practical,kim2025test} suffer from weight degeneracy in high dimension. An explicit prior
instead gives the posterior up to a normalising constant and needs only an \emph{asymptotically exact} sampler: one that is
consistent as the number of particles grows, with exact importance weights and Metropolis-adjusted moves, and so without
bias from a step size or an approximate likelihood.

We introduce \emph{Moment-Preserving Score-Smoothed Sequential Tempering} (\method), a training-free generative sampler
for this density. Its key observation is that the target need not be reached by moving particles through space: the
Gaussian mixture of the training points can be sampled exactly and already has a mode at every training point.
\method{} tempers from this mixture to the target along a path on which every density keeps the mean and covariance of
the mixture, so mass moves between existing modes by reweighting. Selection by a maximal coupling keeps or moves each particle on its own, so one recorded run replays into any number
of independent samples, and conditioning continues the same path through a likelihood, with exact weights and Metropolis-adjusted
moves (\cref{fig:teaser}). Our contributions are as follows.
\begin{itemize}[leftmargin=*,itemsep=1pt,topsep=2pt]
\item \textbf{A fast, asymptotically exact training-free sampler with independent samples} (\cref{sec:method}). On CelebA-HQ, its run and 5000
  samples take 6.4 minutes on a laptop CPU, and each further sample 16\,ms. At equal memorisation it is best or tied
  best on eleven of twelve CelebA-HQ entries, ahead of trained latent diffusion and flow-matching models, and it agrees
  with long MALA runs on its target.
\item \textbf{Asymptotically exact conditional generation} (\cref{sec:exp-cond,sec:exp-text}). On seven attribute events, its posterior means lie
  within 0.009 of large-sample importance-sampling (IS) references, with calibrated uncertainty. Under text prompts, its
  CelebA-HQ KID is 1.6 to 9.5 times lower than that of guided samplers at equal adherence. On ImageNet, with 1.28 million
  training images, its class posteriors match their IS references within sampling error, while guided samplers err 2 to 8 times as much.
\item \textbf{Guarantees} (\cref{sec:theory}). The path is the unique moment-constrained Fisher--Rao gradient flow of
  the free energy, its tilt minimises the variance of the importance weights, and its thermodynamic length sets the
  number of steps. The error due to the finite record is weighted by the probabilities of moving a particle, which the
  maximal coupling minimises, and no error term depends on a step size.
\end{itemize}

%% file: RelatedWork.tex
\section{Related Work}\label{sec:related}

\paragraph{Training-free generation.} Besides score smoothing, generalisation has been traced to
locality and equivariance \citep{kamb2025analytic,niedoba2025towards}, and memorisation to training dynamics and
network capacity \citep{bonnaire2025why,ye2026provable}. Training-free generators use the empirical score through
nearest neighbours \citep{niedoba2024nearest} or closed-form smoothing \citep{scarvelis2025closed}, or transport
particles to the data \citep{liutkus2019sliced}; the target of \method{} came with Langevin samplers
\citep{yao2026training}. None of them samples posteriors.

\paragraph{Tempering, SMC and gradient flows.} SMC samplers weight, resample and move particles through a sequence of
densities \citep{neal2001annealed,delmoral2006sequential,chopin2020introduction}, with adaptive
temperatures \citep{jasra2011inference}. \citet{grosse2013annealing} anneal by averaging moments; our path holds the
moments fixed, and its thermodynamic length \citep{crooks2007measuring} sets the number of steps. Tempering is a
discretised Fisher--Rao gradient flow \citep{chopin2024connection}, and \cref{thm:frflow} gives its moment-constrained
counterpart. Learned samplers train networks to carry mass to a target
\citep{arbel2021annealed,vargas2023denoising}; \method{} needs none. A maximal coupling
\citep{lindvall1992lectures,jacob2020unbiased} moves the fewest particles, and so enables replay.

\paragraph{Conditional generation with diffusion priors.} Guidance approximates the likelihood score along the
denoising path \citep{chung2023diffusion,song2023pseudoinverse,ren2026one} and is biased
\citep{geyfman2026calibrated}; slowly annealed Langevin dynamics \citep{nitanda2026slowly} reduces this bias by
slowing the annealing. SMC methods reweight guided proposals or temper the likelihood
\citep{wu2023practical,cardoso2024monte,kim2025test,singhal2025general}; they are consistent as the number of
particles grows, like \method{}, but their weights degenerate in high dimension. Tempered guided diffusion
\citep{makris2026tempered} also tempers the likelihood over clean signals, but its moves are approximate and
uncorrected. With an explicit prior, \method{} has exact weights and Metropolis-adjusted moves (\cref{app:related}).

%% file: Method.tex
\section{Method}\label{sec:method}

\subsection{Score-Smoothed Target}\label{sec:target}

Let $x_1,\dots,x_N\in\R^d$ be the training points, in our experiments the latent codes of a pretrained autoencoder.
Their kernel density estimate (KDE) with bandwidth $\delta$ is the Gaussian mixture
$k(y)=\frac1N\sum_{i=1}^N\varphi_\delta(y-x_i)$, where $\varphi_\delta$ is the density of $\mathcal N(0,\delta^2I_d)$
\citep{rosenblatt1956remarks,parzen1962estimation}. The score $\nabla\log k$ minimises the denoising score-matching loss
at noise level $\delta$ exactly \citep{vincent2011connection}, so a diffusion model that fits its training loss perfectly
learns the score of $k$, whose samples are noisy copies of training points.

\paragraph{Score smoothing.} Score smoothing averages the score of $k$ over Gaussian perturbations of its argument.
Equivalently, it averages the potential $-\log k$:
\begin{equation}\label{eq:V}
  V(y)=-\E\log k(y+\sigma\zeta),\qquad\zeta\sim\mathcal N(0,I_d).
\end{equation}
In the density domain, this average would only widen $k$ in all
directions. In the log domain, near a low-dimensional data manifold, $e^{-V}$ interpolates between neighbouring
training points along the manifold but keeps the concentration of $k$ across it, and thus adapts to the geometry of
the data \citep{farghly2025diffusion,chen2026interpolation}.

\paragraph{Moment tilt.} A large $\sigma$ averages the score over many training points, so the smoothed score points
towards their barycentres and $e^{-V}$ contracts. Following \citet{yao2026training}, we alleviate this contraction by an exponential
tilt that restores the mean $\bar x$ of the training points and the covariance $\Sigma^*=\widehat\Sigma+\delta^2I_d$ of
$k$, where $\widehat\Sigma=\frac1N\sum_i(x_i-\bar x)(x_i-\bar x)^\top$. A tilt $\theta=(\lambda,\Lambda)$, with
$\lambda\in\R^d$ and $\Lambda$ symmetric, acts on the statistic $T(y)=\big(y,\tfrac12(y-\bar x)(y-\bar
x)^\top\big)$ of the first two moments through
$\langle\theta,T(y)\rangle=\lambda^\top y+\tfrac12(y-\bar x)^\top\Lambda(y-\bar x)$, and $m^*=\E_kT=(\bar
x,\tfrac12\Sigma^*)$ denotes the moments of $k$. The target of \method{} is
\begin{equation}\label{eq:target}
  \pi_1(y)\propto e^{-V(y)-\langle\theta_1,T(y)\rangle},
\end{equation}
where $\theta_1$ is the unique tilt with $\E_{\pi_1}T=m^*$ (\cref{prop:wellposed}). Of all densities with the mean and
covariance of $k$, $\pi_1$ is the closest to $e^{-V}$ in relative entropy. The tilt keeps the geometric adaptivity of the
smoothing: for data in a linear subspace, both $e^{-V}$ and $\pi_1$ keep the width $\delta$ of $k$ across the subspace,
and the tilt acts only along it (\cref{lem:subspace}).

\paragraph{Frozen draws.} Exact weights require a target that can be evaluated, so we replace the expectation in
\eqref{eq:V} by the average over $M$ antithetic draws $\pm z_1,\dots,\pm z_{M/2}$ from $\mathcal N(0,I_d)$, drawn once
and then fixed ($M=32$ in all experiments). The target can then be evaluated up to its normalising constant, and
\cref{thm:frozen} bounds how much the frozen draws change it. When $N$ is large, each kernel sum can also be restricted
to the $K$ training points nearest to $y$, which again gives an explicit potential (\cref{lem:trunc}).

\subsection{Moment-Preserving Path}\label{sec:path}

The sampler moves its particles from $k$, which it samples exactly, to the target through intermediate densities. Let $U=V+\log k$ be the change of potential caused by smoothing; it is bounded
(\cref{lem:Ubounded}). For $\beta\in[0,1]$, the path is
\begin{equation}\label{eq:path}
  \pi_\beta(y)\propto k(y)\,e^{-\beta U(y)-\langle\theta_\beta,T(y)\rangle},\qquad\E_{\pi_\beta}T=m^*.
\end{equation}
Without the tilt, $\pi_\beta$ would be the geometric interpolation $k^{1-\beta}e^{-\beta V}$; the tilt gives every
density on the path the mean and covariance of $k$. At $\beta=0$, $\pi_0=k$, and at $\beta=1$ the path reaches the
target \eqref{eq:target}.

\begin{proposition}[Well-posedness; \citealp{brown1986fundamentals,csiszar1975idivergence}]\label{prop:wellposed}
For every $\beta\in[0,1]$ exactly one $\theta_\beta$ satisfies $\E_{\pi_\beta}T=m^*$, and $\pi_\beta$ is the
I-projection of $k^{1-\beta}e^{-\beta V}$ onto the densities with moments $m^*$. The map $\beta\mapsto\theta_\beta$ is
infinitely differentiable, with
\[
  \theta_\beta'=-\Cov_{\pi_\beta}(T)^{-1}\Cov_{\pi_\beta}(T,U).
\]
\end{proposition}

Two properties suit this path to sampling. First, every $\pi_\beta$ is $k$ times the factor
$e^{-\beta U-\langle\theta_\beta,T\rangle}$, so the path moves mass between the modes that $k$ has at the training
points by reweighting rather than by transport (\cref{thm:frflow}). Importance weights do this exactly, and
the particles need only local moves. Second, the tilt that keeps the moments also makes the importance weights least
variable (\cref{thm:mintilt}), so few steps are needed: five to eight on CelebA-HQ.

\subsection{Sequential Tempering}\label{sec:sampler}

\method{} carries $n$ particles along the path by sequential tempering \citep{neal2001annealed,delmoral2006sequential}:
in each iteration, the particles are weighted by the ratio of the next density to the current one, resampled, and moved
by Markov chain Monte Carlo (MCMC) steps that leave the next density invariant. We write
$\pi_{\beta,\theta}\propto k\,e^{-\beta U-\langle\theta,T\rangle}$, so that $\pi_\beta=\pi_{\beta,\theta_\beta}$.
\Cref{alg:mpsst} lists the operations of an iteration, and \cref{app:alg} gives their details and settings.

\begin{algorithm}[t]
\caption{One run of \method}
\label{alg:mpsst}
\small
\begin{algorithmic}[1]
\renewcommand{\algorithmicrequire}{\textbf{Input:}}
\renewcommand{\algorithmicensure}{\textbf{Output:}}
\REQUIRE training points $x_1,\dots,x_N$; number of particles $n$
\ENSURE record $\mathcal R$ of the run
\STATE $y_i\gets x_{I_i}+\delta\varepsilon_i$ with $I_i\sim\mathrm{Unif}\{1,\dots,N\}$ and
  $\varepsilon_i\sim\mathcal N(0,I_d)$, for $i=1,\dots,n$
\STATE $\beta\gets0$, $\ \theta\gets0$, $\ \mathcal R\gets\emptyset$
\WHILE{$\beta<1$}
\STATE $\theta'\gets-{}$(coefficient of the regression of $U(y_i)$ on $T(y_i)$)
\STATE $h\gets$ the largest $h\le1-\beta$ for which the weights $e^{-hU(y_i)-h\langle\theta',T(y_i)\rangle}$ have
  $\mathrm{ESS}\ge0.7\,n$
\STATE $\Delta\theta\gets h\theta'+\textsc{Project}(\ell)$ with $\ell_i=-hU(y_i)-h\langle\theta',T(y_i)\rangle$
\STATE $\beta\gets\beta+h$, $\ \theta\gets\theta+\Delta\theta$; $\ $\textsc{Select}$(w)$ with
  $w_i=e^{-hU(y_i)-\langle\Delta\theta,T(y_i)\rangle}$
\STATE MALA steps on $\pi_{\beta,\theta}$; add their step sizes to $\mathcal R$
\STATE $\Delta\theta\gets\textsc{Project}(0)$; $\ \theta\gets\theta+\Delta\theta$; $\ $\textsc{Select}$(w)$ with
  $w_i=e^{-\langle\Delta\theta,T(y_i)\rangle}$
\ENDWHILE
\STATE Repeat lines 8--9 until three consecutive projections leave no significant moment error; then line 8 once more
\STATE \textbf{return} $\mathcal R$
\FUNCTION{\textsc{Project}$(\ell)$}
\STATE \textbf{return} the change of tilt $c$ that I-projects the weights $e^{\ell_i}$ onto the moment constraint
  (\cref{app:alg-proj})
\ENDFUNCTION
\FUNCTION{\textsc{Select}$(w)$}
\STATE $\bar w\gets\frac1n\sum_iw_i$; $\ $excess law $\eta(j)\propto(w_j-\bar w)_+$
\STATE Add $\beta$, $\theta$, $\bar w$ and $P$ positions $y_j$, $j\sim\eta$, to $\mathcal R$
\STATE $\tilde y_i\gets y_i$ with probability $\min\{1,w_i/\bar w\}$, else $\tilde y_i\gets y_j$ with $j\sim\eta$;
  $\ y\gets\tilde y$
\ENDFUNCTION
\end{algorithmic}
\end{algorithm}

\paragraph{Tilt prediction and step size (lines 4--5).} By \cref{prop:wellposed}, the tilt changes to first order by
$h\theta'_\beta$, where $-\theta'_\beta$ is the coefficient of the least-squares regression of $U$ on $T$ under
$\pi_\beta$, estimated from the particles. A step of size $h$ then gives each particle the weight
$e^{-hU(y)-h\langle\theta'_\beta,T(y)\rangle}$, and of all changes of tilt the predicted one makes these weights
least variable (\cref{thm:mintilt}). The sampler takes the largest $h$ for which the effective sample size (ESS) of the
weights, $(\sum_iw_i)^2/\sum_iw_i^2$, is at least $0.7\,n$ (\cref{app:alg-step}).

\paragraph{Moment projection (line 6).} The prediction is correct only to first order and is estimated from finitely
many particles. The sampler therefore corrects the tilt so that the weighted particles
have the moments $m^*$, up to their sampling noise, by the I-projection onto the moment constraint, the correction that
changes the weights least in relative entropy and again a change of tilt (\cref{app:alg-proj}). Each particle then carries the exact weight
$w(y)=e^{-hU(y)-\langle\Delta\theta,T(y)\rangle}$ of the change of tilt $\Delta\theta$ actually applied, so an error in
the prediction costs effective sample size but causes no bias.

\paragraph{Selection (line 7).} Selection replaces the weighted particles by equally weighted ones. With $\bar w$ the
mean weight, each particle keeps its position with probability $\min\{1,w(y)/\bar w\}$. Otherwise it takes the position
of a particle drawn from the \emph{excess law}, which selects particle $j$ with probability proportional to
$(w_j-\bar w)_+$. Standard resampling redraws every particle; of all unbiased selections, this one changes the fewest
positions in expectation: it is a maximal coupling of consecutive densities (\cref{lem:coupling}).
The fate of a particle depends only on its own weight, $\bar w$ and the excess law, which lets a single particle
repeat the run (\cref{sec:replay}).

\paragraph{Moves (line 8).} To separate the copies that selection makes, the particles take steps of the
Metropolis-adjusted Langevin algorithm (MALA) \citep{roberts1996exponential} on the new density, preconditioned by
$\Sigma^*$, the covariance of every density on the path (\cref{app:alg-moves}). Each step leaves the new density
invariant, so the moves introduce no bias.

\paragraph{Projection after the moves (lines 9 and 11).} After the moves, the particles are equally
weighted and closer to equilibrium, so the
sampler projects and selects once more at the same $\beta$. At $\beta=1$, these rounds repeat until three consecutive
projections leave no significant moment error. The particles then represent
$\pi_{1,\hat\theta}$ for the applied tilt $\hat\theta$, whose distance to $\pi_1$ is set by its moment error
(\cref{prop:tilt}).

\subsection{Replay and Conditioning}\label{sec:replay}

\paragraph{Replay.} A run records, for every selection, the new values of $\beta$ and $\theta$, the mean weight $\bar w$
and $P$ positions drawn from the excess law, and for every move the MALA step size. With this record, a new particle
executes the run alone (\cref{alg:replay} in \cref{app:alg-record}): it starts from a fresh draw
of $k$, applies each selection rule to its own weight, and jumps to a recorded position whenever it does not stay.
Replayed particles never interact, so given the record they are independent and identically distributed. Any number can
be drawn, each at the cost of one pass through the run, and \cref{thm:replay} decomposes their error exactly.
On CelebA-HQ, the record and the 25{,}000 training codes of the validation split take 41\,MB together.

\paragraph{Conditioning.} For a likelihood $L(y)=p(c\,|\,y)$ of a condition $c$, the posterior is proportional to
$\pi_1L^\gamma$, where $\gamma=1$ gives the Bayesian posterior and $\gamma>1$ sharpens it. It is known up to its
normalising constant $\E_{\pi_1}L^\gamma$, and \method{} reaches it by continuing the path through
$\pi_1L^{\gamma\lambda}$ for $\lambda$ from 0 to 1, from replayed samples and with the same step rule, selections and
moves. The tilt stays fixed, since the posterior need not have the moments of $k$. The conditional record is
appended to the unconditional one, so posterior samples are replayed through both.

\paragraph{Likelihoods.} The product of the recorded mean weights up to any point of the run estimates, without bias
for a fixed schedule (\cref{prop:consistency}), the normalising constant of the density reached there relative to $k$.
The run gives $\log\pi_1$ up to an estimated additive constant, and the evidence $\E_{\pi_1}L^\gamma$.

%% file: Theory.tex
\section{Theory}\label{sec:theory}

Let $\mathcal M=\{\rho:\E_\rho T=m^*\}$, let $\Pi_\rho$ be the $L^2(\rho)$-orthogonal projection onto
$\{h:\E_\rho h=0,\ \E_\rho[hT]=0\}$, the tangent space of $\mathcal M$ at $\rho$, and let
$\mathcal F(\rho)=\int\rho\log\rho+\int\rho V$ be the free energy. Let $r_\beta$ be the residual of $U$ after its
$L^2(\pi_\beta)$ regression on $1$ and $T$, and $s_\beta=\sd_{\pi_\beta}(r_\beta)$. Since
$\partial_\beta\log\pi_\beta=-r_\beta$, $s_\beta^2$ is the Fisher information of the path (\cref{lem:pathderiv}).
Proofs are in \cref{app:proofs}.

\begin{theorem}[Moment-constrained Fisher--Rao flow]\label{thm:frflow}
The curve $\rho_t=\pi_{1-e^{-t}}$, $t\ge0$, is the unique classical solution (\cref{app:frflow}) of the gradient flow
of $\mathcal F$ on $\mathcal M$ under the Fisher--Rao metric started at $\rho_0=k$,
\begin{equation}\label{eq:frflow}
  \partial_t\rho_t=-\rho_t\,\Pi_{\rho_t}\big[\log\rho_t+V\big].
\end{equation}
Along it $\frac{d}{dt}\mathcal F(\rho_t)=-e^{-2t}s_{1-e^{-t}}^2$, and it converges to $\pi_1$, the unique minimiser of
$\mathcal F$ on $\mathcal M$, at an explicit rate:
\begin{align*}
  \mathcal F(\rho_t)-\min_{\mathcal M}\mathcal F&=\KL(\rho_t\,\|\,\pi_1)=\int_{1-e^{-t}}^1(1-b)\,s_b^2\,db\\
  &\le\tfrac18\,(\sup U-\inf U)^2\,e^{-2t}.
\end{align*}
\end{theorem}

The Langevin samplers of \citet{yao2026training} move mass by transport: overdamped Langevin
dynamics is the Wasserstein gradient flow of the free energy \citep{jordan1998variational}, so mass that changes modes
must cross the low-density gaps between the training points. The Fisher--Rao flow reweights instead: without the
constraint it is geometric tempering \citep{chopin2024connection,chen2026sampling}, and with it the I-projection of the
geometric path at every time.

\begin{theorem}[Minimum-variance tilt and number of steps]\label{thm:mintilt}
\leavevmode
\begin{enumerate}[(a),leftmargin=*,itemsep=1pt,topsep=1pt]
\item A step from $(\beta,\theta_\beta)$ to $(\beta+h,\theta_\beta+\Delta\theta)$ has log-weight
  $\ell=-hU-\langle\Delta\theta,T\rangle$ up to a constant, and $\min_{\Delta\theta}\Var_{\pi_\beta}(\ell)=h^2s_\beta^2$,
  attained only at $\Delta\theta=h\theta'_\beta$, the change of tilt that keeps the moments to first order.
\item Suppose that $U$ is not almost everywhere constant. Then
  $s_{\min}=\min_\beta s_\beta>0$ and $L_s=\max_\beta|s'_\beta|<\infty$. From $\beta_0=0$, take steps
  $h_k=\min\{\kappa/s_{\beta_k},\,c_k-\beta_k\}$, where $c_k$ is the next of $J_c$ stopping points (the last is
  $\beta=1$). The number of steps $J$ satisfies
  \begin{equation}\label{eq:steplaw}
    -\frac{L_s}{2s_{\min}}\ \le\ J-\frac1\kappa\int_0^1s_\beta\,d\beta\ \le\ J_c+\frac{L_s}{2s_{\min}} .
  \end{equation}
\end{enumerate}
\end{theorem}

By (a), the steps in (b) bound the standard
deviation of $\ell$ per step by $\kappa$, so the number of steps is the thermodynamic length
$\int_0^1s_\beta\,d\beta$ \citep{crooks2007measuring,grosse2013annealing} divided by $\kappa$, up to bounded terms. The
ESS rule of \cref{sec:sampler} takes these steps to leading order, with $\kappa=(-\log0.7)^{1/2}\approx0.60$
(\cref{rem:ess}); over 74 runs on CelebA-HQ and digits, the number of steps and $\int_0^1s_\beta\,d\beta$ have
correlation $0.995$.

\paragraph{Replay.} Write a run as explicit densities $\pi_0,\dots,\pi_J$ (path points and projections) with
weights $w_k=\tilde\pi_{k+1}/\tilde\pi_k$, $\bar w_k=\E_{\pi_k}w_k$ and $\tau_k=\TV(\pi_k,\pi_{k+1})$. Selection keeps
$y$ with probability $a_k(y)=\min\{1,w_k(y)/\bar w_k\}$ and otherwise draws from the excess law
$\eta_k\propto(w_k-\bar w_k)_+\pi_k$; the MALA moves after selection $k$ leave $\pi_{k+1}$ invariant. This selection is
the maximal coupling of $\pi_k$ and $\pi_{k+1}$ \citep{lindvall1992lectures}: it maps $\pi_k$ to $\pi_{k+1}$ and moves
a particle with probability $\tau_k$, the least possible for a kernel that does so (\cref{lem:coupling}). A chain that
applies these kernels therefore has law $\pi_k$ at every step, the McKean interpretation of SMC \citep{delmoral2004feynman}.
Replay runs it on the record, with $\hat a_k=\min\{1,w_k/\hat w_k\}$ and jumps to the empirical law $\hat\eta_k$ of the
$P$ recorded draws.

\begin{theorem}[Replay error decomposition]\label{thm:replay}
Let $Y_J$ be a replayed particle and, for bounded $f$, $g_k(y)$ the mean of $f(Y_J)$ for a particle at $y$ right
after selection $k$. Then
\begin{align}
  &\E\big[f(Y_J)\,\big|\,\text{record}\big]-\pi_J(f)=\sum_{k<J}\tau_k\big(\hat\eta_k-\eta_k\big)(g_k)\nonumber\\
  &\qquad+\sum_{k<J}\E_{\pi_k}\big[(\hat a_k-a_k)\big(g_k-\hat\eta_k(g_k)\big)\big].\label{eq:replayerror}
\end{align}
Both terms vanish for an exact record. Given the run, the record's finite size $P$ contributes at most
$\|f\|_\infty P^{-1/2}\sum_k\tau_k$ in expectation, and the error of $\hat w_k$ at most $2\|f\|_\infty|\bar w_k/\hat
w_k-1|$ at step $k$.
\end{theorem}

The record's error is weighted by the jump probabilities $\tau_k$, which the maximal coupling makes as small as
possible (multinomial resampling would give weight one at every step). On a 2-D target with known density,
replayed samples are as accurate as the run's own (TV $0.183$ against $0.191$; $0.163$ for independent samples), against
$0.348$ under multinomial resampling (\cref{tab:replay}). The identity holds conditionally on the record, so it also
covers runs that adapt their steps, tilts and move sizes.

\paragraph{Error budget.} Let $\pi^\star$ be the target \eqref{eq:target}, with Gaussian smoothing, full kernel sums and
the exact tilt. A run samples instead $\pi^{(M)}$, with $M$ frozen draws, or $\pi^{(M)}_K$, with kernel sums truncated
to $K$ neighbours, and ends at its applied tilt $\hat\theta$; the density it reaches is explicit, and replay samples it up to the error of
\cref{thm:replay}.

\begin{theorem}[Error budget]\label{thm:budget}
For a replayed sample $Y$ and $f$ with values in $[0,1]$,
$\big|\E[f(Y)\,|\,\text{record}]-\pi^\star(f)\big|\le\epsilon_{\rm draws}+\epsilon_{\rm trunc}+\epsilon_{\rm tilt}+\epsilon_{\rm rec}$,
where
\begin{itemize}[leftmargin=*,itemsep=0pt,topsep=1pt]
\item $\epsilon_{\rm draws}=\sqrt{\KL(\pi^\star\,\|\,\pi^{(M)})/2}$, with
  $\KL(\pi^\star\,\|\,\pi^{(M)})=\min_c\log\E\,e^{-(\Delta_c-\E\Delta_c)}$ for $\Delta_c=V_M-V+\langle c,T\rangle$ under
  $\pi^\star$;
\item $\epsilon_{\rm trunc}=\frac12\sd(\Delta_K)\,e^{\E\Delta_K/2}$ for $\Delta_K=V_{M,K}-V_M\ge0$ under $\pi^{(M)}$;
\item $\epsilon_{\rm tilt}=\frac12\|m(\hat\theta)-m^*\|_{\bar C^{-1}}$, the moment error of the returned tilt (\cref{prop:tilt});
\item $\epsilon_{\rm rec}$ is the replay error, the absolute value of \eqref{eq:replayerror}.
\end{itemize}
\end{theorem}

The first three terms bound distances between explicit densities. The tilt absorbs the part of the frozen-draw error
$V_M-V$ that is linear in $T$ (the minimum over $c$); to leading
order $\epsilon_{\rm draws}\approx\frac12\min_c\sd(\Delta_c)\le\frac12\sd(V_M-V)$, whose square is $O(1/M)$ on average
over the draws (\cref{thm:frozen}), and we use only settings with estimated $\sd(V_M-V)\le0.2$. The last term is the
Monte Carlo error of the run. \Cref{thm:replay} bounds its part due to the finite record; the rest, from the particle
approximation of the mean weights and excess laws, is consistent as $n\to\infty$ for a fixed schedule under
integrability alone (\cref{prop:consistency}), but we do not bound it for finite $n$. Every move is
Metropolis-adjusted, so no term depends on a step size, whereas the bias of Langevin samplers persists in longer runs
(\cref{app:exp-exact}). Conditioning only adds explicit densities to the path.

%% file: Experiments.tex
\section{Experiments}\label{sec:experiments}

\begin{table*}[t]
\centering
\caption{\textbf{Bayesian conditioning on CelebA-HQ attributes} ($\gamma=1$). Absolute error of the posterior mean of the condition's probability against the large-sample importance-sampling (IS) reference of each method's own prior (below each condition, its value for the prior of \method{}), and the smallest share of distinct samples over the seven conditions. Mean\,$\pm$\,SD over 3 seeds for \method{}, SIR, TDS and VA-SALD, and one run for the others. \textbf{Bold}: best and within one SD of it.}
\label{tab:e4}
\vskip 0.06in
\scriptsize
\setlength{\tabcolsep}{3.4pt}
\begin{tabular}{@{}lcccccccc@{}}
\toprule
 & \multicolumn{7}{c}{Error of the posterior mean of $p(c\,|\,y)$$\downarrow$} & Distinct \\
\cmidrule(lr){2-8}
Sampler & Eyeglasses & Smiling & Smiling, glasses & Female & Man, hat, glasses & Woman, grey hair, smiling & Man, bald, glasses & share \\
\textit{IS reference} & \textit{0.772} & \textit{0.881} & \textit{0.616} & \textit{0.970} & \textit{0.534} & \textit{0.444} & \textit{0.454} & (min)$\uparrow$ \\
\midrule
\rowcolor{oursrow}\multicolumn{1}{@{}>{\columncolor{oursrow}[0pt][\tabcolsep]}l}{\textbf{\method{} (ours)}} & \textbf{0.006}{\tiny$\,\pm$.004} & \textbf{0.003}{\tiny$\,\pm$.002} & \textbf{0.004}{\tiny$\,\pm$.003} & 0.002{\tiny$\,\pm$.000} & \textbf{0.003}{\tiny$\,\pm$.002} & \textbf{0.008}{\tiny$\,\pm$.003} & \textbf{0.009}{\tiny$\,\pm$.005} & \multicolumn{1}{>{\columncolor{oursrow}[\tabcolsep][0pt]}c@{}}{\textbf{1.00}} \\
SIR & \textbf{0.005}{\tiny$\,\pm$.005} & \textbf{0.004}{\tiny$\,\pm$.004} & \textbf{0.003}{\tiny$\,\pm$.002} & 0.002{\tiny$\,\pm$.001} & \textbf{0.004}{\tiny$\,\pm$.003} & \textbf{0.007}{\tiny$\,\pm$.005} & \textbf{0.010}{\tiny$\,\pm$.006} & 0.36 \\
SG-BAOAB + SMC & \textbf{0.005} & 0.010 & 0.016 & 0.002 & 0.023 & 0.025 & 0.058 & \textbf{1.00} \\
MALA & 0.711 & 0.375 & 0.589 & 0.335 & 0.530 & 0.436 & 0.447 & \textbf{1.00} \\
DPS (best $\zeta$) & 0.219 & 0.046 & 0.130 & 0.015 & 0.225 & 0.140 & 0.111 & \textbf{1.00} \\
TDS & 0.069{\tiny$\,\pm$.044} & 0.051{\tiny$\,\pm$.022} & 0.047{\tiny$\,\pm$.014} & 0.012{\tiny$\,\pm$.003} & 0.052{\tiny$\,\pm$.047} & 0.060{\tiny$\,\pm$.003} & 0.034{\tiny$\,\pm$.025} & 0.76 \\
VA-SALD (best $r$) & 0.097{\tiny$\,\pm$.007} & 0.008{\tiny$\,\pm$.007} & 0.091{\tiny$\,\pm$.002} & \textbf{0.001}{\tiny$\,\pm$.001} & 0.142{\tiny$\,\pm$.005} & 0.050{\tiny$\,\pm$.017} & 0.039{\tiny$\,\pm$.007} & \textbf{1.00} \\
\bottomrule
\end{tabular}
\end{table*}

All
methods work in the latent space of a pretrained autoencoder and share its decoder: DiffAE \citep{preechakul2022diffusion}
codes in 190 principal components for CelebA-HQ at $256^2$ \citep{karras2018progressive} and LSUN horse at $128^2$
\citep{yu2015lsun}, the 40-dimensional codes of \citet{yao2026training} for handwritten digits
\citep{beaulac2022introducing}, and for ImageNet at $256^2$ \citep{deng2009imagenet},
the representations of RCG \citep{li2024return} in 255 principal components. We set $(\delta,\sigma)=(c_\delta,c_\sigma)\NN/\sqrt d$,
where $\NN$ is the mean nearest-neighbour distance of the training codes
(\cref{app:scale}). \Cref{app:exp} gives all protocols and further results.

\subsection{Unconditional Generation}\label{sec:exp-uncond}

Decoding the CelebA-HQ training codes themselves gives FID 7.07, better than every method, so a fair comparison must
control memorisation. A sample counts as a copy if it is closer to its nearest training point than 99\% of held-out
points are, in ArcFace identity similarity \citep{deng2019arcface} on CelebA-HQ and in code distance on horse. At each
copy-rate level (0.02, 0.05 and 0.10), every method uses its setting with the best validation FID among those whose
copy rate is below the level, and three runs of 5000 samples are scored by FID \citep{heusel2017gans} and KID
\citep{binkowski2018demystifying}. The baselines are the Langevin samplers of the same target from
\citet{yao2026training} (MM-SOLD, Plug-in BAOAB and SG-BAOAB), five other training-free methods, and five models
trained on the same codes, among them a latent DDPM
\citep{ho2020denoising,rombach2022high} and flow matching \citep{lipman2023flow}, both residual MLPs trained for up to
$10^5$ steps (\cref{app:exp-uncond}).

On CelebA-HQ, \method{} is best or tied best on eleven of the twelve entries of \cref{tab:uncond} and ahead of every
trained model at every level. Its lead is largest at the strictest level, with KID 0.69 against 0.90 for MM-SOLD, 0.94
for SG-BAOAB and 1.79 for the latent DDPM, the best trained model. At the loosest level, where copying is allowed, the
KDE, the start of its path, matches it (FID 7.17 against 7.23), but the KDE can copy less only by
widening its isotropic noise, and its FID rises to 9.28 at the
strictest level. Score smoothing spreads mass along the data only (\cref{sec:target}),
so \method{} meets that level with a narrower kernel ($c_\delta=0.6$ against $0.7$) and FID 8.51. On LSUN horse, \method{} is tied best on all four metrics at the middle level, with an FID 2.5 lower than that of the
best trained model, and the KDE is best at the loosest level. At the
strictest level \method{} (FID 17.02) is level with the KDE (16.96) and behind flow matching (16.37) and MM-SOLD
(13.81). MM-SOLD, however, does not sample its target exactly: it copies only a third as often
as long MALA chains on the same target (0.016 against 0.050), with which \method{} agrees (\cref{app:exp-exact}).
\method{} needs neither training nor a GPU. On one laptop CPU, its run and 5000 samples take 6.4 minutes
on CelebA-HQ, and each further sample costs 16\,ms, against 230--240\,ms for the BAOAB samplers and
760--830\,ms for MM-SOLD, which cannot add samples without a new run (\cref{tab:cost}).

\subsection{Bayesian Conditioning}\label{sec:exp-cond}

\begin{figure*}[t]
\centering
\footnotesize
\newlength{\inetL}\setlength{\inetL}{0.6in}%
\newlength{\inetG}\setlength{\inetG}{0.12in}%
\newlength{\inetW}\setlength{\inetW}{\dimexpr(\textwidth-\inetL-5pt-\inetG)/2\relax}%
\newcommand{\inetrow}[2]{\parbox[c]{\inetL}{\raggedleft #1}\hspace{5pt}\raisebox{-0.5\height}{\includegraphics[width=\inetW]{inet_c877_#2_sel.jpg}}\hspace{\inetG}\raisebox{-0.5\height}{\includegraphics[width=\inetW]{inet_m07_#2_sel.jpg}}}%
\makebox[\inetL]{}\hspace{5pt}\makebox[\inetW]{(a) Class ``turnstile'', $\gamma=1$}\hspace{\inetG}\makebox[\inetW]{(b) ``A fish in the water'', $\gamma=4$}\\[2pt]
\inetrow{\textbf{\method}\\\textbf{(ours)}}{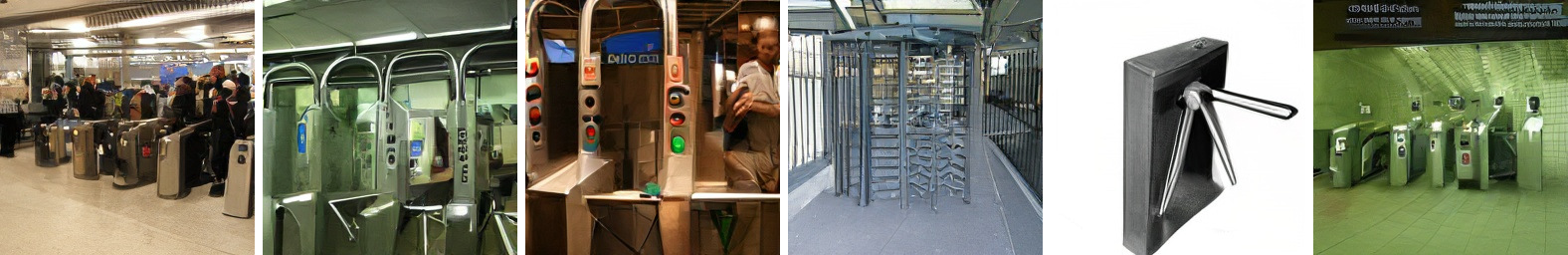}\\[3pt]
\inetrow{DPS}{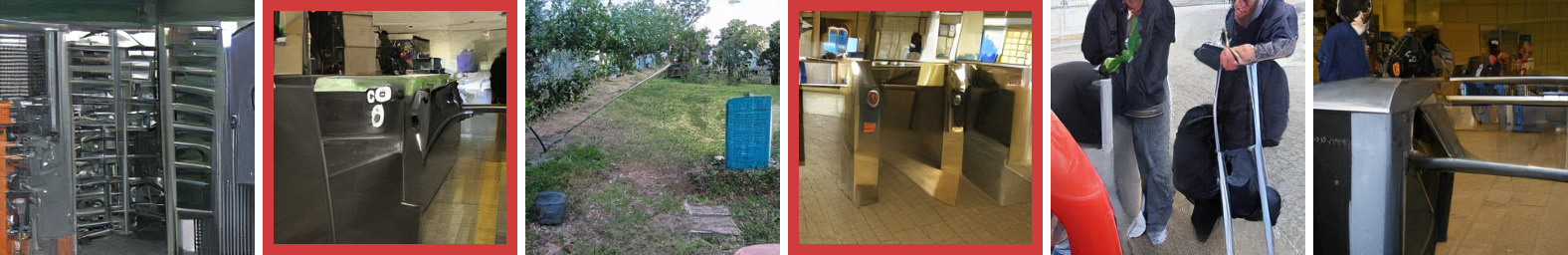}\\[3pt]
\inetrow{TDS}{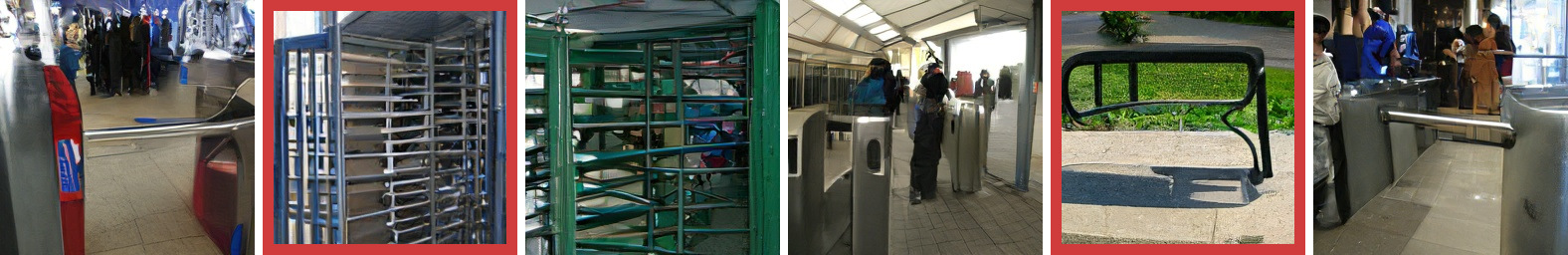}\\[3pt]
\inetrow{DAS}{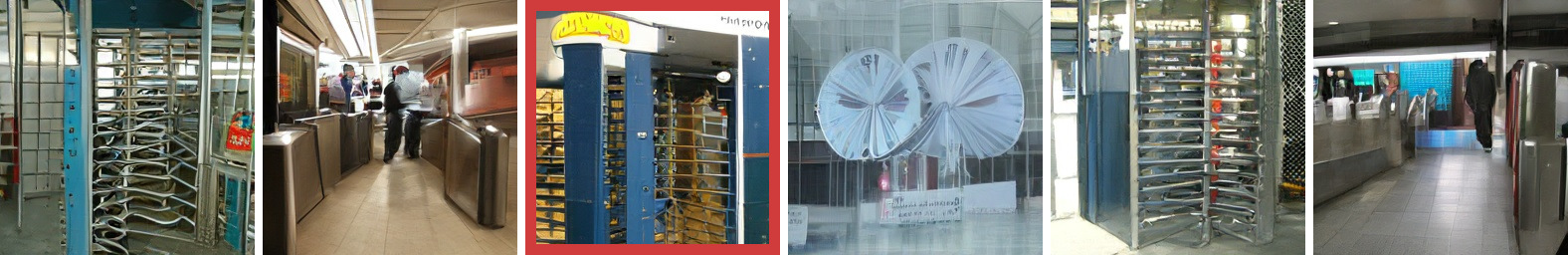}\\[3pt]
\inetrow{ABMS}{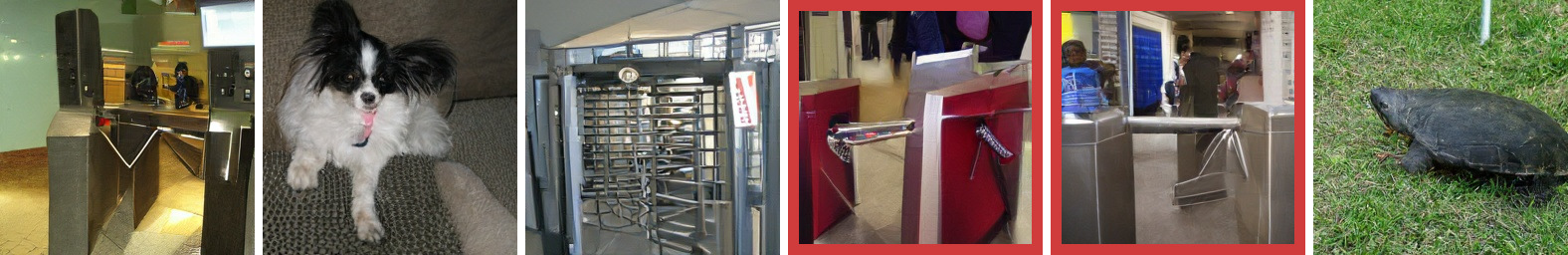}\\[3pt]
\inetrow{VA-SALD}{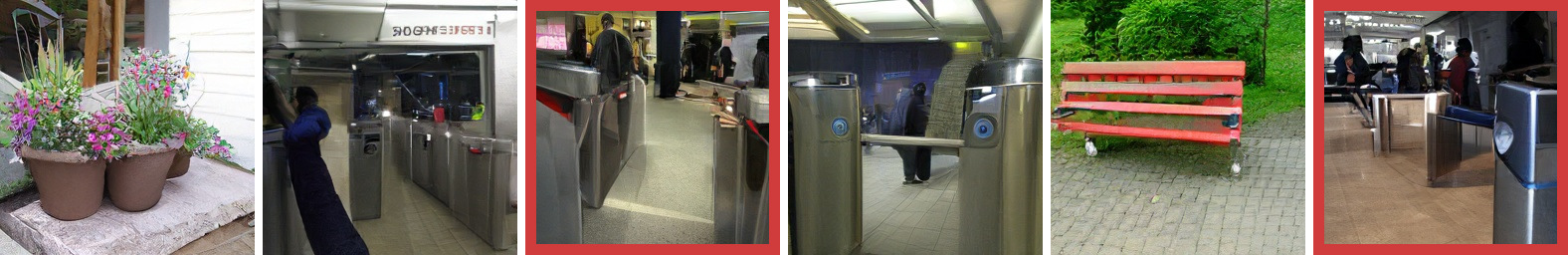}
\vskip -0.01in
\caption{\textbf{Posterior samples on ImageNet} at the strengths of \cref{tab:inet_class}: (a)~the class on which
the guided samplers err most, (b)~the prompt on which their KID differs most from that of \method. Each row shows six samples
of the sampler; \cref{fig:inet_class,fig:inet_text} show more. \flagred{Red frame}: a near-duplicate among the sampler's samples.}
\label{fig:inet}
\end{figure*}

Every sampler is compared with an importance-sampling (IS) reference for the posterior of its own prior: a
large sample of that prior, weighted by $L^\gamma$ ($10^6$ replayed samples for the prior of \method{}, $10^7$ on
ImageNet). For \method{} the reference shares the record of its prior samples, so it tests the
conditioning step; the prior samples are tested against long MALA runs in \cref{app:exp-exact}.
Three samplers use the prior of \method{}: importance resampling of its start pool (SIR), which shares its
start and weights but makes no moves, MALA, and SG-BAOAB followed by tempered SMC, built for this comparison.
DPS \citep{chung2023diffusion}, TDS \citep{wu2023practical}, DAS \citep{kim2025test}, ABMS \citep{ren2026one}
and VA-SALD \citep{nitanda2026slowly} condition a latent DDPM, and on ImageNet the representation diffusion model (RDM) of RCG, trained on
the same representations.

\begin{table*}[t]
\centering
\caption{\textbf{Conditioning on ImageNet.} Classes: 100 classes, likelihood $p(c\,|\,y)^\gamma$, means over 3 seeds; DPS ($\zeta=1$), ABMS ($w=0.05$ at $\gamma=1$, $0.1$ at $\gamma=4$) and VA-SALD ($r=16$, $4$) at their strength with the smallest error. Text prompts: means over 7 prompts of 500 decoded samples; \method{} and the IS references at $\gamma=4$, every baseline at its strength whose pass rate is closest (DPS $\zeta=1$, TDS $\gamma=2$, DAS $\gamma=4$, ABMS $w=0.1$, VA-SALD $\gamma=4$; VA-SALD with $r=4$). FID$_\mathrm{r}$ and KID ($\times10^3$): against the real validation images of the classes, or of those that satisfy the prompt. Err.: error of the posterior mean of $p(c\,|\,y)$ against the IS reference of the sampler's own prior. Near-dup.: share of samples with another sample of the same class or prompt within the copy threshold. Pass: share of samples that the judge Qwen3-VL-8B accepts. Class TV: error in the histogram of the classifier's top class. Sim.: mean cosine similarity of two representations; the posterior fixes it, so the best sampler is the one closest to the IS reference of its own prior. All strengths and SDs: \cref{tab:inet_class_full,tab:inet_text_levels}. \textbf{Bold}: best.}
\label{tab:inet_class}\label{tab:inet_text}
\vskip 0.06in
\scriptsize
\def\inetmainbody{%
\toprule
 & \multicolumn{3}{c}{Classes, $\gamma=1$} & \multicolumn{3}{c}{Classes, $\gamma=4$} & \multicolumn{6}{c}{Text prompts, $\gamma=4$} \\
\cmidrule(lr){2-4}\cmidrule(lr){5-7}\cmidrule(lr){8-13}
Sampler & FID$_\mathrm{r}\!\downarrow$ & Err.$\downarrow$ & Near-dup.$\downarrow$ & FID$_\mathrm{r}\!\downarrow$ & Err.$\downarrow$ & Near-dup.$\downarrow$ & Pass & KID$\downarrow$ & Err.$\downarrow$ & Class TV$\downarrow$ & Near-dup.$\downarrow$ & Sim. \\
\midrule
\multicolumn{13}{@{}l}{\textit{Training-free prior of \method}} \\
\textit{IS reference} & \textit{12.46} & \textit{0.025} & \textit{0.000} & \textit{15.68} & \textit{0.008} & \textit{0.000} & \textit{0.944} & \textit{2.31} & \textit{0.003} & \textit{0.160} & \textit{0.000} & \textit{0.143} \\
\rowcolor{oursrow}\multicolumn{1}{@{}>{\columncolor{oursrow}[0pt][\tabcolsep]}l}{\textbf{\method{} (ours)}} & \textbf{12.53} & \textbf{0.025} & \textbf{0.000} & \textbf{15.72} & \textbf{0.008} & \textbf{0.000} & 0.948 & \textbf{2.33} & \textbf{0.003} & \textbf{0.174} & \textbf{0.000} & \multicolumn{1}{>{\columncolor{oursrow}[\tabcolsep][0pt]}c@{}}{\textbf{0.144}} \\
\addlinespace[2pt]
\multicolumn{13}{@{}l}{\textit{RDM of RCG (trained)}} \\
\textit{IS reference} & \textit{14.75} & \textit{0.024} & \textit{0.060} & \textit{23.26} & \textit{0.007} & \textit{0.086} & \textit{0.961} & \textit{3.10} & \textit{0.002} & \textit{0.160} & \textit{0.043} & \textit{0.142} \\
DPS & 14.82 & 0.133 & 0.028 & 20.75 & 0.032 & 0.072 & 0.958 & 2.98 & 0.008 & 0.212 & 0.015 & 0.173 \\
TDS & 15.16 & 0.095 & 0.065 & 26.02 & 0.021 & 0.104 & 0.933 & 11.79 & 0.026 & 0.386 & 0.121 & 0.217 \\
DAS & 14.72 & 0.057 & 0.079 & 23.75 & 0.017 & 0.104 & 0.957 & 9.45 & 0.017 & 0.343 & 0.118 & 0.205 \\
ABMS & 16.42 & 0.112 & 0.051 & 28.83 & 0.062 & 0.106 & 0.958 & 27.76 & 0.041 & 0.515 & 0.008 & 0.403 \\
VA-SALD & 18.07 & 0.128 & 0.103 & 23.04 & 0.053 & 0.176 & 0.942 & 3.39 & 0.023 & 0.189 & 0.082 & 0.138 \\
\bottomrule}%
\setlength{\tabcolsep}{0pt}\sbox0{\begin{tabular}{@{}lcccccccccccc@{}}\inetmainbody\end{tabular}}%
\setlength{\tabcolsep}{\dimexpr(\textwidth-\wd0)/24\relax}%
\begin{tabular}{@{}lcccccccccccc@{}}\inetmainbody\end{tabular}
\end{table*}

\paragraph{Attributes.} We condition the CelebA-HQ target on seven attribute events with $\gamma=1$, using an ensemble
of attribute classifiers on the codes as the likelihood. On every event, including three rare combinations, the
posterior means of \method{} are within 0.009 of the IS reference, and all its samples are distinct (\cref{tab:e4}).
SIR is as accurate, since it resamples the same pool, but it repeats samples: for a man with a hat and eyeglasses, only
36\% of its samples are distinct, and 15--16\% on two rare events with a four times sharper likelihood
(\cref{app:exp-cond}). SG-BAOAB+SMC errs by
up to 0.058, MALA hardly leaves its starting points, and DPS, TDS and VA-SALD deviate from the IS reference of their
own prior by up to 0.225, 0.069 and 0.142.

\paragraph{Calibration and digits.} In simulation-based calibration \citep{talts2018validating} on CelebA-HQ, with 8 principal
coordinates of a prior draw observed with noise, the central
90\% and 50\% posterior intervals of \method{} cover the truth within 0.013 of the nominal rates, for observed and
unobserved coordinates, and its 90\% intervals for the observed ones are 2.3 times narrower than those of MALA,
which stays close to the prior (\cref{tab:sbc}). TDS and SG-BAOAB+SMC are overconfident, neither DPS nor ABMS
calibrates both groups of coordinates at any tested strength, and VA-SALD covers the observed coordinates more often
than nominal at every slowdown, with wider intervals for them than \method{}.
On handwritten digits, \method{} is as accurate as SIR in class conditioning, where TDS,
SG-BAOAB+SMC, DPS and VA-SALD err 1.9 to 49 times as much, and in inpainting through the decoder, where 62\% of the samples of SIR
are repeats (\cref{tab:digits,fig:digits_inpaint}).

\paragraph{ImageNet.} The prior of \method{} is built from all 1{,}281{,}167 training representations in one run of 7
minutes on one GPU, and we condition it on 100 random classes with the likelihood $p(c\,|\,y)^\gamma$ of a classifier
on the representations, $\gamma\in\{1,4\}$. Conditioning starts from $10^6$ replayed prior samples, about
six GPU hours per seed, shared by all classes and prompts. Conditioning remains accurate at this scale
(\cref{tab:inet_class}). The error of \method{} equals that of its IS reference, 0.025 at $\gamma=1$ and
0.008 at $\gamma=4$, the sampling error of 100 samples per class; its FID$_\mathrm{r}$ matches
that of the reference, and none of its samples is a near-duplicate of another. The guided samplers err 2.3 to 5.4 times as much at $\gamma=1$ and
2.1 to 7.6 times as much at $\gamma=4$, by up to 0.54 on a single class,
where many of their samples do not show a turnstile (\cref{fig:inet}a and \cref{fig:inet_class}). Part of their gap in FID$_\mathrm{r}$ lies in
the prior: the IS reference of the RDM has FID$_\mathrm{r}$ 14.75 and 23.26, and without
conditioning, the prior of \method{} has FID$_\mathrm{r}$ 6.48 against 7.31 for the RDM. The training-free prior is thus the better prior here, and guidance misses even its own posterior.

\subsection{Text-Prompt Conditioning}\label{sec:exp-text}

The likelihood of a prompt, raised to a power $\gamma$, comes from the Perception Encoder \citep{bolya2025perception}
through a small network that predicts the image embedding from the code (\cref{app:exp-text}). Since guidance strengths
are not comparable across methods, we pair each setting of \method{} with the strength of each baseline whose pass rate
is closest, where the pass rate is the share of decoded samples that Qwen3-VL-8B \citep{bai2025qwen3vl} judges to
satisfy the whole prompt. All samplers share the likelihood; on ImageNet it is a probe fitted with this judge's answers as labels, so
likelihood and pass rate are not independent there. We use nine prompts built from CelebA attributes on CelebA-HQ, such as ``a smiling woman'',
and seven prompts on ImageNet, such as ``a fish in the water'', with $\gamma=4$ chosen on three other
prompts. Every set has 500 decoded samples. A prompt takes \method{} 9.5 to 14 GPU minutes
on CelebA-HQ and a median of 218 seconds on ImageNet, against 13 to 104 and 9 to 54 seconds for the guided samplers
(\cref{app:exp-text}).

\paragraph{CelebA-HQ.} At every pass-rate level, \method{} has the lowest KID and attribute error, only
distinct samples, and the identity similarity of its IS reference (\cref{tab:text}). Its KID is 1.6 to
9.5 times lower than that of the guided samplers, and over all guidance strengths it follows that of
its IS reference, while every baseline lies above it (\cref{fig:text_frontier,fig:text_samples}). Part
of the baselines' gap in KID may lie in their DDPM prior, but they also miss the IS reference of their own prior
(energy distance 0.044 for TDS, 0.084 for DAS and 0.0077 for VA-SALD, against 0.0007 for \method{}).

\paragraph{ImageNet.} \method{} matches its IS reference, with pass rate 0.948 against 0.944
and KID 2.33 against 2.31, and at the same pass rate it is best on all five measures
(\cref{tab:inet_text}). Its KID is the lowest (2.98 to 27.76 for
the guided samplers), and it alone has no near-duplicates. TDS and DAS have about three times the
near-duplicate rate of the IS reference of their prior, and two samples of ABMS are almost three times as similar as
two of \method{} (0.403 against 0.144). The guided samplers also shift the mix of classes (class TV
0.189 to 0.515 against 0.174). In \cref{fig:inet}b and \cref{fig:inet_text}, \method{} shows many kinds of fish, whereas TDS draws many goldfish and ABMS murky green tanks. On both datasets,
the prompt fixes what it names and leaves the rest of the distribution intact, as an exact posterior should.

%% file: Conclusion.tex
\section{Conclusion}\label{sec:conclusion}

We have introduced \method{}, a training-free sampler for the explicit density obtained by smoothing the empirical
score and restoring its mean and covariance. It reaches this density in finitely many steps by reweighting, replays one
run into any number of independent samples, and samples posteriors by continuing its path through a likelihood,
with exact weights and no step-size error. Without training, it outperforms trained latent diffusion and
flow-matching models on CelebA-HQ at equal memorisation, and on ImageNet its posteriors agree with their
IS references where guided samplers are biased. An explicit prior with an asymptotically exact sampler is a strong alternative to a trained one, above all for
conditional generation.

\paragraph{Limitations and future work.} We do not bound the Monte Carlo error for finitely many particles, and
conditioning on a new prompt takes minutes, which sharing prior samples across prompts would reduce. Future work could
learn the kernel, add constraints such as attribute frequencies to the tilt without changing the sampler, and scale
beyond ImageNet with approximate nearest-neighbour search.

%% file: ImpactStatement.tex
\section*{Impact Statement}

This paper presents work whose goal is to advance the field of Machine Learning. Generators built directly from a
training set can reproduce their training images, which matters for privacy and copyright; \method{} makes the degree
of memorisation an explicit parameter of its target, and we compare all methods at controlled copy rates. Beyond this,
we see no societal consequences of our work that must be specifically highlighted here.

%% file: AppendixMethod.tex
\section{Algorithm Details}\label{app:alg}

This appendix describes the operations of \cref{alg:mpsst,alg:replay} as they are implemented in all experiments, in
the order in which a run performs them. \Cref{tab:alg_settings} collects their settings, which are the same for every
dataset.

\begin{table}[h]
\caption{\textbf{Settings of \method}, the same in all experiments.}
\label{tab:alg_settings}
\vskip 0.06in
\centering
\small
\begin{tabular}{@{}lp{0.74\linewidth}@{}}
\toprule
Operation & Setting \\
\midrule
Start & $n=10^4$ particles drawn from $k$ (unconditional runs) \\
Step size & largest $h$ for which the predicted weights keep an ESS of at least $0.7\,n$ \\
Moment projection & Newton steps, each halved until the weights keep an ESS of at least $0.3\,n$ \\
Moves & MALA with acceptance rate adapted towards $0.574$; at least 5 and at most 60 steps, until each particle has
  been accepted 5 times on average \\
Final rounds at $\beta=1$ & until 3 consecutive projections leave no significant moment error, at most 40 rounds \\
Record & $P=2000$ positions from the excess law at every selection \\
Smoothing & $M=32$ frozen draws in antithetic pairs; only settings with frozen-draw error at most $0.2$ \\
Truncation & smallest $K\in\{50,100,200,500,1000\}$ within the tolerances of \cref{app:alg-frozen} \\
\bottomrule
\end{tabular}
\end{table}

\subsection{Tilt Prediction and Step Size}\label{app:alg-step}

\paragraph{Reduced regression.} The prediction needs the coefficient of the least-squares regression of $U$ on $T$
under $\pi_\beta$, which is $-\theta'_\beta$ (\cref{prop:wellposed}), and estimates it over the particles. The
statistic $T$ has $d(d+3)/2$ coordinates, 18{,}335 for $d=190$, which is more than $10^4$ particles can resolve. We
therefore restrict the regression to a $(d+2)$-dimensional subspace of the span of $1$ and $T$. It contains the
constant, the $d$ coordinates of $y$, and one quadratic function that captures the curvature of $U$. This quadratic
comes from a least-squares fit of the gradient over the particles,
\[
  \nabla U(y_i)\approx a+B(y_i-m),\qquad i=1,\dots,n,
\]
where $m$ is the mean of the particles. Each particle contributes $d$ equations to this fit, so it is well determined
although a regression of the values on all of $T$ is not. The fit recovers $B$ exactly when $U$ is quadratic, and it
sets $B$ to zero in directions that the particles do not span. With $q_B(y)=\frac12(y-m)^\top B(y-m)$, we regress the
values $U(y_i)$ on $1$, $y$ and $q_B(y)$. Since $q_B$ is quadratic in $y$, the fitted function equals
$\langle c,T(y)\rangle$ plus a constant for some $c$, and the estimate of $\theta'_\beta$ is $-c$. Any part of the
optimal change of tilt that the reduced regression misses only lowers the ESS of the step, and the moment projection
then restores the moments.

\paragraph{Step size.} With the predicted change of tilt $h\theta'$, the log-weight of particle $i$ is $-h\,r_i$ up to a
constant, where $r_i$ is the residual of the regression at $y_i$. Let $n_{\rm eff}(h)=(\sum_iw_i)^2/\sum_iw_i^2$ be the
effective sample size of the weights $w_i=e^{-hr_i}$. It decreases in $h$, and the step is the largest $h\le1-\beta$
with $n_{\rm eff}(h)\ge0.7\,n$, found by bisection. By \cref{rem:ess}, this rule keeps the standard
deviation of the log-weights per step close to $\kappa=(-\log0.7)^{1/2}\approx0.60$, so that the number of steps
follows the thermodynamic length of the path.

\subsection{Moment Projection}\label{app:alg-proj}

\paragraph{The I-projection.} The projection corrects the tilt so that the weighted particles have the moments $m^*$.
Let $\ell_i$ be the log-weights of the particles before the correction: the predicted log-weights
$-hU(y_i)-h\langle\theta',T(y_i)\rangle$ within a tempering step, and zero after the moves. A correction $c$ of the
tilt changes them to $\ell_i-\langle c,T(y_i)\rangle$. The projection takes the $c$ that minimises the convex function
\[
  g(c)=\log\sum_{i=1}^ne^{\ell_i-\langle c,T(y_i)\rangle}+\langle c,m^*\rangle .
\]
The gradient of $g$ is $m^*$ minus the weighted mean of $T$, that is, the moment residual, and the Hessian of $g$ is the
weighted covariance of $T$. The minimiser therefore matches the moments. Among all weights that do so, the new weights
are the closest to the old ones in relative entropy, which makes the correction an I-projection. They differ from the
old weights by the factor $e^{-\langle c,T\rangle}$, so the correction is a change of tilt, and the new weights are the
exact weights of the corrected density. We minimise $g$ by Newton's method, starting from $c=0$, which within a
tempering step is the predicted tilt. Each Newton system is solved by conjugate gradients, which need only products of
the Hessian with vectors, at a cost of $O(nd^2)$ each.

\paragraph{Safeguards.} Four measures keep the projection reliable with finitely many particles. First, the weighted
covariance of $T$ has $D=d(d+3)/2$ rows, and its estimate is noisy unless the effective sample size $n_{\rm eff}$ is
large compared with $D$. We shrink it with weight $D/(n_{\rm eff}+D)$ towards its value for a Gaussian with covariance
$\Sigma^*$. This value is known in closed form, and it also serves as the preconditioner. Second, a correction that
concentrated the weights on a few particles would leave the next moment estimates unreliable. Each Newton step is
therefore halved until the new weights keep an effective sample size of at least $0.3\,n$. If the projected weights of
a tempering step still fall below this bound, the step size $h$ is halved and the step is repeated. Third, the moments
of the particles are themselves noisy, and matching them exactly would fit this noise, which spends effective sample
size and inflates the covariance. The projection therefore corrects only those parts of the residual that exceed their
sampling noise. In coordinates whitened by $\Sigma^*$, the parts and their thresholds are:
\begin{itemize}[leftmargin=*,itemsep=1pt,topsep=2pt]
\item the mean residual, corrected if its squared norm exceeds $2d/n_{\rm eff}$;
\item the average eigenvalue of the covariance residual, corrected if its absolute value exceeds two standard errors,
  $2\sqrt{2/(n_{\rm eff}d)}$;
\item every other eigencomponent of the covariance residual, corrected if its absolute value exceeds
  $2\sqrt{d/n_{\rm eff}}+d/n_{\rm eff}$, the Marchenko--Pastur edge of pure sampling noise.
\end{itemize}
Fourth, the eigenvalues of the quadratic part $\Lambda$ of the tilt are kept above $-0.95/\delta^2$, so that every
density on the path stays normalisable (\cref{lem:expfam}). If this bound lowers the effective sample size below
$0.3\,n$, the correction is scaled down until it does not, and a later projection completes it.

\subsection{Selection and Moves}\label{app:alg-moves}

\paragraph{Selection.} Let $w_1,\dots,w_n$ be the weights of the particles and $\bar w$ their mean. Particle $i$ keeps
its position with probability $\min\{1,w_i/\bar w\}$. Otherwise, independently of the other particles, it takes the
position of particle $j$ with probability $(w_j-\bar w)_+/\sum_l(w_l-\bar w)_+$. Particle $j$ then has $w_j/\bar w$
copies in expectation, so the selection is unbiased. No unbiased selection changes fewer positions in expectation
(\cref{lem:coupling}). For replay, the selection records $\log\bar w$ and $P=2000$ positions drawn independently from
the excess law. These draws are separate from the replacements made by the run itself. By \cref{thm:replay}, their
finite number adds at most $P^{-1/2}\sum_k\tau_k\approx0.022\sum_k\tau_k$ in expectation to the error of a replayed
sample, for test functions with values in $[0,1]$.

\paragraph{Moves.} From a position $y$, a MALA step of size $\epsilon$ on the current density $\pi_{\beta,\theta}$
proposes
\[
  y'=y+\epsilon\,\Sigma^*\nabla\log\pi_{\beta,\theta}(y)+\sqrt{2\epsilon}\,(\Sigma^*)^{1/2}\xi,\qquad
  \xi\sim\mathcal N(0,I_d),
\]
and accepts $y'$ with the Metropolis--Hastings probability, so that $\pi_{\beta,\theta}$ stays invariant. The
preconditioner $\Sigma^*$ is the covariance of every density on the path, so it is fixed in advance. After each step,
the step size is multiplied by $\exp\{2(a-0.574)\}$, where $a$ is the acceptance rate of that step. The step size thus
settles where the acceptance rate is 0.574, the optimal rate for MALA in high dimension \citep{roberts1998optimal}. The
particles keep moving until each has been accepted five times on average, with at least 5 and at most 60 steps, so that
the copies made by the selection separate. The step sizes are recorded, so replay uses the same kernels.

\paragraph{Final rounds.} At $\beta=1$, rounds of moves, projection and selection repeat until three consecutive
projections leave no significant moment residual, with at most 40 rounds. A last round of moves then separates the
copies made by the last selection and ends the run.

\subsection{Record, Replay and Conditioning}\label{app:alg-record}

\begin{algorithm}[t]
\caption{Replay of one sample}
\label{alg:replay}
\small
\begin{algorithmic}[1]
\renewcommand{\algorithmicrequire}{\textbf{Input:}}
\renewcommand{\algorithmicensure}{\textbf{Output:}}
\REQUIRE record $\mathcal R$; training points $x_1,\dots,x_N$
\ENSURE one sample of the final density of the run
\STATE $y\gets x_I+\delta\varepsilon$ with $I\sim\mathrm{Unif}\{1,\dots,N\}$ and $\varepsilon\sim\mathcal N(0,I_d)$
\FOR{each entry of $\mathcal R$, in order}
\IF{the entry is a selection with weights $w$, mean weight $\bar w$ and positions $\tilde y_1,\dots,\tilde y_P$}
\STATE With probability $1-\min\{1,w(y)/\bar w\}$, set $y\gets$ a uniform draw from $\tilde y_1,\dots,\tilde y_P$
\ELSE
\STATE Take one MALA step from $y$ with the recorded density and step size
\ENDIF
\ENDFOR
\STATE \textbf{return} $y$
\end{algorithmic}
\end{algorithm}

\paragraph{Record.} For every selection, the record stores the tilt that the selection sets, in single precision, and
the increment of $\beta$ or of the likelihood exponent. It also stores $\log\bar w$ and the $P$ positions drawn from
the excess law. For every MALA step, it stores $\beta$, the likelihood exponent and the step size. These quantities
determine every density and every kernel of the run. On CelebA-HQ with $(c_\delta,c_\sigma)=(0.3,0.7)$, a run makes 13
selections and 85 MALA steps on the validation split, whose training set has 25{,}000 codes (\cref{app:exp-data}). Its
record takes 21.7\,MB, and replay needs it together with the 19.0\,MB of these codes, about 41\,MB in total. A conditioning run adds about 1.7\,MB per selection, or 5 to 10\,MB for a text prompt.

\paragraph{Replay.} A replayed particle starts from a fresh draw of $k$ and passes through the entries of the record in
order (\cref{alg:replay}). At a selection, it computes its own weight from the recorded changes of $\beta$ and of the
tilt. It keeps its position with probability $\min\{1,w(y)/\bar w\}$ and otherwise jumps to one of the $P$ recorded
positions, chosen uniformly. At a move, it takes one MALA step with the recorded step size and fresh randomness. Replay
needs only the record and the training points.

\paragraph{Conditioning.} A conditioning run starts from a pool of replayed prior samples and tempers the likelihood
along $\pi_1L^{\gamma\lambda}$ for $\lambda$ from 0 to 1. Each step takes the largest increment of $\lambda$ for which
the weights keep an effective sample size of at least 0.7 times the number of particles, followed by a selection and
moves. The tilt stays fixed, so there is no projection, and five rounds of moves end the run. When the pool is larger
than the number of particles, as on ImageNet, the first step uses the whole pool. Its increment is the largest for which
the weights of the pool keep an effective sample size of at least the number of particles. The particles are drawn
uniformly from the pool, and the selection keeps each with probability $\min\{1,w/\bar w\}$ or replaces it by a draw
from the excess law of the weighted pool. Posterior samples are replayed from fresh draws of $k$ through the
unconditional and the conditional records. \Cref{app:exp-cond} gives the sizes of the pools.

\subsection{Frozen Draws and Truncated Kernel Sums}\label{app:alg-frozen}

\paragraph{Frozen draws.} The smoothing uses $M=32$ antithetic draws $\pm z_1,\dots,\pm z_{16}$ with
$z_m\sim\mathcal N(0,I_d)$, drawn once for each run. We measure their error against a reference potential
$V_{\rm ref}$ built from 1024 draws. For every setting of $(c_\delta,c_\sigma)$, we compute the standard deviation of
$V_M-V_{\rm ref}$ at 300 points drawn from $k$ (1000 on digits) and average it over three independent sets of draws.
By the discussion after \cref{thm:frozen}, half of this value estimates the leading-order bound on the total-variation
error of the frozen target. We use only settings where it is at most $0.2$. On CelebA-HQ it is 0.035 at $(0.3,0.7)$ and 0.102 at
$(0.6,1.5)$.

\paragraph{Truncated kernel sums.} When $N$ is large, every evaluation of $V$ costs $M$ kernel sums over all training
points. The truncated potential restricts each sum at $y+\sigma z_m$ to the $K$ training points nearest to $y$, keeps
the factor $1/N$, and is differentiated with this neighbour set held fixed. It is again an explicit potential
(\cref{lem:trunc}). We choose $K$ as the smallest value in $\{50,100,200,500,1000\}$ for which, at 1024 points drawn from
$k$, the potential changes by at most $10^{-3}$ and its gradient by at most $10^{-4}$ relative to the largest gradient.
If no value qualifies, we use the full sums. On CelebA-HQ at $(0.3,0.7)$, this rule gives $K=50$. The largest change of
the potential is then $3\times10^{-5}$, and the validation FID is 10.96, against 10.88 with full sums.

\subsection{Choice of the Scales}\label{app:scale}

A Gaussian vector with covariance $s^2I_d$ has norm $s\sqrt d\,(1+O(d^{-1/2}))$ with high probability. The kernel and
the smoothing therefore act on spheres of radius about $\delta\sqrt d$ and $\sigma\sqrt d$. The scaling
$\delta=c_\delta\NN/\sqrt d$ and $\sigma=c_\sigma\NN/\sqrt d$ fixes these radii at $c_\delta\NN$ and $c_\sigma\NN$ in
every dimension, so the smoothing radius stays comparable to the distance between neighbouring training points, the
scale on which smoothing in the log domain interpolates. With Gaussian smoothing, \cref{lem:Ubounded} then bounds $U$ by
$\sigma^2d/(2\delta^2)=(c_\sigma/c_\delta)^2d/2$.

%% file: AppendixTheory.tex
\section{Proofs}\label{app:proofs}

\theoremstyle{plain}
\newtheorem*{restatedthm}{\restatedname}
\newcommand{\restatedname}{}
\newenvironment{restated}[2]{\renewcommand{\restatedname}{\Cref{#1}}\begin{restatedthm}[#2]}{\end{restatedthm}}

This appendix proves the results of \cref{sec:method,sec:theory}. \Cref{app:family} establishes the properties of the
tilted densities on which every later proof rests, and proves \cref{prop:wellposed}. \Cref{app:subspace} proves the
property of the target stated in \cref{sec:target}. \Cref{app:frflow,app:steps,app:replay} prove
\cref{thm:frflow,thm:mintilt,thm:replay}, and \cref{app:consistency} proves that the run is consistent.
\Cref{app:approx} bounds the effect of the frozen draws, the truncated kernel sums and the estimated tilt, and
\cref{app:budget} combines these bounds into \cref{thm:budget}. Each theorem of the main text is restated before its
proof.

\paragraph{Notation.} The kernel density estimate is $k(y)=\frac1N\sum_{i=1}^N\varphi_\delta(y-x_i)$, where
$\varphi_\delta$ is the density of $\mathcal N(0,\delta^2I_d)$, and $V_0=-\log k$. The smoothed potential is
\[
  V(y)=\int V_0(y+\sigma z)\,\nu(dz),
\]
where the smoothing law $\nu$ is either $\mathcal N(0,I_d)$ or the uniform law on the $M$ antithetic frozen draws
$\pm z_1,\dots,\pm z_{M/2}$. Unless stated otherwise, every result holds for both, because $\nu$ enters only through
its symmetry and its second moment $\bar s^2=\int|z|^2\,\nu(dz)$; for $\nu=\mathcal N(0,I_d)$, $\bar s^2=d$. We write
$U=V-V_0$ for the change of potential caused by smoothing, $\bar x$ and $\widehat\Sigma$ for the mean and the
covariance of the training points, $\Sigma^*=\widehat\Sigma+\delta^2I_d$, and $R=\max_i|x_i-\bar x|$ for the radius of
the data.

The statistic $T(y)=\big(y,\tfrac12(y-\bar x)(y-\bar x)^\top\big)$ takes values in $\R^d\times\mathcal S^d$, where
$\mathcal S^d$ is the space of symmetric $d\times d$ matrices, with the inner product
$\langle(a,A),(b,B)\rangle=a^\top b+\operatorname{tr}(AB)$. For a tilt $\theta=(\lambda,\Lambda)$,
\[
  \langle\theta,T(y)\rangle=\lambda^\top y+\tfrac12(y-\bar x)^\top\Lambda(y-\bar x),
\]
and the moments of $k$ are $m^*=\E_kT=(\bar x,\tfrac12\Sigma^*)$. Covariances that involve $T$ refer to this inner
product: $\Cov(T)$ is the linear map $c\mapsto\Cov(T,\langle c,T\rangle)$, and $\Cov(T,U)=\E[(T-\E T)(U-\E U)]$ is an
element of $\R^d\times\mathcal S^d$. For $\beta\in\R$ and $\theta$ in
\[
  \Theta=\big\{(\lambda,\Lambda):\delta^{-2}I_d+\Lambda\succ0\big\},
\]
let
\begin{equation}\label{eq:family}
  \pi_{\beta,\theta}(y)=\frac{k(y)\,e^{-\beta U(y)-\langle\theta,T(y)\rangle}}{Z(\beta,\theta)},\qquad
  A(\beta,\theta)=\log Z(\beta,\theta),
\end{equation}
so that $\pi_\beta=\pi_{\beta,\theta_\beta}$; since $k\,e^{-U}=e^{-V}$, $\pi_{1,\theta}\propto e^{-V-\langle\theta,T\rangle}$.
We write $\mathcal M$ for the set of probability densities $\rho$ with $\E_\rho|T|<\infty$ and $\E_\rho T=m^*$.
Expectations, variances and covariances without a subscript are under the density that is clear from the context. For
probability densities $p$ and $q$, $\TV(p,q)=\frac12\int|p-q|$ and $\KL(p\,\|\,q)=\int p\log(p/q)\in[0,\infty]$, and
Pinsker's inequality states that $\TV(p,q)\le\sqrt{\KL(p\,\|\,q)/2}$.

\subsection{The Tilted Family and Proposition~\ref{prop:wellposed}}\label{app:family}

Every later proof rests on two facts: the change of potential $U$ is bounded, and for each $\beta$ the densities
$\pi_{\beta,\theta}$ form a regular exponential family with statistic $T$. This section proves both facts and
\cref{prop:wellposed}, and then collects the derivatives along the path that the later proofs use.

\begin{lemma}[$U$ is bounded]\label{lem:Ubounded}
For every $y\in\R^d$,
\[
  \Big(1-\frac{R^2}{\delta^2}\Big)\frac{\sigma^2\bar s^2}{2\delta^2}\ \le\ U(y)\ \le\ \frac{\sigma^2\bar s^2}{2\delta^2}.
\]
In particular, $\sup U-\inf U\le\sigma^2\bar s^2R^2/(2\delta^4)$.
\end{lemma}

\begin{proof}
We bound the Hessian of $V_0$ and then write $U$ as an average of second differences of $V_0$.

\emph{Step 1: the derivatives of $V_0$.} For $y\in\R^d$ let
\[
  w_i(y)=\frac{\varphi_\delta(y-x_i)}{\sum_{j=1}^N\varphi_\delta(y-x_j)},\qquad
  b(y)=\sum_{i=1}^Nw_i(y)\,x_i,\qquad
  C(y)=\sum_{i=1}^Nw_i(y)\,\big(x_i-b(y)\big)\big(x_i-b(y)\big)^\top .
\]
The weights $w_i(y)$ are positive and sum to one, $b(y)$ is their barycentre, and $C(y)$ is the covariance of the law
that puts mass $w_i(y)$ on $x_i$. Since $V_0(y)=\log N-\log\sum_j\varphi_\delta(y-x_j)$ and
$\nabla\varphi_\delta(y-x_i)=-\varphi_\delta(y-x_i)\,(y-x_i)/\delta^2$,
\[
  \nabla V_0(y)=\frac{\sum_i\varphi_\delta(y-x_i)\,(y-x_i)}{\delta^2\sum_j\varphi_\delta(y-x_j)}
  =\sum_iw_i(y)\,\frac{y-x_i}{\delta^2}=\frac{y-b(y)}{\delta^2}.
\]
For the second derivative we differentiate $b$. Since
$\log w_i(y)=\log\varphi_\delta(y-x_i)-\log\sum_j\varphi_\delta(y-x_j)$, and the gradient of the second term is
$-\nabla V_0(y)$,
\[
  \nabla\log w_i(y)=-\frac{y-x_i}{\delta^2}+\frac{y-b(y)}{\delta^2}=\frac{x_i-b(y)}{\delta^2},
  \qquad\text{so}\qquad
  \nabla w_i(y)=w_i(y)\,\frac{x_i-b(y)}{\delta^2}.
\]
The Jacobian of $b$ is therefore
\[
  \frac{\partial b}{\partial y}(y)=\sum_ix_i\,\nabla w_i(y)^\top
  =\frac1{\delta^2}\sum_iw_i(y)\,x_i\big(x_i-b(y)\big)^\top
  =\frac1{\delta^2}\sum_iw_i(y)\,\big(x_i-b(y)\big)\big(x_i-b(y)\big)^\top=\frac{C(y)}{\delta^2},
\]
where the third equality subtracts $b(y)\sum_iw_i(y)\big(x_i-b(y)\big)^\top$, which is zero. Hence
\[
  \nabla^2V_0(y)=\frac1{\delta^2}\Big(I-\frac{\partial b}{\partial y}(y)\Big)=\frac1{\delta^2}\Big(I-\frac{C(y)}{\delta^2}\Big).
\]

\emph{Step 2: bounds on the Hessian.} As a covariance matrix, $C(y)\succeq0$. For a unit vector $u$ and any
$a\in\R^d$, expanding the square around the barycentre gives
\[
  \sum_iw_i\big(u^\top(x_i-a)\big)^2=\sum_iw_i\big(u^\top(x_i-b)\big)^2+\big(u^\top(b-a)\big)^2,
\]
because the cross term $2\,u^\top(b-a)\sum_iw_i\,u^\top(x_i-b)$ is zero. Taking $a=\bar x$,
\[
  u^\top C(y)\,u=\sum_iw_i\big(u^\top(x_i-b)\big)^2\le\sum_iw_i\big(u^\top(x_i-\bar x)\big)^2\le\sum_iw_i\,|x_i-\bar x|^2\le R^2 .
\]
Hence $0\preceq C(y)\preceq R^2I$, and for every $y$,
\begin{equation}\label{eq:hessbounds}
  \Big(1-\frac{R^2}{\delta^2}\Big)\frac{I}{\delta^2}\ \preceq\ \nabla^2V_0(y)\ \preceq\ \frac{I}{\delta^2}.
\end{equation}

\emph{Step 3: second differences.} Fix $y,h\in\R^d$. Taylor's formula with integral remainder, applied to
$s\mapsto V_0(y+sh)$ and to $s\mapsto V_0(y-sh)$ on $[0,1]$, gives
\[
  V_0(y\pm h)=V_0(y)\pm\nabla V_0(y)^\top h+\int_0^1(1-s)\,h^\top\nabla^2V_0(y\pm sh)\,h\,ds .
\]
Adding the two expansions, the first-order terms cancel:
\[
  V_0(y+h)+V_0(y-h)-2V_0(y)=\int_0^1(1-s)\,h^\top\big[\nabla^2V_0(y+sh)+\nabla^2V_0(y-sh)\big]h\,ds .
\]
By \eqref{eq:hessbounds}, the quadratic form in the integrand lies between $2(1-R^2/\delta^2)|h|^2/\delta^2$ and
$2|h|^2/\delta^2$, and $\int_0^1(1-s)\,ds=\frac12$. Hence
\begin{equation}\label{eq:seconddiff}
  \Big(1-\frac{R^2}{\delta^2}\Big)\frac{|h|^2}{\delta^2}\ \le\ V_0(y+h)+V_0(y-h)-2V_0(y)\ \le\ \frac{|h|^2}{\delta^2}.
\end{equation}

\emph{Step 4: conclusion.} $V(y)$ is finite, because $V_0$ grows at most quadratically and $\nu$ has a finite second
moment. Because $\nu$ is symmetric, $\int V_0(y+\sigma z)\,\nu(dz)=\int V_0(y-\sigma z)\,\nu(dz)$, so $V(y)$ is also the
average of the two integrals, and
\[
  U(y)=V(y)-V_0(y)=\frac12\int\big[V_0(y+\sigma z)+V_0(y-\sigma z)-2V_0(y)\big]\,\nu(dz).
\]
Applying \eqref{eq:seconddiff} with $h=\sigma z$ and integrating against $\nu$, with $\int|\sigma z|^2\,\nu(dz)=\sigma^2\bar s^2$,
gives the two bounds. Their difference is $(R^2/\delta^2)\cdot\sigma^2\bar s^2/(2\delta^2)$, which bounds $\sup U-\inf U$.
\end{proof}

Later proofs use \cref{lem:Ubounded} only through the boundedness of $U$ and the bound on $\sup U-\inf U$.

\begin{lemma}[The tilted family]\label{lem:expfam}
Let $\beta\in\R$.
\begin{enumerate}[(a),leftmargin=*,itemsep=1pt,topsep=2pt]
\item $Z(\beta,\theta)<\infty$ if and only if $\theta\in\Theta$.
\item $\{\pi_{\beta,\theta}:\theta\in\Theta\}$ is a minimal and regular exponential family with sufficient statistic $T$
  and base measure $k(y)e^{-\beta U(y)}\,dy$.
\item $m^*$ lies in the interior of the convex hull of $\{T(y):y\in\R^d\}$.
\item The function $A$ is infinitely differentiable on $\R\times\Theta$. For every $h$ that is a polynomial in $U$ and
  the coordinates of $T$, the map $(\beta,\theta)\mapsto\E_{\pi_{\beta,\theta}}h$ is infinitely differentiable, and
  \[
    \partial_\beta A=-\E U,\qquad\nabla_\theta A=-\E T,\qquad
    \partial_\beta\E h=-\Cov(h,U),\qquad\nabla_\theta\E h=-\Cov(h,T),
  \]
  with all moments under $\pi_{\beta,\theta}$.
\end{enumerate}
\end{lemma}

\begin{proof}
(a) By \cref{lem:Ubounded}, $e^{-\beta U}$ lies between the positive constants $e^{-|\beta|\sup|U|}$ and
$e^{|\beta|\sup|U|}$. So $Z(\beta,\theta)<\infty$ if and only if $\int k\,e^{-\langle\theta,T\rangle}<\infty$, that is,
if and only if each of the $N$ nonnegative integrals
\[
  \int\varphi_\delta(y-x_i)\,e^{-\langle\theta,T(y)\rangle}\,dy,\qquad i=1,\dots,N,
\]
is finite. Expanding the exponent,
\begin{equation}\label{eq:expquad}
  -\frac{|y-x_i|^2}{2\delta^2}-\lambda^\top y-\frac12(y-\bar x)^\top\Lambda(y-\bar x)
  =-\frac12\,y^\top Q\,y+a_i^\top y+e_i,\qquad Q=\delta^{-2}I+\Lambda,
\end{equation}
for some $a_i\in\R^d$ and $e_i\in\R$. If $Q\succ0$, the integrand is a multiple of a Gaussian density and the integral
is finite. Otherwise there is a unit vector $u$ with $u^\top Qu\le0$. Write $y=tu+v$ with $t\in\R$ and $v\perp u$.
For fixed $v$, the exponent equals $-\frac12t^2\,u^\top Qu+t\,\alpha(v)+\gamma(v)$ for some $\alpha(v),\gamma(v)\in\R$. If
$u^\top Qu<0$ it tends to $+\infty$ as $|t|\to\infty$, and if $u^\top Qu=0$ it is affine in $t$. In both cases its
exponential has an infinite integral over $t\in\R$, and by Tonelli's theorem the integral over $\R^d$ is infinite.

(b) By (a), the natural parameter space of the family is $\Theta$. It is open, because $Q\succ0$ is an open condition,
and convex, because a convex combination of positive definite matrices is positive definite; so the family is regular.
For minimality, let $c\ne0$. The function $\langle c,T(y)\rangle$ is a polynomial of degree at most two whose
coefficients in the basis $y_j$ and $(y_j-\bar x_j)(y_l-\bar x_l)$, $j\le l$, are not all zero. These polynomials and
the constant $1$ are linearly independent, so $\langle c,T\rangle$ minus any constant is a nonzero polynomial, which
vanishes only on a Lebesgue-null set. As the base measure has a positive density, $\langle c,T\rangle$ is not almost
everywhere constant under it.

(c) Let $\mathcal O=\big\{(a,\tfrac12B):a\in\R^d,\ B\in\mathcal S^d,\ B-(a-\bar x)(a-\bar x)^\top\succ0\big\}$. This set
is open, and it contains $m^*=(\bar x,\tfrac12\Sigma^*)$ because $\Sigma^*=\widehat\Sigma+\delta^2I\succ0$. We show
that every $(a,\tfrac12B)\in\mathcal O$ is a convex combination of points $T(y)$. Let
$D=B-(a-\bar x)(a-\bar x)^\top\succ0$, with eigen-decomposition $D=\sum_{j=1}^d\mu_ju_ju_j^\top$, and let
$e_j=\sqrt{\mu_j}\,u_j$, so that $D=\sum_je_je_j^\top$. Consider the $2d$ points $y=a\pm\sqrt d\,e_j$, each with
weight $1/(2d)$. Their mean is $a$, and their covariance is
\[
  \frac1{2d}\sum_{j=1}^d2\,\big(\sqrt d\,e_j\big)\big(\sqrt d\,e_j\big)^\top=\sum_je_je_j^\top=D .
\]
For any law with mean $a$ and covariance $D$,
$\E\big[\tfrac12(y-\bar x)(y-\bar x)^\top\big]=\tfrac12\big(D+(a-\bar x)(a-\bar x)^\top\big)=\tfrac12B$. So the weighted
average of $T$ over these points is $(a,\tfrac12B)$. Hence $\mathcal O$ is an open set that contains $m^*$ and lies in
the convex hull, and $m^*$ is an interior point.

(d) Fix $(\beta_0,\theta_0)\in\R\times\Theta$, and let $\mathcal K=[\beta_0-1,\beta_0+1]\times B$, where
$B\subset\Theta$ is a closed ball around $\theta_0$. The smallest eigenvalue of $Q=\delta^{-2}I+\Lambda$ is continuous
and positive on $B$, and $a_i$, $e_i$ in \eqref{eq:expquad} depend continuously on $\theta$. With the boundedness of
$U$, this gives constants $\epsilon>0$ and $c_1,c_2<\infty$ such that, for all $(\beta,\theta)\in\mathcal K$ and
$y\in\R^d$,
\[
  k(y)\,e^{-\beta U(y)-\langle\theta,T(y)\rangle}\le c_1\,e^{-\epsilon|y|^2+c_2|y|}.
\]
Every partial derivative, of any order in $(\beta,\theta)$, of $h(y)\,k(y)\,e^{-\beta U(y)-\langle\theta,T(y)\rangle}$ is
this function times a polynomial in $U(y)$ and the coordinates of $T(y)$. Since $U$ is bounded and $|T(y)|$ grows
polynomially in $|y|$, all of them are bounded on $\mathcal K$ by $c_3(1+|y|^p)\,e^{-\epsilon|y|^2+c_2|y|}$ for some
$c_3,p$, which is integrable. By dominated convergence, $Z$ and $\int h\,k\,e^{-\beta U-\langle\theta,T\rangle}$ are
infinitely differentiable, with derivatives taken under the integral. Since $Z>0$, so are $A=\log Z$ and
$\E h=Z^{-1}\int h\,k\,e^{-\beta U-\langle\theta,T\rangle}$. Differentiating under the integral,
\[
  \partial_\beta A=\frac1Z\int(-U)\,k\,e^{-\beta U-\langle\theta,T\rangle}=-\E U,\qquad
  \nabla_\theta A=\frac1Z\int(-T)\,k\,e^{-\beta U-\langle\theta,T\rangle}=-\E T .
\]
Since $\log\pi_{\beta,\theta}=\log k-\beta U-\langle\theta,T\rangle-A(\beta,\theta)$,
\[
  \partial_\beta\E h=\E\big[h\,\partial_\beta\log\pi_{\beta,\theta}\big]=-\E\big[h\,(U-\E U)\big]=-\Cov(h,U),
\]
and in the same way $\nabla_\theta\E h=-\E[h\,(T-\E T)]=-\Cov(h,T)$.
\end{proof}

\paragraph{Proof of \cref{prop:wellposed}.} We restate the proposition.

\begin{restated}{prop:wellposed}{Well-posedness}
For every $\beta\in[0,1]$ exactly one $\theta_\beta$ satisfies $\E_{\pi_\beta}T=m^*$, and $\pi_\beta$ is the
I-projection of $k^{1-\beta}e^{-\beta V}$ onto the densities with moments $m^*$. The map $\beta\mapsto\theta_\beta$ is
infinitely differentiable, with
\[
  \theta_\beta'=-\Cov_{\pi_\beta}(T)^{-1}\Cov_{\pi_\beta}(T,U).
\]
\end{restated}

The proposition collects standard facts about exponential families
\citep{brown1986fundamentals,csiszar1975idivergence}. We prove it because later proofs use its formulas. The argument
applies to every $\beta\in\R$, which the later proofs also use.

\begin{proof}
\emph{Step 1: existence and uniqueness of the tilt.} For a minimal and regular exponential family, the map
$\theta\mapsto\E_\theta T$ is a bijection from the natural parameter space onto the interior of the convex support, the
closed convex hull of the support of the law of $T$ under the base measure \citep[Ch.~3]{brown1986fundamentals}. By
\cref{lem:expfam}(b), this applies for every $\beta\in\R$. The base measure has a positive density and $T$ is
continuous, so the support of the law of $T$ is the closure of $T(\R^d)$, and the convex support contains the convex
hull of $T(\R^d)$. By \cref{lem:expfam}(c), $m^*$ lies in the interior of this convex hull, hence in the interior of the
convex support. So there is exactly one $\theta_\beta\in\Theta$ with $\E_{\pi_{\beta,\theta_\beta}}T=m^*$. At $\beta=0$,
$\pi_{0,0}=k$ and $\E_kT=m^*$, so $\theta_0=0$ and $\pi_0=k$.

\emph{Step 2: smoothness of the tilt.} Let $F(\beta,\theta)=\E_{\pi_{\beta,\theta}}T-m^*$ on $\R\times\Theta$. By
\cref{lem:expfam}(d), $F$ is infinitely differentiable, with
\[
  \nabla_\theta F=-\Cov_{\pi_{\beta,\theta}}(T),\qquad \partial_\beta F=-\Cov_{\pi_{\beta,\theta}}(T,U).
\]
The map $\Cov(T)$ is invertible: for $c\ne0$, $\langle c,\Cov(T)\,c\rangle=\Var\langle c,T\rangle>0$, because
$\langle c,T\rangle$ is not almost everywhere constant (\cref{lem:expfam}(b)). Fix $\beta_0\in\R$. Since
$F(\beta_0,\theta_{\beta_0})=0$, the implicit function theorem gives an open interval $I\ni\beta_0$ and an infinitely
differentiable map $\vartheta:I\to\Theta$ with $\vartheta(\beta_0)=\theta_{\beta_0}$ and $F(\beta,\vartheta(\beta))=0$
for $\beta\in I$. By the uniqueness in Step 1, $\vartheta(\beta)=\theta_\beta$ on $I$. Hence $\beta\mapsto\theta_\beta$
is infinitely differentiable, and differentiating $F(\beta,\theta_\beta)=0$ by the chain rule gives
\[
  -\Cov(T,U)-\Cov(T)\,\theta'_\beta=0,\qquad\text{that is,}\qquad
  \theta'_\beta=-\Cov_{\pi_\beta}(T)^{-1}\Cov_{\pi_\beta}(T,U).
\]

\emph{Step 3: the I-projection.} Let $Z_\beta=\int k\,e^{-\beta U}$, which is finite because $U$ is bounded, and
\[
  g_\beta=\frac{k\,e^{-\beta U}}{Z_\beta}=\frac{k^{1-\beta}e^{-\beta V}}{Z_\beta},
\]
where the second form uses $k=e^{-V_0}$ and $U=V-V_0$. By \eqref{eq:family},
\[
  \log\frac{\pi_\beta}{g_\beta}=-\langle\theta_\beta,T\rangle-A(\beta,\theta_\beta)+\log Z_\beta ,
\]
an affine function of $T$. Let $\rho\in\mathcal M$. This function is $\rho$-integrable, and since $\E_\rho T=m^*$ its
integral is $C_\beta=-\langle\theta_\beta,m^*\rangle-A(\beta,\theta_\beta)+\log Z_\beta$, which does not depend on
$\rho$. Splitting $\log(\rho/g_\beta)=\log(\rho/\pi_\beta)+\log(\pi_\beta/g_\beta)$ and integrating against $\rho$,
\[
  \KL(\rho\,\|\,g_\beta)=\KL(\rho\,\|\,\pi_\beta)+C_\beta ,
\]
as an identity in $(-\infty,\infty]$. Since $\KL(\rho\,\|\,\pi_\beta)\ge0$, with equality only for $\rho=\pi_\beta$,
and $\pi_\beta\in\mathcal M$ by Step 1, $\pi_\beta$ is the unique minimiser of $\KL(\cdot\,\|\,g_\beta)$ on $\mathcal M$:
it is the I-projection of $g_\beta$ onto $\mathcal M$ \citep{csiszar1975idivergence}.
\end{proof}

The next lemma collects the derivatives along the path. Part (b) identifies $s_\beta^2$ as the Fisher information of the
path, and parts (b) and (c) are the computations behind \cref{thm:frflow,thm:mintilt}.

\begin{lemma}[Derivatives along the path]\label{lem:pathderiv}
For $\beta\in\R$ let $c_\beta=\Cov_{\pi_\beta}(T)^{-1}\Cov_{\pi_\beta}(T,U)$, so that $\theta'_\beta=-c_\beta$ by
\cref{prop:wellposed}, and let
\begin{equation}\label{eq:resid}
  r_\beta=U-\E_{\pi_\beta}U-\langle c_\beta,T-m^*\rangle .
\end{equation}
With all moments under $\pi_\beta$:
\begin{enumerate}[(a),leftmargin=*,itemsep=1pt,topsep=2pt]
\item $r_\beta$ is the residual of $U$ after its $L^2(\pi_\beta)$ regression on $1$ and $T$: $\E r_\beta=0$,
  $\Cov(T,r_\beta)=0$, and
  \[
    s_\beta^2=\Var(r_\beta)=\Var(U)-\big\langle\Cov(T,U),\,\Cov(T)^{-1}\Cov(T,U)\big\rangle .
  \]
\item $\partial_\beta\log\pi_\beta(y)=-r_\beta(y)$ for every $y\in\R^d$. Hence $s_\beta^2$ is the Fisher information of
  the family $(\pi_\beta)_\beta$.
\item For every polynomial $h$ in $U$ and the coordinates of $T$, the map $\beta\mapsto\E_{\pi_\beta}h$ is infinitely
  differentiable, with
  \[
    \frac{d}{d\beta}\E_{\pi_\beta}h=-\E[h\,r_\beta].
  \]
  In particular, $\frac{d}{d\beta}\E_{\pi_\beta}U=-s_\beta^2$.
\end{enumerate}
\end{lemma}

\begin{proof}
(a) Since $\E T=m^*$, $\E r_\beta=0$. Since $\Cov(T)\,c_\beta=\Cov(T,U)$,
\[
  \Cov(T,r_\beta)=\Cov(T,U)-\Cov(T)\,c_\beta=0 .
\]
So $r_\beta$ is orthogonal in $L^2(\pi_\beta)$ to $1$ and to the coordinates of $T$, while $U-r_\beta$ lies in their
span: $r_\beta$ is the residual of the regression. Its variance is
\[
  \Var\big(U-\langle c_\beta,T\rangle\big)=\Var(U)-2\langle c_\beta,\Cov(T,U)\rangle+\langle c_\beta,\Cov(T)\,c_\beta\rangle
  =\Var(U)-\langle c_\beta,\Cov(T,U)\rangle,
\]
which is the stated formula, since $c_\beta=\Cov(T)^{-1}\Cov(T,U)$.

(b) By \eqref{eq:family}, $\log\pi_\beta=-V_0-\beta U-\langle\theta_\beta,T\rangle-A(\beta,\theta_\beta)$. The maps
$\beta\mapsto\theta_\beta$ (\cref{prop:wellposed}) and $A$ (\cref{lem:expfam}(d)) are infinitely differentiable, and by
the chain rule and \cref{lem:expfam}(d),
\[
  \frac{d}{d\beta}A(\beta,\theta_\beta)=\partial_\beta A+\langle\nabla_\theta A,\theta'_\beta\rangle
  =-\E U-\langle m^*,\theta'_\beta\rangle .
\]
Therefore, with $\theta'_\beta=-c_\beta$,
\[
  \partial_\beta\log\pi_\beta=-U-\langle\theta'_\beta,T\rangle+\E U+\langle\theta'_\beta,m^*\rangle
  =-\big(U-\E U\big)+\langle c_\beta,T-m^*\rangle=-r_\beta .
\]
The Fisher information of the family is $\E\big[(\partial_\beta\log\pi_\beta)^2\big]=\E\big[r_\beta^2\big]=s_\beta^2$.

(c) The map $\beta\mapsto\E_{\pi_\beta}h$ is the composition of $\beta\mapsto(\beta,\theta_\beta)$ and
$(\beta,\theta)\mapsto\E_{\pi_{\beta,\theta}}h$, which are infinitely differentiable. By the chain rule and
\cref{lem:expfam}(d),
\[
  \frac{d}{d\beta}\E_{\pi_\beta}h=-\Cov(h,U)-\langle\Cov(h,T),\theta'_\beta\rangle
  =-\Cov\big(h,\,U-\langle c_\beta,T\rangle\big)=-\Cov(h,r_\beta)=-\E[h\,r_\beta],
\]
where the third equality holds because $r_\beta$ and $U-\langle c_\beta,T\rangle$ differ by a constant, and the last
because $\E r_\beta=0$. For $h=U$, the function $U-r_\beta$ is affine in $T$ and hence orthogonal to $r_\beta$ by (a), so
$\E[U\,r_\beta]=\E[r_\beta^2]=s_\beta^2$.
\end{proof}

\subsection{Data in a Subspace}\label{app:subspace}

\Cref{sec:target} states that the tilt keeps the geometric adaptivity of the smoothing. The following lemma makes this
precise for data in an affine subspace. Part (a) is the affine case of the geometric adaptivity of log-domain smoothing
\citep{farghly2025diffusion}; part (b) shows that the moment tilt preserves it.

\begin{lemma}[Data in a subspace]\label{lem:subspace}
Suppose that $x_i-\bar x\in S$ for all $i$, where $S\subset\R^d$ is a linear subspace of dimension $d_S<d$. For
$a\in\R^d$ write $a=a_S+a_\perp$ with $a_S\in S$ and $a_\perp\perp S$, and for $y\in\R^d$ let $u=(y-\bar x)_S$ and
$v=(y-\bar x)_\perp$. Identify $S$ with $\R^{d_S}$, and let $k_S$, $V_S$ and $\pi_1^S$ be the mixture, the smoothed
potential and the target constructed as in \cref{sec:target} on $S$ from the points $x_i-\bar x$, with the same
$\delta$ and $\sigma$ and with the smoothing law $\nu_S$ of $z_S$ for $z\sim\nu$. Then:
\begin{enumerate}[(a),leftmargin=*,itemsep=1pt,topsep=2pt]
\item $V(y)-|v|^2/(2\delta^2)-V_S(u)$ does not depend on $y$;
\item $\pi_1(y)=\varphi^\perp_\delta(v)\,\pi_1^S(u)$, where $\varphi^\perp_\delta$ is the density of
  $\mathcal N(0,\delta^2I)$ on $S^\perp$, and the tilt $\theta_1=(\lambda_1,\Lambda_1)$ satisfies $\lambda_1\in S$ and
  $\Lambda_1a=0$ for every $a\perp S$.
\end{enumerate}
\end{lemma}

\begin{proof}
(a) Since $x_i-\bar x\in S$, the vectors $u-(x_i-\bar x)\in S$ and $v\in S^\perp$ are orthogonal, and Pythagoras'
theorem gives
\[
  |y-x_i|^2=\big|u-(x_i-\bar x)\big|^2+|v|^2 .
\]
The Gaussian density factorises accordingly, $\varphi_\delta(y-x_i)=\varphi^S_\delta\big(u-(x_i-\bar x)\big)\,\varphi^\perp_\delta(v)$,
where $\varphi^S_\delta$ is the density of $\mathcal N(0,\delta^2I)$ on $S$. Averaging over $i$,
\[
  k(y)=\varphi^\perp_\delta(v)\,k_S(u),\qquad
  V_0(y)=\frac{|v|^2}{2\delta^2}+\frac{d-d_S}2\log(2\pi\delta^2)-\log k_S(u).
\]
Replacing $y$ by $y+\sigma z$ replaces $u$ by $u+\sigma z_S$ and $v$ by $v+\sigma z_\perp$, so
\[
  V_0(y+\sigma z)=\frac{|v|^2+2\sigma\,v^\top z_\perp+\sigma^2|z_\perp|^2}{2\delta^2}+\frac{d-d_S}2\log(2\pi\delta^2)
  -\log k_S(u+\sigma z_S).
\]
We integrate against $\nu$. The term linear in $z$ vanishes, because $\nu$ is symmetric. By the definition of $\nu_S$,
\[
  -\int\log k_S(u+\sigma z_S)\,\nu(dz)=-\int\log k_S(u+\sigma w)\,\nu_S(dw)=V_S(u).
\]
The remaining terms, $\sigma^2\int|z_\perp|^2\,\nu(dz)/(2\delta^2)$ and $\frac{d-d_S}2\log(2\pi\delta^2)$, do not depend on
$y$. Hence $V(y)-|v|^2/(2\delta^2)-V_S(u)$ is a constant.

(b) The law $\nu_S$ is symmetric and has a finite second moment, so \cref{lem:Ubounded,lem:expfam} and
\cref{prop:wellposed} apply on $S$. The points $x_i-\bar x$ have mean $0$, and their covariance $\widehat\Sigma$ maps $S$
to $S$ and vanishes on $S^\perp$; write $\widehat\Sigma_S$ for its restriction to $S$. So the statistic on $S$ is
$(u,\frac12uu^\top)$, and
\[
  \pi_1^S(u)\propto\exp\Big(-V_S(u)-\lambda_S^\top u-\tfrac12u^\top\Lambda_Su\Big)
\]
for a tilt $(\lambda_S,\Lambda_S)$ with $\delta^{-2}I+\Lambda_S\succ0$ on $S$, chosen so that $\pi_1^S$ has the mean
$0$ and the covariance $\widehat\Sigma_S+\delta^2I$ of $k_S$. Regard $\lambda_S$ as a vector of $S\subset\R^d$, let
$\Lambda$ be the symmetric matrix that acts as $\Lambda_S$ on $S$ and vanishes on $S^\perp$, and let
$\theta=(\lambda_S,\Lambda)$. Since $\lambda_S\perp v$ and $(y-\bar x)^\top\Lambda(y-\bar x)=u^\top\Lambda_Su$,
\[
  \langle\theta,T(y)\rangle=\lambda_S^\top(\bar x+u+v)+\tfrac12u^\top\Lambda_Su
  =\lambda_S^\top u+\tfrac12u^\top\Lambda_Su+\lambda_S^\top\bar x .
\]
Let $g(y)=\varphi^\perp_\delta(v)\,\pi_1^S(u)$. By (a), and as $\lambda_S^\top\bar x$ is a constant,
\[
  g(y)\ \propto\ \exp\Big(-\frac{|v|^2}{2\delta^2}-V_S(u)-\lambda_S^\top u-\tfrac12u^\top\Lambda_Su\Big)
  \ \propto\ e^{-V(y)-\langle\theta,T(y)\rangle}.
\]
Moreover $\theta\in\Theta$, because $\delta^{-2}I+\Lambda$ equals $\delta^{-2}I+\Lambda_S\succ0$ on $S$ and
$\delta^{-2}I$ on $S^\perp$. So $g=\pi_{1,\theta}$. It remains to compute its moments. Under $g$, the components $u$
and $v$ are independent, with $u\sim\pi_1^S$ and $v\sim\mathcal N(0,\delta^2I)$ on $S^\perp$. Hence $\E_gy=\bar x$, and
$\Cov_g(y)$ equals $\widehat\Sigma_S+\delta^2I$ on $S$, $\delta^2I$ on $S^\perp$, and zero between the two. Since
$\widehat\Sigma$ maps $S$ to $S$ and vanishes on $S^\perp$, $\Sigma^*=\widehat\Sigma+\delta^2I$ has the same blocks.
So $\Cov_g(y)=\Sigma^*$ and $\E_gT=(\bar x,\frac12\Sigma^*)=m^*$. By the uniqueness in \cref{prop:wellposed},
$\theta=\theta_1$ and $g=\pi_1$, and $\theta_1=(\lambda_S,\Lambda)$ has the stated form.
\end{proof}

\subsection{Proof of Theorem~\ref{thm:frflow}}\label{app:frflow}

\begin{restated}{thm:frflow}{Moment-constrained Fisher--Rao flow}
The curve $\rho_t=\pi_{1-e^{-t}}$, $t\ge0$, is the unique classical solution of the gradient flow of $\mathcal F$ on
$\mathcal M$ under the Fisher--Rao metric started at $\rho_0=k$,
\begin{equation}
  \partial_t\rho_t=-\rho_t\,\Pi_{\rho_t}\big[\log\rho_t+V\big].\tag{\ref{eq:frflow}}
\end{equation}
Along it $\frac{d}{dt}\mathcal F(\rho_t)=-e^{-2t}s_{1-e^{-t}}^2$, and it converges to $\pi_1$, the unique minimiser of
$\mathcal F$ on $\mathcal M$, at an explicit rate:
\[
  \mathcal F(\rho_t)-\min_{\mathcal M}\mathcal F=\KL(\rho_t\,\|\,\pi_1)=\int_{1-e^{-t}}^1(1-b)\,s_b^2\,db
  \le\tfrac18\,(\sup U-\inf U)^2\,e^{-2t}.
\]
\end{restated}

\paragraph{The gradient-flow structure.} The result is a measure-space counterpart of a property of
Hessian--Riemannian gradient flows: for a linear objective under linear constraints, their orbits are the optimal paths
of viscosity methods \citep{alvarez2004hessian}. Here $\mathcal F(\rho)=\int\rho\,U+\KL(\rho\,\|\,k)$, and by
\cref{prop:wellposed}, $\pi_\beta$ minimises $\int\rho\,U+\beta^{-1}\KL(\rho\,\|\,k)$ on $\mathcal M$ for
$\beta\in(0,1]$.

The form of \eqref{eq:frflow} follows from the formal Riemannian calculus on densities
\citep{otto2001geometry,chen2026sampling}. A curve in $\mathcal M$ through $\rho$ has a velocity of the form $\rho h$.
Differentiating the constraints $\int\rho=1$ and $\int\rho\,T=m^*$ along the curve shows that $h$ lies in
\[
  H_\rho=\{h:\E_\rho h=0,\ \E_\rho[hT]=0\},
\]
the range of $\Pi_\rho$. The Fisher--Rao metric is $\langle\rho h_1,\rho h_2\rangle_\rho=\E_\rho[h_1h_2]$. Along a curve
with velocity $\rho h$, $h\in H_\rho$,
\[
  \frac{d}{d\epsilon}\mathcal F=\int\rho h\,(\log\rho+1+V)=\E_\rho\big[h\,(\log\rho+V)\big]
  =\E_\rho\big[h\,\Pi_\rho(\log\rho+V)\big],
\]
because $\E_\rho h=0$ and $h$ is orthogonal to the constants and to $T$, which $\Pi_\rho$ removes. So the gradient of
$\mathcal F$ on $\mathcal M$ at $\rho$ is $\rho\,\Pi_\rho[\log\rho+V]$, and its gradient flow is \eqref{eq:frflow}. Only
this reading of \eqref{eq:frflow} is formal. The claims of the theorem concern the equation itself and are proved below.

\paragraph{Classical solutions.} Write $P_\rho$ for the $L^2(\rho)$-orthogonal projection onto the span of $1$ and the
coordinates of $T$, so that $\Pi_\rho=I-P_\rho$. A \emph{classical solution} of \eqref{eq:frflow} is a family of
positive densities $\rho_t\in\mathcal M$, $t\ge0$, such that
\begin{enumerate}[(i),leftmargin=*,itemsep=1pt,topsep=2pt]
\item $t\mapsto\rho_t(y)$ is continuously differentiable for every $y$;
\item $T$ and $\log\rho_t+V$ lie in $L^2(\rho_t)$ for every $t$;
\item the coefficients $a_t\in\R$ and $b_t$ in $P_{\rho_t}[\log\rho_t+V]=a_t+\langle b_t,T\rangle$ are continuous in $t$;
\item \eqref{eq:frflow} holds at every $(t,y)$.
\end{enumerate}
The coefficients in (iii) are unique, because $1$ and the coordinates of $T$ are linearly independent in $L^2(\rho_t)$,
as in \cref{lem:expfam}(b).

\begin{proof}[Proof of \cref{thm:frflow}]
\emph{Step 1: the path is a classical solution.} Let $\beta(t)=1-e^{-t}$ and $\rho_t=\pi_{\beta(t)}$, so that
$\rho_0=\pi_0=k$. We evaluate both sides of \eqref{eq:frflow}.

\textit{Right-hand side.} By \eqref{eq:family} and $V=V_0+U$,
\[
  \log\pi_\beta+V=(1-\beta)\,U-\langle\theta_\beta,T\rangle-A(\beta,\theta_\beta).
\]
By \eqref{eq:resid}, $U=r_\beta+\E_{\pi_\beta}U+\langle c_\beta,T-m^*\rangle$, so
\begin{equation}\label{eq:logpiV}
  \log\pi_\beta+V=(1-\beta)\,r_\beta
  +\Big[(1-\beta)\big(\E_{\pi_\beta}U-\langle c_\beta,m^*\rangle\big)-A(\beta,\theta_\beta)\Big]
  +\big\langle(1-\beta)\,c_\beta-\theta_\beta,\,T\big\rangle .
\end{equation}
The last two terms lie in the span of $1$ and $T$, and $r_\beta\in H_{\pi_\beta}$ by \cref{lem:pathderiv}(a). Hence
\[
  \Pi_{\pi_\beta}\big[\log\pi_\beta+V\big]=(1-\beta)\,r_\beta .
\]

\textit{Left-hand side.} By \cref{lem:pathderiv}(b), $\partial_\beta\pi_\beta=-r_\beta\,\pi_\beta$, so
\[
  \partial_t\rho_t=\beta'(t)\,\partial_\beta\pi_\beta\big|_{\beta=\beta(t)}=-\beta'(t)\,r_{\beta(t)}\,\rho_t .
\]

\textit{Matching.} Since $\beta'(t)=e^{-t}=1-\beta(t)$, the two sides agree:
\[
  \partial_t\rho_t=-\big(1-\beta(t)\big)\,r_{\beta(t)}\,\rho_t=-\rho_t\,\Pi_{\rho_t}\big[\log\rho_t+V\big].
\]

\textit{Regularity.} Each $\rho_t$ is a positive density in $\mathcal M$. For fixed $y$, $\log\pi_\beta(y)$ is an
infinitely differentiable function of $\beta$ (\cref{prop:wellposed,lem:expfam}), which gives (i). The density
$\pi_\beta$ has Gaussian tails and $U$ is bounded, so $T$ and $\log\pi_\beta+V$ lie in $L^2(\pi_\beta)$, which gives (ii).
By \eqref{eq:logpiV}, the coefficients of $P_{\pi_\beta}[\log\pi_\beta+V]$ are
\[
  a=(1-\beta)\big(\E_{\pi_\beta}U-\langle c_\beta,m^*\rangle\big)-A(\beta,\theta_\beta),\qquad
  b=(1-\beta)\,c_\beta-\theta_\beta ,
\]
which are continuous in $\beta$ by \cref{prop:wellposed,lem:expfam}, and hence in $t$. This gives (iii), and (iv) was
shown above.

\emph{Step 2: uniqueness.} Let $(\rho_t)$ be any classical solution with $\rho_0=k$. Let $\psi_t=\log\rho_t+V$ and
$P_{\rho_t}\psi_t=a_t+\langle b_t,T\rangle$. Dividing \eqref{eq:frflow} by $\rho_t>0$, and as $V$ does not depend on $t$,
we obtain for every $y$
\[
  \partial_t\psi_t(y)=\partial_t\log\rho_t(y)=-\psi_t(y)+a_t+\langle b_t,T(y)\rangle .
\]
For fixed $y$ this is a linear ordinary differential equation in $t$ with continuous coefficients, and
$\frac{d}{dt}\big(e^t\psi_t(y)\big)=e^t\big(a_t+\langle b_t,T(y)\rangle\big)$. Integrating from $0$ to $t$,
\[
  \psi_t(y)=e^{-t}\psi_0(y)+\alpha_t+\langle\gamma_t,T(y)\rangle,\qquad
  \alpha_t=\int_0^te^{s-t}a_s\,ds,\quad\gamma_t=\int_0^te^{s-t}b_s\,ds .
\]
Since $\psi_0=\log k+V=V-V_0=U$, this says
\[
  \log\rho_t=\psi_t-V=-V_0-\big(1-e^{-t}\big)\,U+\langle\gamma_t,T\rangle+\alpha_t ,
\]
that is, $\rho_t=k\,e^{-(1-e^{-t})U-\langle-\gamma_t,T\rangle}\,e^{\alpha_t}$. As $\rho_t$ integrates to one,
$Z(1-e^{-t},-\gamma_t)=e^{-\alpha_t}<\infty$, so $-\gamma_t\in\Theta$ by \cref{lem:expfam}(a), and
$\rho_t=\pi_{1-e^{-t},-\gamma_t}$. As $\rho_t\in\mathcal M$, the uniqueness in \cref{prop:wellposed} gives
$-\gamma_t=\theta_{1-e^{-t}}$. Hence $\rho_t=\pi_{1-e^{-t}}$ for every $t$.

\emph{Step 3: the free energy on $\mathcal M$.} For $\rho\in\mathcal M$ we read $\mathcal F(\rho)$ as
$\int\rho\,(\log\rho+V)$, which equals $\int\rho\log\rho+\int\rho V$ whenever both integrals are finite. By
\eqref{eq:family} at $\beta=1$,
\[
  \log\pi_1+V=-\langle\theta_1,T\rangle-A(1,\theta_1),
\]
an affine function of $T$, which is $\rho$-integrable with integral $-\langle\theta_1,m^*\rangle-A(1,\theta_1)$. Writing
$\log\rho+V=\log(\rho/\pi_1)+(\log\pi_1+V)$ and integrating against $\rho$,
\begin{equation}\label{eq:Fkl}
  \mathcal F(\rho)=\KL(\rho\,\|\,\pi_1)+\mathcal F(\pi_1),\qquad
  \mathcal F(\pi_1)=-\langle\theta_1,m^*\rangle-A(1,\theta_1),
\end{equation}
as an identity in $(-\infty,\infty]$. Since $\KL(\rho\,\|\,\pi_1)\ge0$, with equality only for $\rho=\pi_1$, and
$\pi_1\in\mathcal M$, $\pi_1$ is the unique minimiser of $\mathcal F$ on $\mathcal M$.

\emph{Step 4: dissipation along the path.} Taking expectations in \eqref{eq:logpiV} under $\pi_\beta$, where
$\E r_\beta=0$ and $\E T=m^*$,
\[
  \mathcal F(\pi_\beta)=(1-\beta)\,\E_{\pi_\beta}U-\langle\theta_\beta,m^*\rangle-A(\beta,\theta_\beta).
\]
Each term is infinitely differentiable in $\beta$. By \cref{lem:pathderiv}(c),
$\frac{d}{d\beta}\E_{\pi_\beta}U=-s_\beta^2$, and by the proof of \cref{lem:pathderiv}(b),
$\frac{d}{d\beta}A(\beta,\theta_\beta)=-\E_{\pi_\beta}U-\langle m^*,\theta'_\beta\rangle$. Hence
\begin{equation}\label{eq:dF}
  \frac{d}{d\beta}\mathcal F(\pi_\beta)
  =-\E_{\pi_\beta}U-(1-\beta)\,s_\beta^2-\langle\theta'_\beta,m^*\rangle+\E_{\pi_\beta}U+\langle m^*,\theta'_\beta\rangle
  =-(1-\beta)\,s_\beta^2 .
\end{equation}
Along $\rho_t=\pi_{\beta(t)}$, with $\beta'(t)=e^{-t}=1-\beta(t)$,
\[
  \frac{d}{dt}\mathcal F(\rho_t)=-\big(1-\beta(t)\big)^2s_{\beta(t)}^2=-e^{-2t}s_{1-e^{-t}}^2 .
\]

\emph{Step 5: convergence and rate.} By \eqref{eq:Fkl} with $\rho=\pi_\beta$, and by integrating \eqref{eq:dF} from
$\beta$ to $1$,
\[
  \KL(\pi_\beta\,\|\,\pi_1)=\mathcal F(\pi_\beta)-\mathcal F(\pi_1)=-\int_\beta^1\frac{d}{db}\mathcal F(\pi_b)\,db
  =\int_\beta^1(1-b)\,s_b^2\,db .
\]
With $\beta=1-e^{-t}$ this is the stated identity, and $\min_{\mathcal M}\mathcal F=\mathcal F(\pi_1)$ by Step 3. For the
bound, a regression residual has at most the variance of the response (\cref{lem:pathderiv}(a)), and a random variable
with values in an interval of length $L$ has variance at most $L^2/4$. So
\[
  s_b^2=\Var_{\pi_b}(r_b)\le\Var_{\pi_b}(U)\le\tfrac14\,(\sup U-\inf U)^2 .
\]
With $\int_\beta^1(1-b)\,db=\frac12(1-\beta)^2$ and $1-\beta=e^{-t}$,
\[
  \KL(\rho_t\,\|\,\pi_1)\le\tfrac18\,(\sup U-\inf U)^2\,e^{-2t},
\]
which is finite by \cref{lem:Ubounded}. In particular $\rho_t\to\pi_1$ in relative entropy, and by Pinsker's
inequality in total variation.
\end{proof}

\subsection{Proof of Theorem~\ref{thm:mintilt}}\label{app:steps}

\begin{restated}{thm:mintilt}{Minimum-variance tilt and number of steps}
\leavevmode
\begin{enumerate}[(a),leftmargin=*,itemsep=1pt,topsep=1pt]
\item A step from $(\beta,\theta_\beta)$ to $(\beta+h,\theta_\beta+\Delta\theta)$ has log-weight
  $\ell=-hU-\langle\Delta\theta,T\rangle$ up to a constant, and $\min_{\Delta\theta}\Var_{\pi_\beta}(\ell)=h^2s_\beta^2$,
  attained only at $\Delta\theta=h\theta'_\beta$, the change of tilt that keeps the moments to first order.
\item Suppose that $U$ is not almost everywhere constant. Then $s_{\min}=\min_\beta s_\beta>0$ and
  $L_s=\max_\beta|s'_\beta|<\infty$. From $\beta_0=0$, take steps $h_k=\min\{\kappa/s_{\beta_k},\,c_k-\beta_k\}$, where
  $c_k$ is the next of $J_c$ stopping points (the last is $\beta=1$). The number of steps $J$ satisfies
  \begin{equation}
    -\frac{L_s}{2s_{\min}}\ \le\ J-\frac1\kappa\int_0^1s_\beta\,d\beta\ \le\ J_c+\frac{L_s}{2s_{\min}} .\tag{\ref{eq:steplaw}}
  \end{equation}
\end{enumerate}
\end{restated}

\begin{proof}[Proof of (a)]
The unnormalised densities of the family are $k\,e^{-\beta U-\langle\theta,T\rangle}$, so the weight of the step is
$e^{-hU-\langle\Delta\theta,T\rangle}$ up to a constant factor, and $\ell=-hU-\langle\Delta\theta,T\rangle$ up to an
additive constant. By \eqref{eq:resid}, $U=r_\beta+\langle c_\beta,T\rangle+\text{const}$, and $c_\beta=-\theta'_\beta$, so
\[
  -\ell=h\,r_\beta+\big\langle\Delta\theta-h\theta'_\beta,\,T\big\rangle+\text{const}.
\]
Since $\Cov(T,r_\beta)=0$ by \cref{lem:pathderiv}(a), the variance has no cross term:
\[
  \Var_{\pi_\beta}(\ell)=h^2s_\beta^2+\big\langle\Delta\theta-h\theta'_\beta,\ \Cov(T)\,(\Delta\theta-h\theta'_\beta)\big\rangle .
\]
The map $\Cov(T)$ is positive definite (proof of \cref{prop:wellposed}), so the second term is nonnegative and vanishes
only at $\Delta\theta=h\theta'_\beta$. This proves the minimum and its uniqueness.

This change of tilt keeps the moments to first order. By \cref{lem:expfam}(d) and the chain rule, the derivative of
$h\mapsto\E_{\pi_{\beta+h,\,\theta_\beta+h\theta'_\beta}}T$ at $h=0$ is
\[
  \partial_\beta\E T+\nabla_\theta\E T\,[\theta'_\beta]=-\Cov(T,U)-\Cov(T)\,\theta'_\beta=-\Cov(T,U)+\Cov(T)\,c_\beta=0 .
  \qedhere
\]
\end{proof}

Part (b) rests on the following properties of the scale $s_\beta$.

\begin{lemma}[The scale $s_\beta$]\label{lem:spos}
The map $\beta\mapsto s_\beta^2$ is infinitely differentiable on $\R$. If $U$ is not almost everywhere constant, then
$s_\beta>0$ for every $\beta$, so that $s_{\min}=\min_{\beta\in[0,1]}s_\beta>0$ and
$L_s=\max_{\beta\in[0,1]}|s'_\beta|<\infty$. If $U$ is almost everywhere constant, then $s_\beta=0$ and $\pi_\beta=k$ for
every $\beta$.
\end{lemma}

\begin{proof}
\emph{Smoothness.} By \cref{lem:pathderiv}(a), with all moments under $\pi_\beta$,
\[
  s_\beta^2=\Var(U)-\big\langle\Cov(T,U),\,\Cov(T)^{-1}\Cov(T,U)\big\rangle .
\]
Each moment in this formula is $\E_{\pi_\beta}h$ for a polynomial $h$ in $U$ and the coordinates of $T$, and is
therefore infinitely differentiable in $\beta$ by \cref{lem:pathderiv}(c). The map $\Cov_{\pi_\beta}(T)$ is invertible
for every $\beta$, and the inverse of a smooth family of invertible linear maps is smooth. Hence $s_\beta^2$ is
infinitely differentiable.

\emph{Positivity.} Suppose that $s_\beta=0$ for some $\beta$. Then $r_\beta=0$ almost everywhere under $\pi_\beta$, and,
as $\pi_\beta$ has a positive density, Lebesgue-almost everywhere. By \eqref{eq:resid},
\[
  U(y)=p(y):=\E_{\pi_\beta}U+\langle c_\beta,T(y)-m^*\rangle\qquad\text{for almost every }y,
\]
where $p$ is a polynomial of degree at most two. Since $U$ is bounded (\cref{lem:Ubounded}), $p$ is bounded on a set of
full measure. Such a set is dense, so $p$ is bounded on $\R^d$ by continuity. A polynomial of degree at most two that is
bounded on $\R^d$ is constant: writing $p(y)=\alpha+b^\top y+y^\top Qy$ with $Q$ symmetric, the function
\[
  t\mapsto p(tu)=\alpha+t\,b^\top u+t^2\,u^\top Qu
\]
is bounded on $\R$ for every unit vector $u$, which forces $u^\top Qu=0$ and $b^\top u=0$ for every $u$, that is,
$Q=0$ and $b=0$. So $U$ is almost everywhere constant. Hence, if $U$ is not almost everywhere constant, then $s_\beta>0$
for every $\beta$. In that case $s_\beta=(s_\beta^2)^{1/2}$ is infinitely differentiable, so $s_\beta$ and $s'_\beta$ are
continuous on the compact interval $[0,1]$, which gives $s_{\min}>0$ and $L_s<\infty$.

\emph{The constant case.} If $U=a$ almost everywhere, then $\pi_{\beta,0}\propto k\,e^{-\beta a}$, that is,
$\pi_{\beta,0}=k$, which has the moments $m^*$. So $\theta_\beta=0$ by the uniqueness in \cref{prop:wellposed}, and
$\pi_\beta=k$. Moreover $\Cov(T,U)=0$, so $c_\beta=0$, $r_\beta=0$ and $s_\beta=0$.
\end{proof}

\begin{proof}[Proof of (b)]
By \cref{lem:spos}, $s_{\min}>0$ and $L_s<\infty$; let also $s_{\max}=\max_{\beta\in[0,1]}s_\beta<\infty$. Step $k$
covers the interval $I_k=[\beta_k,\beta_k+h_k]$. Call it \emph{full} if $h_k=\kappa/s_{\beta_k}$, and \emph{cut}
otherwise; a cut step ends at its stopping point $c_k$. With the tilt of (a), a full step has $\sd(\ell)=h_ks_{\beta_k}=\kappa$.
Distinct cut steps end at distinct stopping points, because $\beta$ increases strictly, so there are at most $J_c$ cut
steps. Every full step has length at least $\kappa/s_{\max}$, so the schedule reaches $\beta=1$ after finitely many
steps, and the intervals $I_k$ tile $[0,1]$. Let $J_f$ and $J_t$ be the numbers of full and cut steps, so that
$J=J_f+J_t$ and $J_t\le J_c$.

\emph{One step.} Since $|s'_\beta|\le L_s$, the mean value theorem gives $|s_b-s_{\beta_k}|\le L_s\,(b-\beta_k)$ for
$b\in I_k$, and therefore
\[
  \Big|\int_{I_k}s_b\,db-h_k\,s_{\beta_k}\Big|\le\int_0^{h_k}L_s\,u\,du=\frac{L_s}{2}\,h_k^2 .
\]
A full step has $h_ks_{\beta_k}=\kappa$, and a cut step has $0\le h_ks_{\beta_k}\le\kappa$.

\emph{Summing over the steps.} Since the intervals $I_k$ tile $[0,1]$,
\[
  \kappa\,J_f-\frac{L_s}2\sum_kh_k^2\ \le\ \int_0^1s_\beta\,d\beta\ \le\ \kappa\,(J_f+J_t)+\frac{L_s}2\sum_kh_k^2 .
\]
Every step has $h_k\le\kappa/s_{\beta_k}\le\kappa/s_{\min}$, and $\sum_kh_k=1$, so
\[
  \sum_kh_k^2\le\Big(\max_kh_k\Big)\sum_kh_k\le\frac{\kappa}{s_{\min}} .
\]
The right inequality then gives $J=J_f+J_t\ge\kappa^{-1}\int_0^1s_\beta\,d\beta-L_s/(2s_{\min})$. The left inequality
gives $J_f\le\kappa^{-1}\int_0^1s_\beta\,d\beta+L_s/(2s_{\min})$, and $J=J_f+J_t\le J_f+J_c$. Together, these are
\eqref{eq:steplaw}.
\end{proof}

\begin{remark}[The rule \method{} uses]\label{rem:ess}
\method{} takes the largest step for which the predicted weights of its particles keep an ESS of at least
$e^{-\kappa^2}n$, with $e^{-\kappa^2}=0.7$, that is, $\kappa=(-\log0.7)^{1/2}\approx0.60$ (\cref{app:alg-step}). Its
population counterpart takes the steps of \cref{thm:mintilt}(b) to leading order in $\kappa$. With the tilt of (a), the
weight of a step of size $h$ is $w=e^{-hr_\beta}$ up to a constant factor. Let $\psi(h)=\log\E_{\pi_\beta}e^{-hr_\beta}$.
The population ESS fraction of $w$ is
\[
  \frac{(\E w)^2}{\E w^2}=\exp\big(2\psi(h)-\psi(2h)\big).
\]
It decreases in $h\ge0$: the cumulant generating function $\psi$ is convex where it is finite, so
$\psi'(2h)\ge\psi'(h)$, and the derivative $2\psi'(h)-2\psi'(2h)$ of the exponent is nonpositive. By
\eqref{eq:family} and \eqref{eq:resid},
\[
  \psi(h)=A\big(\beta+h,\,\theta_\beta-hc_\beta\big)-A(\beta,\theta_\beta)+h\big(\E_{\pi_\beta}U-\langle c_\beta,m^*\rangle\big),
\]
which is infinitely differentiable near $h=0$ by \cref{lem:expfam}(d). As $r_\beta$ has mean zero and variance
$s_\beta^2$, its Taylor expansion is $\psi(h)=\frac12s_\beta^2h^2-\frac16\gamma_3h^3+O(h^4)$, where $\gamma_3=\E r_\beta^3$
is the third cumulant of $r_\beta$. Hence
\[
  2\psi(h)-\psi(2h)=-s_\beta^2h^2+\gamma_3h^3+O(h^4),
\]
and the ESS fraction equals $e^{-\kappa^2}$ at $h=(\kappa/s_\beta)\big(1+O(\kappa)\big)$ as $\kappa\to0$. Among 74 runs on
CelebA-HQ and handwritten digits, those in which \eqref{eq:steplaw} rather than the stopping points sets the count take
between 1.75 and 2.23 steps per unit of $\int_0^1s_\beta\,d\beta$, against $1/\kappa=1.67$.
\end{remark}

\subsection{Proof of Theorem~\ref{thm:replay}}\label{app:replay}

\paragraph{Setting.} A run is described by explicit positive densities $\pi_0,\dots,\pi_J$, with unnormalised versions
$\tilde\pi_k$ and normalising constants $Z_k$. For $k<J$ let
\[
  w_k=\frac{\tilde\pi_{k+1}}{\tilde\pi_k},\qquad \bar w_k=\E_{\pi_k}w_k=\frac{Z_{k+1}}{Z_k},\qquad
  x_k=\frac{w_k}{\bar w_k}=\frac{\pi_{k+1}}{\pi_k},\qquad \tau_k=\TV(\pi_k,\pi_{k+1}),
\]
so that $\E_{\pi_k}x_k=1$. The selection kernel is
\[
  Q_k(y,\cdot)=a_k(y)\,\delta_y+\big(1-a_k(y)\big)\,\eta_k,\qquad a_k=\min(1,x_k),\qquad
  \eta_k=\frac{(x_k-1)_+\,\pi_k}{\tau_k},
\]
and $M_k$, the composition of the MALA steps after selection $k$, is a Markov kernel that leaves $\pi_{k+1}$ invariant.
If $\tau_k=0$, then $\pi_{k+1}=\pi_k$ and $a_k=1$ almost everywhere, so $\eta_k$ is never used; the formulas below then
hold with the terms that contain $\eta_k$ omitted.

\begin{lemma}[Maximal-coupling selection; \citealp{lindvall1992lectures}]\label{lem:coupling}
\leavevmode
\begin{enumerate}[(a),leftmargin=*,itemsep=1pt,topsep=1pt]
\item $\eta_k$ is a probability density, and $\pi_kQ_k=\pi_{k+1}$.
\item If $Y\sim\pi_k$ and $Y'$ is drawn from $Q_k(Y,\cdot)$, then $\mathbb P(Y'\ne Y)=\tau_k$. Every pair $(Y,Y')$ with
  $Y\sim\pi_k$ and $Y'\sim\pi_{k+1}$ has $\mathbb P(Y'\ne Y)\ge\tau_k$.
\item Let particles $y_1,\dots,y_n$ have weights $w_1,\dots,w_n>0$ with mean $\hat w$. Let slot $i$ keep $y_i$ with
  probability $\min(1,w_i/\hat w)$, and otherwise receive $y_j$ with probability $(w_j-\hat w)_+/\sum_l(w_l-\hat w)_+$,
  independently over the slots. Then particle $j$ has $w_j/\hat w$ copies in expectation, so the scheme is unbiased, and
  no unbiased scheme changes fewer slots in expectation.
\end{enumerate}
\end{lemma}

\begin{proof}
(a) Write $x=x_k$. Since $x-1=(x-1)_+-(1-x)_+$ and $\E_{\pi_k}(x-1)=0$,
\[
  \E_{\pi_k}(x-1)_+=\E_{\pi_k}(1-x)_+=\tfrac12\E_{\pi_k}|x-1|=\tfrac12\int|\pi_{k+1}-\pi_k|=\tau_k .
\]
So $\eta_k$ integrates to one. For a measurable set $B$, using $\E_{\pi_k}[1-a_k]=\E_{\pi_k}(1-x)_+=\tau_k$,
\[
  \pi_kQ_k(B)=\int_Ba_k\,\pi_k+\E_{\pi_k}[1-a_k]\,\eta_k(B)=\int_B\big(\min(1,x)+(x-1)_+\big)\,\pi_k=\int_Bx\,\pi_k=\pi_{k+1}(B).
\]

(b) The state changes only if the selection jumps, which has probability $\E_{\pi_k}[1-a_k]=\tau_k$. After a jump,
$Y'$ is drawn from $\eta_k$ independently of $Y$, and $\eta_k$ has a density, so $Y'\ne Y$ almost surely. Hence
$\mathbb P(Y'\ne Y)=\tau_k$. For any pair with $Y\sim\pi_k$ and $Y'\sim\pi_{k+1}$ and any measurable $B$,
\[
  \pi_{k+1}(B)-\pi_k(B)=\mathbb P(Y'\in B)-\mathbb P(Y\in B)\le\mathbb P(Y'\in B,\ Y\notin B)\le\mathbb P(Y'\ne Y).
\]
The supremum of the left side over $B$ is $\tau_k$, which is the coupling inequality.

(c) The expected number of vacated slots is
\[
  \sum_i\Big(1-\frac{w_i}{\hat w}\Big)_+=\frac1{\hat w}\sum_i(\hat w-w_i)_+=\frac1{\hat w}\sum_l(w_l-\hat w)_+ ,
\]
where the second equality holds because $\sum_i(w_i-\hat w)=0$. Each vacated slot receives particle $j$ with probability
$(w_j-\hat w)_+/\sum_l(w_l-\hat w)_+$, so the expected number of copies of particle $j$ is
\[
  \min\Big(1,\frac{w_j}{\hat w}\Big)+\frac{(w_j-\hat w)_+}{\hat w}=\frac{w_j}{\hat w}.
\]
Conversely, in any unbiased scheme slot $i$ keeps $y_i$ with probability at most $\min(1,w_i/\hat w)$, because each such
event adds a copy of particle $i$, which has $w_i/\hat w$ copies in expectation. So every unbiased scheme changes at
least $\sum_i(1-w_i/\hat w)_+$ slots in expectation, and this scheme attains the bound.
\end{proof}

\begin{restated}{thm:replay}{Replay error decomposition}
Let $Y_J$ be a replayed particle and, for bounded $f$, $g_k(y)$ the mean of $f(Y_J)$ for a particle at $y$ right after
selection $k$. Then
\begin{equation}
  \E\big[f(Y_J)\,\big|\,\text{record}\big]-\pi_J(f)=\sum_{k<J}\tau_k\big(\hat\eta_k-\eta_k\big)(g_k)
  +\sum_{k<J}\E_{\pi_k}\big[(\hat a_k-a_k)\big(g_k-\hat\eta_k(g_k)\big)\big].\tag{\ref{eq:replayerror}}
\end{equation}
Both terms vanish for an exact record. Given the run, the record's finite size $P$ contributes at most
$\|f\|_\infty P^{-1/2}\sum_k\tau_k$ in expectation, and the error of $\hat w_k$ at most
$2\|f\|_\infty|\bar w_k/\hat w_k-1|$ at step $k$.
\end{restated}

\begin{proof}[Proof of \cref{thm:replay}]
\emph{Step 1: the exact and the replayed chain.} Let $S_k=Q_kM_k$ be the exact step. By \cref{lem:coupling}(a) and the
invariance of $\pi_{k+1}$ under $M_k$, $\pi_kS_k=\pi_{k+1}M_k=\pi_{k+1}$, and by induction
\[
  \pi_0S_0\cdots S_{k-1}=\pi_k\qquad\text{for }k\le J,
\]
the McKean interpretation \citep{delmoral2004feynman}. The replay's selection kernel is
$\hat Q_k(y,\cdot)=\hat a_k(y)\,\delta_y+\big(1-\hat a_k(y)\big)\,\hat\eta_k$, with $\hat a_k=\min(1,w_k/\hat w_k)$, and
its step is $R_k=\hat Q_kM_k$. The record fixes every density $\pi_k$, every kernel $M_k$, every $\hat w_k$ and every
$\hat\eta_k$. A replayed particle starts from $\pi_0=k$ and applies $R_0,\dots,R_{J-1}$, so given the record its law is
$\pi_0R_0\cdots R_{J-1}$.

\emph{Step 2: telescoping.} For Markov kernels,
\[
  \pi_0R_0\cdots R_{J-1}-\pi_0S_0\cdots S_{J-1}
  =\sum_{k=0}^{J-1}\Big(\pi_0S_0\cdots S_{k-1}R_k\cdots R_{J-1}-\pi_0S_0\cdots S_kR_{k+1}\cdots R_{J-1}\Big),
\]
since the second term of each summand is the first term of the next, and the sum telescopes. Each summand is
$\pi_0S_0\cdots S_{k-1}(R_k-S_k)R_{k+1}\cdots R_{J-1}=\pi_k(\hat Q_k-Q_k)M_kR_{k+1}\cdots R_{J-1}$. Applied to $f$,
\[
  \E\big[f(Y_J)\,\big|\,\text{record}\big]-\pi_J(f)=\sum_{k=0}^{J-1}\pi_k\big(\hat Q_k-Q_k\big)g_k,\qquad
  g_k=M_kR_{k+1}\cdots R_{J-1}f .
\]
This $g_k(y)$ is the expected value of $f(Y_J)$ for a replayed particle at $y$ right after selection $k$, and
$\|g_k\|_\infty\le\|f\|_\infty$ because every factor is a Markov kernel.

\emph{Step 3: one selection.} For a bounded function $g$,
\[
  \pi_k\hat Q_kg=\E_{\pi_k}[\hat a_k\,g]+\E_{\pi_k}[1-\hat a_k]\;\hat\eta_k(g),\qquad
  \pi_kQ_kg=\E_{\pi_k}[a_k\,g]+\tau_k\,\eta_k(g),
\]
where the second identity uses $\E_{\pi_k}[1-a_k]=\tau_k$. Substituting
$\E_{\pi_k}[1-\hat a_k]=\tau_k-\E_{\pi_k}[\hat a_k-a_k]$ into the first identity and subtracting the second,
\[
  \pi_k\big(\hat Q_k-Q_k\big)g=\tau_k\big(\hat\eta_k(g)-\eta_k(g)\big)+\E_{\pi_k}\big[(\hat a_k-a_k)\,\big(g-\hat\eta_k(g)\big)\big].
\]
With $g=g_k$ and summed over $k$, this is \eqref{eq:replayerror}. If $\hat w_k=\bar w_k$ and $\hat\eta_k=\eta_k$ for
every $k$, then $\hat a_k=a_k$ and every term vanishes, so $Y_J\sim\pi_J$.

\emph{Step 4: the error of $\hat w_k$.} Write $\hat a_k=\min(1,s\,x_k)$ with $s=\bar w_k/\hat w_k$. Since
$z\mapsto\min(1,z)$ is $1$-Lipschitz, $|\min(1,sx)-\min(1,x)|\le|s-1|\,x$ for $s,x\ge0$. Also
$|g_k-\hat\eta_k(g_k)|\le2\|f\|_\infty$. With $\E_{\pi_k}x_k=1$, the second term of \eqref{eq:replayerror} at step $k$ is
at most
\[
  \E_{\pi_k}\big[|s-1|\,x_k\big]\cdot2\|f\|_\infty=2\|f\|_\infty\,\big|\bar w_k/\hat w_k-1\big| .
\]

\emph{Step 5: the finite record.} Let $\eta^n_k$ be the run's own excess law on its $n$ particles (\cref{app:consistency}),
and split $\hat\eta_k-\eta_k=(\hat\eta_k-\eta^n_k)+(\eta^n_k-\eta_k)$. Given the run, the $P$ recorded draws of
selection $k$ are independent draws from $\eta^n_k$, and they are independent of the recorded draws of the other
selections, because \method{} draws them separately from the run's own selection. The function $g_k$ depends on the
record only through the steps after $k$. Conditionally on the run and on the draws of the other selections, $g_k$ is
therefore fixed and $\hat\eta_k(g_k)$ is the mean of $P$ independent copies of $g_k(\tilde Y)$ with $\tilde Y\sim\eta^n_k$,
so
\[
  \E\big|\hat\eta_k(g_k)-\eta^n_k(g_k)\big|\le\Big(\E\big|\hat\eta_k(g_k)-\eta^n_k(g_k)\big|^2\Big)^{1/2}
  =\sqrt{\frac{\Var_{\eta^n_k}(g_k)}{P}}\le\frac{\|f\|_\infty}{\sqrt P}.
\]
Multiplying by $\tau_k$ and summing over $k$ bounds the contribution of the finite record by
$\|f\|_\infty P^{-1/2}\sum_k\tau_k$ in expectation. The remaining difference $\eta^n_k-\eta_k$ is the particle error of
the run's excess law; for a fixed schedule, $\eta^n_k(g)\to\eta_k(g)$ in probability for every bounded $g$
(\cref{prop:consistency}).

\emph{Step 6: adaptive runs.} Every quantity above, namely the densities $\pi_k$, the kernels $M_k$, the $\hat w_k$ and
the recorded draws, is fixed by the record. The identity therefore holds as stated whether the run chose its steps,
tilts and move sizes in advance or from its particles.
\end{proof}

\subsection{Consistency of the Run}\label{app:consistency}

The importance weights $w_k$ of \method{} are not bounded in general: a change of tilt multiplies them by
$e^{-\langle\Delta\theta,T\rangle}$, which grows along directions in which $\Delta\Lambda$ is negative. Classical bounds
for sequential Monte Carlo assume bounded potentials \citep{delmoral2004feynman}, and our selection is not multinomial,
so we prove consistency directly, under integrability alone.

\paragraph{Setting.} Fix the sequence $\pi_0,\dots,\pi_J$ of explicit densities, with $w_k$ and $\bar w_k=Z_{k+1}/Z_k$
as in \cref{app:replay}, and kernels $M_k$ that leave $\pi_{k+1}$ invariant. For every measurable $\varphi\ge0$, and for
every $\pi_{k+1}$-integrable $\varphi$,
\begin{equation}\label{eq:wshift}
  \pi_k(w_k\varphi)=\frac1{Z_k}\int\tilde\pi_{k+1}\,\varphi=\bar w_k\,\pi_{k+1}(\varphi).
\end{equation}
The run starts from $n$ independent draws from $\pi_0$. At step $k$, with particles $y_1,\dots,y_n$, weights
$w_i=w_k(y_i)$ and $\hat w_k=\frac1n\sum_iw_i$, the selection of \cref{lem:coupling}(c) sets $\tilde y_i=y_i$ with
probability $a_i=\min(1,w_i/\hat w_k)$, and otherwise draws $\tilde y_i$ from
\[
  \eta^n_k=\frac{\sum_j(w_j-\hat w_k)_+\,\delta_{y_j}}{\sum_l(w_l-\hat w_k)_+},
\]
independently over $i$; then each $\tilde y_i$ moves by $M_k$, independently. We write $\pi^n_k(h)=\frac1n\sum_ih(y_i)$
for the particles of step $k$ before its selection, and $\mathcal F_k$ for the $\sigma$-field that they generate together
with all earlier particles.

The proof uses a weak law of large numbers for conditionally independent variables. It is a standard truncation
argument, which we include for completeness.

\begin{lemma}[A conditional weak law]\label{lem:cwlln}
For each $n$, let $\mathcal G_n$ be a $\sigma$-field and $\xi_{n,1},\dots,\xi_{n,n}$ random variables that are independent
given $\mathcal G_n$, with $\E[|\xi_{n,i}|\,|\,\mathcal G_n]<\infty$. Let
\[
  S_n=\frac1n\sum_{i=1}^n\E\big[|\xi_{n,i}|\,\big|\,\mathcal G_n\big],\qquad
  B_n(\epsilon)=\frac1n\sum_{i=1}^n\E\big[|\xi_{n,i}|\,\mathbf 1\{|\xi_{n,i}|\ge\epsilon n\}\,\big|\,\mathcal G_n\big].
\]
If $S_n$ is bounded in probability and $B_n(\epsilon)\to0$ in probability for every $\epsilon>0$, then
\[
  \frac1n\sum_{i=1}^n\Big(\xi_{n,i}-\E\big[\xi_{n,i}\,\big|\,\mathcal G_n\big]\Big)\to0\qquad\text{in probability.}
\]
\end{lemma}

\begin{proof}
Fix $\epsilon,\epsilon'>0$, and split $\xi_{n,i}=\xi'_{n,i}+\xi''_{n,i}$ with
$\xi'_{n,i}=\xi_{n,i}\mathbf 1\{|\xi_{n,i}|<\epsilon n\}$. Let
\[
  D'=\frac1n\sum_i\big(\xi'_{n,i}-\E[\xi'_{n,i}\,|\,\mathcal G_n]\big),\qquad
  D''=\frac1n\sum_i\big(\xi''_{n,i}-\E[\xi''_{n,i}\,|\,\mathcal G_n]\big),
\]
so that the sum in question is $D'+D''$. Given $\mathcal G_n$, the $\xi'_{n,i}$ are independent and bounded by
$\epsilon n$, so $\E[\xi'^2_{n,i}\,|\,\mathcal G_n]\le\epsilon n\,\E[|\xi_{n,i}|\,|\,\mathcal G_n]$ and
\[
  \E\big[D'^2\,\big|\,\mathcal G_n\big]=\frac1{n^2}\sum_i\Var\big(\xi'_{n,i}\,\big|\,\mathcal G_n\big)
  \le\frac1{n^2}\sum_i\E\big[\xi'^2_{n,i}\,\big|\,\mathcal G_n\big]\le\epsilon\,S_n .
\]
Also $\E[|D''|\,|\,\mathcal G_n]\le\frac2n\sum_i\E[|\xi''_{n,i}|\,|\,\mathcal G_n]=2B_n(\epsilon)$. Chebyshev's and
Markov's inequalities, given $\mathcal G_n$, yield
\[
  \mathbb P\big(|D'|>\epsilon'\,\big|\,\mathcal G_n\big)\le\min\Big\{1,\frac{\epsilon S_n}{\epsilon'^2}\Big\},\qquad
  \mathbb P\big(|D''|>\epsilon'\,\big|\,\mathcal G_n\big)\le\min\Big\{1,\frac{2B_n(\epsilon)}{\epsilon'}\Big\}.
\]
Since $\{|D'+D''|>2\epsilon'\}\subseteq\{|D'|>\epsilon'\}\cup\{|D''|>\epsilon'\}$, taking expectations gives
\[
  \mathbb P\big(|D'+D''|>2\epsilon'\big)\le\E\min\Big\{1,\frac{\epsilon S_n}{\epsilon'^2}\Big\}
  +\E\min\Big\{1,\frac{2B_n(\epsilon)}{\epsilon'}\Big\}.
\]
The second term tends to $0$, because $B_n(\epsilon)\to0$ in probability and $x\mapsto\min\{1,2x/\epsilon'\}$ is
bounded, continuous and zero at $0$. For the first term, given $p>0$ choose $C$ with $\mathbb P(S_n>C)\le p$ for all
$n$; the first term is then at most $p+\epsilon C/\epsilon'^2$. Hence
$\limsup_n\mathbb P(|D'+D''|>2\epsilon')\le p+\epsilon C/\epsilon'^2$, where $C$ does not depend on $\epsilon$. Letting
$\epsilon\to0$ and then $p\to0$ proves the claim.
\end{proof}

\begin{proposition}[Consistency and unbiasedness]\label{prop:consistency}
\leavevmode
\begin{enumerate}[(a),leftmargin=*,itemsep=1pt,topsep=1pt]
\item Let $k\le J$. For every measurable $h$ with $\pi_k(|h|)<\infty$, $\pi^n_k(h)\to\pi_k(h)$ in probability as
  $n\to\infty$, and $\sum_{j<k}\log\hat w_j\to\log(Z_k/Z_0)$ in probability. If $k<J$, also $\hat w_k\to\bar w_k$ and,
  if $\tau_k>0$, $\eta^n_k(g)\to\eta_k(g)$ for every bounded $g$, in probability.
\item $\E\big[\prod_{j<k}\hat w_j\big]=Z_k/Z_0$ for every $k\le J$.
\end{enumerate}
\end{proposition}

\begin{proof}
\emph{Step 1: the selection in expectation.} Given $\mathcal F_k$, the $\tilde y_i$ are independent, and for every
measurable $h\ge0$, and for every $h$ with finite values,
\begin{equation}\label{eq:selmean}
  \E\Big[\frac1n\sum_ih(\tilde y_i)\,\Big|\,\mathcal F_k\Big]=\frac1n\sum_i\Big(a_i\,h(y_i)+(1-a_i)\,\eta^n_k(h)\Big)
  =\frac{\pi^n_k(w_kh)}{\hat w_k}.
\end{equation}
For the second equality, note that $\sum_i(w_i-\hat w_k)=0$, so
\[
  \frac1n\sum_i(1-a_i)=\frac1{n\hat w_k}\sum_i(\hat w_k-w_i)_+=\frac1{n\hat w_k}\sum_i(w_i-\hat w_k)_+ ,
\]
and multiplied by $\eta^n_k(h)$ this is $\frac1{n\hat w_k}\sum_j(w_j-\hat w_k)_+\,h(y_j)$. Adding
$\frac1n\sum_ia_i\,h(y_i)=\frac1{n\hat w_k}\sum_i\min(\hat w_k,w_i)\,h(y_i)$ and using $\min(\hat w_k,w)+(w-\hat w_k)_+=w$
gives the right side. If every $w_i$ equals $\hat w_k$, no particle jumps and \eqref{eq:selmean} holds trivially.

\emph{Step 2: part (a) by induction over $k$.} At $k=0$ the particles are independent draws from $\pi_0$, and the weak
law of large numbers gives $\pi^n_0(h)\to\pi_0(h)$. Assume (a) at step $k$, and let $h$ be $\pi_{k+1}$-integrable.

\textit{Selection.} By \eqref{eq:wshift}, $\pi_k(w_k|h|)=\bar w_k\,\pi_{k+1}(|h|)<\infty$, so the induction hypothesis
applies to $w_kh$ and to $w_k$:
\[
  \pi^n_k(w_kh)\to\bar w_k\,\pi_{k+1}(h),\qquad \hat w_k=\pi^n_k(w_k)\to\bar w_k>0 .
\]
By \eqref{eq:selmean}, $\E[\frac1n\sum_ih(\tilde y_i)\,|\,\mathcal F_k]\to\pi_{k+1}(h)$ in probability. We apply
\cref{lem:cwlln} with $\mathcal G_n=\mathcal F_k$ and $\xi_{n,i}=h(\tilde y_i)$. By \eqref{eq:selmean} with $|h|$,
$S_n=\pi^n_k(w_k|h|)/\hat w_k$, which converges in probability and is therefore bounded in probability. Given
$\epsilon'>0$, choose $c$ with $\pi_{k+1}(|h|\mathbf 1\{|h|\ge c\})<\epsilon'/2$. Once $\epsilon n\ge c$,
\eqref{eq:selmean} applied to $|h|\mathbf 1\{|h|\ge\epsilon n\}\le|h|\mathbf 1\{|h|\ge c\}$ gives
\[
  B_n(\epsilon)\le\frac{\pi^n_k\big(w_k|h|\mathbf 1\{|h|\ge c\}\big)}{\hat w_k},
\]
which converges in probability to $\pi_{k+1}(|h|\mathbf 1\{|h|\ge c\})<\epsilon'/2$. So
$\mathbb P(B_n(\epsilon)>\epsilon')\to0$. The lemma gives $\frac1n\sum_ih(\tilde y_i)\to\pi_{k+1}(h)$ in probability.

\textit{Move.} Let $y'_i$ be the moved particles. By invariance, $\pi_{k+1}(M_k|h|)=\pi_{k+1}(|h|)<\infty$, and
$|M_kh|\le M_k|h|$, so $M_kh$ is $\pi_{k+1}$-integrable. The selection step applied to $M_kh$ gives
\[
  \E\Big[\frac1n\sum_ih(y'_i)\,\Big|\,\mathcal F_k,\tilde y\Big]=\frac1n\sum_iM_kh(\tilde y_i)\to\pi_{k+1}(M_kh)=\pi_{k+1}(h).
\]
We apply \cref{lem:cwlln} with $\mathcal G_n$ generated by $\mathcal F_k$ and the $\tilde y_i$. Here
$S_n=\frac1n\sum_iM_k|h|(\tilde y_i)\to\pi_{k+1}(|h|)$, and once $\epsilon n\ge c$,
\[
  B_n(\epsilon)\le\frac1n\sum_iM_k\big(|h|\mathbf 1\{|h|\ge c\}\big)(\tilde y_i)\to\pi_{k+1}\big(|h|\mathbf 1\{|h|\ge c\}\big),
\]
both by the selection step; so $B_n(\epsilon)\to0$ in probability as before. Hence
$\pi^n_{k+1}(h)=\frac1n\sum_ih(y'_i)\to\pi_{k+1}(h)$, which completes the induction.

\emph{Step 3: the consequences in (a).} By (a) with $h=w_k$, $\hat w_k=\pi^n_k(w_k)\to\bar w_k$, and by continuity of
the logarithm
\[
  \sum_{j<k}\log\hat w_j\to\sum_{j<k}\log\bar w_j=\log\frac{Z_k}{Z_0}.
\]
For bounded $g$, $|(w-\hat w_k)_+-(w-\bar w_k)_+|\le|\hat w_k-\bar w_k|$, so
\[
  \Big|\pi^n_k\big((w_k-\hat w_k)_+g\big)-\pi^n_k\big((w_k-\bar w_k)_+g\big)\Big|\le\|g\|_\infty\,|\hat w_k-\bar w_k|\to0 .
\]
Since $(w_k-\bar w_k)_+\le w_k$ is $\pi_k$-integrable, $\pi^n_k((w_k-\bar w_k)_+g)\to\pi_k((w_k-\bar w_k)_+g)$. With
$g=1$ the limit is $\bar w_k\,\E_{\pi_k}(x_k-1)_+=\bar w_k\tau_k$ (proof of \cref{lem:coupling}). So, if $\tau_k>0$,
\[
  \eta^n_k(g)=\frac{\pi^n_k\big((w_k-\hat w_k)_+g\big)}{\pi^n_k\big((w_k-\hat w_k)_+\big)}
  \to\frac{\pi_k\big((w_k-\bar w_k)_+g\big)}{\bar w_k\,\tau_k}=\eta_k(g).
\]

\emph{Step 4: part (b).} For measurable $h\ge0$ let $\Gamma^n_k(h)=\big(\prod_{j<k}\hat w_j\big)\,\pi^n_k(h)$. We show
by induction that
\[
  \E\,\Gamma^n_k(h)=\frac{Z_k}{Z_0}\,\pi_k(h),
\]
both sides possibly infinite. At $k=0$ this is $\E\pi^n_0(h)=\pi_0(h)$. For the step from $k$ to $k+1$, the moves and
\eqref{eq:selmean} applied to $M_kh\ge0$ give
\[
  \E\big[\pi^n_{k+1}(h)\,\big|\,\mathcal F_k\big]=\E\Big[\frac1n\sum_iM_kh(\tilde y_i)\,\Big|\,\mathcal F_k\Big]
  =\frac{\pi^n_k(w_kM_kh)}{\hat w_k}.
\]
As $\prod_{j\le k}\hat w_j$ is $\mathcal F_k$-measurable,
\[
  \E\big[\Gamma^n_{k+1}(h)\,\big|\,\mathcal F_k\big]=\Big(\prod_{j<k}\hat w_j\Big)\,\pi^n_k(w_kM_kh)=\Gamma^n_k(w_kM_kh).
\]
Taking expectations and applying the induction hypothesis to the nonnegative function $w_kM_kh$, then
\eqref{eq:wshift} and the invariance of $\pi_{k+1}$ under $M_k$,
\[
  \E\,\Gamma^n_{k+1}(h)=\frac{Z_k}{Z_0}\,\pi_k(w_kM_kh)=\frac{Z_k}{Z_0}\cdot\frac{Z_{k+1}}{Z_k}\,\pi_{k+1}(M_kh)
  =\frac{Z_{k+1}}{Z_0}\,\pi_{k+1}(h).
\]
With $h=1$, $\E\prod_{j<k}\hat w_j=Z_k/Z_0$.
\end{proof}

\begin{remark}[Adaptive runs]\label{rem:adaptive}
\Cref{prop:consistency} fixes the schedule, whereas \cref{alg:mpsst} chooses its steps, tilts and move sizes from its
particles. The proposition applies as stated to a run that follows a schedule fixed in advance, for instance the
schedule recorded by a pilot run, followed with fresh particles. Consistency of adaptive sequential Monte Carlo is
established by \citet{beskos2016convergence} under further conditions. \Cref{thm:replay} holds conditionally on any
record, adaptive or not.
\end{remark}

\subsection{Frozen Draws, Truncated Kernel Sums and Inexact Tilts}\label{app:approx}

A run samples the target with $M$ frozen draws, possibly with truncated kernel sums, and ends at the tilt that it has
estimated. This section bounds the effect of each of these three changes on the target.

\begin{proposition}[Frozen draws]\label{thm:frozen}
Let $\pi^{(\infty)}$ and $\pi^{(M)}$ be the targets of \cref{prop:wellposed} at $\beta=1$ with Gaussian smoothing and
with $M$ frozen draws, with potentials $V$ and $V_M$, and let $\Delta_c=V_M-V+\langle c,T\rangle$. With expectations
under $\pi^{(\infty)}$:
\begin{enumerate}[(a),leftmargin=*,itemsep=1pt,topsep=2pt]
\item the divergence between the two targets is
  \begin{equation}\label{eq:frozen}
    \KL\big(\pi^{(\infty)}\,\big\|\,\pi^{(M)}\big)=\min_c\,\log\E\,e^{-(\Delta_c-\E\Delta_c)};
  \end{equation}
\item if the $M/2$ draws $z_m$ are independent $\mathcal N(0,I_d)$, then
  \[
    \E_{\rm draws}\Var_{\pi^{(\infty)}}(V_M-V)\le\frac2M\,\E_{\pi^{(\infty)}}\Var_\zeta\big(q_y(\zeta)\big),\qquad
    q_y(\zeta)=\tfrac12\big[V_0(y+\sigma\zeta)+V_0(y-\sigma\zeta)\big],\quad\zeta\sim\mathcal N(0,I_d).
  \]
\end{enumerate}
\end{proposition}

\begin{proof}
(a) By \cref{lem:Ubounded}, which holds for both smoothing laws, \cref{lem:expfam} and \cref{prop:wellposed} apply to
both potentials. For $\theta\in\Theta$ let $\pi_{M,\theta}\propto e^{-V_M-\langle\theta,T\rangle}$ and
$A_M(\theta)=\log\int e^{-V_M-\langle\theta,T\rangle}$, so that $\pi^{(M)}=\pi_{M,\theta_M}$ for the unique $\theta_M$
with $\E_{\pi_{M,\theta_M}}T=m^*$. Similarly $\pi^{(\infty)}\propto e^{-V-\langle\theta_\infty,T\rangle}$ with
$\E_{\pi^{(\infty)}}T=m^*$.

\textit{The frozen target is a reverse-KL projection.} Since $\log\pi_{M,\theta}=-V_M-\langle\theta,T\rangle-A_M(\theta)$
and $\E_{\pi^{(\infty)}}T=m^*$,
\[
  \KL\big(\pi^{(\infty)}\,\big\|\,\pi_{M,\theta}\big)=\E\log\pi^{(\infty)}+\E V_M+\langle\theta,m^*\rangle+A_M(\theta).
\]
This is finite, since $V_M-V=U_M-U$ is bounded and $\log\pi^{(\infty)}+V$ is affine in $T$. As a function of $\theta$
it is convex, because $A_M$ is convex (its Hessian is $\Cov_{\pi_{M,\theta}}(T)\succeq0$), and by \cref{lem:expfam}(d)
its gradient is $m^*-\E_{\pi_{M,\theta}}T$. A differentiable convex function on the open convex set $\Theta$ is minimised
where its gradient vanishes, that is, at $\theta_M$. Hence
\[
  \KL\big(\pi^{(\infty)}\,\big\|\,\pi^{(M)}\big)=\min_{\theta\in\Theta}\KL\big(\pi^{(\infty)}\,\big\|\,\pi_{M,\theta}\big).
\]

\textit{The expression.} Parametrise $\theta=\theta_\infty+c$. Then
\[
  \pi_{M,\theta_\infty+c}\ \propto\ e^{-V-\langle\theta_\infty,T\rangle}\,e^{-(V_M-V)-\langle c,T\rangle}
  \ \propto\ \pi^{(\infty)}\,e^{-\Delta_c},
  \qquad\text{so}\qquad \pi_{M,\theta_\infty+c}=\frac{\pi^{(\infty)}e^{-\Delta_c}}{\E\,e^{-\Delta_c}} .
\]
Therefore
\[
  \KL\big(\pi^{(\infty)}\,\big\|\,\pi_{M,\theta_\infty+c}\big)=\E\Big[\Delta_c+\log\E\,e^{-\Delta_c}\Big]
  =\log\E\,e^{-(\Delta_c-\E\Delta_c)} ,
\]
where values of $c$ with $\theta_\infty+c\notin\Theta$ give $\E e^{-\Delta_c}=\infty$ by \cref{lem:expfam}(a). Minimising
over $c$ gives \eqref{eq:frozen}.

(b) By the symmetry of the Gaussian, $V(y)=\E_\zeta V_0(y+\sigma\zeta)=\E_\zeta q_y(\zeta)$. The frozen potential is the
average over the antithetic pairs,
\[
  V_M(y)=\frac1M\sum_{m=1}^{M/2}\big[V_0(y+\sigma z_m)+V_0(y-\sigma z_m)\big]=\frac2M\sum_{m=1}^{M/2}q_y(z_m).
\]
For fixed $y$, $V_M(y)-V(y)$ is therefore the centred mean of $M/2$ independent copies of $q_y(\zeta)$, and
\[
  \E_{\rm draws}\big[(V_M(y)-V(y))^2\big]=\frac2M\,\Var_\zeta\big(q_y(\zeta)\big).
\]
Since $\Var_{\pi^{(\infty)}}(V_M-V)\le\E_{\pi^{(\infty)}}\big[(V_M-V)^2\big]$, and $\pi^{(\infty)}$ does not depend on the
draws, Tonelli's theorem gives the bound.
\end{proof}

\paragraph{Size of the frozen-draw error.} The tilt absorbs the part of $V_M-V$ that is linear in $T$: this is the
minimum over $c$ in (a). For small $\Delta_c$, a second-order expansion gives
$\log\E e^{-(\Delta_c-\E\Delta_c)}\approx\frac12\Var(\Delta_c)$, so to leading order the divergence is
$\frac12\min_c\Var(\Delta_c)$ and, by Pinsker's inequality,
\[
  \TV\big(\pi^{(\infty)},\pi^{(M)}\big)\lesssim\tfrac12\min_c\sd(\Delta_c)\le\tfrac12\sd(V_M-V).
\]
\Cref{app:alg-frozen} estimates $\sd(V_M-V)$ for every setting, and we use only settings where it is at most $0.2$.

\begin{lemma}[Truncated kernel sums]\label{lem:trunc}
For $y\in\R^d$ let $N_K(y)$ be the indices of the $K\ge1$ training points nearest to $y$,
\[
  k_y(w)=\frac1N\sum_{i\in N_K(y)}\varphi_\delta(w-x_i),\qquad V_K(y)=-\int\log k_y(y+\sigma z)\,\nu(dz),\qquad U_K=V_K-V_0,
\]
with $\nu$ as above.
\begin{enumerate}[(a),leftmargin=*,itemsep=1pt,topsep=2pt]
\item $V_K\ge V$, and $U\le U_K\le\log N+\sigma^2\bar s^2/(2\delta^2)$. So $U_K$ is bounded. \Cref{lem:expfam,lem:pathderiv,lem:spos},
  \cref{prop:wellposed,prop:tilt} and \cref{thm:frflow,thm:mintilt} use $V$ only through the boundedness and
  measurability of $U$, and therefore hold with $V_K$ in place of $V$.
\item Let $\pi$ and $\pi'$ be the targets ($\beta=1$, tilts matching the moments) with potentials $V$ and $V_K$, and let
  $\Delta=V_K-V$. With expectations under $\pi$,
  \[
    \KL(\pi\,\|\,\pi')\le\tfrac12\Var(\Delta)\,e^{\E\Delta},\qquad \TV(\pi,\pi')\le\tfrac12\,\sd(\Delta)\,e^{\E\Delta/2}.
  \]
\end{enumerate}
\end{lemma}

\begin{proof}
(a) For every $w$, $k_y(w)\le k(w)$, because $k_y$ is a sum of fewer nonnegative terms with the same factor $1/N$.
Hence $-\log k_y(y+\sigma z)\ge V_0(y+\sigma z)$, and integrating against $\nu$ gives $V_K(y)\ge V(y)$, that is,
$U_K\ge U$.

For the upper bound, let $x_{(1)}$ be the training point nearest to $y$. It belongs to $N_K(y)$, so
$k_y(w)\ge\frac1N\varphi_\delta(w-x_{(1)})$ and
\[
  -\log k_y(y+\sigma z)\le\log N+\frac d2\log(2\pi\delta^2)+\frac{|y-x_{(1)}+\sigma z|^2}{2\delta^2}.
\]
Because $\nu$ is symmetric with $\int|z|^2\,\nu(dz)=\bar s^2$, $\int|a+\sigma z|^2\,\nu(dz)=|a|^2+\sigma^2\bar s^2$ for
every $a\in\R^d$; the cross term integrates to zero. Integrating,
\[
  V_K(y)\le\log N+\frac d2\log(2\pi\delta^2)+\frac{|y-x_{(1)}|^2+\sigma^2\bar s^2}{2\delta^2}.
\]
On the other hand, an average is at most its largest term, so $k(y)\le\max_i\varphi_\delta(y-x_i)=\varphi_\delta(y-x_{(1)})$,
and
\[
  V_0(y)\ge\frac d2\log(2\pi\delta^2)+\frac{|y-x_{(1)}|^2}{2\delta^2}.
\]
Subtracting gives $U_K(y)\le\log N+\sigma^2\bar s^2/(2\delta^2)$, and with \cref{lem:Ubounded}, $U_K$ is bounded. It is
measurable, because $N_K(y)$ is constant on each of finitely many measurable cells. The results listed in (a) use the
smoothing only through these two properties of the change of potential, with \cref{lem:Ubounded} replaced by the bound
just proved, so they hold for $V_K$.

(b) By (a) and \cref{prop:wellposed}, $\pi$ and $\pi'$ are the moment-matched members of the families
$\propto e^{-V-\langle\theta,T\rangle}$ and $\propto e^{-V_K-\langle\theta,T\rangle}$, and the second family is
$\propto\pi\,e^{-\Delta_c}$ with $\Delta_c=\Delta+\langle c,T\rangle$. The proof of \cref{thm:frozen}(a) uses nothing
else about the two potentials than these facts and the boundedness of their difference, so it gives, on taking $c=0$,
\[
  \KL(\pi\,\|\,\pi')=\min_c\log\E\,e^{-(\Delta_c-\E\Delta_c)}\le\log\E\,e^X,\qquad X=-(\Delta-\E\Delta).
\]
Here $\E X=0$, $\Var(X)=\Var(\Delta)$, and $X\le b:=\E\Delta$, because $\Delta\ge0$ by (a). If $b=0$, then $\Delta=0$
almost everywhere under $\pi$, $\pi'=\pi$, and there is nothing to prove. Otherwise let
$\phi(x)=\int_0^1(1-u)\,e^{ux}\,du$. Taylor's formula with integral remainder gives $e^x=1+x+x^2\phi(x)$, and $\phi$ is
nondecreasing. For $x\le b$ we therefore have $e^x\le1+x+x^2\phi(b)$, and taking expectations,
\[
  \E\,e^X\le1+\E X+\phi(b)\,\E X^2=1+\phi(b)\Var(X)\le\exp\big(\phi(b)\Var(X)\big).
\]
Finally $\phi(b)\le e^b\int_0^1(1-u)\,du=\frac12e^b$ for $b\ge0$. Hence $\KL(\pi\,\|\,\pi')\le\frac12\Var(\Delta)\,e^{\E\Delta}$,
and Pinsker's inequality gives the bound on the total variation.
\end{proof}

The run estimates its tilts from its particles, but every change of tilt is matched by its importance weight, so the
particles represent $\hat\pi=\pi_{1,\hat\theta}$ for the tilt $\hat\theta$ that the run returns (\cref{sec:sampler}). An
error in $\hat\theta$ changes the law only through the moments, by a standard computation for exponential families.

\begin{proposition}[Inexact tilts]\label{prop:tilt}
For $\theta\in\Theta$ let $m(\theta)=\E_{\pi_{1,\theta}}T$ and
\[
  \bar C=\int_0^1\Cov_{\pi_{1,\theta_1+u(\theta-\theta_1)}}(T)\,du .
\]
Then
\[
  \KL(\pi_{1,\theta}\,\|\,\pi_1)+\KL(\pi_1\,\|\,\pi_{1,\theta})=\|m(\theta)-m^*\|^2_{\bar C^{-1}},
\]
where $\|v\|_{A}^2=\langle v,Av\rangle$, and $\TV(\pi_{1,\theta},\pi_1)\le\frac12\|m(\theta)-m^*\|_{\bar C^{-1}}$.
\end{proposition}

\begin{proof}
Write $\pi_\theta=\pi_{1,\theta}$ and $A(\theta)=A(1,\theta)$, so that $\log\pi_\theta=-V_0-U-\langle\theta,T\rangle-A(\theta)$,
$\pi_{\theta_1}=\pi_1$ and $m(\theta_1)=m^*$.

\emph{Step 1: the symmetrised divergence.} For $\theta,\theta'\in\Theta$,
\[
  \log\pi_\theta-\log\pi_{\theta'}=-\langle\theta-\theta',T\rangle-A(\theta)+A(\theta').
\]
$T$ has all moments under both densities, so both divergences below are finite. Taking expectations of this difference
under $\pi_\theta$, and of its negative under $\pi_{\theta'}$,
\[
  \KL(\pi_\theta\,\|\,\pi_{\theta'})=-\langle\theta-\theta',m(\theta)\rangle-A(\theta)+A(\theta'),\qquad
  \KL(\pi_{\theta'}\,\|\,\pi_\theta)=\langle\theta-\theta',m(\theta')\rangle+A(\theta)-A(\theta').
\]
Adding, the terms in $A$ cancel:
\[
  \KL(\pi_\theta\,\|\,\pi_{\theta'})+\KL(\pi_{\theta'}\,\|\,\pi_\theta)=\big\langle\theta-\theta',\,m(\theta')-m(\theta)\big\rangle .
\]

\emph{Step 2: the moments along a segment.} Take $\theta'=\theta_1$, and let $\theta_u=\theta_1+u(\theta-\theta_1)$ for
$u\in[0,1]$; the segment lies in $\Theta$, because $\Theta$ is convex. By \cref{lem:expfam}(d) the derivative of $m$ is
$-\Cov_{\pi_\theta}(T)$, so
\[
  m(\theta)-m^*=\int_0^1\frac{d}{du}m(\theta_u)\,du=-\int_0^1\Cov_{\pi_{\theta_u}}(T)\,(\theta-\theta_1)\,du
  =-\bar C\,(\theta-\theta_1).
\]
$\bar C$ is positive definite, as an average of positive definite maps, so $\theta-\theta_1=-\bar C^{-1}(m(\theta)-m^*)$.

\emph{Step 3: conclusion.} Substituting into Step 1,
\[
  \KL(\pi_\theta\,\|\,\pi_1)+\KL(\pi_1\,\|\,\pi_\theta)=\big\langle-\bar C^{-1}(m(\theta)-m^*),\,m^*-m(\theta)\big\rangle
  =\|m(\theta)-m^*\|^2_{\bar C^{-1}} .
\]
Both divergences are nonnegative, so one of them is at most half of this sum. Pinsker's inequality applied to that one,
together with the symmetry of the total variation, gives
$\TV(\pi_\theta,\pi_1)\le\sqrt{\|m(\theta)-m^*\|^2_{\bar C^{-1}}/4}=\frac12\|m(\theta)-m^*\|_{\bar C^{-1}}$.
\end{proof}

\subsection{Proof of Theorem~\ref{thm:budget}}\label{app:budget}

\begin{restated}{thm:budget}{Error budget}
For a replayed sample $Y$ and $f$ with values in $[0,1]$,
$\big|\E[f(Y)\,|\,\text{record}]-\pi^\star(f)\big|\le\epsilon_{\rm draws}+\epsilon_{\rm trunc}+\epsilon_{\rm tilt}+\epsilon_{\rm rec}$,
where
\begin{itemize}[leftmargin=*,itemsep=1pt,topsep=1pt]
\item $\epsilon_{\rm draws}=\sqrt{\KL(\pi^\star\,\|\,\pi^{(M)})/2}$, with
  $\KL(\pi^\star\,\|\,\pi^{(M)})=\min_c\log\E\,e^{-(\Delta_c-\E\Delta_c)}$ for $\Delta_c=V_M-V+\langle c,T\rangle$ under
  $\pi^\star$;
\item $\epsilon_{\rm trunc}=\frac12\sd(\Delta_K)\,e^{\E\Delta_K/2}$ for $\Delta_K=V_{M,K}-V_M\ge0$ under $\pi^{(M)}$;
\item $\epsilon_{\rm tilt}=\frac12\|m(\hat\theta)-m^*\|_{\bar C^{-1}}$, the moment error of the returned tilt (\cref{prop:tilt});
\item $\epsilon_{\rm rec}$ is the replay error, the absolute value of \eqref{eq:replayerror}.
\end{itemize}
\end{restated}

\begin{proof}[Proof of \cref{thm:budget}]
Let $\pi^{(M)}_K$ be the target with frozen draws, truncated kernel sums and the exact tilt, and let
$\hat\pi=\pi_{1,\hat\theta}$ be the member of the same family with the tilt that the run returns. It is the last density
$\pi_J$ of the replayed path. When the kernel sums are not truncated, $V_{M,K}=V_M$ and $\epsilon_{\rm trunc}=0$.

\emph{Step 1: total variation bounds expectations.} For probability densities $p$, $q$ and $f$ with values in $[0,1]$,
\[
  p(f)-q(f)=\int f\,(p-q)\le\int(p-q)_+=\TV(p,q),
\]
and the same holds with $p$ and $q$ exchanged, so $|p(f)-q(f)|\le\TV(p,q)$.

\emph{Step 2: the chain of targets.} By the triangle inequality and Step 1,
\[
  \big|\E[f(Y)\,|\,\text{record}]-\pi^\star(f)\big|
  \le\TV\big(\pi^\star,\pi^{(M)}\big)+\TV\big(\pi^{(M)},\pi^{(M)}_K\big)+\TV\big(\pi^{(M)}_K,\hat\pi\big)
  +\big|\E[f(Y)\,|\,\text{record}]-\hat\pi(f)\big|.
\]

\emph{Step 3: the four terms.}
\begin{itemize}[leftmargin=*,itemsep=1pt,topsep=1pt]
\item Since $\pi^\star=\pi^{(\infty)}$, Pinsker's inequality and \cref{thm:frozen}(a) bound the first term by
  $\epsilon_{\rm draws}$.
\item \Cref{lem:trunc}(b), applied with the frozen-draw potential $V_M$ in the role of $V$, bounds the second term by
  $\epsilon_{\rm trunc}$.
\item \Cref{prop:tilt}, applied to the family with potential $V_{M,K}$, which it covers by \cref{lem:trunc}(a), bounds
  the third term by $\epsilon_{\rm tilt}$.
\item Since $\hat\pi=\pi_J$, the last term is $\epsilon_{\rm rec}$ by \cref{thm:replay}.\qedhere
\end{itemize}
\end{proof}

%% file: AppendixExperiments.tex
\clearpage
\section{Experimental Details and Additional Results}\label{app:exp}

This appendix follows the structure of \cref{sec:experiments}. \Cref{app:exp-data} describes the data, the decoders and
the metrics that all experiments share. \Cref{app:exp-uncond,app:exp-exact,app:exp-cond,app:exp-text} give
the protocol, the settings of every method and further results for each experiment of the main text.
\Cref{app:exp-replay} reports the experiment on replay that \cref{sec:theory} refers to, and \cref{app:exp-compute}
lists the hardware.

\subsection{Data, Decoding and Metrics}\label{app:exp-data}

\begin{table*}[t]
\centering
\caption{\textbf{The four latent datasets.} Codes of the pretrained autoencoder, and for ImageNet the representations of RCG, projected onto their leading principal components (share of the variance in brackets). ImageNet uses its validation images as test images.}
\label{tab:data}
\vskip 0.06in
\small
\setlength{\tabcolsep}{4.5pt}
\begin{tabular}{@{}lcccc@{}}
\toprule
 & CelebA-HQ & LSUN horse & Digits & ImageNet \\
\midrule
Images & $256\times256$ RGB & $128\times128$ RGB & $64\times64$ grey & $256\times256$ RGB \\
Training / test images & 27{,}000 / 3000 & 30{,}000 / 3000 & 10{,}000 / 3000 & 1{,}281{,}167 / 50{,}000 \\
Autoencoder & DiffAE (FFHQ, $256^2$) & DiffAE (horse, $128^2$) & NRAE of \citet{yao2026training} & RCG (MoCo v3 ViT-B) \\
Code dimension & 512 & 512 & 100 & 256 \\
Principal components $d$ & 190 (90.1\%) & 190 (95.8\%) & 40 (99.9\%) & 255 (100\%) \\
Decoder & \multicolumn{2}{c}{DiffAE, 20 steps of DPM-Solver++} & NRAE decoder & MAGE-B, 20 steps \\
\bottomrule
\end{tabular}
\end{table*}

\paragraph{CelebA-HQ.} We use the 30{,}000 CelebA-HQ images \citep{karras2018progressive} at $256\times256$, split
into 27{,}000 training and 3000 test images as in \citet{yao2026training}. The semantic encoder of the official DiffAE
autoencoder for FFHQ at $256^2$ \citep{preechakul2022diffusion} maps each image to a 512-dimensional code. This
autoencoder was not trained on CelebA-HQ. We centre the training codes and project them onto their 190 leading
principal components, which explain 90.1\% of the variance. Every method works on these 190 coordinates. To decode a
generated code, we complete it to 512 dimensions by drawing the 322 discarded principal coordinates independently from Gaussians with the training variances, and then run the DiffAE decoder for 20 steps of DPM-Solver++
\citep{lu2025dpmsolver} from one fixed noise image. The completed coordinates affect only details. The completion and the decoder are the same for every
method. For selection, the validation split holds out 2000 training codes as the validation reference, and the other
25{,}000 are the training set.

\paragraph{LSUN horse.} We take the first 33{,}000 distinct images of the official LSUN horse archive
\citep{yu2015lsun}. The archive stores its records in the order of a hash of their keys, so these images form a random
subset. They are preprocessed as in DiffAE: the shorter side is resized to 256 pixels, the image is cropped at the
centre, and then resized to $128\times128$ and cropped again. A random split gives 30{,}000 training and 3000 test
images. The DiffAE autoencoder for horses at $128^2$ encodes them, and we keep 190 principal components (95.8\% of the
variance) and complete and decode the codes as for CelebA-HQ. The projection costs little: against the 3000 real test
images, the decoded test codes have FID 12.73 with full codes and 14.38 through the 190 components, while a second set
of 3000 real images has FID 13.29. The validation split holds out 2000 training codes, as for CelebA-HQ.

\paragraph{Digits.} The ten classes of handwritten digits of \citet{beaulac2022introducing} are used at $64\times64$,
with 10{,}000 training and 3000 test images (1000 and 300 per class). The nuclear-norm-regularised autoencoder (NRAE)
\citep{scarvelis2024nuclear} of \citet{yao2026training} maps an image to a 100-dimensional code, and we project the
training codes onto their 40 leading principal components, which explain 99.9\% of the variance. The digit classifier
of \citet{yao2026training} recognises decoded held-out codes with accuracy 0.994 after the projection and 0.995
without it.
For selection, 1000 training codes are held out.

\paragraph{ImageNet.} We use the 1{,}281{,}167 training and 50{,}000 validation images of ImageNet-1k
\citep{deng2009imagenet}. Each image is resized with bicubic interpolation so that its shorter side has 256 pixels and
is cropped at the centre to $256\times256$. The encoder of RCG \citep{li2024return}, a MoCo v3 ViT-B
\citep{chen2021empirical} with its projection head, maps the image to a 256-dimensional representation, which RCG
standardises to mean zero and variance one across its entries. The standardisation removes one direction, so 255
principal components keep all the variance, and every method works on these 255 coordinates. A generated
representation is mapped back to 256 entries, standardised again, and decoded by the MAGE-B decoder of RCG
\citep{li2023mage} with the settings of RCG: 20 decoding steps, temperature 6 and guidance scale 1. The decoder uses
fixed random seeds, the same for every method, like the fixed noise of DiffAE, and every distinct representation is
decoded once. The decoder loses little: the first 10{,}000 validation representations, decoded, have FID 5.26 against
the 50{,}000 real validation images, while 10{,}000 real training images have FID 5.20.

\paragraph{Image metrics.} FID \citep{heusel2017gans} and KID \citep{binkowski2018demystifying} use the
2048-dimensional pool features of the InceptionV3 network of the clean-fid implementation \citep{parmar2022aliased}.
KID is the unbiased squared maximum mean discrepancy with the polynomial kernel $k(a,b)=(a^\top b/2048+1)^3$, averaged
over 50 random subsets of $\min(100,m)$ features from each set, where $m$ is the size of the smaller set, and we report
it multiplied by $10^3$. As an unbiased estimate it
can be negative when two sets are very close. The reference is either the set of decoded test codes, so that samples
and reference share the error of the decoder (FID and KID), or the set of real test images (FID$_\mathrm{r}$ and
KID$_\mathrm{r}$). Identity similarity is the cosine similarity of ArcFace embeddings \citep{deng2019arcface} of two
decoded faces, computed as in \citet{yao2026training}.

\paragraph{Copy rates.} The identity copy rate of CelebA-HQ is computed as follows. For a sample, we take the largest
identity similarity between its decoded face and the decoded training faces. The sample is a copy if this value exceeds
the 99th percentile of the same statistic over held-out faces, so held-out data have copy rate 0.01 by construction. On
LSUN horse, image features do not recognise a decoded copy, because the decoder renders the same code differently from
different noise: CLIP features \citep{radford2021learning} flag only 4.6\% of the decoded training codes themselves as
copies. The semantic copy rate therefore works in the latent space. A sample is a copy if its code is closer to the
nearest training code than 99\% of the held-out codes are. With this definition, outputting the training codes has
copy rate 1. ImageNet uses the same semantic copy rate on the representations, with the validation images as held-out
data. Some validation images also occur in the training set. Their representations lie within 0.1 of a training
representation, separated by a gap from all other validation representations. With them excluded, the percentile gives the threshold
0.527.

\paragraph{Latent statistics.} The energy distance \citep{szekely2013energy} between two sets of codes $A$ and $B$ is
$2\,\E\|a-b\|-\E\|a-a'\|-\E\|b-b'\|$ with all expectations over distinct pairs, so that it is unbiased and can be
negative. The share of distinct samples is the number of distinct codes in a set divided by its size. Repeated codes
arise from resampling, as in SIR and TDS.

\begin{table*}[t]
\centering
\caption{\textbf{Selected settings} of \cref{tab:uncond}. For every method and level, the setting with the best validation FID among those whose validation copy rate is below the level and whose duplicate rate is at most 0.01 (\cref{app:exp-uncond}). The kernel width is $\delta=c_\delta\NN/\sqrt d$. The smoothing scale is $\sigma=c_\sigma\NN/\sqrt d$ for \method{} and $\sigma=s\,\NN$, the parametrisation of \citet{yao2026training}, for the other methods. \textit{None}: no setting has a validation copy rate below the level. Methods without a memorisation parameter have one setting for all levels. The nearest-neighbour probability flow has no setting below any level.}
\label{tab:settings}
\vskip 0.06in
\small
\setlength{\tabcolsep}{4pt}
\begin{tabular}{@{}llcccccc@{}}
\toprule
 & & \multicolumn{3}{c}{CelebA-HQ} & \multicolumn{3}{c}{LSUN horse} \\
\cmidrule(lr){3-5}\cmidrule(lr){6-8}
Method & Parameters & $\le0.02$ & $\le0.05$ & $\le0.10$ & $\le0.02$ & $\le0.05$ & $\le0.10$ \\
\midrule
\method & $(c_\delta,c_\sigma)$ & (0.6, 1.5) & (0.4, 0.3) & (0.3, 0.7) & (0.5, 0.3) & (0.4, 0.3) & (0.4, 0.3) \\
MM-SOLD & $(c_\delta,s)$ & (0.4, 0.4) & (0.4, 0.2) & (0.4, 0.2) & (0.4, 0.1) & (0.4, 0.1) & (0.4, 0.1) \\
SG-BAOAB & $(c_\delta,s)$ & (0.7, 0.1) & (0.4, 0.1) & (0.4, 0.1) & (0.2, 0.4) & (0.2, 0.4) & (0.2, 0.4) \\
Plug-in BAOAB & $(c_\delta,s)$ & (0.7, 0.1) & (0.4, 0.1) & (0.4, 0.1) & (0.7, 0.1) & (0.7, 0.1) & (0.7, 0.1) \\
KDE & $c_\delta$ & 0.7 & 0.5 & 0.3 & 0.5 & 0.5 & 0.4 \\
$\sigma$-CFDM & $s$ & \textit{none} & \textit{none} & 0.4 & 0.4 & 0.4 & 0.4 \\
SWF & steps, projections, step size & \multicolumn{3}{c}{1000, 256, 0.1} & \multicolumn{3}{c}{300, 256, 0.05} \\
Latent DDPM & width, training steps, sampling steps & \multicolumn{3}{c}{1024, $100\cdot10^3$, 100} & \multicolumn{3}{c}{1024, $100\cdot10^3$, 20} \\
Flow matching & width, training steps, sampling steps & \multicolumn{3}{c}{1024, $100\cdot10^3$, 100} & \multicolumn{3}{c}{1024, $100\cdot10^3$, 20} \\
MeanFlow & width, training steps, sampling steps & \multicolumn{3}{c}{1024, $10\cdot10^3$, 1} & \multicolumn{3}{c}{1024, $20\cdot10^3$, 1} \\
GMM & components & \multicolumn{3}{c}{16} & \multicolumn{3}{c}{64} \\
MAF & MADE blocks, training steps & \multicolumn{3}{c}{5, $5\cdot10^3$} & \multicolumn{3}{c}{5, $5\cdot10^3$} \\
\bottomrule
\end{tabular}
\end{table*}

\subsection{Unconditional Generation}\label{app:exp-uncond}

\begin{table*}[t]
\centering
\caption{\textbf{Unconditional generation at equal memorisation.} Each method uses its best validation setting whose copy rate is below the level (\cref{app:exp-uncond}). FID and KID ($\times10^3$) of 5000 samples are computed against the decoded test codes, and with subscript r against the real test images. Mean\,$\pm$\,SD over 3 runs. \textbf{Bold}: the best mean and the means within one SD of it. Decoding the training codes themselves gives FID 7.07 on CelebA-HQ and 10.83 on horse.}
\label{tab:uncond}
\vskip 0.06in
\scriptsize
\setlength{\tabcolsep}{1.6pt}
\renewcommand{\arraystretch}{1.08}
\begin{tabular}{@{}lcccccccccccc@{}}
\toprule
\multicolumn{13}{@{}l}{\textbf{CelebA-HQ (identity copy rate)}} \\
 & \multicolumn{4}{c}{Copy rate $\le$ 0.02} & \multicolumn{4}{c}{Copy rate $\le$ 0.05} & \multicolumn{4}{c}{Copy rate $\le$ 0.10} \\
\cmidrule(lr){2-5}\cmidrule(lr){6-9}\cmidrule(lr){10-13}
Method & FID$\downarrow$ & KID$\downarrow$ & FID$_\mathrm{r}\!\downarrow$ & KID$_\mathrm{r}\!\downarrow$ & FID$\downarrow$ & KID$\downarrow$ & FID$_\mathrm{r}\!\downarrow$ & KID$_\mathrm{r}\!\downarrow$ & FID$\downarrow$ & KID$\downarrow$ & FID$_\mathrm{r}\!\downarrow$ & KID$_\mathrm{r}\!\downarrow$ \\
\midrule
\multicolumn{13}{@{}l}{\textit{Samplers of the score-smoothed target}} \\
\rowcolor{oursrow}\multicolumn{1}{@{}>{\columncolor{oursrow}[0pt][\tabcolsep]}l}{\textbf{\method{} (ours)}} & \textbf{8.51}{\tiny$\,\pm$.18} & \textbf{0.69}{\tiny$\,\pm$.19} & \textbf{12.36}{\tiny$\,\pm$.21} & \textbf{2.88}{\tiny$\,\pm$.25} & 7.40{\tiny$\,\pm$.08} & \textbf{0.16}{\tiny$\,\pm$.12} & \textbf{11.30}{\tiny$\,\pm$.03} & \textbf{2.45}{\tiny$\,\pm$.14} & \textbf{7.23}{\tiny$\,\pm$.05} & \textbf{$-$0.03}{\tiny$\,\pm$.15} & \textbf{11.13}{\tiny$\,\pm$.15} & \multicolumn{1}{>{\columncolor{oursrow}[\tabcolsep][0pt]}c@{}}{\textbf{2.21}{\tiny$\,\pm$.25}} \\
MM-SOLD & 8.58{\tiny$\,\pm$.10} & 0.90{\tiny$\,\pm$.20} & 13.64{\tiny$\,\pm$.16} & 4.48{\tiny$\,\pm$.28} & 7.31{\tiny$\,\pm$.02} & \textbf{0.16}{\tiny$\,\pm$.12} & \textbf{11.36}{\tiny$\,\pm$.08} & \textbf{2.52}{\tiny$\,\pm$.15} & 7.31{\tiny$\,\pm$.02} & 0.16{\tiny$\,\pm$.12} & 11.36{\tiny$\,\pm$.08} & 2.52{\tiny$\,\pm$.15} \\
SG-BAOAB & \textbf{8.40}{\tiny$\,\pm$.03} & 0.94{\tiny$\,\pm$.15} & 12.91{\tiny$\,\pm$.12} & 3.60{\tiny$\,\pm$.25} & \textbf{7.20}{\tiny$\,\pm$.04} & \textbf{0.14}{\tiny$\,\pm$.14} & 11.55{\tiny$\,\pm$.15} & \textbf{2.68}{\tiny$\,\pm$.26} & \textbf{7.20}{\tiny$\,\pm$.04} & 0.14{\tiny$\,\pm$.14} & 11.55{\tiny$\,\pm$.15} & 2.68{\tiny$\,\pm$.26} \\
Plug-in BAOAB & 9.78{\tiny$\,\pm$.04} & 1.98{\tiny$\,\pm$.12} & 15.79{\tiny$\,\pm$.15} & 6.34{\tiny$\,\pm$.26} & 7.37{\tiny$\,\pm$.07} & 0.32{\tiny$\,\pm$.17} & 12.22{\tiny$\,\pm$.14} & 3.37{\tiny$\,\pm$.31} & 7.37{\tiny$\,\pm$.07} & 0.32{\tiny$\,\pm$.17} & 12.22{\tiny$\,\pm$.14} & 3.37{\tiny$\,\pm$.31} \\
\addlinespace[2pt]
\multicolumn{13}{@{}l}{\textit{Other training-free methods}} \\
KDE & 9.28{\tiny$\,\pm$.15} & 1.49{\tiny$\,\pm$.16} & 13.03{\tiny$\,\pm$.11} & 3.59{\tiny$\,\pm$.15} & 7.81{\tiny$\,\pm$.13} & 0.40{\tiny$\,\pm$.20} & 11.76{\tiny$\,\pm$.10} & 2.67{\tiny$\,\pm$.19} & \textbf{7.17}{\tiny$\,\pm$.07} & \textbf{0.08}{\tiny$\,\pm$.21} & \textbf{11.10}{\tiny$\,\pm$.08} & \textbf{2.32}{\tiny$\,\pm$.21} \\
NN probability flow & \multicolumn{12}{c}{\textit{every setting reproduces training codes (copy rate 0.15, as for the training codes)}} \\
$\sigma$-CFDM & \multicolumn{8}{c}{\textit{no setting with a copy rate below 0.05}} & 54.35{\tiny$\,\pm$.16} & 43.04{\tiny$\,\pm$.24} & 65.36{\tiny$\,\pm$.19} & 54.87{\tiny$\,\pm$.23} \\
SWF & 17.88{\tiny$\,\pm$.16} & 8.37{\tiny$\,\pm$.11} & 23.68{\tiny$\,\pm$.16} & 12.56{\tiny$\,\pm$.13} & 17.88{\tiny$\,\pm$.16} & 8.37{\tiny$\,\pm$.11} & 23.68{\tiny$\,\pm$.16} & 12.56{\tiny$\,\pm$.13} & 17.88{\tiny$\,\pm$.16} & 8.37{\tiny$\,\pm$.11} & 23.68{\tiny$\,\pm$.16} & 12.56{\tiny$\,\pm$.13} \\
Gaussian fit & 18.06{\tiny$\,\pm$.42} & 8.64{\tiny$\,\pm$.08} & 23.86{\tiny$\,\pm$.45} & 12.80{\tiny$\,\pm$.07} & 18.06{\tiny$\,\pm$.42} & 8.64{\tiny$\,\pm$.08} & 23.86{\tiny$\,\pm$.45} & 12.80{\tiny$\,\pm$.07} & 18.06{\tiny$\,\pm$.42} & 8.64{\tiny$\,\pm$.08} & 23.86{\tiny$\,\pm$.45} & 12.80{\tiny$\,\pm$.07} \\
\addlinespace[2pt]
\multicolumn{13}{@{}l}{\textit{Trained generative models}} \\
Latent DDPM & 9.02{\tiny$\,\pm$.14} & 1.79{\tiny$\,\pm$.26} & 15.42{\tiny$\,\pm$.17} & 6.53{\tiny$\,\pm$.18} & 9.02{\tiny$\,\pm$.14} & 1.79{\tiny$\,\pm$.26} & 15.42{\tiny$\,\pm$.17} & 6.53{\tiny$\,\pm$.18} & 9.02{\tiny$\,\pm$.14} & 1.79{\tiny$\,\pm$.26} & 15.42{\tiny$\,\pm$.17} & 6.53{\tiny$\,\pm$.18} \\
Flow matching & 9.68{\tiny$\,\pm$.19} & 2.63{\tiny$\,\pm$.25} & 16.48{\tiny$\,\pm$.24} & 7.93{\tiny$\,\pm$.34} & 9.68{\tiny$\,\pm$.19} & 2.63{\tiny$\,\pm$.25} & 16.48{\tiny$\,\pm$.24} & 7.93{\tiny$\,\pm$.34} & 9.68{\tiny$\,\pm$.19} & 2.63{\tiny$\,\pm$.25} & 16.48{\tiny$\,\pm$.24} & 7.93{\tiny$\,\pm$.34} \\
MeanFlow & 31.82{\tiny$\,\pm$.93} & 24.18{\tiny$\,\pm$1.33} & 34.31{\tiny$\,\pm$.86} & 25.05{\tiny$\,\pm$1.25} & 31.82{\tiny$\,\pm$.93} & 24.18{\tiny$\,\pm$1.33} & 34.31{\tiny$\,\pm$.86} & 25.05{\tiny$\,\pm$1.25} & 31.82{\tiny$\,\pm$.93} & 24.18{\tiny$\,\pm$1.33} & 34.31{\tiny$\,\pm$.86} & 25.05{\tiny$\,\pm$1.25} \\
GMM & 13.33{\tiny$\,\pm$.06} & 5.00{\tiny$\,\pm$.12} & 19.24{\tiny$\,\pm$.04} & 9.09{\tiny$\,\pm$.11} & 13.33{\tiny$\,\pm$.06} & 5.00{\tiny$\,\pm$.12} & 19.24{\tiny$\,\pm$.04} & 9.09{\tiny$\,\pm$.11} & 13.33{\tiny$\,\pm$.06} & 5.00{\tiny$\,\pm$.12} & 19.24{\tiny$\,\pm$.04} & 9.09{\tiny$\,\pm$.11} \\
MAF & 73.34{\tiny$\,\pm$.45} & 73.07{\tiny$\,\pm$2.14} & 78.40{\tiny$\,\pm$.47} & 79.26{\tiny$\,\pm$2.14} & 73.34{\tiny$\,\pm$.45} & 73.07{\tiny$\,\pm$2.14} & 78.40{\tiny$\,\pm$.47} & 79.26{\tiny$\,\pm$2.14} & 73.34{\tiny$\,\pm$.45} & 73.07{\tiny$\,\pm$2.14} & 78.40{\tiny$\,\pm$.47} & 79.26{\tiny$\,\pm$2.14} \\
\midrule[0.8pt]
\multicolumn{13}{@{}l}{\textbf{LSUN horse (semantic copy rate)}} \\
 & \multicolumn{4}{c}{Copy rate $\le$ 0.02} & \multicolumn{4}{c}{Copy rate $\le$ 0.05} & \multicolumn{4}{c}{Copy rate $\le$ 0.10} \\
\cmidrule(lr){2-5}\cmidrule(lr){6-9}\cmidrule(lr){10-13}
Method & FID$\downarrow$ & KID$\downarrow$ & FID$_\mathrm{r}\!\downarrow$ & KID$_\mathrm{r}\!\downarrow$ & FID$\downarrow$ & KID$\downarrow$ & FID$_\mathrm{r}\!\downarrow$ & KID$_\mathrm{r}\!\downarrow$ & FID$\downarrow$ & KID$\downarrow$ & FID$_\mathrm{r}\!\downarrow$ & KID$_\mathrm{r}\!\downarrow$ \\
\midrule
\multicolumn{13}{@{}l}{\textit{Samplers of the score-smoothed target}} \\
\rowcolor{oursrow}\multicolumn{1}{@{}>{\columncolor{oursrow}[0pt][\tabcolsep]}l}{\textbf{\method{} (ours)}} & 17.02{\tiny$\,\pm$.34} & 5.71{\tiny$\,\pm$.78} & 23.10{\tiny$\,\pm$.47} & 12.48{\tiny$\,\pm$.91} & \textbf{13.83}{\tiny$\,\pm$.20} & \textbf{3.03}{\tiny$\,\pm$.29} & \textbf{18.77}{\tiny$\,\pm$.41} & \textbf{8.52}{\tiny$\,\pm$.37} & \textbf{13.83}{\tiny$\,\pm$.20} & 3.03{\tiny$\,\pm$.29} & \textbf{18.77}{\tiny$\,\pm$.41} & \multicolumn{1}{>{\columncolor{oursrow}[\tabcolsep][0pt]}c@{}}{8.52{\tiny$\,\pm$.37}} \\
MM-SOLD & \textbf{13.81}{\tiny$\,\pm$.29} & \textbf{2.96}{\tiny$\,\pm$.59} & \textbf{18.82}{\tiny$\,\pm$.40} & \textbf{8.45}{\tiny$\,\pm$.83} & \textbf{13.81}{\tiny$\,\pm$.29} & \textbf{2.96}{\tiny$\,\pm$.59} & \textbf{18.82}{\tiny$\,\pm$.40} & \textbf{8.45}{\tiny$\,\pm$.83} & \textbf{13.81}{\tiny$\,\pm$.29} & \textbf{2.96}{\tiny$\,\pm$.59} & \textbf{18.82}{\tiny$\,\pm$.40} & 8.45{\tiny$\,\pm$.83} \\
SG-BAOAB & 19.90{\tiny$\,\pm$.30} & 4.25{\tiny$\,\pm$.50} & 25.99{\tiny$\,\pm$.32} & 10.22{\tiny$\,\pm$.72} & 19.90{\tiny$\,\pm$.30} & 4.25{\tiny$\,\pm$.50} & 25.99{\tiny$\,\pm$.32} & 10.22{\tiny$\,\pm$.72} & 19.90{\tiny$\,\pm$.30} & 4.25{\tiny$\,\pm$.50} & 25.99{\tiny$\,\pm$.32} & 10.22{\tiny$\,\pm$.72} \\
Plug-in BAOAB & 19.09{\tiny$\,\pm$.25} & 9.42{\tiny$\,\pm$.15} & 26.75{\tiny$\,\pm$.26} & 18.29{\tiny$\,\pm$.23} & 19.09{\tiny$\,\pm$.25} & 9.42{\tiny$\,\pm$.15} & 26.75{\tiny$\,\pm$.26} & 18.29{\tiny$\,\pm$.23} & 19.09{\tiny$\,\pm$.25} & 9.42{\tiny$\,\pm$.15} & 26.75{\tiny$\,\pm$.26} & 18.29{\tiny$\,\pm$.23} \\
\addlinespace[2pt]
\multicolumn{13}{@{}l}{\textit{Other training-free methods}} \\
KDE & 16.96{\tiny$\,\pm$.17} & 5.52{\tiny$\,\pm$.27} & 23.05{\tiny$\,\pm$.13} & 12.20{\tiny$\,\pm$.41} & 16.96{\tiny$\,\pm$.17} & 5.52{\tiny$\,\pm$.27} & 23.05{\tiny$\,\pm$.13} & 12.20{\tiny$\,\pm$.41} & \textbf{13.63}{\tiny$\,\pm$.10} & \textbf{2.39}{\tiny$\,\pm$.24} & \textbf{18.55}{\tiny$\,\pm$.10} & \textbf{7.53}{\tiny$\,\pm$.44} \\
NN probability flow & \multicolumn{12}{c}{\textit{every setting reproduces training codes (copy rate 1.00)}} \\
$\sigma$-CFDM & 48.85{\tiny$\,\pm$.26} & 33.42{\tiny$\,\pm$.19} & 50.30{\tiny$\,\pm$.12} & 35.38{\tiny$\,\pm$.15} & 48.85{\tiny$\,\pm$.26} & 33.42{\tiny$\,\pm$.19} & 50.30{\tiny$\,\pm$.12} & 35.38{\tiny$\,\pm$.15} & 48.85{\tiny$\,\pm$.26} & 33.42{\tiny$\,\pm$.19} & 50.30{\tiny$\,\pm$.12} & 35.38{\tiny$\,\pm$.15} \\
SWF & 37.00{\tiny$\,\pm$.82} & 27.49{\tiny$\,\pm$1.19} & 47.86{\tiny$\,\pm$1.03} & 40.97{\tiny$\,\pm$1.44} & 37.00{\tiny$\,\pm$.82} & 27.49{\tiny$\,\pm$1.19} & 47.86{\tiny$\,\pm$1.03} & 40.97{\tiny$\,\pm$1.44} & 37.00{\tiny$\,\pm$.82} & 27.49{\tiny$\,\pm$1.19} & 47.86{\tiny$\,\pm$1.03} & 40.97{\tiny$\,\pm$1.44} \\
Gaussian fit & 36.01{\tiny$\,\pm$.53} & 27.17{\tiny$\,\pm$.83} & 46.71{\tiny$\,\pm$.52} & 40.54{\tiny$\,\pm$.91} & 36.01{\tiny$\,\pm$.53} & 27.17{\tiny$\,\pm$.83} & 46.71{\tiny$\,\pm$.52} & 40.54{\tiny$\,\pm$.91} & 36.01{\tiny$\,\pm$.53} & 27.17{\tiny$\,\pm$.83} & 46.71{\tiny$\,\pm$.52} & 40.54{\tiny$\,\pm$.91} \\
\addlinespace[2pt]
\multicolumn{13}{@{}l}{\textit{Trained generative models}} \\
Latent DDPM & 17.64{\tiny$\,\pm$.36} & 7.31{\tiny$\,\pm$1.10} & 25.38{\tiny$\,\pm$.53} & 15.77{\tiny$\,\pm$1.56} & 17.64{\tiny$\,\pm$.36} & 7.31{\tiny$\,\pm$1.10} & 25.38{\tiny$\,\pm$.53} & 15.77{\tiny$\,\pm$1.56} & 17.64{\tiny$\,\pm$.36} & 7.31{\tiny$\,\pm$1.10} & 25.38{\tiny$\,\pm$.53} & 15.77{\tiny$\,\pm$1.56} \\
Flow matching & 16.37{\tiny$\,\pm$.23} & 6.10{\tiny$\,\pm$.34} & 23.61{\tiny$\,\pm$.39} & 13.94{\tiny$\,\pm$.59} & 16.37{\tiny$\,\pm$.23} & 6.10{\tiny$\,\pm$.34} & 23.61{\tiny$\,\pm$.39} & 13.94{\tiny$\,\pm$.59} & 16.37{\tiny$\,\pm$.23} & 6.10{\tiny$\,\pm$.34} & 23.61{\tiny$\,\pm$.39} & 13.94{\tiny$\,\pm$.59} \\
MeanFlow & 34.10{\tiny$\,\pm$.20} & 23.62{\tiny$\,\pm$.53} & 44.03{\tiny$\,\pm$.22} & 35.84{\tiny$\,\pm$.75} & 34.10{\tiny$\,\pm$.20} & 23.62{\tiny$\,\pm$.53} & 44.03{\tiny$\,\pm$.22} & 35.84{\tiny$\,\pm$.75} & 34.10{\tiny$\,\pm$.20} & 23.62{\tiny$\,\pm$.53} & 44.03{\tiny$\,\pm$.22} & 35.84{\tiny$\,\pm$.75} \\
GMM & 29.85{\tiny$\,\pm$.89} & 21.31{\tiny$\,\pm$.93} & 39.96{\tiny$\,\pm$1.09} & 33.47{\tiny$\,\pm$1.03} & 29.85{\tiny$\,\pm$.89} & 21.31{\tiny$\,\pm$.93} & 39.96{\tiny$\,\pm$1.09} & 33.47{\tiny$\,\pm$1.03} & 29.85{\tiny$\,\pm$.89} & 21.31{\tiny$\,\pm$.93} & 39.96{\tiny$\,\pm$1.09} & 33.47{\tiny$\,\pm$1.03} \\
MAF & 36.54{\tiny$\,\pm$.05} & 21.98{\tiny$\,\pm$.27} & 41.38{\tiny$\,\pm$.04} & 28.79{\tiny$\,\pm$.46} & 36.54{\tiny$\,\pm$.05} & 21.98{\tiny$\,\pm$.27} & 41.38{\tiny$\,\pm$.04} & 28.79{\tiny$\,\pm$.46} & 36.54{\tiny$\,\pm$.05} & 21.98{\tiny$\,\pm$.27} & 41.38{\tiny$\,\pm$.04} & 28.79{\tiny$\,\pm$.46} \\
\bottomrule
\end{tabular}
\end{table*}

\paragraph{Selection and testing.} In the validation phase every setting of every method generates 3000 samples from
the training codes of the validation split, and we compute their FID and copy rate against the 2000 held-out
codes. At each copy-rate level, a method takes the setting with the best validation FID among those whose validation
copy rate is below the level and whose duplicate rate is at most 0.01. The duplicate rate of \citet{yao2026training} is
the share of samples whose code is closer to a training code than 99\% of the training codes are to their
nearest other training code. Methods without a memorisation parameter take their best setting at every level. For
\method{} we consider only settings whose frozen-draw error is small, as described in \cref{sec:theory}
(\cref{app:alg}). In the test phase, each selected setting is run three times with different seeds on all training
codes, and each run's 5000 samples are scored against the test set. \Cref{tab:settings} lists the selected settings.

\paragraph{\method.} The grid is $c_\delta\in\{0.2,0.25,0.3,0.4,0.5,0.6,0.7\}$ and $c_\sigma\in\{0.3,0.7,1.5\}$, with
$M=32$ frozen draws, on both datasets. A run carries $n=10^4$ particles from the KDE to the target, and the samples are
replayed from its record (\cref{app:alg}). All runs of \cref{tab:uncond} use full kernel sums.

\paragraph{Other samplers of the score-smoothed target.} MM-SOLD, Plug-in BAOAB and SG-BAOAB are run with the official
code and grid of \citet{yao2026training}. The grid is $c_\delta\in\{0.1,0.2,0.4,0.7\}$ with $\delta=c_\delta\NN/\sqrt d$
and the smoothing scale $\sigma=s\,\NN$ with $s\in\{0.1,0.2,0.4\}$, the parametrisation of that paper, and $M=32$.
MM-SOLD moves $n$ particles together for 1000 steps of overdamped Langevin dynamics on the manifold of the moment
constraints, discretised by the Leimkuhler--Matthews scheme with step $h=0.2\,\delta^2$, and estimates the smoothed
score from the $K=50$ nearest codes plus $L=50$ random others. Plug-in BAOAB estimates the tilt in closed form and then
runs 1000 steps of BAOAB \citep{leimkuhler2013rational} with step $\delta/4$ and friction
$1/\sqrt{\lambda_{\max}(\widehat\Sigma)}$ for each sample, with $K=L=200$ in the score estimator. SG-BAOAB fits the
tilt by the official stochastic dual optimisation with the Lion optimiser \citep{chen2023symbolic} (300 iterations,
each with 1000 BAOAB chains of 100 steps) and then samples like Plug-in BAOAB.

\paragraph{Other training-free methods.} The KDE adds isotropic Gaussian noise of standard deviation
$\delta=c_\delta\NN/\sqrt d$ to a uniformly drawn training code, with $c_\delta\in\{0.25,0.3,0.4,0.5,0.7,1.0\}$ and also
$0.2$ on horse. $\sigma$-CFDM \citep{scarvelis2025closed} uses its official code with $\sigma=s\,\NN$,
$s\in\{0.05,0.1,0.2,0.4\}$, $M=32$, 1000 Euler steps and the same nearest-neighbour score estimator as MM-SOLD. The
nearest-neighbour probability flow \citep{niedoba2024nearest} integrates the probability-flow ODE of the empirical
distribution, restricted to the $K\in\{50,250\}$ nearest codes, with Heun's method from
$\sigma_{\max}=c_{\max}\NN$, $c_{\max}\in\{1,2,4\}$, to $\sigma_{\min}=c_{\min}\NN/\sqrt d$,
$c_{\min}\in\{0.025,0.05,0.1\}$. Every one of its settings reproduces training codes: on CelebA-HQ its identity copy
rate is 0.15, the rate of the decoded training codes themselves, and on horse its semantic copy rate is 1. Sliced
Wasserstein flows (SWF) \citep{liutkus2019sliced} start from a Gaussian fit and run $\{300,1000\}$ steps with
$\{64,256\}$ random projections and step size $\{0.05,0.1\}$. The Gaussian fit samples $\mathcal N(\bar x,\widehat\Sigma)$
of the training codes.

\paragraph{Trained models.} All trained models see the training codes after whitening. The latent DDPM, flow matching
and MeanFlow share one backbone: a residual MLP of width 1024 with four blocks, each with LayerNorm, SiLU and a
sinusoidal time embedding added inside the block. They are trained with Adam \citep{kingma2015adam} at learning rate
$10^{-3}$ with warm-up and cosine decay, gradient clipping at norm 1, batch size 512 and an exponential moving average
of the weights (rate 0.999), and checkpoints are kept after $\{5,10,20,50,100\}\cdot10^3$ steps. The latent DDPM
\citep{ho2020denoising,rombach2022high} uses the cosine variance-preserving path with $v$-prediction and deterministic
DDIM sampling \citep{song2021denoising} with 20 or 100 steps. Flow matching \citep{lipman2023flow} uses the straight
path and Euler sampling with 20 or 100 steps. MeanFlow \citep{geng2025mean} learns the average velocity and samples in
one or two steps. The Gaussian mixture has full covariances and $\{1,4,16,64\}$ components and is fitted by 300 EM
iterations from a $k$-means++ start \citep{arthur2007kmeans}, with $10^{-4}$ added to the diagonal of every covariance.
MAF \citep{papamakarios2017masked} stacks $\{5,10\}$ MADE blocks \citep{germain2015made} with two hidden layers of 512
units, reverses the order of the coordinates between blocks, and keeps checkpoints after $\{5,20,50\}\cdot10^3$ steps.

\begin{figure*}[t]
\centering
\begin{minipage}[t]{0.493\textwidth}\centering
{\footnotesize CelebA-HQ ($256^2$), copy rate $\le 0.02$}\\[2pt]
\includegraphics[width=\linewidth]{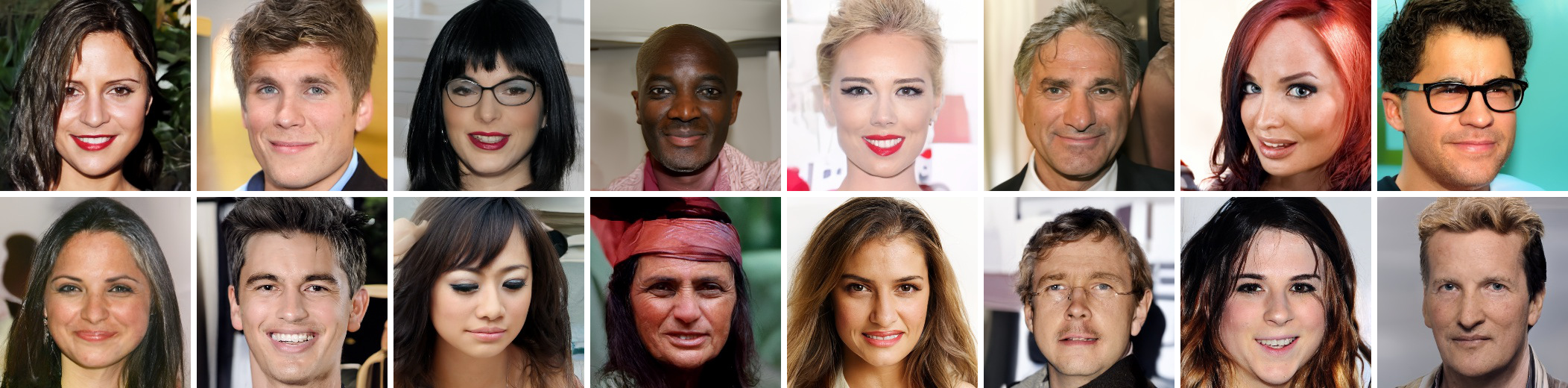}
\end{minipage}\hfill
\begin{minipage}[t]{0.493\textwidth}\centering
{\footnotesize LSUN horse ($128^2$), copy rate $\le 0.05$}\\[2pt]
\includegraphics[width=\linewidth]{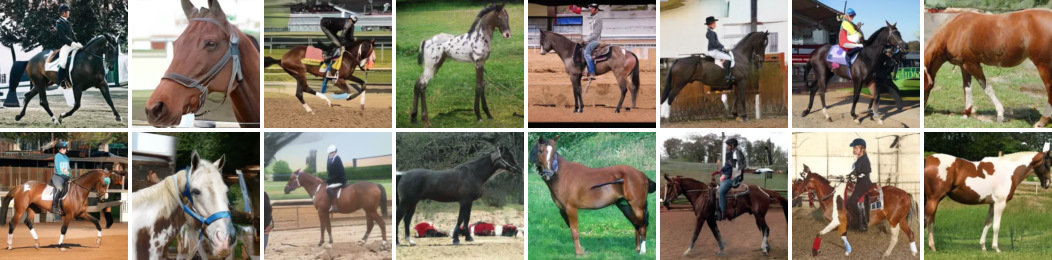}
\end{minipage}
\vskip -0.05in
\caption{\textbf{Selected unconditional samples of \method{}} at the settings of \cref{tab:uncond} for the strictest
copy-rate level on CelebA-HQ and the middle level on LSUN horse.}
\label{fig:samples}
\end{figure*}

\paragraph{Results.} \Cref{tab:uncond} gives all results of \cref{sec:exp-uncond}, and \cref{fig:samples} shows
samples of \method{}. At the strictest level on CelebA-HQ, \method{} also has the lowest scores against the real
images. Three observations explain \cref{tab:uncond}. First, copying decides the
ranking at loose levels and score smoothing decides it at strict ones. When copying is allowed, the KDE with a narrow
kernel is close to the training codes and scores well (FID 7.17 at the level 0.10 on CelebA-HQ). Its quality falls fast
as the kernel widens, because its isotropic noise moves samples away from the data in every direction. Score smoothing
spreads the mass of the target along the data while its width across them stays $\delta$ (\cref{sec:target}), so
\method{} reaches the same copy rate with a narrower kernel ($c_\delta=0.6$
against 0.7 at the level 0.02, and 0.4 against 0.5 at the level 0.05, \cref{tab:settings}) and loses less quality.
At the level 0.02 it is clearly ahead (FID 8.51 against 9.28, FID$_\mathrm{r}$ 12.36 against 13.03). Second, the trained models copy little, but at 27{,}000 codes in 190 dimensions none of them
reaches the quality of the score-smoothed target: the latent DDPM and flow matching have FID 9.02 and 9.68 on
CelebA-HQ, and MeanFlow, the Gaussian mixture and MAF are far behind. Third, the samplers of the score-smoothed target
reach similar scores when their sampling error is small, as on CelebA-HQ, and differ where their biases change the copy
rate, as for MM-SOLD on horse (\cref{app:exp-exact}).

\begin{table}[t]
\centering
\caption{\textbf{Cost of unconditional generation.} One-time cost (\method's run, a fit or a training), time per sample, and the total for 5000 samples, at the settings of the copy-rate level 0.05 (validation split). (a) Training-free methods on one laptop CPU (Apple M4 Pro). (b) The trained models on one NVIDIA RTX A6000 GPU, on which they were trained.}
\label{tab:cost}
\vskip 0.06in
\small
\setlength{\tabcolsep}{4pt}
\textbf{(a) Training-free methods, one CPU}\\[3pt]
\begin{tabular}{@{}lcccccc@{}}
\toprule
 & \multicolumn{3}{c}{CelebA-HQ} & \multicolumn{3}{c}{LSUN horse} \\
\cmidrule(lr){2-4}\cmidrule(lr){5-7}
Method & One-time (s) & Per sample (ms) & 5000 (min) & One-time (s) & Per sample (ms) & 5000 (min) \\
\midrule
\rowcolor{oursrow}\multicolumn{1}{@{}>{\columncolor{oursrow}[0pt][\tabcolsep]}l}{\textbf{\method{} (ours)}} & 309 & 15.6 & 6.4 & 221 & 15.8 & \multicolumn{1}{>{\columncolor{oursrow}[\tabcolsep][0pt]}c@{}}{5.0} \\
MM-SOLD & 0 & 758 & 63 & 0 & 827 & 69 \\
SG-BAOAB & $>$3600 & 230 & $>$79 & $>$3600 & 241 & $>$80 \\
Plug-in BAOAB & 7.5 & 233 & 20 & 8.2 & 240 & 20 \\
KDE & 0 & $<$0.01 & $<$0.1 & 0 & $<$0.01 & $<$0.1 \\
$\sigma$-CFDM & 0 & 123 & 10 & 0 & 132 & 11 \\
SWF & 0 & 360 & 30 & 0 & 121 & 10 \\
Gaussian fit & 0.01 & $<$0.01 & $<$0.1 & 0.01 & $<$0.01 & $<$0.1 \\
\bottomrule
\end{tabular}
\\[8pt]
\textbf{(b) Trained models, one GPU (CelebA-HQ)}\\[3pt]
\begin{tabular}{@{}lccc@{}}
\toprule
Method & Training (s) & Per sample (ms) & 5000 (min) \\
\midrule
Latent DDPM & 282 & 1.7 & 4.8 \\
Flow matching & 281 & 1.7 & 4.8 \\
MeanFlow & 33 & 1.5 & 0.7 \\
GMM & 8.8 & 0.26 & 0.2 \\
MAF & 13 & 3.5 & 0.5 \\
\bottomrule
\end{tabular}
\end{table}

\paragraph{Cost.} \Cref{tab:cost} measures the cost of every method at its setting of the level 0.05, on the
validation split. Part (a) runs on one laptop CPU (Apple M4 Pro with 14 cores, JAX on the CPU). For \method{} the one-time
cost is a complete run with $10^4$ particles, with kernel sums restricted to the $K=50$ nearest codes by the
rule of \cref{app:alg}, and the time per sample is that of replay. MM-SOLD generates its 5000
samples as 5000 interacting particles. The official tilt fit of SG-BAOAB did not finish within one hour on this CPU,
and the table gives this lower bound. The time per sample of the two BAOAB samplers is that of their 1000-step chains.
$\sigma$-CFDM is timed at its only setting of \cref{tab:uncond}. Part (b) gives the trained models on the GPU on which
we trained them (one NVIDIA RTX A6000), from their validation runs. The training time is that of the steps the
selected model uses, and the time per sample is that of drawing 3000 samples.

\method{} is the only sampler of the score-smoothed target that is practical on a CPU. It generates 5000 samples, its
run included, in 6.4 minutes on CelebA-HQ, against 63 minutes for MM-SOLD,
20 minutes for Plug-in BAOAB and more than 79 minutes for SG-BAOAB. After its run
every further sample costs 16\,ms, so a million samples take about 4.3 hours on the same CPU. MM-SOLD has to be rerun with more particles for every additional sample. The trained models sample
faster per sample, but only after training on a GPU.

\begin{table}[t]
\centering
\caption{\textbf{One target, several samplers: all statistics.} The setting $(c_\delta,c_\sigma)$ is $(0.3,0.7)$ on CelebA-HQ and $(0.4,0.3)$ on LSUN horse (validation split). Columns: energy distance to the reference ($\times10^3$), variance ratio to the reference in three blocks of principal components, and copy rate (identity on CelebA-HQ, semantic on horse). Every set has 1500 samples. \flagred{Red}: differs from the reference by more than its sampling error.}
\label{tab:same_full}
\vskip 0.06in
\small
\setlength{\tabcolsep}{5pt}
\begin{tabular}{@{}lccccc@{}}
\toprule
 & & \multicolumn{3}{c}{Variance ratio, components} & \\
\cmidrule(lr){3-5}
Sampler & Energy & 1--10 & 11--50 & 51--190 & Copy rate \\
\midrule
\multicolumn{6}{@{}l}{\textit{CelebA-HQ}} \\
MALA, $10^4$ steps (reference) & (0.3) & 1.002 & 0.995 & 1.000 & 0.082 \\
MALA, $10^3$ steps & $-$1.2 & 1.009 & 0.999 & 1.001 & 0.086 \\
\rowcolor{oursrow}\multicolumn{1}{@{}>{\columncolor{oursrow}[0pt][\tabcolsep]}l}{\method{}, replayed samples} & $-$0.5 & 1.008 & 0.996 & 0.995 & \multicolumn{1}{>{\columncolor{oursrow}[\tabcolsep][0pt]}c@{}}{0.084} \\
\method{}, particles of the run & $-$0.1 & 1.013 & 0.983 & 0.983 & 0.086 \\
\method{} + $10^3$ MALA steps & $-$0.1 & 0.991 & 0.981 & 0.987 & 0.078 \\
MM-SOLD, $10^3$ steps ($1\times$) & $-$0.6 & 1.000 & 0.998 & 0.991 & 0.076 \\
MM-SOLD, $10^4$ steps ($10\times$) & $-$0.6 & 0.998 & 0.999 & 0.988 & 0.083 \\
SG-BAOAB, $10^3$ steps ($1\times$) & \flagred{0.8} & 0.989 & 0.984 & \flagred{0.843} & 0.081 \\
SG-BAOAB, $10^4$ steps ($10\times$) & \flagred{0.8} & 1.003 & 0.987 & \flagred{0.837} & 0.076 \\
\midrule
\multicolumn{6}{@{}l}{\textit{LSUN horse}} \\
MALA, $10^4$ steps (reference) & (0.1) & 1.012 & 0.996 & 1.000 & 0.050 \\
MALA, $10^3$ steps & $-$0.9 & 0.999 & 0.997 & 0.994 & 0.052 \\
\rowcolor{oursrow}\multicolumn{1}{@{}>{\columncolor{oursrow}[0pt][\tabcolsep]}l}{\method{}, replayed samples} & $-$0.1 & 1.005 & 1.005 & 0.992 & \multicolumn{1}{>{\columncolor{oursrow}[\tabcolsep][0pt]}c@{}}{0.049} \\
\method{}, particles of the run & $-$0.1 & 0.970 & 0.995 & 0.987 & 0.048 \\
\method{} + $10^3$ MALA steps & 0.0 & 0.979 & 0.997 & 0.995 & 0.050 \\
MM-SOLD, $10^3$ steps ($1\times$) & $-$0.5 & 1.005 & 1.011 & 0.991 & \flagred{0.016} \\
MM-SOLD, $10^4$ steps ($10\times$) & $-$0.7 & 1.007 & 1.003 & 0.992 & \flagred{0.020} \\
SG-BAOAB, $10^3$ steps ($1\times$) & \flagred{0.7} & 1.001 & 1.011 & \flagred{0.772} & \flagred{0.157} \\
SG-BAOAB, $10^4$ steps ($10\times$) & \flagred{0.6} & 0.982 & 1.017 & \flagred{0.771} & \flagred{0.155} \\
\bottomrule
\end{tabular}
\end{table}

\subsection{One Target, Several Samplers}\label{app:exp-exact}

\paragraph{Protocol.} Several samplers run on one explicit density per dataset, and their samples are compared with long MALA runs on that density. \Cref{sec:exp-uncond} uses the result for MM-SOLD on horse. The setting is $(c_\delta,c_\sigma)=(0.3,0.7)$ on CelebA-HQ
and $(0.4,0.3)$ on horse, with full kernel sums, on the validation split. \method{} runs once with $10^4$ particles, and its target is the explicit density with
the tilt that this run returns. The reference consists of 3000 chains of MALA on this density, each started at a
training code drawn at random. MALA uses the kernel of \method{}: it is preconditioned by $\Sigma^*$ and its step size
is adapted towards an acceptance rate of 0.574. The chains run for $10^3$ steps and then on to $10^4$ steps. Every set of
the study has 1500 points. Its energy distance is computed against one half of the reference, and the distance between
the two halves gives the floor. The variance ratio of a block of principal components is the mean over its coordinates
of the variance in the set divided by the variance in the reference. MM-SOLD and SG-BAOAB use the same $\delta$,
$\sigma$ and $M$ with their official number of steps and with ten times as many. A value is marked in red if it differs
from the reference by more than its sampling error: an energy distance above the floor, a variance ratio more than
0.1 from one, or a copy rate more than three standard errors of a difference of two proportions away from the
reference.

\paragraph{Results.} \Cref{tab:same_full} gives all statistics. Four observations stand out. First, the reference has
converged: after $10^3$ steps the chains already agree with their state after $10^4$ steps. Second, the replayed
samples of \method{} agree with the reference in every block of principal components, and they agree better than the
particles of the run itself. The particles of a run share ancestors through selection, which slightly reduces their
spread, whereas replayed samples are independent. Third, 1000 further MALA steps from the replayed samples change
none of the statistics beyond the sampling error, so the samples are already stationary. Fourth, the biases of the
Langevin samplers do not shrink with ten times as many steps. SG-BAOAB loses 16 to 23\% of the variance in components
51--190, which is the bias of its unadjusted steps at a fixed step size. MM-SOLD keeps the covariance of the target by
construction, so its variance ratios are close to one, but on horse it copies only a third as often as the target.

\begin{table}[t]
\centering
\caption{\textbf{Where the path starts.} \method{} on the target of \cref{tab:same_full} (CelebA-HQ), started at the KDE or at a Gaussian, with the same frozen draws, seeds and $n=10^4$ particles. Cost on one RTX A6000 GPU: tempering steps, gradient evaluations per particle, time of the run, and replay time per sample. Accuracy of the replayed samples, as in \cref{tab:same_full}: energy distance ($\times10^3$) and copy rate. The reference has floor 0.3, copy rate 0.082 and FID 10.95. \flagred{Red}: differs from the reference by more than its sampling error.}
\label{tab:start}
\vskip 0.06in
\small
\setlength{\tabcolsep}{5pt}
\begin{tabular}{@{}lccccccc@{}}
\toprule
 & \multicolumn{4}{c}{Cost} & \multicolumn{3}{c}{Accuracy} \\
\cmidrule(lr){2-5}\cmidrule(lr){6-8}
Start & Steps & Evals & Run (min) & Replay (ms) & Energy & Copy & FID$\downarrow$ \\
\midrule
\rowcolor{oursrow}\multicolumn{1}{@{}>{\columncolor{oursrow}[0pt][\tabcolsep]}l}{\textbf{KDE (\method)}} & 5 & 122 & 4.1 & 6.6 & $-$0.5 & 0.084 & \multicolumn{1}{>{\columncolor{oursrow}[\tabcolsep][0pt]}c@{}}{10.88} \\
Gaussian $\mathcal{N}(\bar x,\Sigma^*)$ & 55 & 569 & 63.5 & 45.6 & \flagred{1.1} & \flagred{0.051} & 11.74 \\
\bottomrule
\end{tabular}
\end{table}

\paragraph{Where the path starts.} \method{} starts its path at the KDE, which it samples exactly. To show what this
choice brings, we run \method{} on the CelebA-HQ target of this section a second time from the Gaussian
$\mathcal N(\bar x,\Sigma^*)$, which has the moments $m^*$, along the path \eqref{eq:path} with $k$ replaced by a
constant and $U$ by $V$. The frozen draws, the seeds and $n=10^4$ are those of the run above, so only the start
differs, and the run from the KDE is the run of \cref{tab:same_full}. \Cref{tab:start} shows two results. First, the
KDE start is far cheaper. Its path needs 5 steps against 55, and its run is
15 times faster. Its record takes 21.7\,MB against 188\,MB. Since replay
retraces the path, the shorter path also makes replay 7 times faster per sample. A replayed sample jumps to a recorded draw
0.91 times on average, against 22.7 times from the Gaussian, so it depends far less on the
record (\cref{thm:replay}). Second, only the KDE start reaches the target. From the Gaussian, the energy distance is
above the floor and the copy rate falls to 0.051, against 0.082 for the reference. The target
keeps part of its mass close to the training codes, where the KDE starts. Particles from the Gaussian must reach this
mass through selection and local MALA moves, and fewer of them do. The decoded images confirm this, with FID
11.74 against 10.88.

\subsection{Bayesian Conditioning}\label{app:exp-cond}

This section first describes the priors, the IS references and the samplers, and then each experiment of
\cref{sec:exp-cond} under the name of its paragraph there. The text prompts of \cref{app:exp-text} use the same IS references and samplers.

\paragraph{Priors.} Every prior of \method{} is a score-smoothed target with $M=32$ frozen draws. The attribute and
calibration experiments use the CelebA-HQ target with $(c_\delta,c_\sigma)=(0.3,0.7)$ and $K=50$, the setting with the
best validation FID, and the digits experiments the target with $(0.8,0.7)$, the digits setting with the best
validation KID. These two priors are built on the validation split. On ImageNet, the prior is the target with
$(c_\delta,c_\sigma)=(0.2,0.3)$ on all 1{,}281{,}167 training representations. It is the setting with the best FID on
10{,}000 held-out training representations among 26 settings with $c_\delta$ between 0.1 and 0.7 and
$c_\sigma\in\{0.3,0.7,1.5\}$, and its frozen-draw error is 0.012. Its kernel sums are restricted to the $K$ nearest
training representations (\cref{app:alg-frozen}), which we find by exact search on the GPU with all matrix products in
float32 arithmetic. The rule of \cref{app:alg-frozen} gives $K=50$ at points drawn from the KDE. At the final particles of the
run, $K=50$ does not meet the same tolerances, so the run uses $K=100$, which does. This run with $10^4$ particles took
412 seconds on one GPU, its record takes 16\,MB, and replaying one sample takes 21\,ms.

The guided samplers condition a trained diffusion model. On CelebA-HQ it is the latent DDPM of \citet{yao2026training},
a DiffAE network on the 512-dimensional codes with 20-step DDIM sampling, and the likelihood acts on the 190 principal
coordinates of its samples. On digits it is a latent DDPM with the architecture of \cref{app:exp-uncond}, trained on the
40-dimensional codes at its best validation setting, with 100-step DDIM sampling. On ImageNet it is the RDM of
\citet{li2024return}, trained on the same representations, with its stochastic DDIM sampler (250 steps, $\eta=1$, the
sampling setting of RCG), and the likelihood acts on the 255 principal coordinates of its standardised samples.

\paragraph{Large-sample IS references.} The reference for the posterior of a prior is a large sample of that prior,
weighted by $L^\gamma$ with self-normalised weights. For the prior of \method{} these are $10^6$ replayed samples
($10^7$ on ImageNet), drawn independently of the samplers' pools and outputs. For the latent DDPMs they are samples of their deterministic DDIM sampler (the prior of DPS) or of
their stochastic DDIM sampler (the prior of TDS, DAS and ABMS), $10^6$ in the attribute experiments and $10^5$ in the others, and for the RDM they are $10^7$
samples of its sampler. The prior of VA-SALD is its unguided sampler at $r=1$. On CelebA-HQ it differs from the
stochastic DDIM sampler by up to 0.018 in the probability of an event, so its reference is built from
$10^6$ of its own samples ($10^5$ on digits). On ImageNet, $10^5$ of its samples agree with $10^6$ samples of the RDM's
sampler in the mean probability of every class (largest $z$-score 3.1 over the 100 classes), so it is
compared with the reference of the RDM. Self-normalised importance sampling is consistent but biased for a finite sample, so a reference
is used only where the effective sample size of its weights is at least 2000. Reported errors compare the weighted
expectation of the reference with the sampler's set. Where a table or a figure shows a reference as a set of samples, this set is drawn from the reference by
systematic resampling and has the size of the samplers' sets, so that its errors show the sampling error of such a set.

\paragraph{Samplers.} \method{} conditions as described in \cref{app:alg-record}, from a pool of replayed prior
samples. The pool has $10^5$ samples on CelebA-HQ and digits, except for inpainting (see below), and $10^6$ on ImageNet,
where the first step selects 2000 particles for a class and $10^4$ for a prompt, 20 times the number of output samples
in both cases. The output samples are replayed from fresh prior samples through both records. SIR weights the same pool
by $L^\gamma$ and draws its output from it by systematic resampling. MALA runs chains on the posterior from KDE draws
for 1000 steps with the kernel of \method{}: 1000 chains on CelebA-HQ and digits, and one chain per output sample on
ImageNet. SG-BAOAB+SMC, which we constructed for this comparison, starts from 3000 SG-BAOAB samples of the prior and
tempers the likelihood in stages that keep the effective sample size at half the particles, with systematic resampling
and 100 BAOAB steps per stage and 300 steps after the last. DPS \citep{chung2023diffusion} adds $\zeta$ times the
gradient of $\log L$ at the denoised estimate to every step of the DDIM sampler, with $\zeta\in\{0.1,0.3,1,3\}$. This sampler is deterministic on the latent DDPM
and, as in the original form of DPS, stochastic on the RDM. TDS
\citep{wu2023practical} runs 3000 particles of the stochastic DDIM sampler, twisted by the likelihood at the denoised
estimate, and resamples when the effective sample size falls below half the particles. DAS \citep{kim2025test} runs
3000 particles in the same way but tempers the twist, with the schedule of its official code adapted to the number of
DDIM steps. On ImageNet, TDS and DAS take their output from the final particles without replacement. ABMS
\citep{ren2026one} uses three Monte Carlo samples per step and the guidance rates
$w\in\{0.025,0.05,0.1,0.2,0.4,0.8\}$. VA-SALD \citep{nitanda2026slowly} follows the denoising path of the
diffusion model with a Langevin diffusion, slowed down by a factor $r$, and its Option~I adds the velocity of the
pretrained marginals. For a VP model with noise prediction $\hat\epsilon_t$, score
$\hat s_t=-\hat\epsilon_t/\sqrt{1-\bar\alpha_t}$ and noise rate $\beta_t$, and with the linear slowdown, its process
is
\[
\mathrm dX_s=\tfrac{\beta_t}{2}\bigl[X_s/r+(1+1/r)\,\hat s_t(X_s)+\nabla\log L_t^\gamma(X_s)\bigr]\,\mathrm ds
+\sqrt{\beta_t}\,\mathrm dW_s,
\]
where the noise level $t$ falls from its largest value to zero at rate $1/r$ in $s$, as in the official code. As in the
paper and its code, we discretise it by the Euler--Maruyama scheme with $r$ times as many steps as a base schedule (100
steps on CelebA-HQ and digits, the 250 steps of the RDM's sampler on ImageNet). The cost thus grows linearly in $r$,
and the last step returns the denoised estimate. We use $r\in\{1,2,4,8,16\}$ and evaluate the
guide $L_t$ at the denoised estimate, as DPS and TDS do. Evaluated at the current state, as in the official code, it
errs by 0.091 to 0.498 on the attribute events (\cref{tab:vasald_celeba}) and by 0.467 to
0.709 on the ImageNet classes at every $r$, since the classifiers are trained on clean codes. In the attribute and digits experiments, every sampler other than MALA outputs
3000 samples, and \method{}, SIR, TDS and VA-SALD are run with three seeds and the other samplers once; on
inpainting, VA-SALD is run with three seeds at its best slowdown, chosen on the first seed by the class TV.

\paragraph{Attributes.} The likelihood comes from an ensemble of five residual MLPs (four blocks of width 512) that
predict ten CelebA attributes \citep{liu2015deep} from the code: eyeglasses, smiling, male, blond hair, wearing a hat,
black hair, grey hair, bald, mustache and young. They are trained on the labels of the training codes. On held-out
codes their log-loss is 0.103, their AUROC 0.980 and their calibration error at most 0.018. The probability of an
event is the product, over the attributes it names, of the ensemble's mean probability of the required value. The seven
events are eyeglasses, smiling, smiling with eyeglasses, female, a man with a hat and eyeglasses, a smiling woman with
grey hair, and a bald man with eyeglasses. The error of \cref{tab:e4} is the
absolute difference between the posterior mean of the event's probability under the sampler and under the IS reference, and DPS and VA-SALD are reported at their best $\zeta$ and $r$ for each condition (VA-SALD at every $r$:
\cref{tab:vasald_celeba}). On five events, the error of VA-SALD at $r=16$ exceeds that at its best $r$ by
more than the two SDs together, up to 0.318. With a fixed step, a larger $r$ takes more steps at every noise
level, and their discretisation error accumulates: its unguided sampler at $r=16$ moves away from that at $r=1$ by up
to 0.014 in the probability of an event. The guarantees of VA-SALD hold as the annealing slows and the
step size shrinks together.

\begin{table}[t]
\centering
\caption{\textbf{Attribute conditioning on CelebA-HQ with a sharper likelihood} ($\gamma=4$), for the samplers of the \method{} prior and the conditions whose IS reference is reliable at this $\gamma$. Top: absolute error of the posterior mean of the condition's probability, averaged over seeds as in \cref{tab:e4}. Bottom: share of distinct samples, the smallest over the seeds.}
\label{tab:e4_g4}
\vskip 0.06in
\small
\setlength{\tabcolsep}{4pt}
\begin{tabular}{@{}lcccccc@{}}
\toprule
Sampler & Eyeglasses & Smiling & Smiling, glasses & Female & Woman, grey hair, smiling & Man, bald, glasses \\
\textit{IS reference} & \textit{0.954} & \textit{0.969} & \textit{0.896} & \textit{0.990} & \textit{0.778} & \textit{0.778} \\
\midrule
\multicolumn{7}{@{}l}{\textit{Error of the posterior mean}$\downarrow$} \\
\rowcolor{oursrow}\multicolumn{1}{@{}>{\columncolor{oursrow}[0pt][\tabcolsep]}l}{\textbf{\method{} (ours)}} & \textbf{0.003}{\tiny$\,\pm$.003} & \textbf{0.002}{\tiny$\,\pm$.001} & 0.003{\tiny$\,\pm$.002} & \textbf{0.001}{\tiny$\,\pm$.001} & \textbf{0.004}{\tiny$\,\pm$.005} & \multicolumn{1}{>{\columncolor{oursrow}[\tabcolsep][0pt]}c@{}}{\textbf{0.007}{\tiny$\,\pm$.005}} \\
SIR & \textbf{0.002}{\tiny$\,\pm$.001} & \textbf{0.002}{\tiny$\,\pm$.001} & 0.002{\tiny$\,\pm$.002} & \textbf{0.001}{\tiny$\,\pm$.000} & \textbf{0.002}{\tiny$\,\pm$.001} & \textbf{0.006}{\tiny$\,\pm$.006} \\
SG-BAOAB + SMC & 0.005 & 0.003 & \textbf{0.000} & \textbf{0.001} & 0.008 & 0.021 \\
MALA & 0.780 & 0.345 & 0.794 & 0.297 & 0.759 & 0.760 \\
\midrule
\multicolumn{7}{@{}l}{\textit{Share of distinct samples}$\uparrow$} \\
\rowcolor{oursrow}\multicolumn{1}{@{}>{\columncolor{oursrow}[0pt][\tabcolsep]}l}{\textbf{\method{} (ours)}} & \textbf{1.00} & \textbf{1.00} & \textbf{1.00} & \textbf{1.00} & \textbf{1.00} & \multicolumn{1}{>{\columncolor{oursrow}[\tabcolsep][0pt]}c@{}}{\textbf{1.00}} \\
SIR & \textbf{1.00} & \textbf{1.00} & 0.47 & \textbf{1.00} & 0.16 & 0.15 \\
SG-BAOAB + SMC & \textbf{1.00} & \textbf{1.00} & \textbf{1.00} & \textbf{1.00} & \textbf{1.00} & \textbf{1.00} \\
MALA & \textbf{1.00} & \textbf{1.00} & \textbf{1.00} & \textbf{1.00} & \textbf{1.00} & \textbf{1.00} \\
\bottomrule
\end{tabular}
\end{table}

\begin{table*}[t]
\centering
\caption{\textbf{VA-SALD on the CelebA-HQ attribute events} ($\gamma=1$), at every slowdown $r$ and with the guide evaluated at the denoised estimate or at the current state. Absolute error of the posterior mean of the condition's probability against the IS reference of the VA-SALD prior (top row), mean\,$\pm$\,SD over 3 seeds of 3000 samples; all samples are distinct. NFE: network evaluations per sample. Time: milliseconds per sample on one A6000 GPU. \textbf{Bold}: the setting of \cref{tab:e4} for each condition.}
\label{tab:vasald_celeba}
\vskip 0.06in
\scriptsize
\setlength{\tabcolsep}{3.4pt}
\begin{tabular}{@{}lccccccccc@{}}
\toprule
 & \multicolumn{7}{c}{Error of the posterior mean of $p(c\,|\,y)$$\downarrow$} & & \\
\cmidrule(lr){2-8}
Slowdown & Eyeglasses & Smiling & Smiling, glasses & Female & Man, hat, glasses & Woman, grey hair, smiling & Man, bald, glasses & NFE & Time \\
\textit{IS reference} & \textit{0.726} & \textit{0.886} & \textit{0.572} & \textit{0.979} & \textit{0.527} & \textit{0.473} & \textit{0.449} & & \\
\midrule
\multicolumn{10}{@{}l}{\textit{Guide at the denoised estimate}} \\
$r=1$ & 0.117{\tiny$\,\pm$.004} & 0.014{\tiny$\,\pm$.004} & 0.107{\tiny$\,\pm$.006} & 0.001{\tiny$\,\pm$.001} & 0.161{\tiny$\,\pm$.006} & 0.145{\tiny$\,\pm$.002} & 0.065{\tiny$\,\pm$.004} & 101 & 1.9 \\
$r=2$ & \textbf{0.097}{\tiny$\,\pm$.007} & \textbf{0.008}{\tiny$\,\pm$.007} & \textbf{0.091}{\tiny$\,\pm$.002} & 0.002{\tiny$\,\pm$.001} & \textbf{0.142}{\tiny$\,\pm$.005} & 0.085{\tiny$\,\pm$.004} & \textbf{0.039}{\tiny$\,\pm$.007} & 201 & 3.9 \\
$r=4$ & 0.140{\tiny$\,\pm$.009} & 0.017{\tiny$\,\pm$.004} & 0.131{\tiny$\,\pm$.008} & \textbf{0.001}{\tiny$\,\pm$.001} & 0.195{\tiny$\,\pm$.002} & 0.065{\tiny$\,\pm$.008} & 0.065{\tiny$\,\pm$.003} & 401 & 7.9 \\
$r=8$ & 0.198{\tiny$\,\pm$.008} & 0.020{\tiny$\,\pm$.007} & 0.182{\tiny$\,\pm$.008} & 0.002{\tiny$\,\pm$.002} & 0.250{\tiny$\,\pm$.006} & \textbf{0.050}{\tiny$\,\pm$.017} & 0.120{\tiny$\,\pm$.003} & 801 & 15.8 \\
$r=16$ & 0.247{\tiny$\,\pm$.007} & 0.035{\tiny$\,\pm$.005} & 0.243{\tiny$\,\pm$.008} & 0.001{\tiny$\,\pm$.000} & 0.318{\tiny$\,\pm$.007} & 0.051{\tiny$\,\pm$.003} & 0.169{\tiny$\,\pm$.003} & 1601 & 31.6 \\
\addlinespace[2pt]\multicolumn{10}{@{}l}{\textit{Guide at the current state}} \\
$r=1$ & 0.466{\tiny$\,\pm$.002} & 0.130{\tiny$\,\pm$.005} & 0.397{\tiny$\,\pm$.002} & 0.181{\tiny$\,\pm$.004} & 0.406{\tiny$\,\pm$.006} & 0.389{\tiny$\,\pm$.001} & 0.249{\tiny$\,\pm$.002} & 101 & 1.4 \\
$r=2$ & 0.473{\tiny$\,\pm$.007} & 0.125{\tiny$\,\pm$.003} & 0.399{\tiny$\,\pm$.004} & 0.160{\tiny$\,\pm$.007} & 0.402{\tiny$\,\pm$.004} & 0.372{\tiny$\,\pm$.009} & 0.228{\tiny$\,\pm$.004} & 201 & 2.9 \\
$r=4$ & 0.479{\tiny$\,\pm$.007} & 0.114{\tiny$\,\pm$.005} & 0.412{\tiny$\,\pm$.003} & 0.138{\tiny$\,\pm$.008} & 0.396{\tiny$\,\pm$.007} & 0.358{\tiny$\,\pm$.001} & 0.217{\tiny$\,\pm$.006} & 401 & 5.8 \\
$r=8$ & 0.485{\tiny$\,\pm$.009} & 0.108{\tiny$\,\pm$.007} & 0.417{\tiny$\,\pm$.002} & 0.109{\tiny$\,\pm$.005} & 0.404{\tiny$\,\pm$.004} & 0.340{\tiny$\,\pm$.010} & 0.221{\tiny$\,\pm$.005} & 801 & 11.6 \\
$r=16$ & 0.498{\tiny$\,\pm$.001} & 0.101{\tiny$\,\pm$.009} & 0.429{\tiny$\,\pm$.005} & 0.091{\tiny$\,\pm$.002} & 0.416{\tiny$\,\pm$.001} & 0.321{\tiny$\,\pm$.008} & 0.235{\tiny$\,\pm$.002} & 1601 & 23.4 \\
\bottomrule
\end{tabular}
\end{table*}

With the Bayesian likelihood ($\gamma=1$), \method{} and SIR are equally accurate, because both are consistent for the
same posterior. What separates them is diversity. The posterior of a rare event concentrates on few of the $10^5$
starting samples, and SIR can only repeat those, while the moves of \method{} spread its particles over the posterior.
\Cref{tab:e4_g4} sharpens the likelihood to $\gamma=4$. \method{} stays within 0.007 of the IS reference on all
six events whose reference is reliable, and all its samples remain distinct. Only 47\% of the samples of SIR are
distinct for smiling with eyeglasses and 15--16\% for the two rare events. SG-BAOAB+SMC is accurate on the common events
but errs by 0.021 on the bald man with eyeglasses, and MALA again fails to leave its starting points. The records of
\method{} also give the evidence $\E_{\pi_1}L^\gamma$: on the common events with $\gamma=1$, its estimate of
$\log\E_{\pi_1}L$ is within 0.001 to 0.02 of the IS estimate. One conditioning of \method{} from $10^5$ starting
samples took 107 to 230 seconds on an A6000 GPU, and replaying 3000 posterior samples another 18 to 53 seconds.

\begin{table}[t]
\centering
\caption{\textbf{Calibration on CelebA-HQ} (simulation-based calibration, 200 trials). Share of trials in which the truth lies in the central 90\% and 50\% posterior intervals (nominal 0.90 and 0.50), for the 8 observed and the next 8 unobserved coordinates. Largest deviation: the largest of the four deviations from nominal. 90\% width: mean width of the 90\% intervals in prior standard deviations (about 3.3 in both groups for the prior itself). ABMS at all six guidance rates and VA-SALD at all five slowdowns: \cref{tab:sbc_abms}. VA-SALD at the slowdown with the smallest largest deviation. \textbf{Bold}: best.}
\label{tab:sbc}
\vskip 0.06in
\scriptsize
\setlength{\tabcolsep}{3pt}
\begin{tabular}{@{}lccccccc@{}}
\toprule
 & \multicolumn{2}{c}{Observed} & \multicolumn{2}{c}{Unobserved} & Largest & \multicolumn{2}{c}{90\% width} \\
\cmidrule(lr){2-3}\cmidrule(lr){4-5}\cmidrule(lr){7-8}
Sampler & 90\% & 50\% & 90\% & 50\% & deviation$\downarrow$ & obs. & unobs. \\
\midrule
\rowcolor{oursrow}\multicolumn{1}{@{}>{\columncolor{oursrow}[0pt][\tabcolsep]}l}{\textbf{\method{} (ours)}} & 0.906 & 0.487 & 0.894 & 0.504 & \textbf{0.013} & 1.34 & \multicolumn{1}{>{\columncolor{oursrow}[\tabcolsep][0pt]}c@{}}{2.86} \\
TDS & 0.873 & 0.451 & 0.869 & 0.459 & 0.049 & 1.31 & 2.44 \\
SG-BAOAB + SMC & 0.799 & 0.395 & 0.774 & 0.393 & 0.126 & 1.28 & 2.58 \\
DPS, $\zeta = 1$ & 0.489 & 0.216 & 0.868 & 0.475 & 0.411 & 0.68 & 2.65 \\
DPS, $\zeta = 0.3$ & 0.958 & 0.589 & 0.897 & 0.507 & 0.089 & 1.76 & 2.87 \\
MALA & 0.905 & 0.499 & 0.897 & 0.487 & \textbf{0.013} & 3.13 & 3.32 \\
ABMS, $w = 0.1$ & 0.977 & 0.641 & 0.891 & 0.477 & 0.141 & 1.98 & 2.54 \\
ABMS, $w = 0.2$ & 0.892 & 0.487 & 0.851 & 0.452 & 0.049 & 1.47 & 2.32 \\
ABMS, $w = 0.4$ & 0.756 & 0.360 & 0.814 & 0.422 & 0.144 & 1.12 & 2.19 \\
VA-SALD, $r = 16$ & 0.923 & 0.534 & 0.896 & 0.502 & 0.034 & 1.56 & 2.76 \\
\bottomrule
\end{tabular}
\end{table}

\begin{table}[t]
\centering
\caption{\textbf{ABMS at all six guidance rates and VA-SALD at all five slowdowns} in the calibration test of \cref{tab:sbc}, with \method{} for comparison. Columns as in \cref{tab:sbc}.}
\label{tab:sbc_abms}
\vskip 0.06in
\small
\setlength{\tabcolsep}{3pt}
\begin{tabular}{@{}lccccccc@{}}
\toprule
 & \multicolumn{2}{c}{Observed} & \multicolumn{2}{c}{Unobserved} & Largest & \multicolumn{2}{c}{90\% width} \\
\cmidrule(lr){2-3}\cmidrule(lr){4-5}\cmidrule(lr){7-8}
Sampler & 90\% & 50\% & 90\% & 50\% & deviation$\downarrow$ & obs. & unobs. \\
\midrule
\rowcolor{oursrow}\multicolumn{1}{@{}>{\columncolor{oursrow}[0pt][\tabcolsep]}l}{\textbf{\method{} (ours)}} & 0.906 & 0.487 & 0.894 & 0.504 & \textbf{0.013} & 1.34 & \multicolumn{1}{>{\columncolor{oursrow}[\tabcolsep][0pt]}c@{}}{2.86} \\
ABMS, $w = 0.025$ & 0.952 & 0.596 & 0.911 & 0.505 & 0.096 & 2.81 & 2.78 \\
ABMS, $w = 0.05$ & 0.979 & 0.652 & 0.908 & 0.502 & 0.152 & 2.52 & 2.71 \\
ABMS, $w = 0.1$ & 0.977 & 0.641 & 0.891 & 0.477 & 0.141 & 1.98 & 2.54 \\
ABMS, $w = 0.2$ & 0.892 & 0.487 & 0.851 & 0.452 & 0.049 & 1.47 & 2.32 \\
ABMS, $w = 0.4$ & 0.756 & 0.360 & 0.814 & 0.422 & 0.144 & 1.12 & 2.19 \\
ABMS, $w = 0.8$ & 0.598 & 0.276 & 0.782 & 0.384 & 0.302 & 0.83 & 2.10 \\
VA-SALD, $r = 1$ & 0.927 & 0.563 & 0.909 & 0.524 & 0.063 & 1.57 & 2.81 \\
VA-SALD, $r = 2$ & 0.920 & 0.542 & 0.902 & 0.512 & 0.042 & 1.49 & 2.77 \\
VA-SALD, $r = 4$ & 0.913 & 0.535 & 0.898 & 0.512 & 0.035 & 1.48 & 2.74 \\
VA-SALD, $r = 8$ & 0.914 & 0.539 & 0.896 & 0.495 & 0.039 & 1.51 & 2.75 \\
VA-SALD, $r = 16$ & 0.923 & 0.534 & 0.896 & 0.502 & 0.034 & 1.56 & 2.76 \\
\bottomrule
\end{tabular}
\end{table}

\paragraph{Calibration.} Each of the 200 trials draws a true code from the sampler's own prior, so that DPS, TDS,
ABMS and VA-SALD are tested against the prior they condition. The 8 leading principal coordinates of the code are observed
with Gaussian noise of 0.5 times their prior standard deviation, and the same noise draws are used for every sampler.
The sampler then draws 1000 posterior samples. For each of the 8 observed and the next 8 unobserved coordinates, we
record whether the true value lies in the central 90\% and 50\% intervals of the posterior samples, which gives 1600
checks per group of coordinates and interval. The width of an interval is measured in prior standard deviations, so a
90\% interval of the prior itself has width about 3.3. DPS uses $\zeta\in\{0.3,1\}$, ABMS all six guidance
rates and VA-SALD all five slowdowns.

\Cref{tab:sbc} gives the coverages of all samplers. \method{} is the only sampler whose four
coverages are all within 0.013 of the nominal values and whose intervals are informative: its 90\% intervals for the
observed coordinates have width 1.34 prior standard deviations, against 3.13 for MALA, whose coverage is nominal only
because it stays at the prior. TDS and SG-BAOAB+SMC are overconfident in both groups of coordinates. DPS is
overconfident in the observed coordinates at $\zeta=1$ (coverage 0.489 for the 90\% intervals) and too wide at
$\zeta=0.3$ (0.958). VA-SALD covers the observed coordinates more often than nominal at every slowdown
(0.913 to 0.927 for the 90\% intervals and 0.534 to 0.563 for the 50\%
intervals), with 90\% intervals of width 1.48 to 1.57 against 1.34 for \method{}
(\cref{tab:sbc_abms}). \Cref{tab:sbc_abms} also shows that ABMS cannot be tuned to calibration. As its guidance rate grows,
the intervals of the observed coordinates go from too wide, with coverage close to that of the prior, to
overconfident, while the coverage of the unobserved coordinates falls throughout. At $w=0.2$, where the observed
coordinates are covered at nearly the nominal rates, the unobserved coordinates are already overconfident (coverage
0.851 for the 90\% intervals). A sampler that is calibrated only for some coordinates and some strengths gives no
usable uncertainty, since the right strength cannot be found without knowing the truth. \method{} needs no such tuning:
its posterior is the Bayesian one, and its coverage is nominal for both groups of coordinates.

\begin{table}[t]
\centering
\caption{\textbf{Class conditioning and inpainting on digits.} Every method against the IS reference of its own prior. Class conditioning: mean absolute error of the posterior class probabilities over the 10 classes. Inpainting: averages over the observations whose IS reference is reliable (Obs.) of the class TV between the classes of the samples and those of the IS reference, of the energy distance in the latent space, and of the share of distinct samples. \textbf{Bold}: best among the samplers of the \method{} prior. DPS uses its best strengths, $\zeta=1$ for class conditioning and $\zeta=3$ for inpainting, and VA-SALD its best slowdown, $r=16$ for both.}
\label{tab:digits}
\vskip 0.06in
\small
\setlength{\tabcolsep}{4.5pt}
\begin{tabular}{@{}lccccc@{}}
\toprule
 & Class conditioning & \multicolumn{4}{c}{Inpainting through the decoder} \\
\cmidrule(lr){2-2}\cmidrule(lr){3-6}
Sampler & Error$\downarrow$ & Obs. & Class TV$\downarrow$ & Energy ($\times10^3$)$\downarrow$ & Distinct$\uparrow$ \\
\midrule
\multicolumn{6}{@{}l}{\textit{\method{} prior}} \\
\rowcolor{oursrow}\multicolumn{1}{@{}>{\columncolor{oursrow}[0pt][\tabcolsep]}l}{\textbf{\method{} (ours)}} & \textbf{0.0043} & 14 & \textbf{0.033} & \textbf{0.7} & \multicolumn{1}{>{\columncolor{oursrow}[\tabcolsep][0pt]}c@{}}{\textbf{1.000}} \\
SIR & 0.0048 & 14 & 0.035 & 1.7 & 0.378 \\
SG-BAOAB + SMC & 0.0346 & 14 & 0.154 & 23.7 & \textbf{1.000} \\
MALA & 0.6933 & 14 & 0.598 & 114.7 & \textbf{1.000} \\
\addlinespace[2pt]\multicolumn{6}{@{}l}{\textit{Latent DDPM prior}} \\
SIR & 0.0022 & 4 & 0.008 & $-$0.3 & 0.802 \\
TDS & 0.0162 & 3 & 0.352 & 109.3 & 0.855 \\
DPS (best $\zeta$) & 0.2109 & 4 & 0.356 & 104.6 & 1.000 \\
VA-SALD (best $r$) & 0.0080 & 3 & 0.116 & 8.0 & 1.000 \\
\bottomrule
\end{tabular}
\end{table}

\begin{figure*}[t]
\centering
\footnotesize
\newcommand{\dlab}[1]{\makebox[0.80in][r]{#1}\hspace{4pt}}
\newcommand{\drow}[3]{\dlab{#1}\raisebox{-0.5\height}{\includegraphics[width=2.3in]{digits_#2_#3_x4.png}}\\[2pt]}
\newcommand{\dpanel}[3]{%
\begin{minipage}[t]{0.48\textwidth}\centering
{\textit{Observation #2: true digit #3}}\\[3pt]
\dlab{Truth, observed}\raisebox{-0.5\height}{\includegraphics[width=0.5653in]{digits_#1_given_x4.png}}\hspace{1.7347in}\\[4pt]
\drow{IS reference}{#1}{ref}
\drow{\textbf{\method{} (ours)}}{#1}{ours}
\drow{SIR}{#1}{sir}
\drow{DPS}{#1}{dps}
\drow{TDS}{#1}{tds}
\drow{VA-SALD}{#1}{vasald}
\end{minipage}}
\newlength{\digW}\setlength{\digW}{4.6in}%
\newlength{\digT}\setlength{\digT}{\dimexpr 4.6in*64/667\relax}%
\newlength{\digG}\setlength{\digG}{\dimexpr 4.6in*3/667\relax}%
\newcommand{\dleg}[2]{\makebox[1.05in][r]{#1}\hspace{4pt}\raisebox{-0.5\height}{#2}}%
\newcommand{\dhd}[1]{\makebox[\digT]{#1}}%
{\textit{The ten test digits, one of each class, and their two observations}}\\[3pt]
\dleg{}{\dhd{0}\hspace{\digG}\dhd{1}\hspace{\digG}\dhd{2}\hspace{\digG}\dhd{3}\hspace{\digG}\dhd{4}\hspace{\digG}%
\dhd{5}\hspace{\digG}\dhd{6}\hspace{\digG}\dhd{7}\hspace{\digG}\dhd{8}\hspace{\digG}\dhd{9}}\\[1pt]
\dleg{Truth}{\includegraphics[width=\digW]{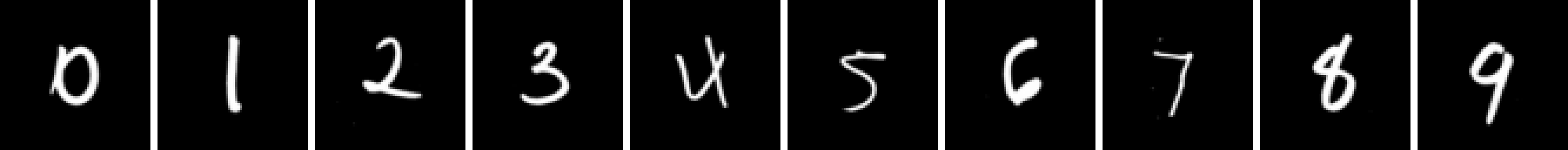}}\\[2pt]
\dleg{Left half observed}{\includegraphics[width=\digW]{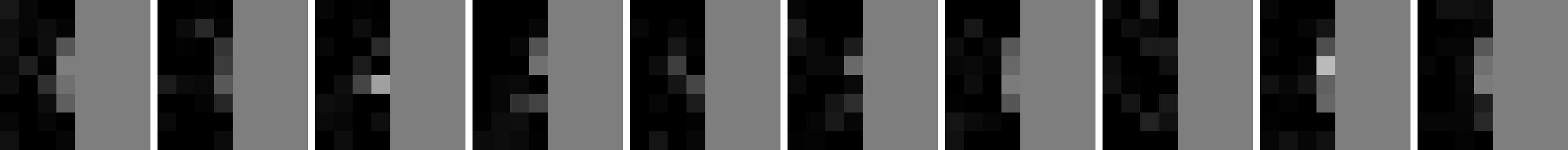}}\\[2pt]
\dleg{Top half observed}{\includegraphics[width=\digW]{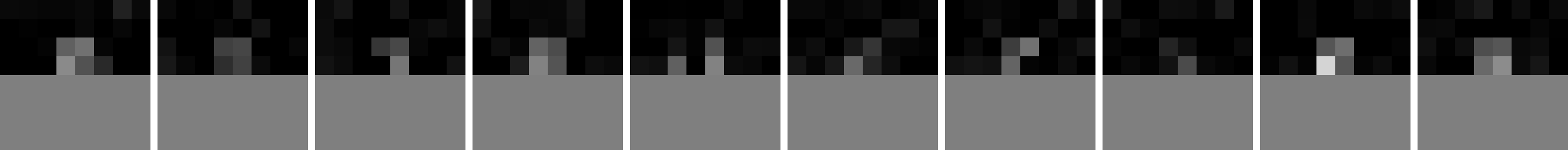}}\\[12pt]
\dpanel{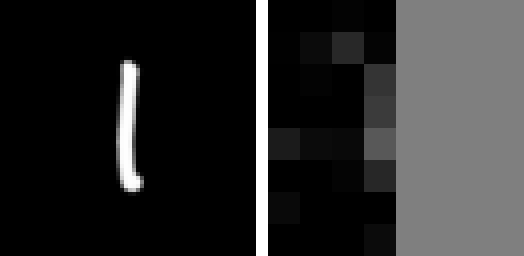}{1}{1}\hfill\dpanel{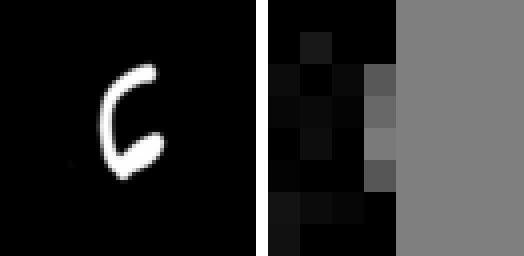}{2}{6}\\[8pt]
\dpanel{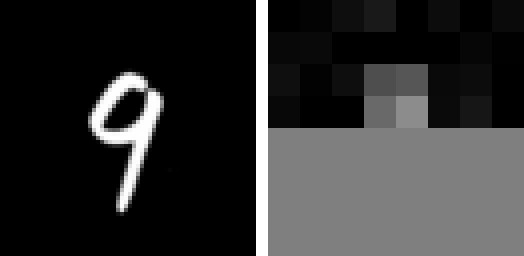}{3}{9}\hfill\dpanel{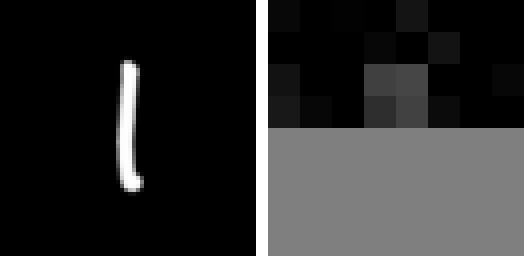}{4}{1}
\caption{\textbf{Inpainting on digits.} Top: the ten test digits of the experiment, one of each class, and their two
observations, the noisy $8\times8$ block means of the left or the top half (the unobserved half in grey), which give
the 20 observations. Bottom: four observations whose IS references are reliable under both priors. For each, the true
test digit, the observed half and eight posterior samples per sampler. The samples of a row are ordered by the class
that the digit classifier assigns and taken at evenly spaced positions among the sampler's 3000 samples, so the row
shows the sampler's class proportions. \flagred{Red frame}: the sample occurs more than once in its set. DPS and TDS
condition a latent DDPM prior and VA-SALD (at $r=16$) its own unguided sampler of this DDPM; their IS
references differ from those of the \method{} prior by a class TV of at most 0.08 and 0.10.}
\label{fig:digits_inpaint}
\end{figure*}

\paragraph{Digits.} Class conditioning uses an ensemble of five residual MLPs (two blocks of width 256) on the 40-dimensional codes, which classifies held-out codes with accuracy 0.964, as the likelihood of
each of the ten classes with $\gamma=1$. Its error in \cref{tab:digits} is the mean over the ten classes of the absolute
difference between the posterior mean of the class probability and that of the IS reference. Inpainting observes the
$8\times8$ block means of a test image, restricted to its top or left half (32 values), with Gaussian noise of standard
deviation 0.05. The likelihood is $L(y)=\mathcal N(\mathrm{obs};\,A\,D(y),\,0.05^2I)$, where $D$ is the decoder and
$A$ takes the observed block means, so every evaluation of the likelihood and its gradient passes through the decoder.
We use ten test images, one of each class, with both halves, which gives 20 observations. Their IS references are reliable on 14 observations for the \method{} prior, on 4 for the deterministic DDPM prior and on 3 for the stochastic
one and for the prior of VA-SALD. For inpainting, the pool of \method{} and SIR has $2\times10^4$ samples, and $10^5$ where the posterior is so
narrow that $2\times10^4$ samples contain fewer than 300 effective ones. The class
TV compares the classes that the digit classifier assigns to the decoded samples with those of the IS reference.

\Cref{tab:digits} shows that \method{} is the only method that is both accurate and free of repeats. Its class TV and
that of SIR are equal within noise, but 62\% of the samples of SIR are repeats, which raises its energy distance to 2.4
times that of \method{}. SG-BAOAB+SMC errs by a class TV of 0.154 and MALA, which stays near its starting points, by
0.598. On the DDPM prior, importance resampling recovers the IS reference of that prior (class TV 0.008), so the error lies in the
guidance, not in the prior. TDS and DPS miss the class distribution of the IS reference of their own prior by 0.35 to 0.36, and
VA-SALD, at its best slowdown $r=16$, by 0.116, 3.5 times as much as \method.
\Cref{fig:digits_inpaint} shows this on the four observations whose references are reliable under both priors. Each
row orders the sampler's samples by class and shows them at evenly spaced positions, so the row displays the
sampler's class proportions. \method{} reproduces the proportions of the IS reference, including the class of the
true digit, and all its samples differ. SIR has the right proportions but repeats samples. TDS collapses onto one class,
DPS puts much of its mass on classes that the IS reference hardly contains, and VA-SALD, at its best slowdown, is
closer to them than TDS and DPS. In the last panel, for example, the
true digit is a 1 and the IS references of both priors give 59 to 64\% of their mass to the
class 1, but fewer than 2\% of the samples of DPS are 1s.

\begin{table*}[t]
\centering
\caption{\textbf{Class conditioning on ImageNet, all samplers and strengths.} FID and KID ($\times10^3$) against the decoded validation representations of the 100 classes, and with subscript r against their real validation images (seed 0, 10{,}000 samples). Err.: as in \cref{tab:inet_class}, and Worst: the largest error over the classes. Class TV: total variation between the histograms of the classifier's top class under the sampler and under the IS reference, averaged over the classes. Distinct: share of distinct samples. Latent metrics over the classes whose IS reference is reliable (all 100 at $\gamma=1$; 95 for the \method{} prior and 94 for the RDM at $\gamma=4$), mean\,$\pm$\,SD over 3 seeds, one run for MALA. ABMS has no exponent, and its runs are compared with the IS reference at each $\gamma$. VA-SALD: guide at the denoised estimate, slowdown $r$. \textbf{Bold}: the best sampler and those within one SD of it.}
\label{tab:inet_class_full}
\vskip 0.06in
\scriptsize
\setlength{\tabcolsep}{3.6pt}
\begin{tabular}{@{}lccccccccc@{}}
\toprule
Sampler & FID$\downarrow$ & KID$\downarrow$ & FID$_\mathrm{r}\!\downarrow$ & KID$_\mathrm{r}\!\downarrow$ & Err.$\downarrow$ & Worst$\downarrow$ & Class TV$\downarrow$ & Distinct$\uparrow$ & Near-dup.$\downarrow$ \\
\midrule
\multicolumn{10}{@{}l}{\textbf{$\gamma=1$}} \\
\multicolumn{10}{@{}l}{\textit{Training-free prior of \method}} \\
\textit{IS reference} & \textit{10.09} & \textit{0.26} & \textit{12.46} & \textit{0.91} & \textit{0.025{\tiny$\,\pm$.002}} & \textit{0.096{\tiny$\,\pm$.021}} & \textit{0.155{\tiny$\,\pm$.002}} & \textit{1.000{\tiny$\,\pm$.000}} & \textit{0.000{\tiny$\,\pm$.000}} \\
\rowcolor{oursrow}\multicolumn{1}{@{}>{\columncolor{oursrow}[0pt][\tabcolsep]}l}{\textbf{\method{} (ours)}} & \textbf{10.23} & 0.35 & \textbf{12.53} & 0.94 & \textbf{0.025}{\tiny$\,\pm$.002} & 0.103{\tiny$\,\pm$.012} & 0.156{\tiny$\,\pm$.002} & \textbf{1.000}{\tiny$\,\pm$.000} & \multicolumn{1}{>{\columncolor{oursrow}[\tabcolsep][0pt]}c@{}}{\textbf{0.000}{\tiny$\,\pm$.000}} \\
SIR & 10.33 & 0.38 & 12.57 & 0.92 & \textbf{0.024}{\tiny$\,\pm$.001} & \textbf{0.082}{\tiny$\,\pm$.002} & \textbf{0.151}{\tiny$\,\pm$.001} & \textbf{1.000}{\tiny$\,\pm$.000} & \textbf{0.000}{\tiny$\,\pm$.000} \\
MALA & 31.38 & 1.27 & 37.40 & 1.91 & 0.587 & 0.926 & 0.980 & \textbf{1.000} & \textbf{0.000} \\
\addlinespace[2pt]
\multicolumn{10}{@{}l}{\textit{RDM of RCG}} \\
\textit{IS reference} & \textit{12.47} & \textit{1.02} & \textit{14.75} & \textit{1.45} & \textit{0.024{\tiny$\,\pm$.002}} & \textit{0.088{\tiny$\,\pm$.012}} & \textit{0.152{\tiny$\,\pm$.002}} & \textit{1.000{\tiny$\,\pm$.000}} & \textit{0.060{\tiny$\,\pm$.000}} \\
DPS, $\zeta\!=\!0.1$ & 31.26 & 0.98 & 37.19 & 1.65 & 0.572{\tiny$\,\pm$.001} & 0.928{\tiny$\,\pm$.006} & 0.948{\tiny$\,\pm$.001} & \textbf{1.000}{\tiny$\,\pm$.000} & \textbf{0.001}{\tiny$\,\pm$.001} \\
DPS, $\zeta\!=\!0.3$ & 27.22 & 1.18 & 32.95 & 1.83 & 0.518{\tiny$\,\pm$.001} & 0.876{\tiny$\,\pm$.008} & 0.804{\tiny$\,\pm$.002} & \textbf{1.000}{\tiny$\,\pm$.000} & 0.002{\tiny$\,\pm$.000} \\
DPS, $\zeta\!=\!1$ & 11.60 & 0.26 & 14.82 & 0.88 & 0.133{\tiny$\,\pm$.000} & 0.524{\tiny$\,\pm$.037} & 0.265{\tiny$\,\pm$.000} & \textbf{1.000}{\tiny$\,\pm$.000} & 0.028{\tiny$\,\pm$.001} \\
DPS, $\zeta\!=\!3$ & 18.42 & 4.10 & 18.74 & 4.45 & 0.190{\tiny$\,\pm$.002} & 0.393{\tiny$\,\pm$.005} & 0.250{\tiny$\,\pm$.003} & \textbf{1.000}{\tiny$\,\pm$.000} & 0.061{\tiny$\,\pm$.001} \\
TDS & 12.53 & 0.58 & 15.16 & 1.07 & 0.095{\tiny$\,\pm$.003} & 0.536{\tiny$\,\pm$.060} & 0.244{\tiny$\,\pm$.006} & 0.992{\tiny$\,\pm$.001} & 0.065{\tiny$\,\pm$.004} \\
DAS & 12.26 & 0.43 & 14.72 & 0.91 & 0.057{\tiny$\,\pm$.003} & 0.288{\tiny$\,\pm$.086} & 0.193{\tiny$\,\pm$.002} & 0.990{\tiny$\,\pm$.001} & 0.079{\tiny$\,\pm$.003} \\
ABMS, $w\!=\!0.025$ & 25.45 & 0.49 & 30.95 & 1.24 & 0.497{\tiny$\,\pm$.002} & 0.850{\tiny$\,\pm$.019} & 0.799{\tiny$\,\pm$.002} & \textbf{1.000}{\tiny$\,\pm$.000} & 0.002{\tiny$\,\pm$.000} \\
ABMS, $w\!=\!0.05$ & 14.51 & 1.67 & 16.42 & 2.06 & 0.112{\tiny$\,\pm$.000} & 0.428{\tiny$\,\pm$.033} & 0.325{\tiny$\,\pm$.003} & \textbf{1.000}{\tiny$\,\pm$.000} & 0.051{\tiny$\,\pm$.001} \\
ABMS, $w\!=\!0.1$ & 29.71 & 6.18 & 28.83 & 6.24 & 0.296{\tiny$\,\pm$.001} & 0.662{\tiny$\,\pm$.022} & 0.309{\tiny$\,\pm$.001} & \textbf{1.000}{\tiny$\,\pm$.000} & 0.100{\tiny$\,\pm$.001} \\
ABMS, $w\!=\!0.2$ & 33.55 & 6.31 & 32.43 & 6.32 & 0.341{\tiny$\,\pm$.001} & 0.780{\tiny$\,\pm$.004} & 0.324{\tiny$\,\pm$.001} & \textbf{1.000}{\tiny$\,\pm$.000} & 0.096{\tiny$\,\pm$.001} \\
ABMS, $w\!=\!0.4$ & 34.53 & 5.83 & 33.53 & 5.86 & 0.353{\tiny$\,\pm$.001} & 0.803{\tiny$\,\pm$.000} & 0.329{\tiny$\,\pm$.001} & \textbf{1.000}{\tiny$\,\pm$.000} & 0.078{\tiny$\,\pm$.002} \\
ABMS, $w\!=\!0.8$ & 34.46 & 5.81 & 33.58 & 5.86 & 0.349{\tiny$\,\pm$.000} & 0.806{\tiny$\,\pm$.001} & 0.327{\tiny$\,\pm$.000} & \textbf{1.000}{\tiny$\,\pm$.000} & 0.054{\tiny$\,\pm$.001} \\
VA-SALD, $r\!=\!1$ & 21.43 & 1.40 & 26.55 & 2.07 & 0.421{\tiny$\,\pm$.003} & 0.797{\tiny$\,\pm$.007} & 0.632{\tiny$\,\pm$.002} & \textbf{1.000}{\tiny$\,\pm$.000} & 0.004{\tiny$\,\pm$.000} \\
VA-SALD, $r\!=\!2$ & 16.96 & 0.43 & 21.45 & 1.17 & 0.331{\tiny$\,\pm$.001} & 0.682{\tiny$\,\pm$.019} & 0.514{\tiny$\,\pm$.004} & \textbf{1.000}{\tiny$\,\pm$.000} & 0.018{\tiny$\,\pm$.000} \\
VA-SALD, $r\!=\!4$ & 14.17 & \textbf{0.21} & 18.12 & \textbf{0.78} & 0.250{\tiny$\,\pm$.001} & 0.574{\tiny$\,\pm$.021} & 0.415{\tiny$\,\pm$.002} & \textbf{1.000}{\tiny$\,\pm$.000} & 0.056{\tiny$\,\pm$.000} \\
VA-SALD, $r\!=\!8$ & 13.55 & 0.63 & 16.80 & 1.07 & 0.179{\tiny$\,\pm$.004} & 0.479{\tiny$\,\pm$.032} & 0.347{\tiny$\,\pm$.004} & \textbf{1.000}{\tiny$\,\pm$.000} & 0.086{\tiny$\,\pm$.004} \\
VA-SALD, $r\!=\!16$ & 15.02 & 1.34 & 18.07 & 1.79 & 0.128{\tiny$\,\pm$.005} & 0.373{\tiny$\,\pm$.027} & 0.303{\tiny$\,\pm$.005} & \textbf{1.000}{\tiny$\,\pm$.000} & 0.103{\tiny$\,\pm$.002} \\
\midrule
\multicolumn{10}{@{}l}{\textbf{$\gamma=4$}} \\
\multicolumn{10}{@{}l}{\textit{Training-free prior of \method}} \\
\textit{IS reference} & \textit{15.90} & \textit{2.30} & \textit{15.68} & \textit{2.51} & \textit{0.008{\tiny$\,\pm$.000}} & \textit{0.048{\tiny$\,\pm$.020}} & \textit{0.010{\tiny$\,\pm$.001}} & \textit{1.000{\tiny$\,\pm$.000}} & \textit{0.000{\tiny$\,\pm$.000}} \\
\rowcolor{oursrow}\multicolumn{1}{@{}>{\columncolor{oursrow}[0pt][\tabcolsep]}l}{\textbf{\method{} (ours)}} & 15.85 & 2.25 & 15.72 & 2.60 & \textbf{0.008}{\tiny$\,\pm$.000} & \textbf{0.038}{\tiny$\,\pm$.013} & \textbf{0.010}{\tiny$\,\pm$.001} & \textbf{1.000}{\tiny$\,\pm$.000} & \multicolumn{1}{>{\columncolor{oursrow}[\tabcolsep][0pt]}c@{}}{\textbf{0.000}{\tiny$\,\pm$.000}} \\
SIR & 15.70 & 2.19 & 15.52 & 2.52 & \textbf{0.008}{\tiny$\,\pm$.001} & \textbf{0.038}{\tiny$\,\pm$.004} & \textbf{0.010}{\tiny$\,\pm$.001} & \textbf{1.000}{\tiny$\,\pm$.000} & \textbf{0.000}{\tiny$\,\pm$.000} \\
MALA & 31.67 & 1.02 & 37.63 & 1.76 & 0.847 & 0.995 & 0.998 & \textbf{1.000} & \textbf{0.000} \\
\addlinespace[2pt]
\multicolumn{10}{@{}l}{\textit{RDM of RCG}} \\
\textit{IS reference} & \textit{23.71} & \textit{5.60} & \textit{23.26} & \textit{5.74} & \textit{0.007{\tiny$\,\pm$.000}} & \textit{0.047{\tiny$\,\pm$.014}} & \textit{0.010{\tiny$\,\pm$.001}} & \textit{1.000{\tiny$\,\pm$.000}} & \textit{0.086{\tiny$\,\pm$.003}} \\
DPS, $\zeta\!=\!0.1$ & 24.23 & 1.19 & 29.68 & 2.01 & 0.728{\tiny$\,\pm$.004} & 0.929{\tiny$\,\pm$.002} & 0.853{\tiny$\,\pm$.006} & \textbf{1.000}{\tiny$\,\pm$.000} & 0.004{\tiny$\,\pm$.001} \\
DPS, $\zeta\!=\!0.3$ & \textbf{11.42} & 0.70 & \textbf{14.07} & 1.27 & 0.284{\tiny$\,\pm$.004} & 0.597{\tiny$\,\pm$.018} & 0.315{\tiny$\,\pm$.005} & \textbf{1.000}{\tiny$\,\pm$.000} & 0.037{\tiny$\,\pm$.001} \\
DPS, $\zeta\!=\!1$ & 20.91 & 5.32 & 20.75 & 5.49 & 0.032{\tiny$\,\pm$.001} & 0.203{\tiny$\,\pm$.014} & 0.030{\tiny$\,\pm$.000} & \textbf{1.000}{\tiny$\,\pm$.000} & 0.072{\tiny$\,\pm$.002} \\
DPS, $\zeta\!=\!3$ & 26.10 & 6.55 & 25.07 & 6.59 & 0.046{\tiny$\,\pm$.001} & 0.192{\tiny$\,\pm$.016} & 0.028{\tiny$\,\pm$.000} & \textbf{1.000}{\tiny$\,\pm$.000} & 0.089{\tiny$\,\pm$.001} \\
TDS & 26.50 & 6.99 & 26.02 & 7.17 & 0.021{\tiny$\,\pm$.001} & 0.185{\tiny$\,\pm$.011} & 0.019{\tiny$\,\pm$.002} & 0.993{\tiny$\,\pm$.001} & 0.104{\tiny$\,\pm$.003} \\
DAS & 24.23 & 5.64 & 23.75 & 5.86 & 0.017{\tiny$\,\pm$.001} & 0.136{\tiny$\,\pm$.021} & 0.015{\tiny$\,\pm$.002} & 0.991{\tiny$\,\pm$.001} & 0.104{\tiny$\,\pm$.006} \\
ABMS, $w\!=\!0.025$ & 25.45 & \textbf{0.49} & 30.95 & \textbf{1.24} & 0.753{\tiny$\,\pm$.003} & 0.954{\tiny$\,\pm$.006} & 0.887{\tiny$\,\pm$.003} & \textbf{1.000}{\tiny$\,\pm$.000} & 0.002{\tiny$\,\pm$.000} \\
ABMS, $w\!=\!0.05$ & 14.51 & 1.67 & 16.42 & 2.06 & 0.266{\tiny$\,\pm$.005} & 0.638{\tiny$\,\pm$.007} & 0.341{\tiny$\,\pm$.004} & \textbf{1.000}{\tiny$\,\pm$.000} & 0.054{\tiny$\,\pm$.001} \\
ABMS, $w\!=\!0.1$ & 29.71 & 6.18 & 28.83 & 6.24 & 0.062{\tiny$\,\pm$.000} & 0.225{\tiny$\,\pm$.008} & 0.049{\tiny$\,\pm$.001} & \textbf{1.000}{\tiny$\,\pm$.000} & 0.106{\tiny$\,\pm$.001} \\
ABMS, $w\!=\!0.2$ & 33.55 & 6.31 & 32.43 & 6.32 & 0.091{\tiny$\,\pm$.000} & 0.298{\tiny$\,\pm$.016} & 0.039{\tiny$\,\pm$.001} & \textbf{1.000}{\tiny$\,\pm$.000} & 0.102{\tiny$\,\pm$.002} \\
ABMS, $w\!=\!0.4$ & 34.53 & 5.83 & 33.53 & 5.86 & 0.101{\tiny$\,\pm$.000} & 0.338{\tiny$\,\pm$.006} & 0.041{\tiny$\,\pm$.001} & \textbf{1.000}{\tiny$\,\pm$.000} & 0.083{\tiny$\,\pm$.002} \\
ABMS, $w\!=\!0.8$ & 34.46 & 5.81 & 33.58 & 5.86 & 0.097{\tiny$\,\pm$.000} & 0.302{\tiny$\,\pm$.004} & 0.040{\tiny$\,\pm$.001} & \textbf{1.000}{\tiny$\,\pm$.000} & 0.058{\tiny$\,\pm$.002} \\
VA-SALD, $r\!=\!1$ & 14.97 & 2.56 & 16.22 & 2.98 & 0.125{\tiny$\,\pm$.001} & 0.428{\tiny$\,\pm$.037} & 0.131{\tiny$\,\pm$.001} & \textbf{1.000}{\tiny$\,\pm$.000} & 0.041{\tiny$\,\pm$.000} \\
VA-SALD, $r\!=\!2$ & 19.40 & 4.70 & 19.91 & 5.02 & 0.071{\tiny$\,\pm$.001} & 0.320{\tiny$\,\pm$.020} & 0.083{\tiny$\,\pm$.001} & \textbf{1.000}{\tiny$\,\pm$.000} & 0.095{\tiny$\,\pm$.001} \\
VA-SALD, $r\!=\!4$ & 22.85 & 5.77 & 23.04 & 5.96 & 0.053{\tiny$\,\pm$.000} & 0.331{\tiny$\,\pm$.011} & 0.071{\tiny$\,\pm$.002} & \textbf{1.000}{\tiny$\,\pm$.000} & 0.176{\tiny$\,\pm$.002} \\
VA-SALD, $r\!=\!8$ & 24.26 & 5.51 & 24.53 & 5.64 & 0.056{\tiny$\,\pm$.002} & 0.300{\tiny$\,\pm$.017} & 0.078{\tiny$\,\pm$.002} & \textbf{1.000}{\tiny$\,\pm$.000} & 0.190{\tiny$\,\pm$.003} \\
VA-SALD, $r\!=\!16$ & 24.59 & 4.78 & 25.06 & 4.97 & 0.078{\tiny$\,\pm$.002} & 0.361{\tiny$\,\pm$.004} & 0.106{\tiny$\,\pm$.002} & \textbf{1.000}{\tiny$\,\pm$.000} & 0.178{\tiny$\,\pm$.001} \\
\bottomrule
\end{tabular}
\end{table*}

\begin{figure*}[t]
\centering
\footnotesize
\makebox[0.86in][r]{\parbox[c]{0.86in}{\raggedleft \textbf{\method{} (ours)}\\[1pt]{\scriptsize $\gamma = 1$, err.\ 0.045}}}\hspace{5pt}\raisebox{-0.5\height}{\includegraphics[width=\dimexpr\textwidth-0.86in-5pt\relax]{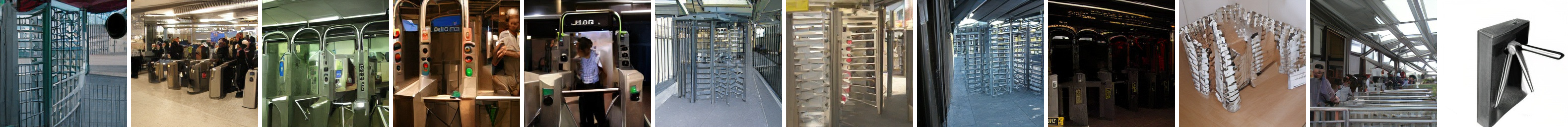}}\\[3pt]
\makebox[0.86in][r]{\parbox[c]{0.86in}{\raggedleft DPS\\[1pt]{\scriptsize $\zeta = 1$, err.\ 0.538}}}\hspace{5pt}\raisebox{-0.5\height}{\includegraphics[width=\dimexpr\textwidth-0.86in-5pt\relax]{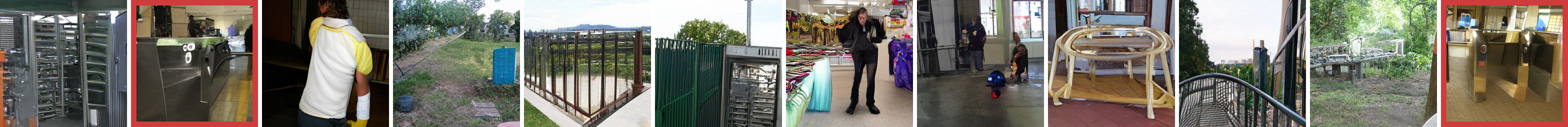}}\\[3pt]
\makebox[0.86in][r]{\parbox[c]{0.86in}{\raggedleft TDS\\[1pt]{\scriptsize $\gamma = 1$, err.\ 0.285}}}\hspace{5pt}\raisebox{-0.5\height}{\includegraphics[width=\dimexpr\textwidth-0.86in-5pt\relax]{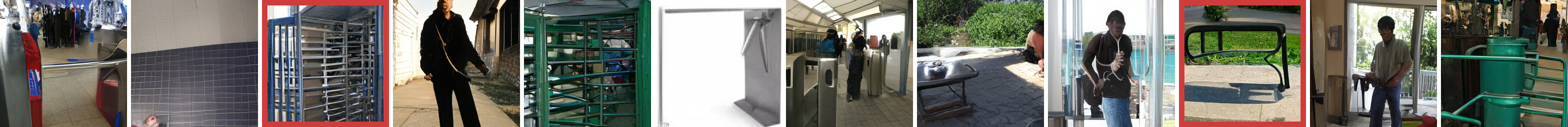}}\\[3pt]
\makebox[0.86in][r]{\parbox[c]{0.86in}{\raggedleft DAS\\[1pt]{\scriptsize $\gamma = 1$, err.\ 0.292}}}\hspace{5pt}\raisebox{-0.5\height}{\includegraphics[width=\dimexpr\textwidth-0.86in-5pt\relax]{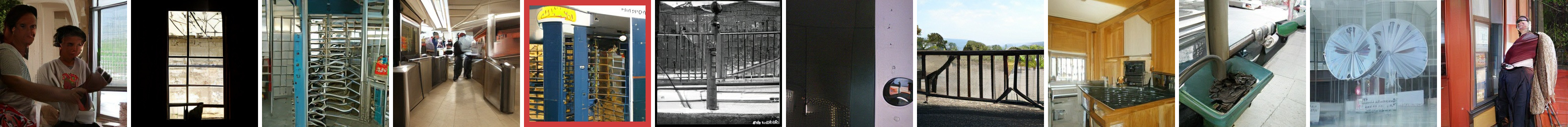}}\\[3pt]
\makebox[0.86in][r]{\parbox[c]{0.86in}{\raggedleft ABMS\\[1pt]{\scriptsize $w = 0.05$, err.\ 0.452}}}\hspace{5pt}\raisebox{-0.5\height}{\includegraphics[width=\dimexpr\textwidth-0.86in-5pt\relax]{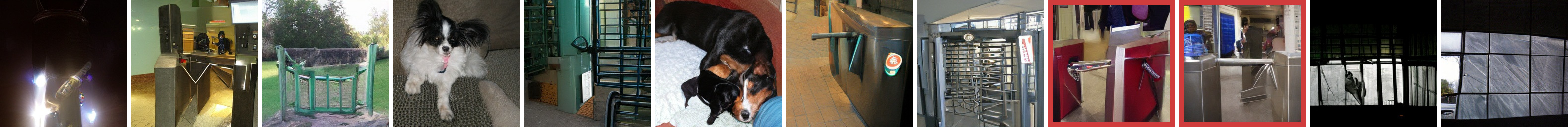}}\\[3pt]
\makebox[0.86in][r]{\parbox[c]{0.86in}{\raggedleft VA-SALD\\[1pt]{\scriptsize $r = 16$, err.\ 0.374}}}\hspace{5pt}\raisebox{-0.5\height}{\includegraphics[width=\dimexpr\textwidth-0.86in-5pt\relax]{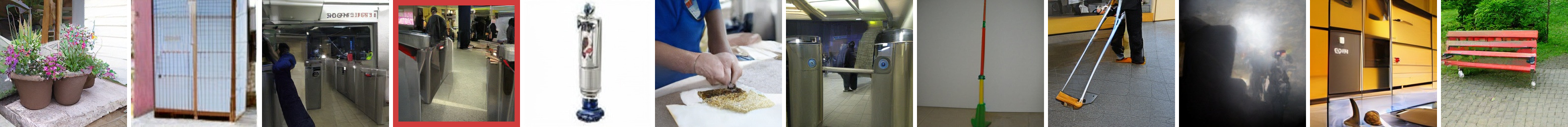}}
\caption{\textbf{Class ``turnstile'' on ImageNet at $\gamma=1$}, the class on which the guided samplers of
\cref{tab:inet_class} err most. Each row shows the first 12 samples of the sampler in a random order, by the same rule
for all samplers. \flagred{Red frame}: the sample has a near-duplicate among the
sampler's samples for this class. Error of the posterior mean of $p(c\,|\,y)$ on this class, for the first seed
(\cref{tab:inet_class_full} gives means over three seeds).}
\label{fig:inet_class}
\end{figure*}

\begin{figure*}[p]
\centering
\footnotesize
{\itshape Class ``trilobite''}\\[2pt]
\makebox[0.80in][r]{\textbf{\method{} (ours)}}\hspace{5pt}\raisebox{-0.5\height}{\includegraphics[width=0.85\dimexpr\textwidth-0.80in-5pt\relax]{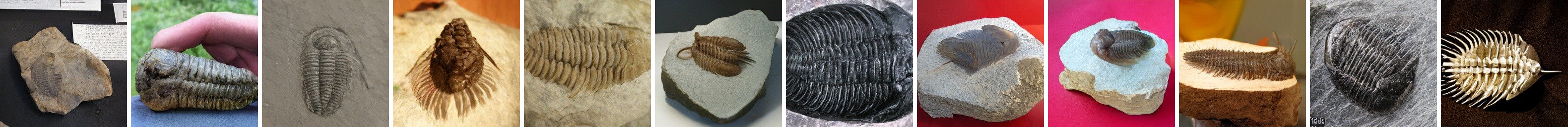}}\\[1pt]
\makebox[0.80in][r]{DPS}\hspace{5pt}\raisebox{-0.5\height}{\includegraphics[width=0.85\dimexpr\textwidth-0.80in-5pt\relax]{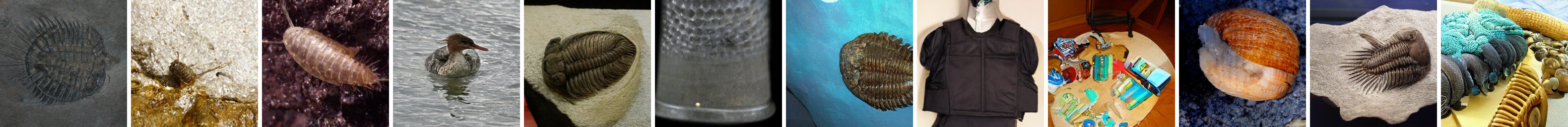}}\\[1pt]
\makebox[0.80in][r]{TDS}\hspace{5pt}\raisebox{-0.5\height}{\includegraphics[width=0.85\dimexpr\textwidth-0.80in-5pt\relax]{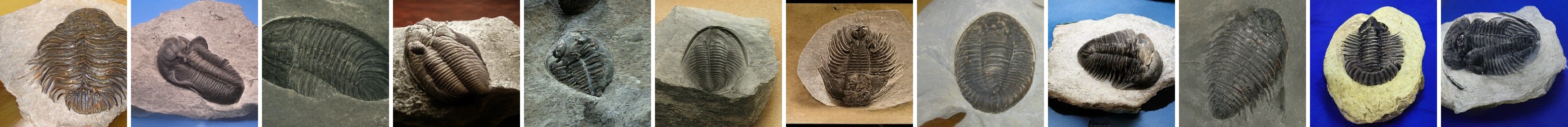}}\\[1pt]
\makebox[0.80in][r]{DAS}\hspace{5pt}\raisebox{-0.5\height}{\includegraphics[width=0.85\dimexpr\textwidth-0.80in-5pt\relax]{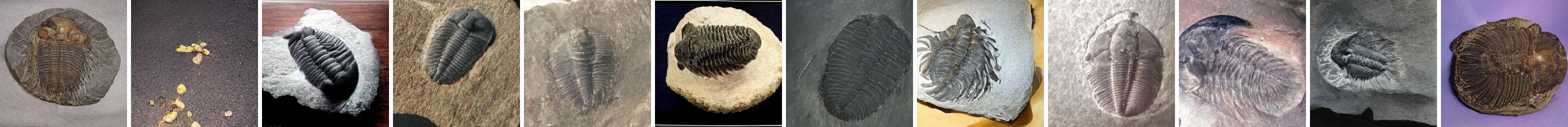}}\\[1pt]
\makebox[0.80in][r]{ABMS}\hspace{5pt}\raisebox{-0.5\height}{\includegraphics[width=0.85\dimexpr\textwidth-0.80in-5pt\relax]{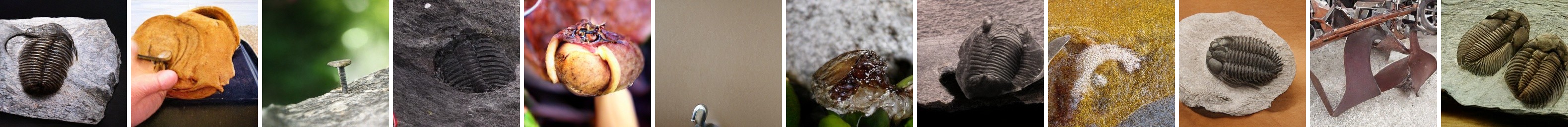}}\\[1pt]
\makebox[0.80in][r]{VA-SALD}\hspace{5pt}\raisebox{-0.5\height}{\includegraphics[width=0.85\dimexpr\textwidth-0.80in-5pt\relax]{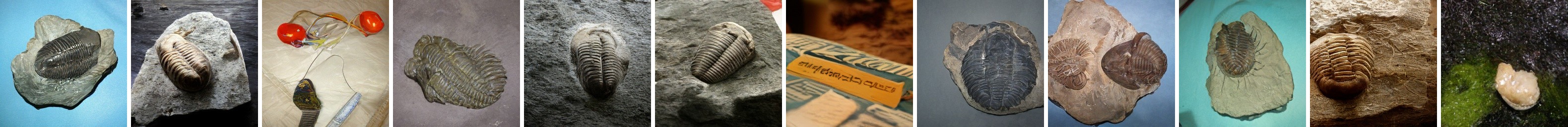}}\\[1pt]
\vspace{4pt}
{\itshape Class ``carpenter's plane''}\\[2pt]
\makebox[0.80in][r]{\textbf{\method{} (ours)}}\hspace{5pt}\raisebox{-0.5\height}{\includegraphics[width=0.85\dimexpr\textwidth-0.80in-5pt\relax]{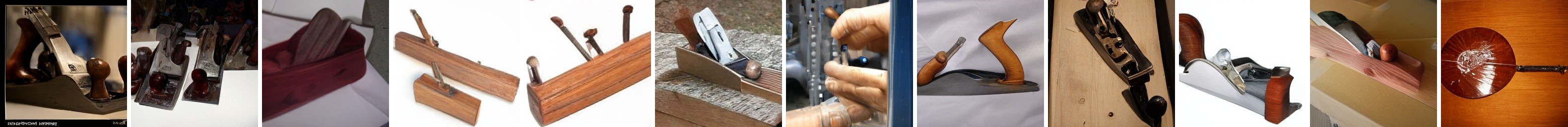}}\\[1pt]
\makebox[0.80in][r]{DPS}\hspace{5pt}\raisebox{-0.5\height}{\includegraphics[width=0.85\dimexpr\textwidth-0.80in-5pt\relax]{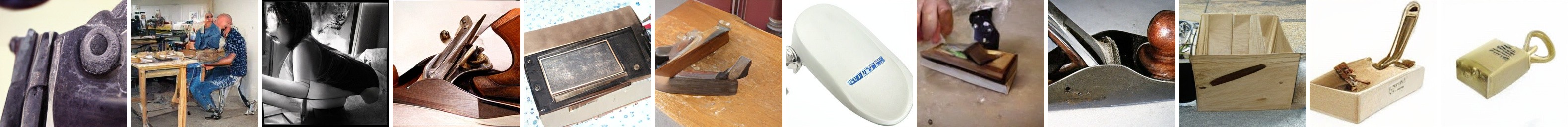}}\\[1pt]
\makebox[0.80in][r]{TDS}\hspace{5pt}\raisebox{-0.5\height}{\includegraphics[width=0.85\dimexpr\textwidth-0.80in-5pt\relax]{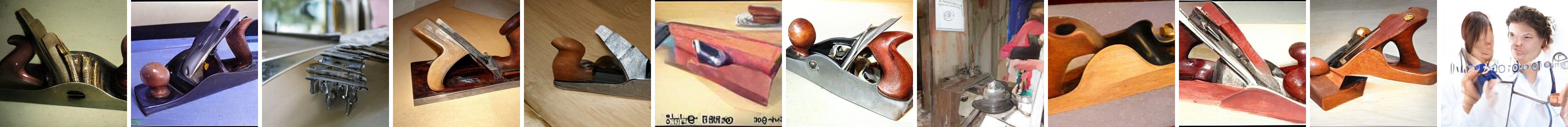}}\\[1pt]
\makebox[0.80in][r]{DAS}\hspace{5pt}\raisebox{-0.5\height}{\includegraphics[width=0.85\dimexpr\textwidth-0.80in-5pt\relax]{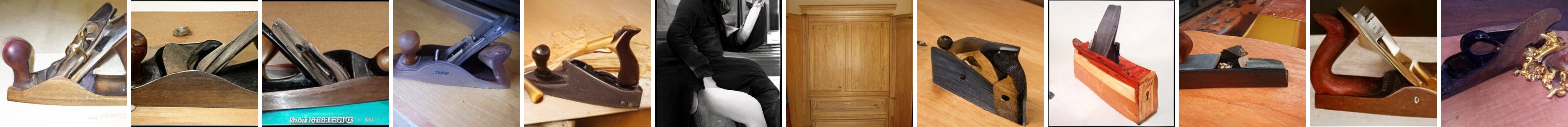}}\\[1pt]
\makebox[0.80in][r]{ABMS}\hspace{5pt}\raisebox{-0.5\height}{\includegraphics[width=0.85\dimexpr\textwidth-0.80in-5pt\relax]{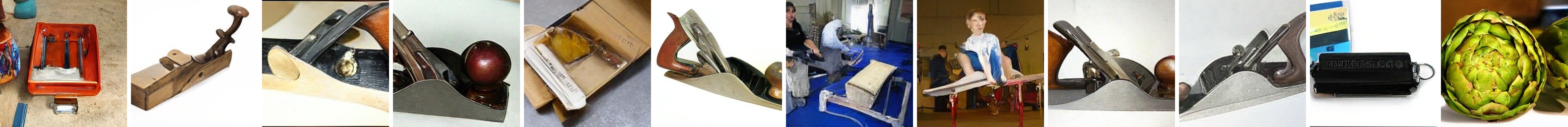}}\\[1pt]
\makebox[0.80in][r]{VA-SALD}\hspace{5pt}\raisebox{-0.5\height}{\includegraphics[width=0.85\dimexpr\textwidth-0.80in-5pt\relax]{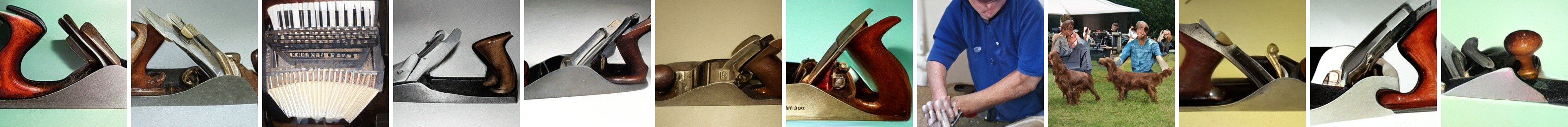}}\\[1pt]
\vspace{4pt}
{\itshape Class ``prayer rug''}\\[2pt]
\makebox[0.80in][r]{\textbf{\method{} (ours)}}\hspace{5pt}\raisebox{-0.5\height}{\includegraphics[width=0.85\dimexpr\textwidth-0.80in-5pt\relax]{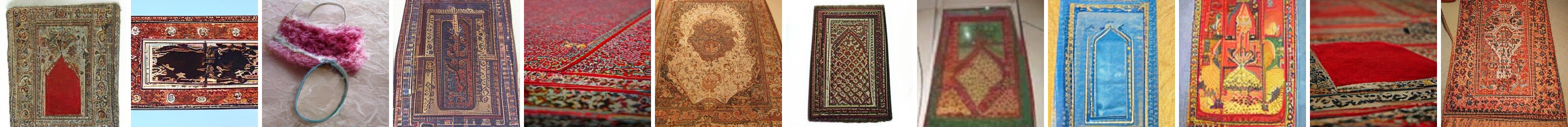}}\\[1pt]
\makebox[0.80in][r]{DPS}\hspace{5pt}\raisebox{-0.5\height}{\includegraphics[width=0.85\dimexpr\textwidth-0.80in-5pt\relax]{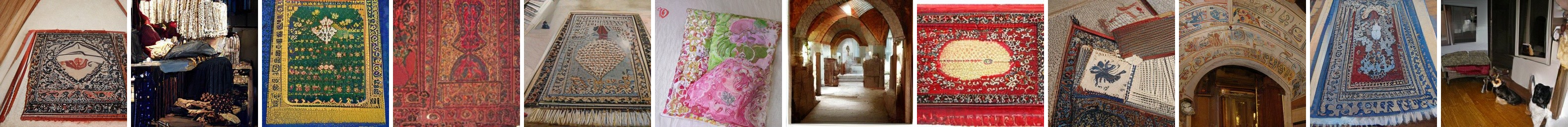}}\\[1pt]
\makebox[0.80in][r]{TDS}\hspace{5pt}\raisebox{-0.5\height}{\includegraphics[width=0.85\dimexpr\textwidth-0.80in-5pt\relax]{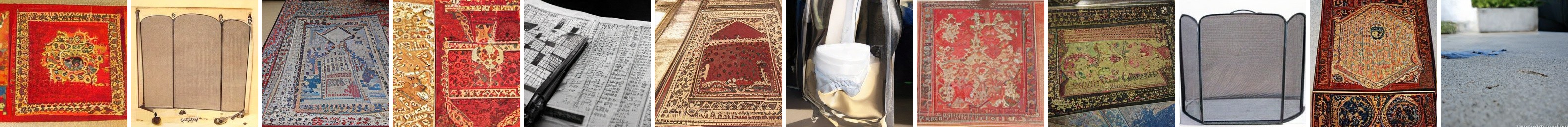}}\\[1pt]
\makebox[0.80in][r]{DAS}\hspace{5pt}\raisebox{-0.5\height}{\includegraphics[width=0.85\dimexpr\textwidth-0.80in-5pt\relax]{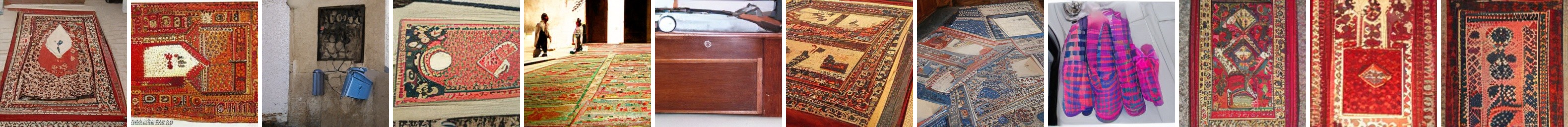}}\\[1pt]
\makebox[0.80in][r]{ABMS}\hspace{5pt}\raisebox{-0.5\height}{\includegraphics[width=0.85\dimexpr\textwidth-0.80in-5pt\relax]{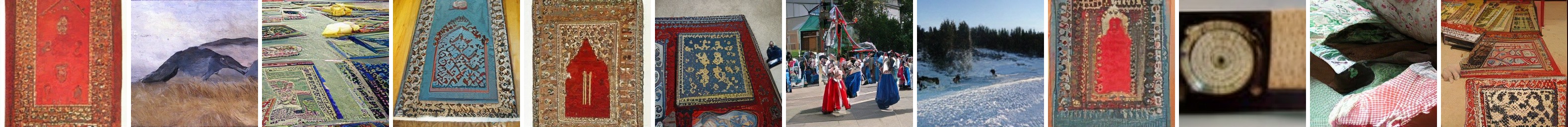}}\\[1pt]
\makebox[0.80in][r]{VA-SALD}\hspace{5pt}\raisebox{-0.5\height}{\includegraphics[width=0.85\dimexpr\textwidth-0.80in-5pt\relax]{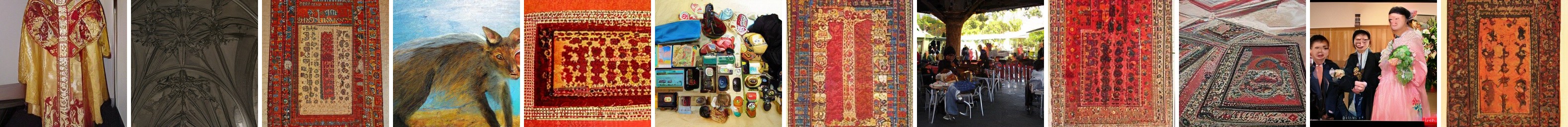}}\\[1pt]
\caption{\textbf{Class conditioning on ImageNet, further classes} at $\gamma=1$: three of the seven classes on which the guided samplers err most. \method{}, DPS ($\zeta=1$), TDS, DAS, ABMS ($w=0.05$) and VA-SALD ($r=16$). Each row shows the first 12 samples of the sampler for the class, in the fixed random order of \cref{fig:inet_class}.}
\label{fig:inet_class_app}
\end{figure*}

\paragraph{ImageNet.} We condition on 100 classes, drawn at random from the 1000 classes of ImageNet with a fixed
seed, while the prior still covers all 1000 classes. The likelihood is $p(c\,|\,y)^\gamma$ with $\gamma\in\{1,4\}$, and the
classifier is an ensemble of five residual MLPs with two blocks of width 256 and a 1000-way softmax on the 255
coordinates, trained on the labelled training representations. On 1\% of them held out, its top-1 accuracy is 0.732,
its top-5 accuracy 0.907 and its expected calibration error 0.011. Every sampler outputs 100 samples per class and
seed, and every sampler except MALA is run with three seeds. The IS references are reliable for all 100 classes at
$\gamma=1$ under both priors, and at $\gamma=4$ for 95 classes under the prior of \method{} and
94 under the RDM. The latent metrics of a sampler average over the classes that are reliable for its
prior. ABMS has no exponent, so each of its runs is compared with the IS references at both values of $\gamma$. FID
and KID pool the 10{,}000 samples of the 100 classes from the first seed and compare them with the 5000 validation
images of these classes, either real (subscript r) or decoded from their representations. The error on a class is the
absolute difference between the mean of $p(c\,|\,y)$ over the samples and that of the IS reference. The class TV is the
total variation between the histograms of the classifier's most probable class over the samples and under the IS reference. The near-duplicate rate is the share of samples whose nearest other sample of the same class lies closer
than the copy threshold of \cref{app:exp-data}.

\Cref{tab:inet_class_full} gives every sampler and strength, and three points complete \cref{tab:inet_class}. First,
\method{} agrees with its IS reference in every metric. Its worst class errs by 0.103 at $\gamma=1$ and
0.038 at $\gamma=4$, against up to 0.536 and 0.331 for the guided
samplers of \cref{tab:inet_class}. SIR agrees equally well. Its weakness, repeated samples, appears when the posterior
is narrow compared with the pool of starting samples, as for the attributes on CelebA-HQ. MALA errs by
0.587 and 0.847, with FID$_\mathrm{r}$ 37.40 and 37.63, because its
chains stay in the classes of their starting points. Second, no strength of DPS or ABMS and no slowdown of
VA-SALD reaches the error of \method{}: their smallest errors are 0.133, 0.112 and
0.128 at $\gamma=1$ and 0.032, 0.062 and 0.053 at $\gamma=4$,
against 0.025 and 0.008 for \method{}. Their weak strengths give a low FID because they hardly
condition. DPS with $\zeta=0.3$ at $\gamma=4$, for example, has FID$_\mathrm{r}$
14.07 but an error of 0.284. A low KID does not indicate an accurate posterior either:
VA-SALD with $r=4$ at $\gamma=1$ has KID$_\mathrm{r}$ 0.78 but an error of
0.250, 10 times that of \method{}. Third,
near-duplicates come partly from the RDM itself: its IS reference has near-duplicate rates of 0.060 at
$\gamma=1$ and 0.086 at $\gamma=4$, and the guided samplers of \cref{tab:inet_class} have
0.028 to 0.176. The samples of \method{}, of SIR and of the IS reference for the \method{} prior have none, and no sample of any sampler is closer to a training representation than the copy threshold.

Part of the difference in FID$_\mathrm{r}$ between the two groups of samplers lies in the priors, as their IS references in \cref{tab:inet_class} show. We therefore also compare the two priors without conditioning, in three
independent runs each. Every run of \method{} has its own frozen draws and seeds, with $K$ set by the same rule, and
every run of the RDM uses its stochastic DDIM sampler. The first run of \method{} is the prior that we condition. Each
run gives $10^4$ samples, which are decoded as in \cref{app:exp-data}. Against the 50{,}000 real validation images, the
prior of \method{} has FID$_\mathrm{r}$ 6.48 $\pm$ 0.08 and KID$_\mathrm{r}$ ($\times10^3$) 1.11 $\pm$ 0.13,
against 7.31 $\pm$ 0.06 and 1.59 $\pm$ 0.14 for the RDM. Against the first 10{,}000 validation representations,
decoded, it has FID 7.75 $\pm$ 0.07 and KID ($\times10^3$) 0.41 $\pm$ 0.15, against 8.37 $\pm$ 0.09 and
0.91 $\pm$ 0.17. The training-free prior is thus better than the trained model on all four metrics.

\Cref{fig:inet_class} shows the first 12 samples of every sampler on the class of \cref{fig:inet}a, in a
random order, with the error of each sampler on this class. \Cref{fig:inet_class_app} shows three further classes under the same rule, without frames. The
samples of \method{} show the class in varied scenes, poses and styles, whereas DPS and ABMS often produce other
objects, such as a duck, a vest and a thimble for ``trilobite'', and VA-SALD a wedding couple and a market stall for
``prayer rug''.

\subsection{Text-Prompt Conditioning}\label{app:exp-text}

\paragraph{Likelihood.} The likelihood of a prompt $c$ is computed from the embeddings of the Perception Encoder
PE-Core-bigG \citep{bolya2025perception} and raised to the power $\gamma$. The image embedding of a code is known only
after decoding, so a network predicts it from the code. On both datasets this network is an ensemble of five residual
MLPs. On CelebA-HQ it is trained on the training codes and $5\times10^4$ samples of the \method{} prior, each paired with the embedding
of its decoded image, and its mean cosine similarity with the true embeddings is 0.943 on held-out codes and 0.949 on
held-out prior samples. On ImageNet it is trained on about 200{,}000 training representations, 200 per class, paired
with the embeddings of their real images, and on $5\times10^4$ samples of the \method{} prior, paired with the embeddings
of their decoded images. On 3000 held-out decoded prior samples, its mean cosine similarity with the true embeddings is 0.851. On
CelebA-HQ, with $g(y)$ the predicted embedding, the likelihood is the zero-shot score
\[
  p(c\,|\,y)=\mathrm{sigmoid}\big(s\,[\cos(g(y),t_c)-\cos(g(y),t_0)]\big).
\]
Here $t_c$ is the normalised average of the PE text embeddings of the prompt in three templates (``a photo of \{\}.'',
``a close-up photo of \{\}.'' and ``a portrait of \{\}.''), $t_0$ is the same for ``a person'', and $s$ is the logit
scale of the model. On ImageNet, the zero-shot score recognises the object that a prompt names but hardly its relation
to the scene, such as a bird \emph{near water}. The likelihood there is a linear probe on the predicted embedding $\hat
g(y)$, normalised to unit length,
\[
  p(c\,|\,y)=\mathrm{sigmoid}\big(w_c^\top\hat g(y)+b_c\big).
\]
The probe starts from the zero-shot direction $d_c=s\,(t_c-t_0)$, where $t_c$ now uses the templates ``a photo of
\{\}.'', ``a good photo of \{\}.'' and ``an image of \{\}.'' and $t_0$ the prompt ``a photo.'', and sets
$w_c=a_c\,d_c+v_c$, with a free scale $a_c$ and a ridge penalty on the correction $v_c$. It is fitted by weighted
logistic regression on the predicted embeddings, with the judge's answers as labels, on 5000 of these decoded prior
samples: the 2500 with the highest zero-shot score and 2500 drawn uniformly, weighted by the inverse of their
probability of selection so that the fit represents the prior. The penalty is chosen by five-fold cross-validation.
With an infinite penalty, the probe is the zero-shot score with a fitted scale and offset. On each dataset, every
sampler uses the same likelihood.

\paragraph{Prompts and judge.} The judge is Qwen3-VL-8B-Instruct \citep{bai2025qwen3vl}. It answers yes-or-no
questions about a decoded image, and the probability of its answer is read from its output. On CelebA-HQ, the nine
prompts combine CelebA attributes, so that every prompt can be checked against labels: a woman wearing lipstick, a
smiling woman, a person wearing a hat, an old man, a man wearing a hat, a man wearing eyeglasses, a smiling man, a woman
with black hair, and a young woman. For every attribute that a prompt names, the judge is asked a question such as ``Is
the person smiling?'' or ``Is the person a man?'', and a sample passes if every named attribute is answered in its
favour with probability above 0.5. On decoded held-out faces, the judge recognises the attributes of these prompts with
an AUROC between 0.91 and 0.99. On ImageNet, the seven prompts are ``a dog'', ``a close-up of an animal'', ``a boat on
the water'', ``a bird near water'', ``a dog indoors'', ``an insect on a plant'' and ``a fish in the water''. Each covers
several ImageNet classes, and they range from content that the judge finds in more than 10\% of the validation images,
such as ``a dog'', to content that it finds in fewer than 2\%, such as ``a fish in the water''. The judge is asked
``Does this image show \{prompt\}?'', and a sample passes if the probability of ``yes'' exceeds 0.5.

\paragraph{Metrics.} On CelebA-HQ every set has 3000 samples, of which 500 are decoded at random for all metrics, and on
ImageNet every set has 500 samples, all of which are decoded. KID compares the Inception features of the decoded
samples with those of images that satisfy the prompt: on CelebA-HQ the decoded held-out faces of the validation split
whose CelebA labels satisfy the prompt, and on ImageNet the real validation images that the judge finds to satisfy the
prompt, among 20 images per class. The near-duplicate rate is the share of samples that have a near-duplicate in the
same set. On CelebA-HQ, this is another sample with identity similarity above 0.333, the 99th percentile of the same
statistic in sets of 500 held-out faces, so that sets of real faces have a near-duplicate rate of about 0.01. On
ImageNet, it is another sample closer than the copy threshold of \cref{app:exp-data}, as for the classes. The similarity
of a set is the mean similarity of two of its samples: their identity similarity on CelebA-HQ and the cosine
similarity of their representations on ImageNet. On CelebA-HQ, the attribute error averages, over the CelebA attributes
that the prompt does not name, the absolute difference between their share among the samples and among the held-out
faces above, where both shares are given by logistic classifiers on CLIP ViT-L/14 image embeddings
\citep{radford2021learning} trained on CelebA labels. On ImageNet, the error is the absolute difference between the mean
of $p(c\,|\,y)$ over the samples and that of the IS reference, and the class TV is computed as for the classes.

\paragraph{Samplers.} The prior of \method{} is the target of the strictest copy-rate level on CelebA-HQ, the setting
$(0.6,1.5)$ with full kernel sums on the validation split, and the prior of \cref{app:exp-cond} on ImageNet. \method{}
conditions from $10^5$ replayed prior samples on CelebA-HQ and from $10^6$, with $10^4$ particles, on ImageNet. On
CelebA-HQ, \method{} uses $\gamma\in\{8,16,32,64,128\}$, TDS and DAS use $\gamma\in\{4,8,16,32,64\}$, VA-SALD uses $\gamma\in\{4,8,16,\dots,256\}$, and DPS uses
$\zeta\in\{0.1,0.3,1,3\}$ at $\gamma=16$. VA-SALD uses the slowdown chosen in the experiments
with known posteriors: $r=2$ on CelebA-HQ, which has the smallest mean error on the attribute events, and
$r=4$ on ImageNet, which has the smallest error on the classes at $\gamma=4$. On ImageNet, the level of \cref{tab:inet_text} is \method{} at
$\gamma=4$, chosen on three other prompts (``an animal outdoors'',
``a car on a road'' and ``a bird perched on a branch'') as the smallest $\gamma\in\{1,2,4,\dots,64\}$ at which the IS reference of \method{} passes 85\% of its samples on average. There, \method{} uses $\gamma\in\{2,4,8,16,32\}$,
TDS and DAS use $\gamma\in\{1,2,4,8,16\}$, VA-SALD with $r=4$ uses $\gamma\in\{1,2,4,\dots,64\}$, and DPS uses $\zeta\in\{0.1,0.3,1,3,10,30\}$ at $\gamma=4$. ABMS uses its six guidance rates, which take the role of $\gamma$, and on ImageNet its
errors are computed against the IS reference at $\gamma=4$. Three seeds are used for \method, TDS, DAS and VA-SALD at $\gamma=16$ on CelebA-HQ, and for the IS references, \method, SIR, TDS, DAS and VA-SALD at $\gamma=4$ on ImageNet, and the tables report their
means. All other settings are run once. A level of the pass rate is defined by a
setting of \method, and for each baseline we take the strength whose pass rate, averaged over the prompts, is closest
to that of \method.

\begin{table}[t]
\centering
\caption{\textbf{Text-prompt conditioning on CelebA-HQ at matched prompt adherence.} Means over 9 prompts, 500 decoded samples each. Pass: share of samples that satisfy the prompt, judged by Qwen3-VL-8B. At each level of the pass rate, every baseline is shown at its guidance strength whose pass rate is closest to \method's (VA-SALD with slowdown $r=2$). KID ($\times10^3$): against decoded held-out faces whose CelebA labels satisfy the prompt. Attr.: error in the attributes that the prompt does not name. Distinct: share of distinct samples. Near-dup.: share of samples that show the same person as another sample. Sim.: mean identity similarity of two samples; the posterior fixes it, so the best sampler is the one closest to the IS reference of the level (italics, for the prior of \method). \textbf{Bold}: best at each level.}
\label{tab:text}
\vskip 0.06in
\scriptsize
\setlength{\tabcolsep}{2.4pt}
\begin{tabular}{@{}lcccccc@{}}
\toprule
Sampler & Pass & KID$\downarrow$ & Attr.$\downarrow$ & Distinct$\uparrow$ & Near-dup.$\downarrow$ & Sim. \\
\midrule
\multicolumn{7}{@{}l}{\textit{Pass rate $\approx$ 0.95}} \\
\textit{IS reference, $\gamma\!=\!16$} & \textit{0.955} & \textit{3.75} & \textit{0.034} & \textit{1.000} & \textit{0.105} & \textit{0.016} \\
\rowcolor{oursrow}\multicolumn{1}{@{}>{\columncolor{oursrow}[0pt][\tabcolsep]}l}{\textbf{\method}, $\gamma\!=\!16$} & 0.956 & \textbf{3.91} & \textbf{0.035} & \textbf{1.000} & 0.090 & \multicolumn{1}{>{\columncolor{oursrow}[\tabcolsep][0pt]}c@{}}{\textbf{0.016}} \\
TDS, $\gamma\!=\!8$ & 0.954 & 12.80 & 0.057 & 0.852 & 0.161 & 0.043 \\
DAS, $\gamma\!=\!8$ & 0.943 & 11.18 & 0.049 & 0.894 & 0.129 & 0.038 \\
ABMS, $w\!=\!0.2$ & 0.950 & 35.36 & 0.072 & \textbf{1.000} & 0.234 & 0.059 \\
VA-SALD, $\gamma\!=\!16$ & 0.945 & 8.03 & 0.051 & \textbf{1.000} & \textbf{0.050} & 0.030 \\
\midrule
\multicolumn{7}{@{}l}{\textit{Pass rate $\approx$ 0.98}} \\
\textit{IS reference, $\gamma\!=\!64$} & \textit{0.984} & \textit{7.93} & \textit{0.042} & \textit{1.000} & \textit{0.155} & \textit{0.020} \\
\rowcolor{oursrow}\multicolumn{1}{@{}>{\columncolor{oursrow}[0pt][\tabcolsep]}l}{\textbf{\method}, $\gamma\!=\!64$} & 0.983 & \textbf{8.43} & \textbf{0.041} & \textbf{1.000} & 0.129 & \multicolumn{1}{>{\columncolor{oursrow}[\tabcolsep][0pt]}c@{}}{\textbf{0.020}} \\
TDS, $\gamma\!=\!16$ & 0.979 & 14.40 & 0.059 & 0.866 & 0.157 & 0.042 \\
DAS, $\gamma\!=\!32$ & 0.986 & 15.78 & 0.064 & 0.892 & 0.171 & 0.045 \\
ABMS, $w\!=\!0.4$ & 0.988 & 79.72 & 0.089 & \textbf{1.000} & 0.552 & 0.110 \\
VA-SALD, $\gamma\!=\!64$ & 0.980 & 13.66 & 0.056 & \textbf{1.000} & \textbf{0.069} & 0.034 \\
\midrule
\multicolumn{7}{@{}l}{\textit{Pass rate $\approx$ 0.99}} \\
\textit{IS reference, $\gamma\!=\!128$} & \textit{0.989} & \textit{11.04} & \textit{0.043} & \textit{0.993} & \textit{0.197} & \textit{0.022} \\
\rowcolor{oursrow}\multicolumn{1}{@{}>{\columncolor{oursrow}[0pt][\tabcolsep]}l}{\textbf{\method}, $\gamma\!=\!128$} & 0.992 & \textbf{10.31} & \textbf{0.043} & \textbf{1.000} & 0.166 & \multicolumn{1}{>{\columncolor{oursrow}[\tabcolsep][0pt]}c@{}}{\textbf{0.022}} \\
TDS, $\gamma\!=\!64$ & 0.991 & 19.91 & 0.069 & 0.920 & 0.191 & 0.048 \\
DAS, $\gamma\!=\!64$ & 0.995 & 20.78 & 0.067 & 0.871 & 0.204 & 0.048 \\
ABMS, $w\!=\!0.4$ & 0.988 & 79.72 & 0.089 & \textbf{1.000} & 0.552 & 0.110 \\
VA-SALD, $\gamma\!=\!256$ & 0.991 & 20.71 & 0.057 & \textbf{1.000} & \textbf{0.096} & 0.039 \\
\bottomrule
\end{tabular}
\end{table}

\begin{figure*}[t]
\centering
\footnotesize
\makebox[0.86in][r]{\parbox[c]{0.86in}{\raggedleft \textbf{\method{} (ours)}\\[1pt]{\scriptsize $\gamma = 16$, KID 1.5}}}\hspace{5pt}\raisebox{-0.5\height}{\includegraphics[width=\dimexpr\textwidth-0.86in-5pt\relax]{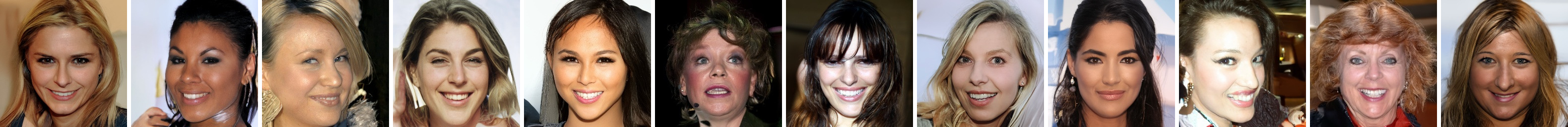}}\\[3pt]
\makebox[0.86in][r]{\parbox[c]{0.86in}{\raggedleft TDS\\[1pt]{\scriptsize $\gamma = 8$, KID 7.7}}}\hspace{5pt}\raisebox{-0.5\height}{\includegraphics[width=\dimexpr\textwidth-0.86in-5pt\relax]{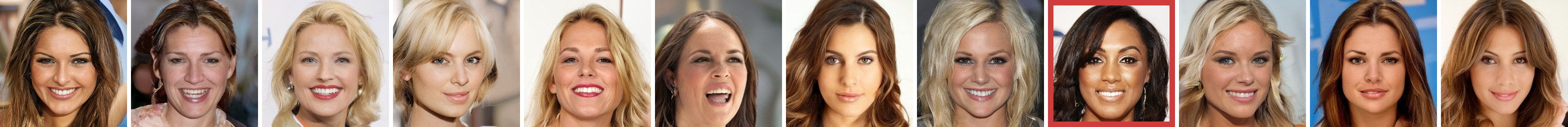}}\\[3pt]
\makebox[0.86in][r]{\parbox[c]{0.86in}{\raggedleft DAS\\[1pt]{\scriptsize $\gamma = 8$, KID 7.4}}}\hspace{5pt}\raisebox{-0.5\height}{\includegraphics[width=\dimexpr\textwidth-0.86in-5pt\relax]{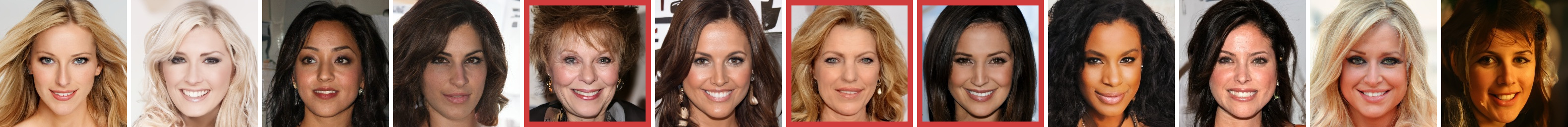}}\\[3pt]
\makebox[0.86in][r]{\parbox[c]{0.86in}{\raggedleft ABMS\\[1pt]{\scriptsize $w = 0.2$, KID 19.4}}}\hspace{5pt}\raisebox{-0.5\height}{\includegraphics[width=\dimexpr\textwidth-0.86in-5pt\relax]{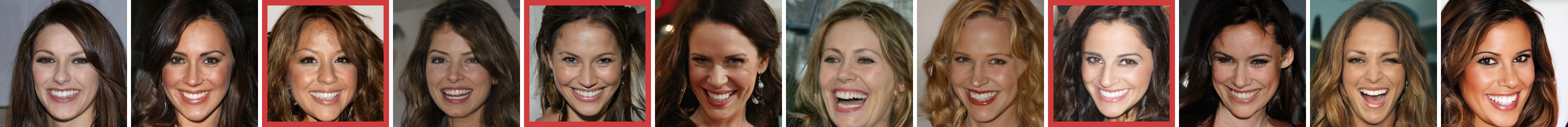}}\\[3pt]
\makebox[0.86in][r]{\parbox[c]{0.86in}{\raggedleft VA-SALD\\[1pt]{\scriptsize $\gamma = 16$, KID 4.7}}}\hspace{5pt}\raisebox{-0.5\height}{\includegraphics[width=\dimexpr\textwidth-0.86in-5pt\relax]{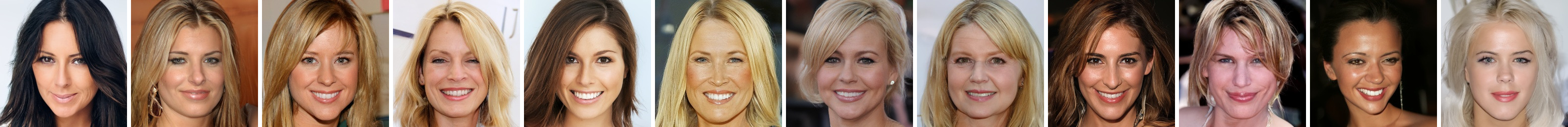}}
\caption{\textbf{``A smiling woman'' on CelebA-HQ at the pass-rate level $\approx$\,0.95 of \cref{tab:text}.} Each row shows the
first 12 samples of the sampler in a fixed random order, which is the same for all samplers. \flagred{Red frame}: the
sample has a near-duplicate among the sampler's 500 decoded samples. KID ($\times10^3$) of the sampler on this
prompt, for the first seed.}
\label{fig:text_samples}
\end{figure*}

\paragraph{Results at matched adherence.} \Cref{tab:text} gives the comparison of \cref{sec:exp-text} on CelebA-HQ. At
every level of the pass rate, \method{} also has the lowest error on the attributes that the prompt does not name, and
two of its samples are as similar in identity as two samples of its IS reference, whereas two samples of a guided
sampler are 1.7 to 5.5 times as similar. Its near-duplicate rate is that of its IS reference
(0.090 against 0.105 at $\gamma=16$): the posterior itself contains look-alike faces, and no sample of
\method{} is a copy of another. VA-SALD has fewer near-duplicates (0.050), but its KID is
2.1 times that of \method{} and its energy distance to the IS reference of its own prior
11 times as large.

\Cref{fig:text_samples} shows the prompt ``a smiling woman'' on CelebA-HQ. The samples of \method{} vary in age,
ethnicity, hair and photographic style, while the guided samplers narrow the posterior to young women with long, light
or wavy hair. In the IS reference, 42\% of the women have wavy hair and 11\% are not judged young.
\method{} has 40\% and 11\%, whereas TDS, DAS, ABMS and VA-SALD have 60 to 79\% wavy hair
and only 2 to 7\% women who are not judged young, and 7 to 34\% of their samples are
near-duplicates (\method: 2\%). The baselines lose this variety for two reasons. TDS and DAS correct their
guidance by weights, which degenerate in 190 dimensions, so their resampling keeps few lineages. ABMS has no such
correction and exaggerates the features that raise the likelihood. VA-SALD has no weights either, and at
intermediate noise levels it evaluates the likelihood at the denoised estimate, which only approximates the
likelihood of the noisy state.

\begin{figure}[t]
\centering
\includegraphics[width=\textwidth]{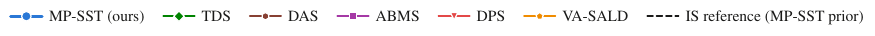}\\[2pt]
\includegraphics[width=0.4815\textwidth]{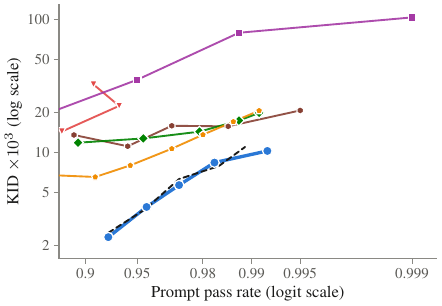}
\caption{\textbf{Text-prompt conditioning on CelebA-HQ over all guidance strengths.} KID ($\times10^3$) against the
pass rate, means over the nine prompts with 500 decoded samples each. From left to right, the points of \method{} are
$\gamma=8,16,32,64,128$, and VA-SALD has slowdown $r=2$. Dashed: the IS reference for the prior of \method. Settings with a pass rate below
0.86 lie outside the plot.}
\label{fig:text_frontier}
\end{figure}

\paragraph{Results over all strengths.} On CelebA-HQ, \cref{fig:text_frontier} shows the KID of every setting against
its pass rate. At every $\gamma$, the KID of \method{} follows that of the IS reference for its prior, and its pass rate is within 0.003 of the reference's. Its trade-off between adherence and quality is therefore set by the posterior
and not by the sampler. Every setting of every baseline has a higher KID than the setting of \method{} with the nearest
pass rate. The lowest KID of TDS is 11.9, at pass rate 0.89, that of DAS is 11.2, at pass rate 0.94, and that of
VA-SALD is 6.6, at pass rate 0.91. At pass rate
0.93, \method{} has KID 2.3. ABMS and DPS are worse still. The baselines also repeat faces more often as their strength
grows. For TDS and DAS, the cause is the degeneracy of their weights: during a run, their effective sample size typically falls to a
few percent of the particles or less, and their resampling then copies few particles many times. With respect to the IS reference of its own prior, \method{} has an error of 0.0005 in the mean probability of the prompt and an energy
distance of 0.0007 at $\gamma=16$. TDS, DAS and VA-SALD err by 0.0086, 0.0069 and 0.0076 and have energy distances of 0.044, 0.084 and
0.0077 with respect to theirs. At the pass-rate level 0.95, \method{} has the lowest KID on
eight of the nine prompts.

On ImageNet, \cref{tab:inet_text_levels} pairs the samplers at five levels of the pass rate. At every level, \method{}
reproduces its IS reference: its pass rate is within 0.008 of the reference's and its KID within
0.32. At every level it also has the smallest error and the smallest class TV of all samplers, and no
near-duplicates. TDS, DAS, ABMS and VA-SALD have a higher KID than \method{} at every level, and so does DPS at every
level but one. At the pass-rate level 0.97, DPS with $\zeta=3$ has a lower
KID (3.85 against 4.25), lower even than that of the IS reference for the \method{} prior (4.35). It reaches this KID by departing from the IS reference of its own prior: its error is 0.029 against 0.001 for \method{}, its class
TV 0.217 against 0.155, and its near-duplicate rate 0.016 against 0. At this
level a lower KID therefore does not indicate a more accurate posterior. The KID of the IS reference itself grows
with $\gamma$, from 1.51 to 5.81, as a sharper likelihood narrows the posterior.
Per prompt (\cref{tab:inet_text_prompts}), \method{} has the lowest KID on 5 of the
7 prompts at $\gamma=4$, and TDS and DAS have their highest KID and the most
near-duplicates on ``a fish in the water''.

\begin{figure*}[p]
\centering
\footnotesize
{\itshape ``a smiling man''}\\[2pt]
\makebox[0.80in][r]{\textbf{\method{} (ours)}}\hspace{5pt}\raisebox{-0.5\height}{\includegraphics[width=\dimexpr\textwidth-0.80in-5pt\relax]{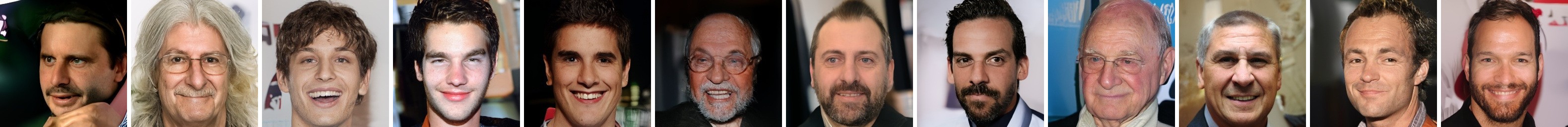}}\\[2pt]
\makebox[0.80in][r]{TDS}\hspace{5pt}\raisebox{-0.5\height}{\includegraphics[width=\dimexpr\textwidth-0.80in-5pt\relax]{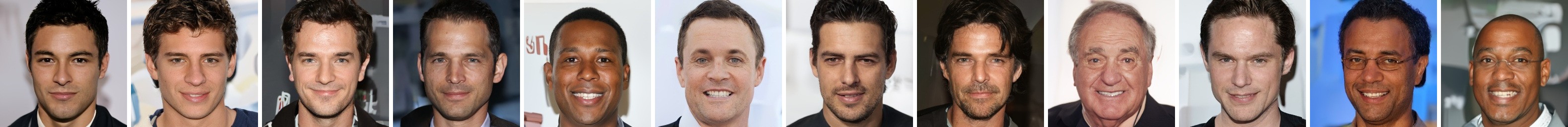}}\\[2pt]
\makebox[0.80in][r]{DAS}\hspace{5pt}\raisebox{-0.5\height}{\includegraphics[width=\dimexpr\textwidth-0.80in-5pt\relax]{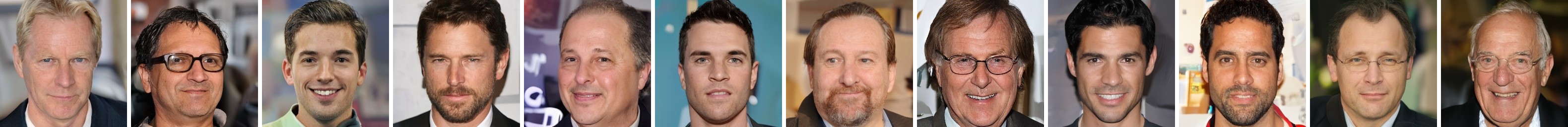}}\\[2pt]
\makebox[0.80in][r]{ABMS}\hspace{5pt}\raisebox{-0.5\height}{\includegraphics[width=\dimexpr\textwidth-0.80in-5pt\relax]{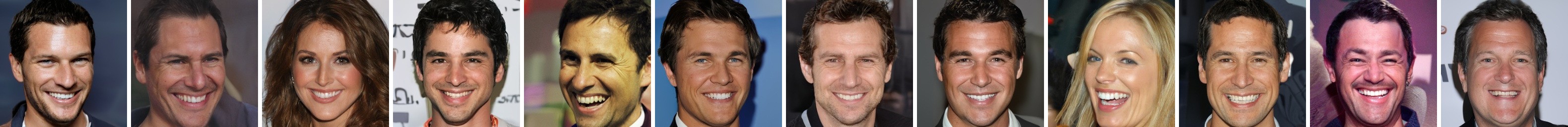}}\\[2pt]
\makebox[0.80in][r]{VA-SALD}\hspace{5pt}\raisebox{-0.5\height}{\includegraphics[width=\dimexpr\textwidth-0.80in-5pt\relax]{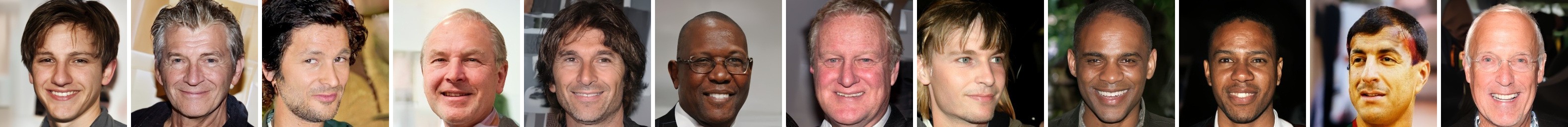}}\\[2pt]
\vspace{8pt}
{\itshape ``a man wearing eyeglasses''}\\[2pt]
\makebox[0.80in][r]{\textbf{\method{} (ours)}}\hspace{5pt}\raisebox{-0.5\height}{\includegraphics[width=\dimexpr\textwidth-0.80in-5pt\relax]{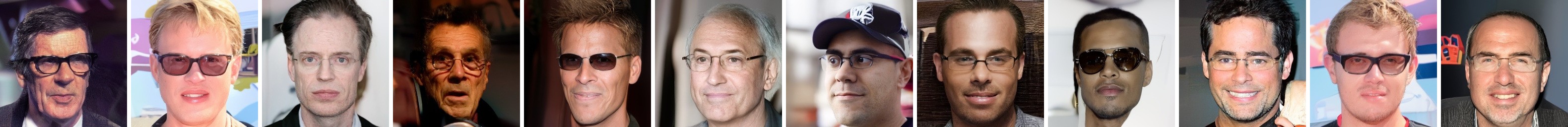}}\\[2pt]
\makebox[0.80in][r]{TDS}\hspace{5pt}\raisebox{-0.5\height}{\includegraphics[width=\dimexpr\textwidth-0.80in-5pt\relax]{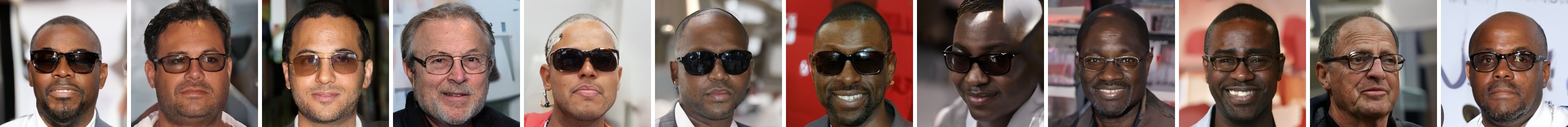}}\\[2pt]
\makebox[0.80in][r]{DAS}\hspace{5pt}\raisebox{-0.5\height}{\includegraphics[width=\dimexpr\textwidth-0.80in-5pt\relax]{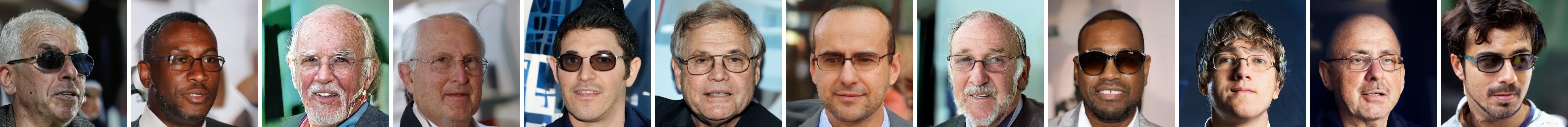}}\\[2pt]
\makebox[0.80in][r]{ABMS}\hspace{5pt}\raisebox{-0.5\height}{\includegraphics[width=\dimexpr\textwidth-0.80in-5pt\relax]{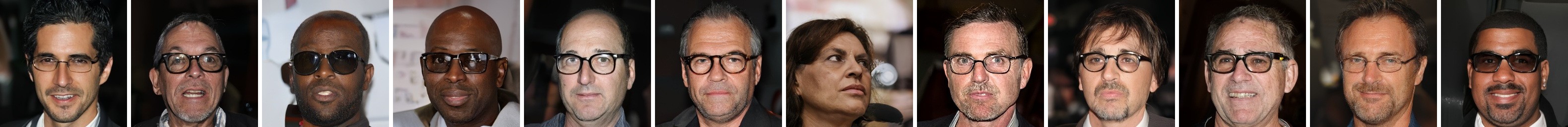}}\\[2pt]
\makebox[0.80in][r]{VA-SALD}\hspace{5pt}\raisebox{-0.5\height}{\includegraphics[width=\dimexpr\textwidth-0.80in-5pt\relax]{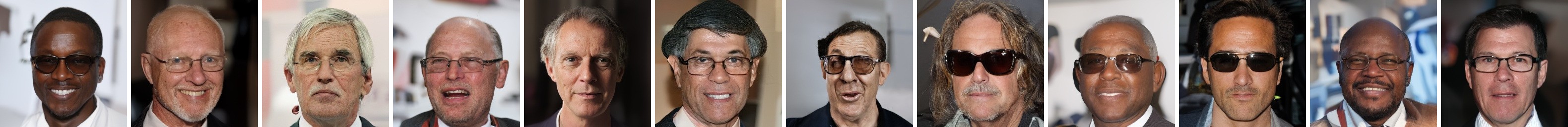}}\\[2pt]
\vspace{8pt}
{\itshape ``an old man''}\\[2pt]
\makebox[0.80in][r]{\textbf{\method{} (ours)}}\hspace{5pt}\raisebox{-0.5\height}{\includegraphics[width=\dimexpr\textwidth-0.80in-5pt\relax]{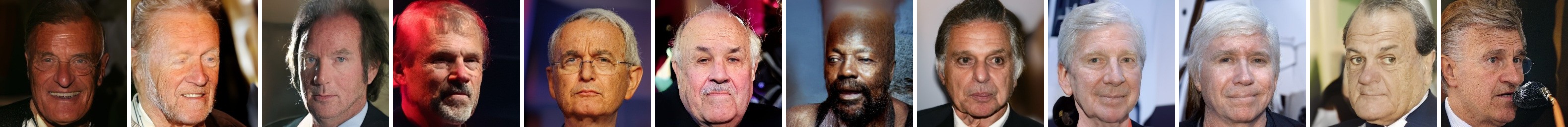}}\\[2pt]
\makebox[0.80in][r]{TDS}\hspace{5pt}\raisebox{-0.5\height}{\includegraphics[width=\dimexpr\textwidth-0.80in-5pt\relax]{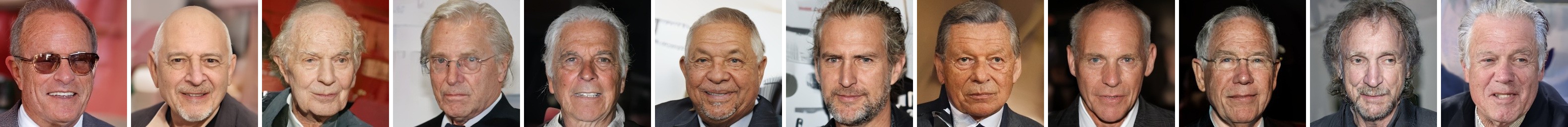}}\\[2pt]
\makebox[0.80in][r]{DAS}\hspace{5pt}\raisebox{-0.5\height}{\includegraphics[width=\dimexpr\textwidth-0.80in-5pt\relax]{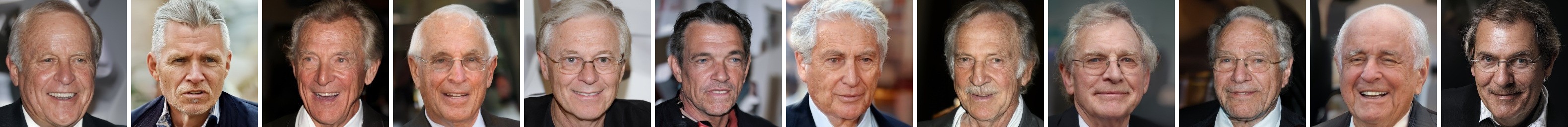}}\\[2pt]
\makebox[0.80in][r]{ABMS}\hspace{5pt}\raisebox{-0.5\height}{\includegraphics[width=\dimexpr\textwidth-0.80in-5pt\relax]{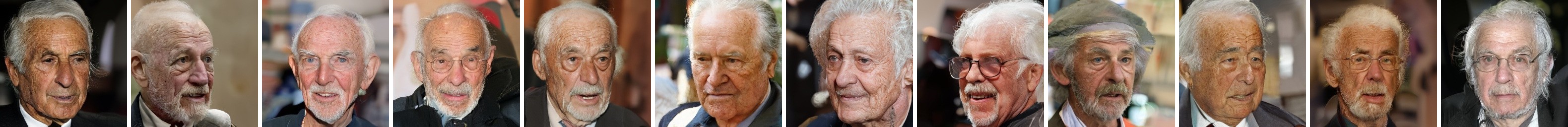}}\\[2pt]
\makebox[0.80in][r]{VA-SALD}\hspace{5pt}\raisebox{-0.5\height}{\includegraphics[width=\dimexpr\textwidth-0.80in-5pt\relax]{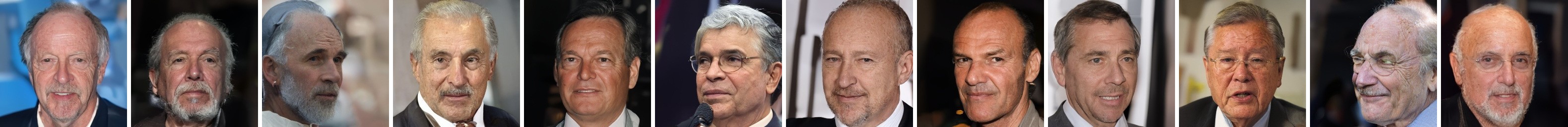}}\\[2pt]
\caption{\textbf{Text-prompt conditioning on CelebA-HQ, further prompts (1/2).} Every sampler at the pass-rate level $\approx$\,0.95
of \cref{tab:text} (\method{} $\gamma=16$, TDS $\gamma=8$, DAS $\gamma=8$, ABMS $w=0.2$, VA-SALD $\gamma=16$). Each row shows the first 12
samples in a fixed random order, which is the same for all samplers.}
\label{fig:text_all1}
\end{figure*}

\begin{figure*}[p]
\centering
\footnotesize
{\itshape ``a person wearing a hat''}\\[2pt]
\makebox[0.80in][r]{\textbf{\method{} (ours)}}\hspace{5pt}\raisebox{-0.5\height}{\includegraphics[width=\dimexpr\textwidth-0.80in-5pt\relax]{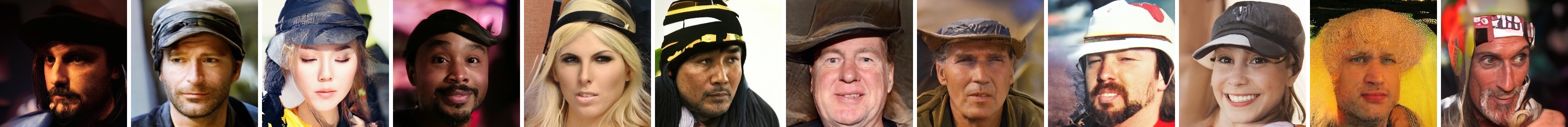}}\\[2pt]
\makebox[0.80in][r]{TDS}\hspace{5pt}\raisebox{-0.5\height}{\includegraphics[width=\dimexpr\textwidth-0.80in-5pt\relax]{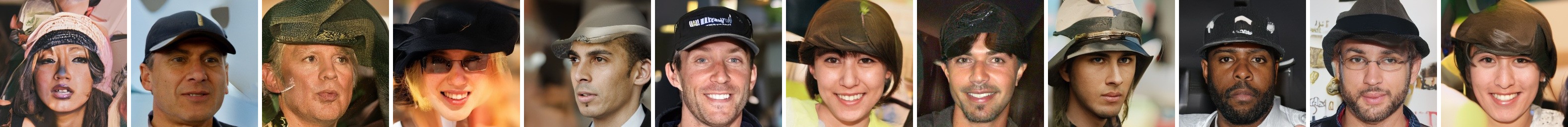}}\\[2pt]
\makebox[0.80in][r]{DAS}\hspace{5pt}\raisebox{-0.5\height}{\includegraphics[width=\dimexpr\textwidth-0.80in-5pt\relax]{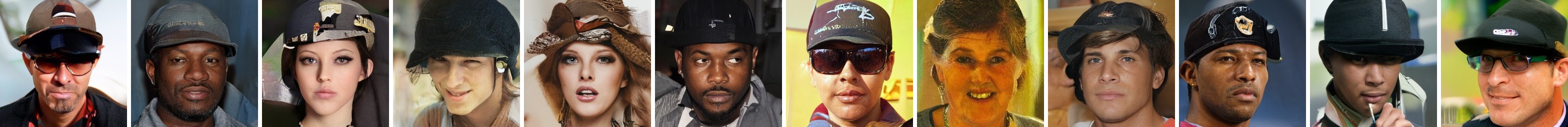}}\\[2pt]
\makebox[0.80in][r]{ABMS}\hspace{5pt}\raisebox{-0.5\height}{\includegraphics[width=\dimexpr\textwidth-0.80in-5pt\relax]{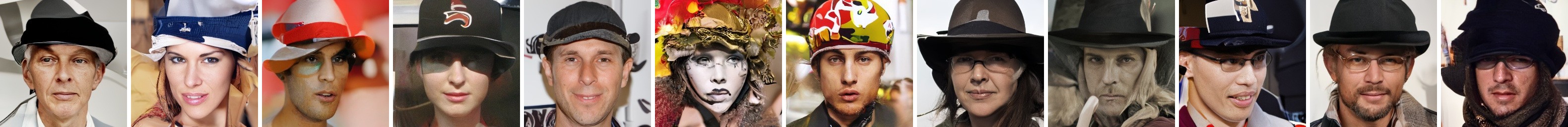}}\\[2pt]
\makebox[0.80in][r]{VA-SALD}\hspace{5pt}\raisebox{-0.5\height}{\includegraphics[width=\dimexpr\textwidth-0.80in-5pt\relax]{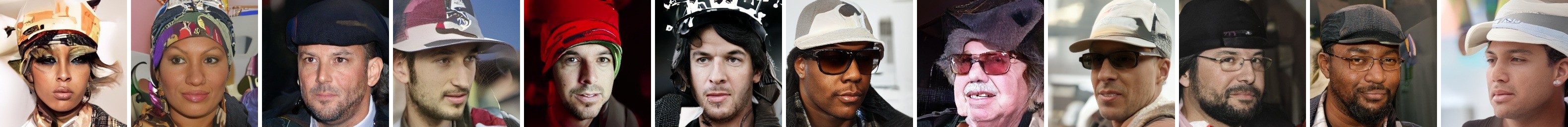}}\\[2pt]
\vspace{8pt}
{\itshape ``a young woman''}\\[2pt]
\makebox[0.80in][r]{\textbf{\method{} (ours)}}\hspace{5pt}\raisebox{-0.5\height}{\includegraphics[width=\dimexpr\textwidth-0.80in-5pt\relax]{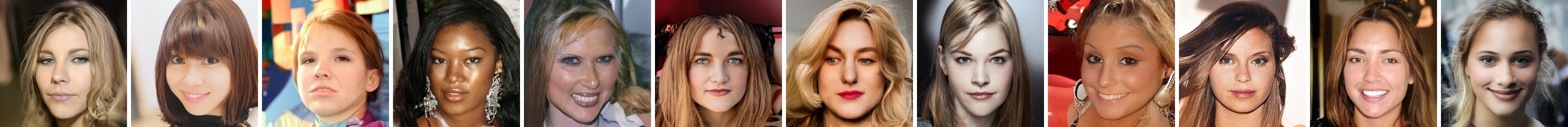}}\\[2pt]
\makebox[0.80in][r]{TDS}\hspace{5pt}\raisebox{-0.5\height}{\includegraphics[width=\dimexpr\textwidth-0.80in-5pt\relax]{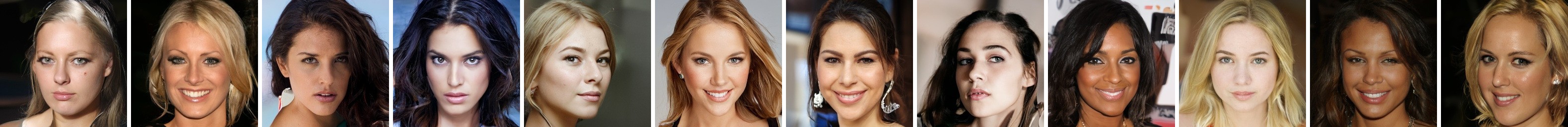}}\\[2pt]
\makebox[0.80in][r]{DAS}\hspace{5pt}\raisebox{-0.5\height}{\includegraphics[width=\dimexpr\textwidth-0.80in-5pt\relax]{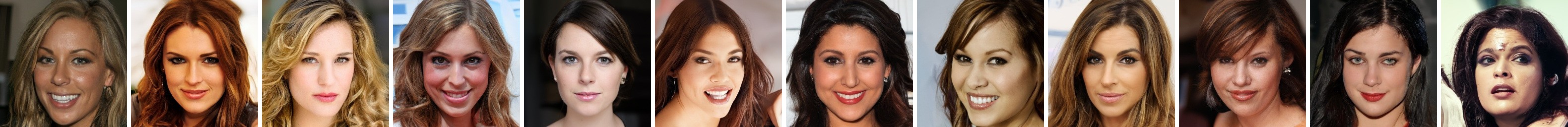}}\\[2pt]
\makebox[0.80in][r]{ABMS}\hspace{5pt}\raisebox{-0.5\height}{\includegraphics[width=\dimexpr\textwidth-0.80in-5pt\relax]{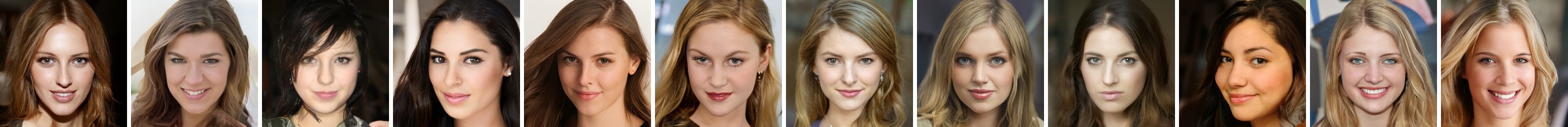}}\\[2pt]
\makebox[0.80in][r]{VA-SALD}\hspace{5pt}\raisebox{-0.5\height}{\includegraphics[width=\dimexpr\textwidth-0.80in-5pt\relax]{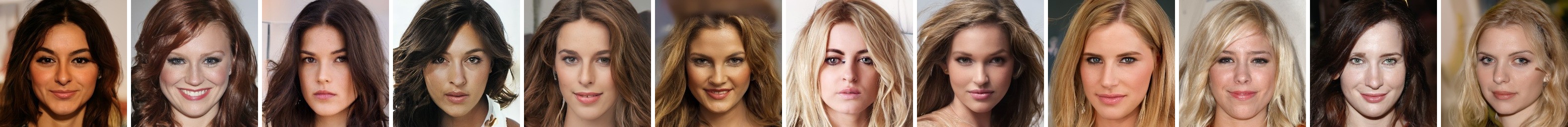}}\\[2pt]
\vspace{8pt}
{\itshape ``a woman with black hair''}\\[2pt]
\makebox[0.80in][r]{\textbf{\method{} (ours)}}\hspace{5pt}\raisebox{-0.5\height}{\includegraphics[width=\dimexpr\textwidth-0.80in-5pt\relax]{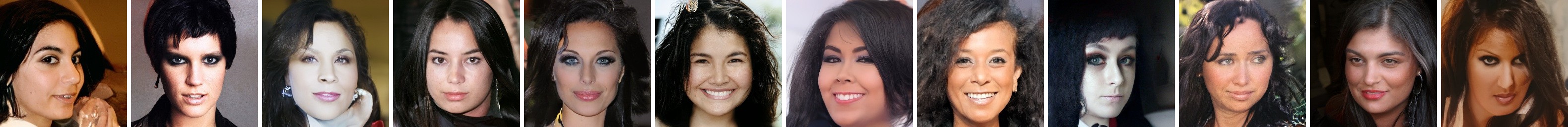}}\\[2pt]
\makebox[0.80in][r]{TDS}\hspace{5pt}\raisebox{-0.5\height}{\includegraphics[width=\dimexpr\textwidth-0.80in-5pt\relax]{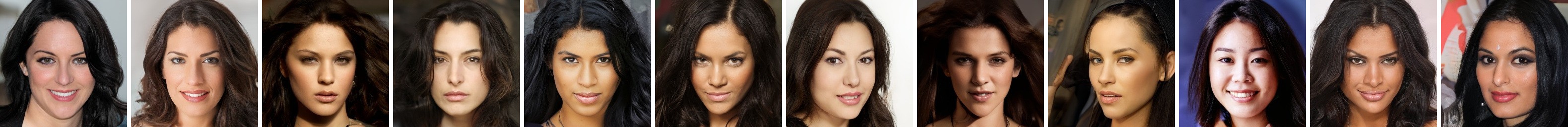}}\\[2pt]
\makebox[0.80in][r]{DAS}\hspace{5pt}\raisebox{-0.5\height}{\includegraphics[width=\dimexpr\textwidth-0.80in-5pt\relax]{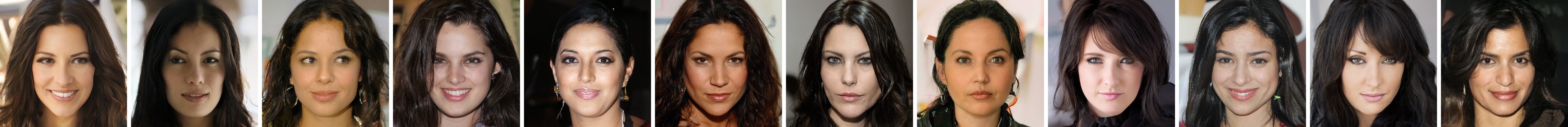}}\\[2pt]
\makebox[0.80in][r]{ABMS}\hspace{5pt}\raisebox{-0.5\height}{\includegraphics[width=\dimexpr\textwidth-0.80in-5pt\relax]{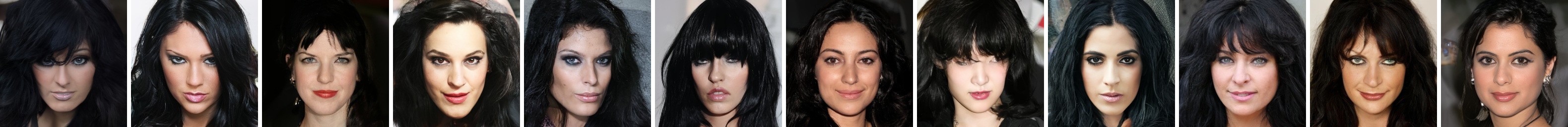}}\\[2pt]
\makebox[0.80in][r]{VA-SALD}\hspace{5pt}\raisebox{-0.5\height}{\includegraphics[width=\dimexpr\textwidth-0.80in-5pt\relax]{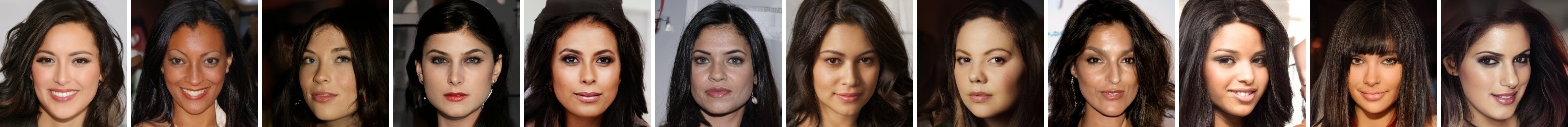}}\\[2pt]
\caption{\textbf{Text-prompt conditioning on CelebA-HQ, further prompts (2/2)}, as in \cref{fig:text_all1}.}
\label{fig:text_all2}
\end{figure*}

\begin{figure*}[t]
\centering
\footnotesize
\makebox[0.86in][r]{\parbox[c]{0.86in}{\raggedleft \textbf{\method{} (ours)}\\[1pt]{\scriptsize $\gamma = 4$, KID 2.9}}}\hspace{5pt}\raisebox{-0.5\height}{\includegraphics[width=\dimexpr\textwidth-0.86in-5pt\relax]{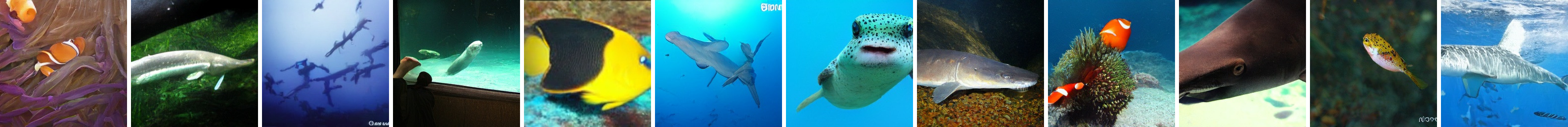}}\\[3pt]
\makebox[0.86in][r]{\parbox[c]{0.86in}{\raggedleft DPS\\[1pt]{\scriptsize $\zeta = 1$, KID 3.0}}}\hspace{5pt}\raisebox{-0.5\height}{\includegraphics[width=\dimexpr\textwidth-0.86in-5pt\relax]{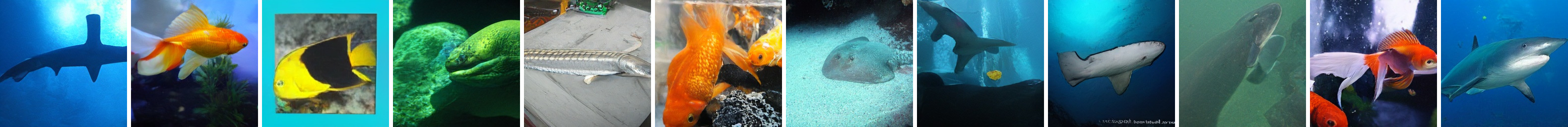}}\\[3pt]
\makebox[0.86in][r]{\parbox[c]{0.86in}{\raggedleft TDS\\[1pt]{\scriptsize $\gamma = 2$, KID 47.8}}}\hspace{5pt}\raisebox{-0.5\height}{\includegraphics[width=\dimexpr\textwidth-0.86in-5pt\relax]{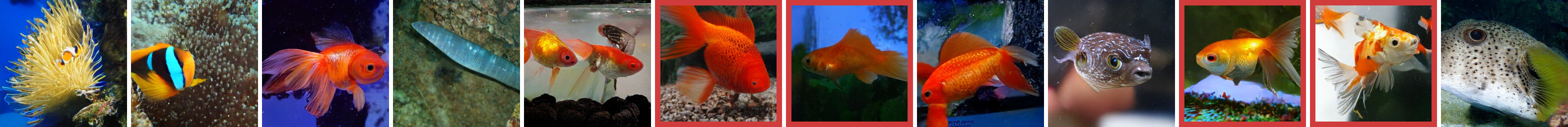}}\\[3pt]
\makebox[0.86in][r]{\parbox[c]{0.86in}{\raggedleft DAS\\[1pt]{\scriptsize $\gamma = 4$, KID 13.9}}}\hspace{5pt}\raisebox{-0.5\height}{\includegraphics[width=\dimexpr\textwidth-0.86in-5pt\relax]{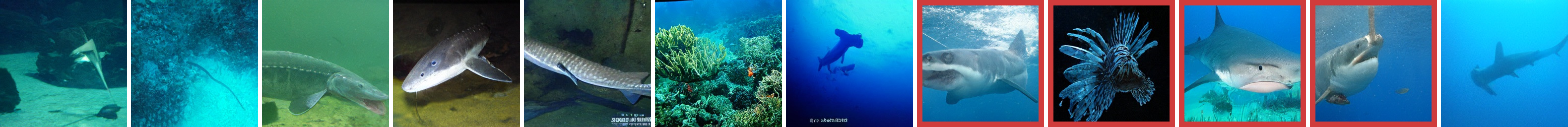}}\\[3pt]
\makebox[0.86in][r]{\parbox[c]{0.86in}{\raggedleft ABMS\\[1pt]{\scriptsize $w = 0.1$, KID 23.5}}}\hspace{5pt}\raisebox{-0.5\height}{\includegraphics[width=\dimexpr\textwidth-0.86in-5pt\relax]{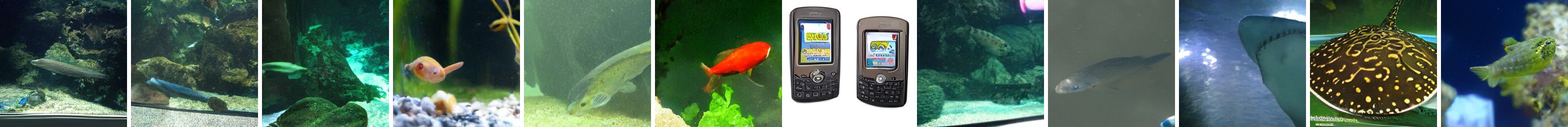}}\\[3pt]
\makebox[0.86in][r]{\parbox[c]{0.86in}{\raggedleft VA-SALD\\[1pt]{\scriptsize $\gamma = 4$, KID 4.5}}}\hspace{5pt}\raisebox{-0.5\height}{\includegraphics[width=\dimexpr\textwidth-0.86in-5pt\relax]{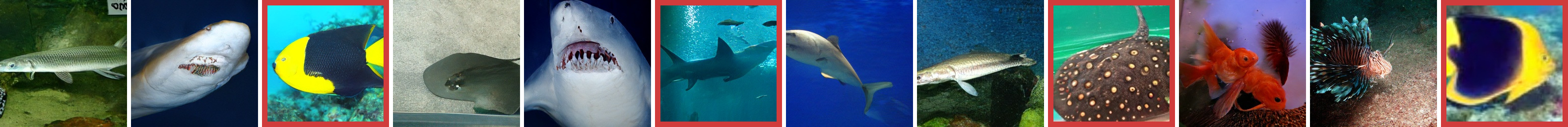}}
\caption{\textbf{``A fish in the water'' on ImageNet at $\gamma=4$}, the prompt on which the KID of the guided samplers
of \cref{tab:inet_text} differs most from that of \method.
Rows and frames as in \cref{fig:inet_class}. KID
($\times10^3$) of the sampler on this prompt, for the first seed (\cref{tab:inet_text_prompts} gives means over
seeds).}
\label{fig:inet_text}
\end{figure*}

\begin{figure*}[p]
\centering
\footnotesize
{\itshape ``a dog''}\\[2pt]
\makebox[0.80in][r]{\textbf{\method{} (ours)}}\hspace{5pt}\raisebox{-0.5\height}{\includegraphics[width=0.85\dimexpr\textwidth-0.80in-5pt\relax]{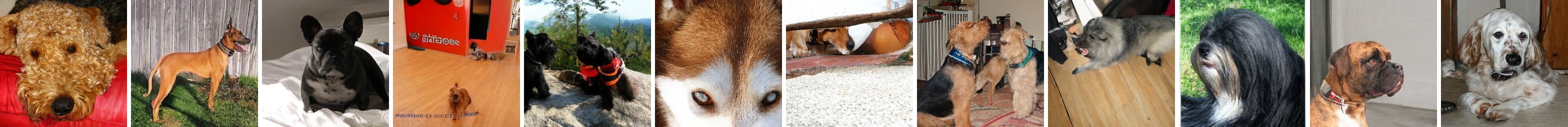}}\\[1pt]
\makebox[0.80in][r]{DPS}\hspace{5pt}\raisebox{-0.5\height}{\includegraphics[width=0.85\dimexpr\textwidth-0.80in-5pt\relax]{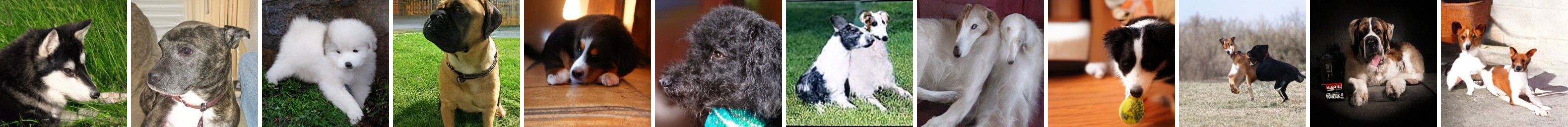}}\\[1pt]
\makebox[0.80in][r]{TDS}\hspace{5pt}\raisebox{-0.5\height}{\includegraphics[width=0.85\dimexpr\textwidth-0.80in-5pt\relax]{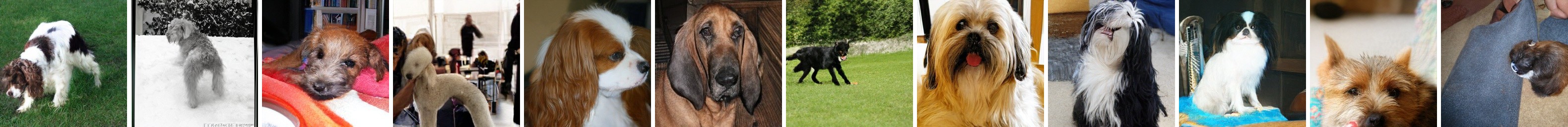}}\\[1pt]
\makebox[0.80in][r]{DAS}\hspace{5pt}\raisebox{-0.5\height}{\includegraphics[width=0.85\dimexpr\textwidth-0.80in-5pt\relax]{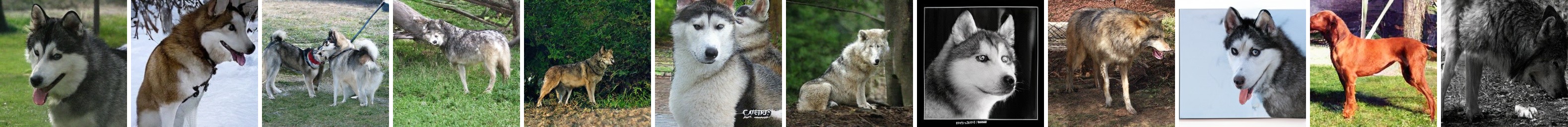}}\\[1pt]
\makebox[0.80in][r]{ABMS}\hspace{5pt}\raisebox{-0.5\height}{\includegraphics[width=0.85\dimexpr\textwidth-0.80in-5pt\relax]{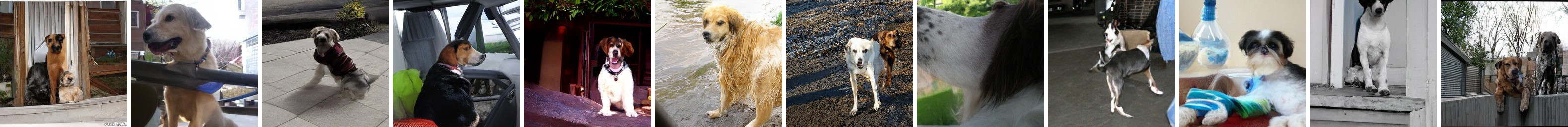}}\\[1pt]
\makebox[0.80in][r]{VA-SALD}\hspace{5pt}\raisebox{-0.5\height}{\includegraphics[width=0.85\dimexpr\textwidth-0.80in-5pt\relax]{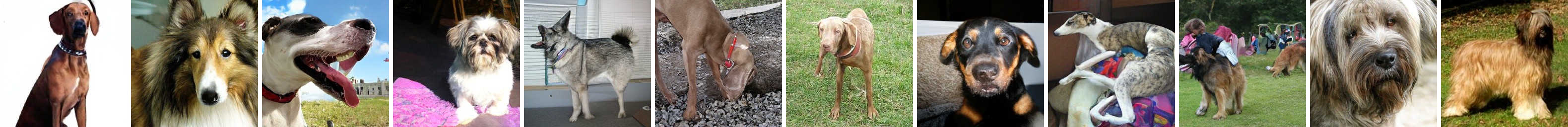}}\\[1pt]
\vspace{4pt}
{\itshape ``a bird near water''}\\[2pt]
\makebox[0.80in][r]{\textbf{\method{} (ours)}}\hspace{5pt}\raisebox{-0.5\height}{\includegraphics[width=0.85\dimexpr\textwidth-0.80in-5pt\relax]{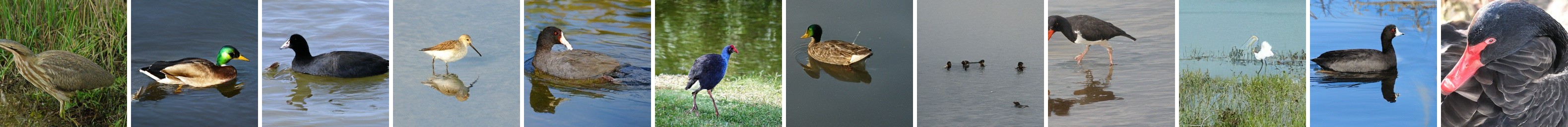}}\\[1pt]
\makebox[0.80in][r]{DPS}\hspace{5pt}\raisebox{-0.5\height}{\includegraphics[width=0.85\dimexpr\textwidth-0.80in-5pt\relax]{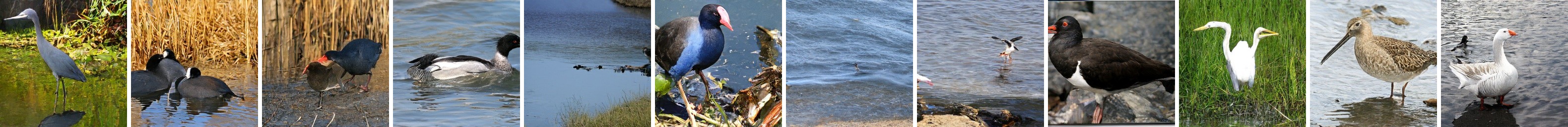}}\\[1pt]
\makebox[0.80in][r]{TDS}\hspace{5pt}\raisebox{-0.5\height}{\includegraphics[width=0.85\dimexpr\textwidth-0.80in-5pt\relax]{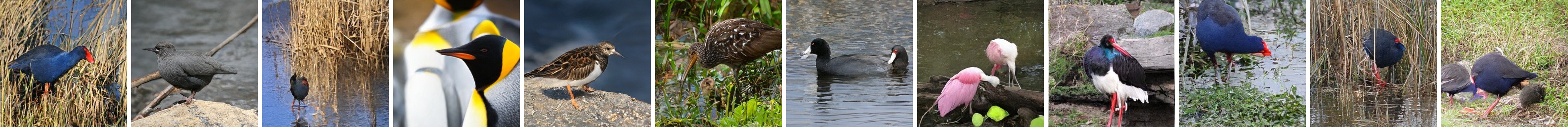}}\\[1pt]
\makebox[0.80in][r]{DAS}\hspace{5pt}\raisebox{-0.5\height}{\includegraphics[width=0.85\dimexpr\textwidth-0.80in-5pt\relax]{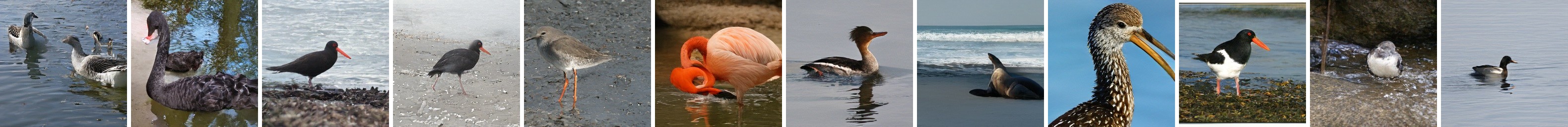}}\\[1pt]
\makebox[0.80in][r]{ABMS}\hspace{5pt}\raisebox{-0.5\height}{\includegraphics[width=0.85\dimexpr\textwidth-0.80in-5pt\relax]{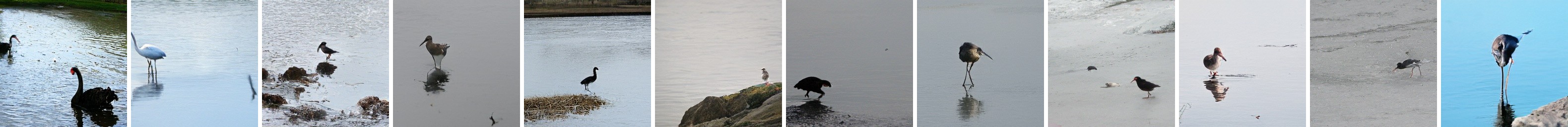}}\\[1pt]
\makebox[0.80in][r]{VA-SALD}\hspace{5pt}\raisebox{-0.5\height}{\includegraphics[width=0.85\dimexpr\textwidth-0.80in-5pt\relax]{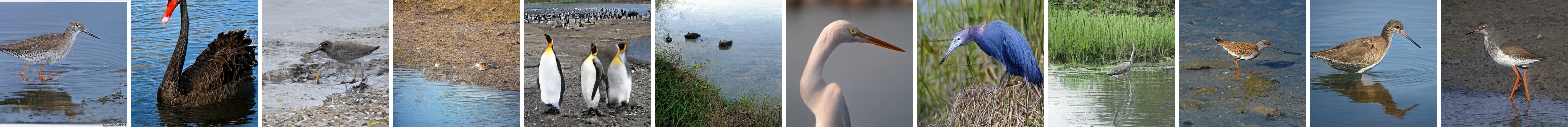}}\\[1pt]
\vspace{4pt}
{\itshape ``a boat on the water''}\\[2pt]
\makebox[0.80in][r]{\textbf{\method{} (ours)}}\hspace{5pt}\raisebox{-0.5\height}{\includegraphics[width=0.85\dimexpr\textwidth-0.80in-5pt\relax]{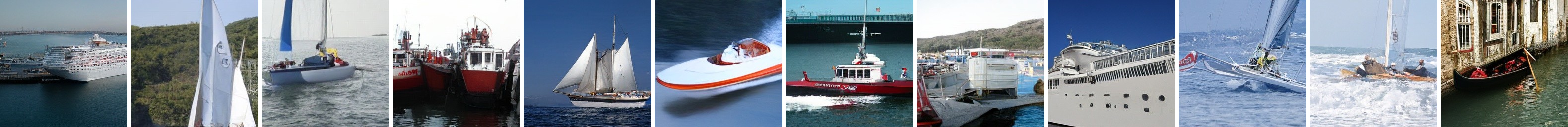}}\\[1pt]
\makebox[0.80in][r]{DPS}\hspace{5pt}\raisebox{-0.5\height}{\includegraphics[width=0.85\dimexpr\textwidth-0.80in-5pt\relax]{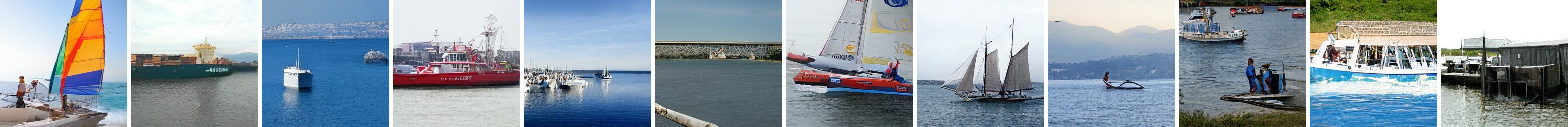}}\\[1pt]
\makebox[0.80in][r]{TDS}\hspace{5pt}\raisebox{-0.5\height}{\includegraphics[width=0.85\dimexpr\textwidth-0.80in-5pt\relax]{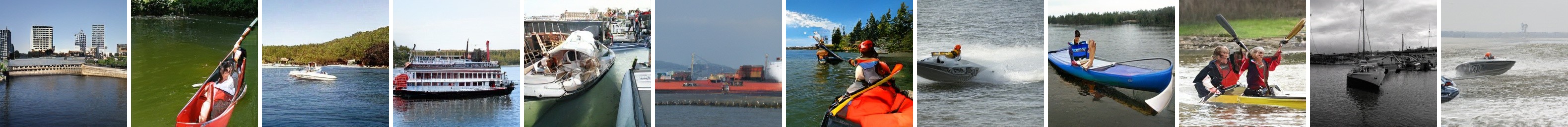}}\\[1pt]
\makebox[0.80in][r]{DAS}\hspace{5pt}\raisebox{-0.5\height}{\includegraphics[width=0.85\dimexpr\textwidth-0.80in-5pt\relax]{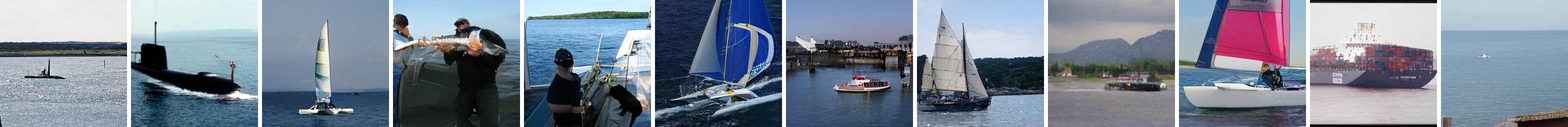}}\\[1pt]
\makebox[0.80in][r]{ABMS}\hspace{5pt}\raisebox{-0.5\height}{\includegraphics[width=0.85\dimexpr\textwidth-0.80in-5pt\relax]{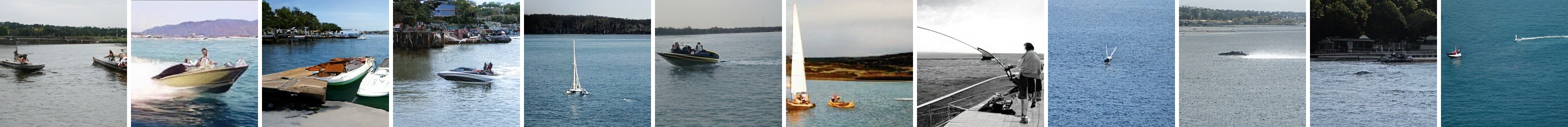}}\\[1pt]
\makebox[0.80in][r]{VA-SALD}\hspace{5pt}\raisebox{-0.5\height}{\includegraphics[width=0.85\dimexpr\textwidth-0.80in-5pt\relax]{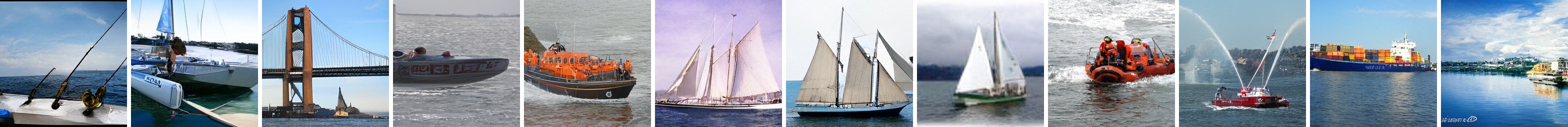}}\\[1pt]
\caption{\textbf{Text-prompt conditioning on ImageNet, further prompts (1/2).} Every sampler at the level $\gamma=4$ of \cref{tab:inet_text} (\method{} $\gamma=4$, DPS $\zeta=1$, TDS $\gamma=2$, DAS $\gamma=4$, ABMS $w=0.1$, VA-SALD $\gamma=4$). Each row shows the first 12 samples in the fixed random order of \cref{fig:inet_text}, which is the same for all samplers.}
\label{fig:inet_text_app1}
\end{figure*}

\begin{figure*}[p]
\centering
\footnotesize
{\itshape ``a close-up of an animal''}\\[2pt]
\makebox[0.80in][r]{\textbf{\method{} (ours)}}\hspace{5pt}\raisebox{-0.5\height}{\includegraphics[width=0.85\dimexpr\textwidth-0.80in-5pt\relax]{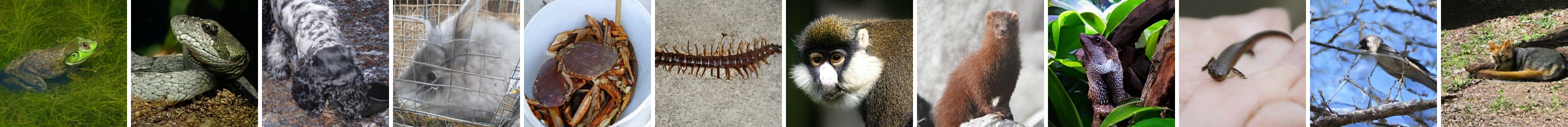}}\\[1pt]
\makebox[0.80in][r]{DPS}\hspace{5pt}\raisebox{-0.5\height}{\includegraphics[width=0.85\dimexpr\textwidth-0.80in-5pt\relax]{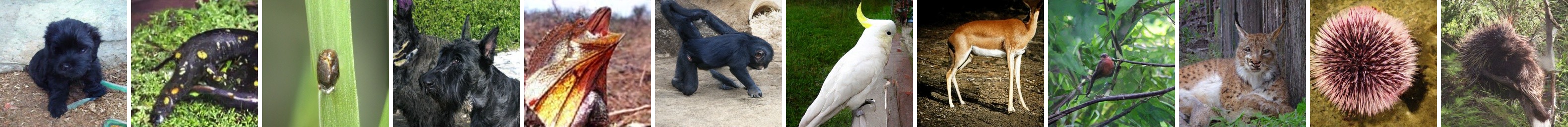}}\\[1pt]
\makebox[0.80in][r]{TDS}\hspace{5pt}\raisebox{-0.5\height}{\includegraphics[width=0.85\dimexpr\textwidth-0.80in-5pt\relax]{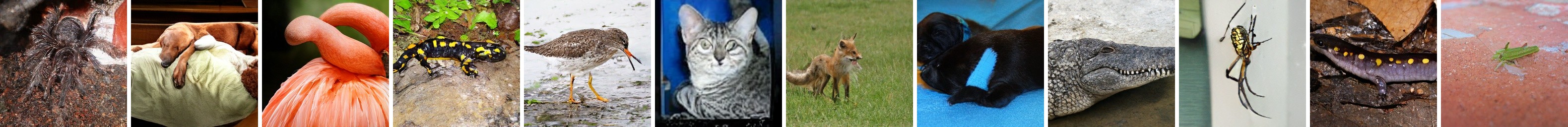}}\\[1pt]
\makebox[0.80in][r]{DAS}\hspace{5pt}\raisebox{-0.5\height}{\includegraphics[width=0.85\dimexpr\textwidth-0.80in-5pt\relax]{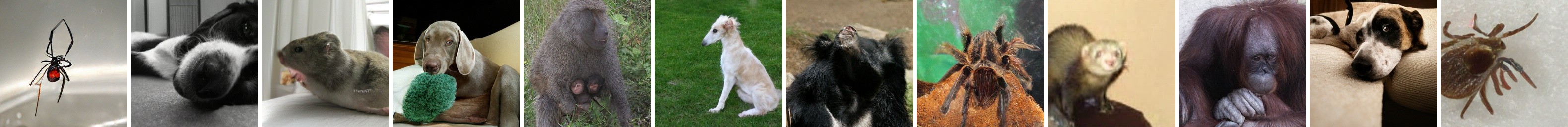}}\\[1pt]
\makebox[0.80in][r]{ABMS}\hspace{5pt}\raisebox{-0.5\height}{\includegraphics[width=0.85\dimexpr\textwidth-0.80in-5pt\relax]{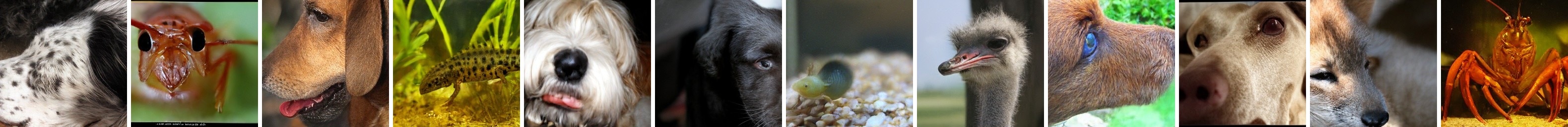}}\\[1pt]
\makebox[0.80in][r]{VA-SALD}\hspace{5pt}\raisebox{-0.5\height}{\includegraphics[width=0.85\dimexpr\textwidth-0.80in-5pt\relax]{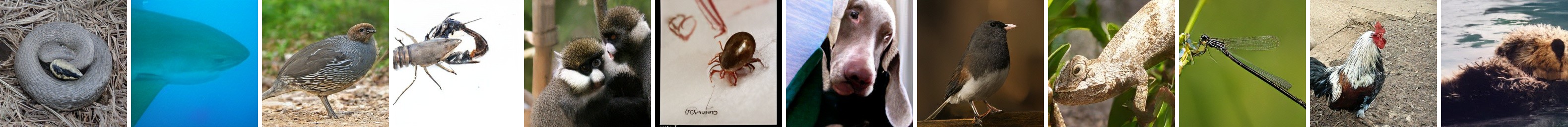}}\\[1pt]
\vspace{4pt}
{\itshape ``a dog indoors''}\\[2pt]
\makebox[0.80in][r]{\textbf{\method{} (ours)}}\hspace{5pt}\raisebox{-0.5\height}{\includegraphics[width=0.85\dimexpr\textwidth-0.80in-5pt\relax]{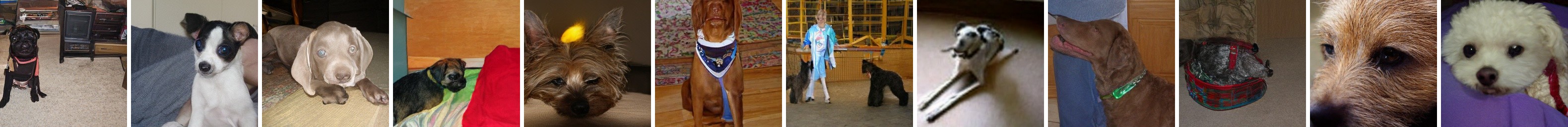}}\\[1pt]
\makebox[0.80in][r]{DPS}\hspace{5pt}\raisebox{-0.5\height}{\includegraphics[width=0.85\dimexpr\textwidth-0.80in-5pt\relax]{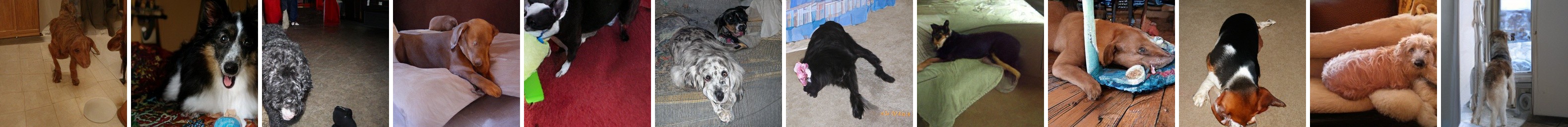}}\\[1pt]
\makebox[0.80in][r]{TDS}\hspace{5pt}\raisebox{-0.5\height}{\includegraphics[width=0.85\dimexpr\textwidth-0.80in-5pt\relax]{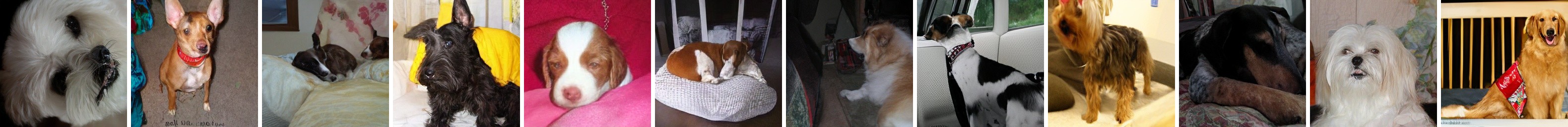}}\\[1pt]
\makebox[0.80in][r]{DAS}\hspace{5pt}\raisebox{-0.5\height}{\includegraphics[width=0.85\dimexpr\textwidth-0.80in-5pt\relax]{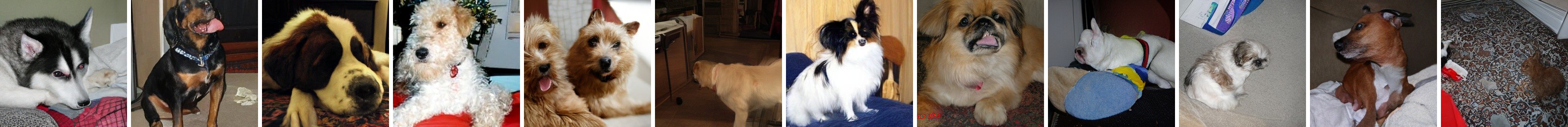}}\\[1pt]
\makebox[0.80in][r]{ABMS}\hspace{5pt}\raisebox{-0.5\height}{\includegraphics[width=0.85\dimexpr\textwidth-0.80in-5pt\relax]{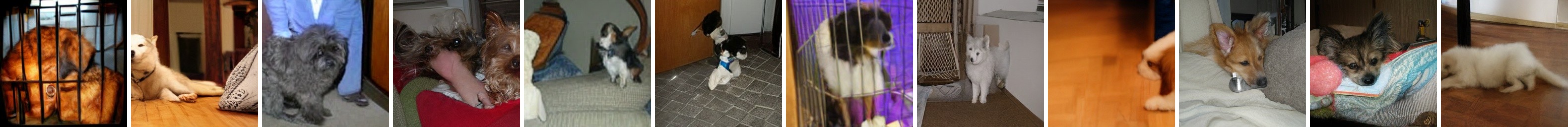}}\\[1pt]
\makebox[0.80in][r]{VA-SALD}\hspace{5pt}\raisebox{-0.5\height}{\includegraphics[width=0.85\dimexpr\textwidth-0.80in-5pt\relax]{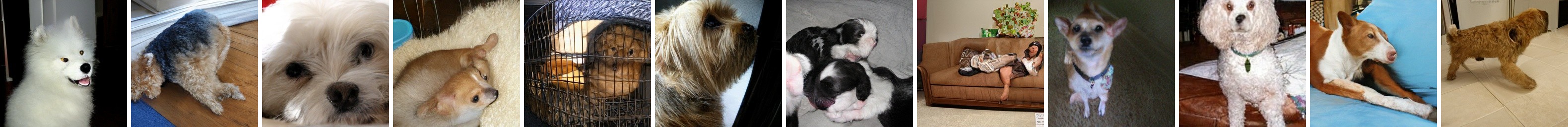}}\\[1pt]
\vspace{4pt}
{\itshape ``an insect on a plant''}\\[2pt]
\makebox[0.80in][r]{\textbf{\method{} (ours)}}\hspace{5pt}\raisebox{-0.5\height}{\includegraphics[width=0.85\dimexpr\textwidth-0.80in-5pt\relax]{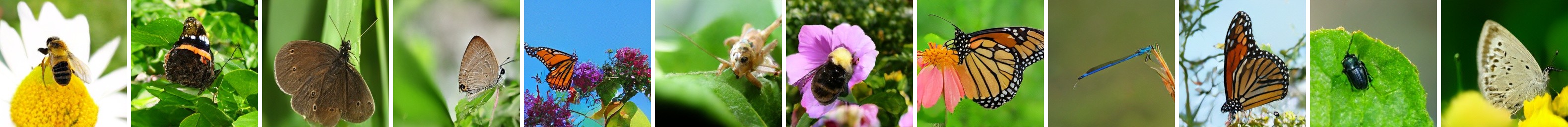}}\\[1pt]
\makebox[0.80in][r]{DPS}\hspace{5pt}\raisebox{-0.5\height}{\includegraphics[width=0.85\dimexpr\textwidth-0.80in-5pt\relax]{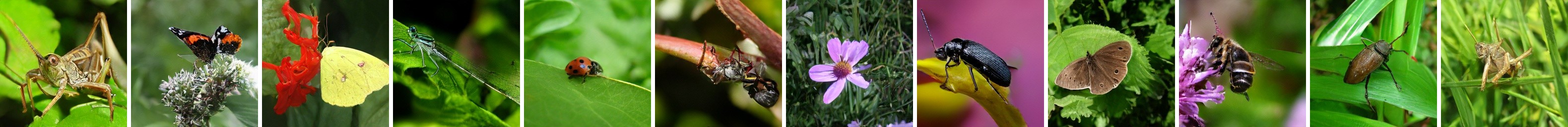}}\\[1pt]
\makebox[0.80in][r]{TDS}\hspace{5pt}\raisebox{-0.5\height}{\includegraphics[width=0.85\dimexpr\textwidth-0.80in-5pt\relax]{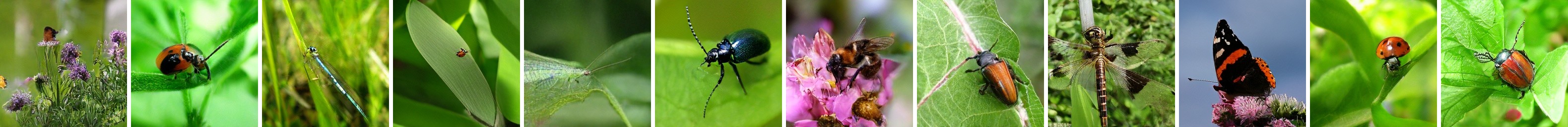}}\\[1pt]
\makebox[0.80in][r]{DAS}\hspace{5pt}\raisebox{-0.5\height}{\includegraphics[width=0.85\dimexpr\textwidth-0.80in-5pt\relax]{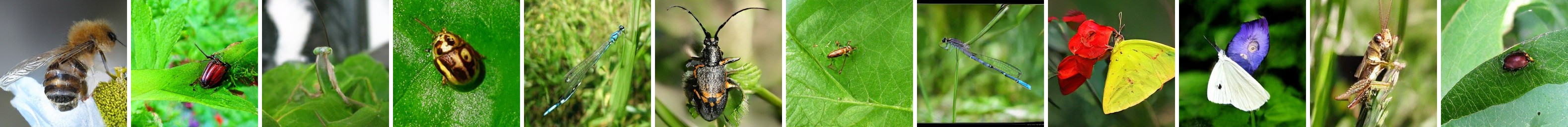}}\\[1pt]
\makebox[0.80in][r]{ABMS}\hspace{5pt}\raisebox{-0.5\height}{\includegraphics[width=0.85\dimexpr\textwidth-0.80in-5pt\relax]{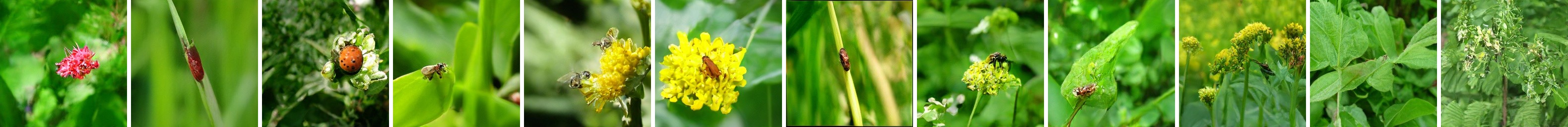}}\\[1pt]
\makebox[0.80in][r]{VA-SALD}\hspace{5pt}\raisebox{-0.5\height}{\includegraphics[width=0.85\dimexpr\textwidth-0.80in-5pt\relax]{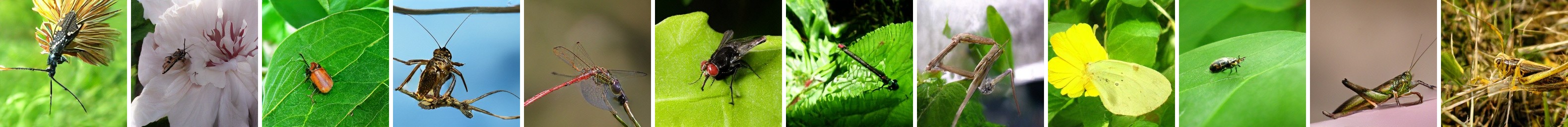}}\\[1pt]
\caption{\textbf{Text-prompt conditioning on ImageNet, further prompts (2/2)}, as in \cref{fig:inet_text_app1}.}
\label{fig:inet_text_app2}
\end{figure*}

\paragraph{Samples.} \Cref{fig:text_all1,fig:text_all2} show six further prompts on CelebA-HQ under the rule of
\cref{fig:text_samples}: every sampler at the pass-rate level 0.95 of \cref{tab:text}, and the first 12 samples in the
same fixed random order. Across prompts, the samples of \method{} vary in age, ethnicity, pose, accessories and
photographic style. The guided samplers concentrate on fewer looks. For ``a man wearing eyeglasses'', most samples of
TDS are similar-looking men, many of them with dark sunglasses. ABMS exaggerates the attribute that the prompt names,
with very old white-haired men for ``an old man'' and the same heavy make-up for ``a woman with black hair'', and for
``a smiling man'' and ``a man wearing eyeglasses'' some of its samples are women. For ``a young woman'' and ``a woman
with black hair'', VA-SALD draws mostly front-facing women with long hair. On ImageNet,
\cref{fig:inet_text} shows the first 12 samples of every sampler on the prompt of \cref{fig:inet}b, in
the same random order, with the KID of each sampler on this prompt. The samples of \method{} show many kinds of fish, in the sea and in aquariums, whereas TDS draws mostly
goldfish, DAS repeats sharks, ABMS draws murky green tanks and even a mobile phone, and VA-SALD repeats sharks and
rays.
\Cref{fig:inet_text_app1,fig:inet_text_app2} show the other six prompts under the same rule, without frames. The samples of \method{} show the prompt in varied scenes, poses and styles. DAS draws mostly huskies for ``a
dog''. ABMS repeats one composition, small birds or boats on grey or blue water, for ``a bird near water'' and ``a boat
on the water'', and many of its samples for ``an insect on a plant'' show plants with hardly visible insects.

\paragraph{Cost.} On CelebA-HQ, one conditioning of \method{} took 9.5 to 14 minutes per prompt on one A6000 GPU,
including 3000 posterior samples with full kernel sums. TDS and DAS need about 20 seconds per prompt, ABMS 104
seconds and VA-SALD 13 seconds, after the 106 minutes of training of their DDPM. On ImageNet, replaying the $10^6$ starting samples of one seed
takes about six GPU hours, at 21\,ms per sample, and all classes or prompts of that seed share them with SIR. One
conditioning of \method{} on a prompt then took 218 seconds in the median over all its runs
(139 to 562), including the replay of its 500 output samples. In the median, DPS needs
9 seconds per prompt, TDS and DAS 53 to 54 seconds, ABMS
27 seconds and VA-SALD 37 seconds, after the training of the RDM by \citet{li2024return}. The IS references serve only the evaluation.

\begin{table}[p]
\centering
\caption{\textbf{Text-prompt conditioning on ImageNet at every level of the pass rate.} A level is a setting of \method, and every baseline is shown at its strength whose pass rate, averaged over the 7 prompts, is closest. Columns as in \cref{tab:inet_text}, and Distinct is the share of distinct samples. VA-SALD with slowdown $r=4$. Mean\,$\pm$\,SD over 3 seeds at $\gamma=4$, one run otherwise.}
\label{tab:inet_text_levels}
\vskip 0.06in
\scriptsize
\setlength{\tabcolsep}{2.4pt}
\begin{tabular}{@{}lccccccc@{}}
\toprule
Sampler & Pass & KID$\downarrow$ & Err.$\downarrow$ & Class TV$\downarrow$ & Distinct$\uparrow$ & Near-dup.$\downarrow$ & Sim. \\
\midrule
\multicolumn{8}{@{}l}{\textit{Pass rate $\approx$ 0.89}} \\
\textit{IS reference, $\gamma\!=\!2$} & \textit{0.897} & \textit{1.51} & \textit{0.005} & \textit{0.179} & \textit{1.000} & \textit{0.000} & \textit{0.125} \\
\rowcolor{oursrow}\multicolumn{1}{@{}>{\columncolor{oursrow}[0pt][\tabcolsep]}l}{\textbf{\method}, $\gamma\!=\!2$} & 0.895 & \textbf{1.40} & \textbf{0.007} & \textbf{0.185} & \textbf{1.000} & \textbf{0.000} & \multicolumn{1}{>{\columncolor{oursrow}[\tabcolsep][0pt]}c@{}}{\textbf{0.126}} \\
DPS, $\zeta\!=\!0.3$ & 0.833 & 1.42 & 0.105 & 0.282 & \textbf{1.000} & 0.010 & 0.120 \\
TDS, $\gamma\!=\!2$ & 0.933 & 11.79 & 0.026 & 0.386 & 0.965 & 0.121 & 0.217 \\
DAS, $\gamma\!=\!2$ & 0.897 & 6.01 & 0.021 & 0.345 & 0.959 & 0.121 & 0.152 \\
ABMS, $w\!=\!0.05$ & 0.875 & 10.42 & 0.057 & 0.406 & \textbf{1.000} & 0.012 & 0.238 \\
VA-SALD, $\gamma\!=\!2$ & 0.879 & 2.89 & 0.039 & 0.210 & \textbf{1.000} & 0.081 & 0.118 \\
\midrule
\multicolumn{8}{@{}l}{\textit{Pass rate $\approx$ 0.95}} \\
\textit{IS reference, $\gamma\!=\!4$} & \textit{0.944} & \textit{2.31{\tiny$\,\pm$.05}} & \textit{0.003{\tiny$\,\pm$.001}} & \textit{0.160{\tiny$\,\pm$.001}} & \textit{1.000{\tiny$\,\pm$.000}} & \textit{0.000{\tiny$\,\pm$.000}} & \textit{0.143{\tiny$\,\pm$.001}} \\
\rowcolor{oursrow}\multicolumn{1}{@{}>{\columncolor{oursrow}[0pt][\tabcolsep]}l}{\textbf{\method}, $\gamma\!=\!4$} & 0.948 & \textbf{2.33}{\tiny$\,\pm$.14} & \textbf{0.003}{\tiny$\,\pm$.001} & \textbf{0.174}{\tiny$\,\pm$.005} & \textbf{1.000}{\tiny$\,\pm$.000} & \textbf{0.000}{\tiny$\,\pm$.000} & \multicolumn{1}{>{\columncolor{oursrow}[\tabcolsep][0pt]}c@{}}{\textbf{0.144}{\tiny$\,\pm$.001}} \\
DPS, $\zeta\!=\!1$ & 0.958 & 2.98 & 0.008 & 0.212 & \textbf{1.000} & 0.015 & 0.173 \\
TDS, $\gamma\!=\!2$ & 0.933 & 11.79 & 0.026 & 0.386 & 0.965 & 0.121 & 0.217 \\
DAS, $\gamma\!=\!4$ & 0.957 & 9.45{\tiny$\,\pm$.37} & 0.017{\tiny$\,\pm$.004} & 0.343{\tiny$\,\pm$.004} & 0.962{\tiny$\,\pm$.006} & 0.118{\tiny$\,\pm$.008} & 0.205{\tiny$\,\pm$.006} \\
ABMS, $w\!=\!0.1$ & 0.958 & 27.76 & 0.041 & 0.515 & \textbf{1.000} & 0.008 & 0.403 \\
VA-SALD, $\gamma\!=\!4$ & 0.942 & 3.39{\tiny$\,\pm$.10} & 0.023{\tiny$\,\pm$.001} & 0.189{\tiny$\,\pm$.004} & \textbf{1.000}{\tiny$\,\pm$.000} & 0.082{\tiny$\,\pm$.002} & 0.138{\tiny$\,\pm$.001} \\
\midrule
\multicolumn{8}{@{}l}{\textit{Pass rate $\approx$ 0.96}} \\
\textit{IS reference, $\gamma\!=\!8$} & \textit{0.971} & \textit{3.26} & \textit{0.001} & \textit{0.152} & \textit{1.000} & \textit{0.000} & \textit{0.161} \\
\rowcolor{oursrow}\multicolumn{1}{@{}>{\columncolor{oursrow}[0pt][\tabcolsep]}l}{\textbf{\method}, $\gamma\!=\!8$} & 0.963 & \textbf{2.94} & \textbf{0.002} & \textbf{0.170} & \textbf{1.000} & \textbf{0.000} & \multicolumn{1}{>{\columncolor{oursrow}[\tabcolsep][0pt]}c@{}}{\textbf{0.159}} \\
DPS, $\zeta\!=\!1$ & 0.958 & 2.98 & 0.008 & 0.212 & \textbf{1.000} & 0.015 & 0.173 \\
TDS, $\gamma\!=\!4$ & 0.969 & 5.96{\tiny$\,\pm$.54} & 0.018{\tiny$\,\pm$.002} & 0.287{\tiny$\,\pm$.012} & 0.967{\tiny$\,\pm$.002} & 0.083{\tiny$\,\pm$.003} & 0.199{\tiny$\,\pm$.009} \\
DAS, $\gamma\!=\!4$ & 0.957 & 9.45{\tiny$\,\pm$.37} & 0.017{\tiny$\,\pm$.004} & 0.343{\tiny$\,\pm$.004} & 0.962{\tiny$\,\pm$.006} & 0.118{\tiny$\,\pm$.008} & 0.205{\tiny$\,\pm$.006} \\
ABMS, $w\!=\!0.8$ & 0.964 & 52.45 & 0.050 & 0.663 & \textbf{1.000} & 0.003 & 0.624 \\
VA-SALD, $\gamma\!=\!8$ & 0.965 & 4.22 & 0.017 & 0.187 & \textbf{1.000} & 0.097 & 0.153 \\
\midrule
\multicolumn{8}{@{}l}{\textit{Pass rate $\approx$ 0.97}} \\
\textit{IS reference, $\gamma\!=\!16$} & \textit{0.980} & \textit{4.35} & \textit{0.001} & \textit{0.142} & \textit{1.000} & \textit{0.000} & \textit{0.180} \\
\rowcolor{oursrow}\multicolumn{1}{@{}>{\columncolor{oursrow}[0pt][\tabcolsep]}l}{\textbf{\method}, $\gamma\!=\!16$} & 0.975 & 4.25 & \textbf{0.001} & \textbf{0.155} & \textbf{1.000} & \textbf{0.000} & \multicolumn{1}{>{\columncolor{oursrow}[\tabcolsep][0pt]}c@{}}{\textbf{0.180}} \\
DPS, $\zeta\!=\!3$ & 0.981 & \textbf{3.85} & 0.029 & 0.217 & \textbf{1.000} & 0.016 & 0.201 \\
TDS, $\gamma\!=\!8$ & 0.980 & 7.47 & 0.012 & 0.338 & 0.960 & 0.116 & 0.242 \\
DAS, $\gamma\!=\!8$ & 0.984 & 12.58 & 0.007 & 0.350 & 0.953 & 0.142 & 0.239 \\
ABMS, $w\!=\!0.4$ & 0.975 & 56.02 & 0.061 & 0.662 & \textbf{1.000} & \textbf{0.000} & 0.628 \\
VA-SALD, $\gamma\!=\!16$ & 0.979 & 5.55 & 0.016 & 0.193 & \textbf{1.000} & 0.089 & 0.170 \\
\midrule
\multicolumn{8}{@{}l}{\textit{Pass rate $\approx$ 0.99}} \\
\textit{IS reference, $\gamma\!=\!32$} & \textit{0.985} & \textit{5.81} & \textit{0.001} & \textit{0.145} & \textit{1.000} & \textit{0.000} & \textit{0.206} \\
\rowcolor{oursrow}\multicolumn{1}{@{}>{\columncolor{oursrow}[0pt][\tabcolsep]}l}{\textbf{\method}, $\gamma\!=\!32$} & 0.988 & \textbf{6.01} & \textbf{0.001} & \textbf{0.155} & \textbf{1.000} & \textbf{0.000} & \multicolumn{1}{>{\columncolor{oursrow}[\tabcolsep][0pt]}c@{}}{\textbf{0.206}} \\
DPS, $\zeta\!=\!10$ & 0.989 & 6.07 & 0.044 & 0.271 & \textbf{1.000} & 0.023 & 0.242 \\
TDS, $\gamma\!=\!16$ & 0.993 & 10.27 & 0.006 & 0.279 & 0.964 & 0.087 & 0.254 \\
DAS, $\gamma\!=\!16$ & 0.991 & 9.04 & 0.005 & 0.273 & 0.957 & 0.109 & 0.234 \\
ABMS, $w\!=\!0.4$ & 0.975 & 56.02 & 0.061 & 0.662 & \textbf{1.000} & \textbf{0.000} & 0.628 \\
VA-SALD, $\gamma\!=\!32$ & 0.987 & 7.12 & 0.012 & 0.189 & \textbf{1.000} & 0.090 & 0.192 \\
\bottomrule
\end{tabular}
\end{table}

\begin{table*}[p]
\centering
\caption{\textbf{Text-prompt conditioning on ImageNet, per prompt}, at the level $\gamma=4$ of \cref{tab:inet_text}. Top: KID ($\times10^3$) against real validation images that the judge finds to satisfy the prompt. Bottom: near-duplicate rate. Means over 3 seeds for the IS references, \method, DAS and VA-SALD, one run for the others. VA-SALD with $r=4$. \textbf{Bold}: the best sampler on the prompt.}
\label{tab:inet_text_prompts}
\vskip 0.06in
\scriptsize
\setlength{\tabcolsep}{3pt}
\begin{tabular}{@{}lccccccc@{}}
\toprule
Sampler & \parbox[b]{0.095\textwidth}{\centering a dog} & \parbox[b]{0.095\textwidth}{\centering a close-up of an animal} & \parbox[b]{0.095\textwidth}{\centering a boat on the water} & \parbox[b]{0.095\textwidth}{\centering a bird near water} & \parbox[b]{0.095\textwidth}{\centering a dog indoors} & \parbox[b]{0.095\textwidth}{\centering an insect on a plant} & \parbox[b]{0.095\textwidth}{\centering a fish in the water} \\
\midrule
\multicolumn{8}{@{}l}{\textit{KID$\downarrow$}} \\
\textit{IS reference} & \textit{1.73} & \textit{1.02} & \textit{4.37} & \textit{2.71} & \textit{1.84} & \textit{0.87} & \textit{3.64} \\
\rowcolor{oursrow}\multicolumn{1}{@{}>{\columncolor{oursrow}[0pt][\tabcolsep]}l}{\textbf{\method{} (ours)}} & \textbf{1.72} & \textbf{1.42} & \textbf{4.33} & \textbf{2.56} & 1.84 & \textbf{1.29} & \multicolumn{1}{>{\columncolor{oursrow}[\tabcolsep][0pt]}c@{}}{3.17} \\
\textit{IS reference (RDM)} & \textit{1.97} & \textit{1.74} & \textit{5.53} & \textit{4.04} & \textit{2.52} & \textit{1.34} & \textit{4.59} \\
DPS, $\zeta\!=\!1$ & 1.91 & 1.99 & 5.76 & 4.07 & \textbf{1.47} & 2.68 & \textbf{2.96} \\
TDS, $\gamma\!=\!2$ & 3.00 & 1.87 & 5.32 & 14.90 & 3.07 & 6.56 & 47.81 \\
DAS, $\gamma\!=\!4$ & 11.53 & 2.82 & 14.77 & 9.36 & 3.23 & 4.25 & 20.21 \\
ABMS, $w\!=\!0.1$ & 35.24 & 5.41 & 30.63 & 35.10 & 10.04 & 54.41 & 23.52 \\
VA-SALD, $\gamma\!=\!4$ & 2.03 & 1.56 & 7.60 & 4.16 & 2.27 & 1.91 & 4.24 \\
\midrule
\multicolumn{8}{@{}l}{\textit{Near-duplicate rate$\downarrow$}} \\
\textit{IS reference} & \textit{0.000} & \textit{0.000} & \textit{0.000} & \textit{0.000} & \textit{0.000} & \textit{0.000} & \textit{0.000} \\
\rowcolor{oursrow}\multicolumn{1}{@{}>{\columncolor{oursrow}[0pt][\tabcolsep]}l}{\textbf{\method{} (ours)}} & \textbf{0.000} & \textbf{0.000} & \textbf{0.000} & \textbf{0.000} & \textbf{0.000} & \textbf{0.000} & \multicolumn{1}{>{\columncolor{oursrow}[\tabcolsep][0pt]}c@{}}{\textbf{0.000}} \\
\textit{IS reference (RDM)} & \textit{0.003} & \textit{0.009} & \textit{0.053} & \textit{0.004} & \textit{0.000} & \textit{0.004} & \textit{0.226} \\
DPS, $\zeta\!=\!1$ & \textbf{0.000} & 0.006 & 0.004 & \textbf{0.000} & \textbf{0.000} & \textbf{0.000} & 0.098 \\
TDS, $\gamma\!=\!2$ & 0.042 & 0.086 & 0.080 & 0.062 & 0.044 & 0.064 & 0.468 \\
DAS, $\gamma\!=\!4$ & 0.061 & 0.070 & 0.127 & 0.068 & 0.051 & 0.099 & 0.347 \\
ABMS, $w\!=\!0.1$ & \textbf{0.000} & 0.018 & 0.004 & \textbf{0.000} & \textbf{0.000} & \textbf{0.000} & 0.036 \\
VA-SALD, $\gamma\!=\!4$ & \textbf{0.000} & 0.011 & 0.095 & 0.013 & 0.008 & 0.029 & 0.419 \\
\bottomrule
\end{tabular}
\end{table*}

\begingroup
\makeatletter
\renewenvironment{table}[1][]{\par\vspace{4pt}\noindent\begin{minipage}{\linewidth}\def\@captype{table}}{\end{minipage}\par\vspace{8pt}}
\makeatother
\begin{table}[t]
\centering
\caption{\textbf{Replay needs the maximal coupling.} A two-dimensional checkerboard target whose density is known on a grid, one run with $n=5000$ particles, and 5000 replayed samples. TV distance to the target on $0.2\times0.2$ bins. For comparison, 5000 independent samples of the target have TV 0.163, the sampling floor. Sharing: the mean number of replayed samples that jump to the same recorded draw.}
\label{tab:replay}
\vskip 0.06in
\small
\setlength{\tabcolsep}{5pt}
\begin{tabular}{@{}lcccc@{}}
\toprule
 & Particles moved & \multicolumn{2}{c}{TV to the target$\downarrow$} & \\
\cmidrule(lr){3-4}
Selection & per selection & run & replay & Sharing$\downarrow$ \\
\midrule
\rowcolor{oursrow}\multicolumn{1}{@{}>{\columncolor{oursrow}[0pt][\tabcolsep]}l}{\textbf{Maximal coupling (\method)}} & 5\% & \textbf{0.191} & \textbf{0.183} & \multicolumn{1}{>{\columncolor{oursrow}[\tabcolsep][0pt]}c@{}}{\textbf{1.34}} \\
Multinomial resampling & 100\% & 0.312 & 0.348 & 3.48 \\
\bottomrule
\end{tabular}
\end{table}
\endgroup

\subsection{Replay and the Maximal Coupling}\label{app:exp-replay}

Replay uses the record only when a particle jumps, so the error of the record enters \eqref{eq:replayerror} weighted
by the jump probabilities, which the maximal coupling makes as small as possible (\cref{lem:coupling,thm:replay}). To
show what happens
otherwise, we run \method{} on a two-dimensional checkerboard whose density is known on a grid, with $n=5000$
particles, once with the maximal coupling and once with multinomial resampling, which is also unbiased. In both cases we
replay 5000 samples from the record and compute the total variation distance to the target on bins of size $0.2\times0.2$, whose probabilities we compute
on the grid. Five thousand independent samples of the target have a total variation of 0.163, which is the floor for
this sample size. With the maximal coupling, about 5\% of the particles change position at a selection, and replayed
samples are as accurate as the particles of the run (\cref{tab:replay}). Multinomial resampling redraws every particle
at every selection. A replayed particle then jumps to a recorded draw at every step, the error of the record enters
\eqref{eq:replayerror} with weight one, and replayed samples share recorded draws 3.5 times on average. Their total
variation rises to 0.348, against 0.183 with the maximal coupling. Since both selections are unbiased, the
difference comes only from how much of the run each replayed particle must reuse, which is what the maximal coupling
minimises.

\paragraph{Size of the record.} Each selection records $P=2000$ draws from its excess law. On the same checkerboard
with $n=10^4$ particles, records of $P=250$, 1000 and 4000 draws give replayed samples a total variation
of 0.143, 0.130 and 0.126 (means over three runs). The particles of the same runs have
0.136 to 0.138, and $10^4$ independent samples of the target have 0.116. From $P=1000$ on, replayed samples are
more accurate than the particles of the run, so $P=2000$ suffices.

\clearpage

\subsection{Compute Resources}\label{app:exp-compute}

The runs of \method{} and of all samplers ran as single-GPU jobs on NVIDIA RTX A6000 GPUs (48\,GB) of a SLURM cluster,
and some baseline and evaluation jobs ran on NVIDIA RTX 6000 Ada and A100 (80\,GB) GPUs of the same cluster. The CPU
times of \cref{tab:cost} were measured on one laptop with an Apple M4 Pro processor. All samplers are implemented in
JAX, except the guided samplers of the latent DDPM of \citet{yao2026training} and of the RDM, which run in PyTorch.
PyTorch also runs these two models, the DiffAE decoders, the encoder and decoder of RCG, the Perception Encoder, the
judge and the feature extractors. For the guided samplers of the RDM, the classifier and the text probe are evaluated in PyTorch with
the same weights as in JAX. The autoencoders, the encoder, decoder and RDM of RCG, and the judge are pretrained models,
and their cost is not included in any of our timings.

%% file: AppendixRelatedWork.tex
\section{Further Related Work}\label{app:related}

This appendix discusses the work related to \method{} in more detail than \cref{sec:related}.

\paragraph{Memorisation, generalisation and training-free generation.} The onset of memorisation in diffusion models has
been located in the dynamics of sampling and of training \citep{biroli2024dynamical,bonnaire2025why} and in the capacity
of the network \citep{ye2026provable}. Copies of training images are detected by retrieval features
\citep{carlini2023extracting,somepalli2023diffusion}. Generalisation has been traced to geometry-adaptive bases
\citep{kadkhodaie2024generalization}, to locality and equivariance
\citep{kamb2025analytic,niedoba2025towards,lukoianov2025locality}, and to a smoothing of the empirical score
\citep{chen2026interpolation,gabriel2025kernel,zhou2026smoothing}. In the log domain, this smoothing acts along the data
manifold rather than across it \citep{farghly2025diffusion}. Training-free generators use the empirical score directly.
Nearest-neighbour estimators make it cheap to evaluate \citep{niedoba2024nearest}, but followed exactly it still returns
the training points. Closed-form diffusion models smooth it inside the sampling flow and generate convex combinations of
barycentres of training subsets \citep{scarvelis2025closed}. Sliced-Wasserstein flows instead transport particles
towards the data \citep{liutkus2019sliced}. The density that \method{} samples was introduced together with Langevin
samplers \citep{yao2026training}: interacting particles that hold the moments, and independent chains on an estimated
tilt. None of these generators samples posteriors.

\paragraph{Tempering, SMC and gradient flows.} Annealed importance sampling moves particles through a sequence of
densities by weighting and MCMC moves \citep{neal2001annealed}. SMC samplers add resampling
\citep{delmoral2006sequential,delmoral2004feynman,chopin2020introduction}, and adaptive schemes choose the temperatures
from the effective sample size \citep{jasra2011inference,zhou2016toward,beskos2016convergence}.
\citet{grosse2013annealing} replace the geometric path by one that averages moments. Our path instead holds the moments
fixed, and its thermodynamic length \citep{crooks2007measuring} sets the number of steps. Tempering is a discretised
Fisher--Rao gradient flow \citep{chopin2024connection}, and Fisher--Rao dynamics have also been studied as samplers
\citep{lu2019accelerating,domingoenrich2023explicit,chen2026sampling,crucinio2026properties}. \Cref{thm:frflow} gives
their moment-constrained counterpart. Learned transports \citep{wu2020stochastic,arbel2021annealed,matthews2022continual}
and diffusion-based samplers \citep{zhang2022path,vargas2023denoising,grenioux2026diffusion} train networks to carry mass
to a target. \method{} needs no network, because its start already has a mode at every training point. Standard
resampling redraws every particle \citep{douc2005comparison}, and independent resampling pays for independence at every
step \citep{lamberti2017independent}. A maximal coupling \citep{lindvall1992lectures}, as used in unbiased MCMC
\citep{jacob2020unbiased}, moves the fewest particles and lets each act alone, which makes replay possible.

\paragraph{Conditional generation with diffusion priors.} With a diffusion prior, exact posterior sampling is
intractable in general \citep{gupta2024diffusion}. Guidance methods approximate the score of the likelihood along the
denoising path \citep{chung2023diffusion,song2023pseudoinverse,yang2024guidance,ren2026one}, and they do not sample the
true posterior \citep{geyfman2026calibrated}. SMC methods correct guided proposals by importance weights
\citep{trippe2023diffusion,wu2023practical,cardoso2024monte,dou2024diffusion,gleich2026multilevel}, temper the
likelihood \citep{kim2025test}, or steer the denoising path by Feynman--Kac potentials
\citep{singhal2025general,skreta2025feynman}; \citet{janati2025bridging} review this line. Like \method{}, they are
consistent as the number of particles grows, but in high dimension their weights degenerate. All of these methods
condition an implicit prior along the denoising path. \method{} conditions an explicit prior along a likelihood path, on
which every density is known up to a constant. Its weights are therefore exact, and every move is Metropolis-adjusted.

Tempered guided diffusion \citep{makris2026tempered} is the closest to our conditioning. Its SMC targets are tempered
posteriors over clean signals, the prior times a power $\lambda$ of the likelihood with $\lambda$ rising to one, which
is the likelihood path of \cref{sec:replay}, and its particles are weighted by the same incremental likelihood ratios.
Its prior, however, is a diffusion model. Particles therefore move between tempering levels by re-noising and an
approximate guided reconstruction, whose density is neither evaluated nor corrected by a weight, and its consistency is
proved for exact reconstructions only. Its image experiments address inverse problems and report single
reconstructions. With an explicit prior, the moves of \method{} are Metropolis-adjusted kernels that leave each
tempered posterior invariant, so this approximation does not arise.

Slowly annealed Langevin dynamics \citep{nitanda2026slowly} targets the same kind of tilted distribution, the prior
times $e^{-f}$ for a guide $f$, using only the score of a pretrained model and the gradient of the guide. It follows the
guided path by a Langevin diffusion in slowed time and adds the transport velocity of the pretrained marginals, so that
the slowdown only has to correct the deviation that the guide induces. Its guarantees are non-asymptotic bounds in
relative entropy, governed by functional inequalities of the intermediate targets and by the complexity of the path,
for an exact score. This is transport along the denoising path with unadjusted steps, whose error vanishes as the
annealing slows and the step size shrinks. \method{} instead reweights along a likelihood path on an explicit prior,
with exact weights and Metropolis-adjusted moves, and its error vanishes as the number of particles grows.